\pdfoutput=1
\documentclass{article}

\usepackage{microtype}
\usepackage{graphicx}
\usepackage{booktabs}
\PassOptionsToPackage{table}{xcolor}

\usepackage{hyperref}

\usepackage[preprint]{icml2026}
\usepackage{amsmath,amssymb,amsfonts}
\usepackage{mathtools}
\usepackage{nicefrac}
\usepackage{placeins}
\usepackage{needspace}
\usepackage{tikz}
\usepackage[siunitx]{circuitikz}
\usetikzlibrary{arrows.meta, positioning, shapes.geometric, calc, fit, decorations.pathmorphing, decorations.pathreplacing, patterns}

\definecolor{cpblue}{RGB}{35,89,140}
\definecolor{cpgreen}{RGB}{46,139,87}
\definecolor{cpred}{RGB}{188,60,63}
\definecolor{cporange}{RGB}{220,124,38}
\definecolor{cppurple}{RGB}{127,119,221}
\definecolor{dissipred}{RGB}{180,50,50}
\newcommand{\compositionfocus}[2][cpblue]{\begingroup\setlength{\fboxsep}{1.5pt}%
  \colorbox{#1!10}{$\displaystyle\color{#1!80!black}#2$}\endgroup}
\newcommand{\compositionabove}[3][cpblue]{\begingroup\color{#1!80!black}%
  \overbrace{\compositionfocus[#1]{#2}}^{\mathclap{\text{#3}}}\endgroup}
\newcommand{\compositionbelow}[3][cpblue]{\begingroup\color{#1!80!black}%
  \underbrace{\compositionfocus[#1]{#2}}_{\mathclap{\text{#3}}}\endgroup}
\definecolor{loopdata}{HTML}{168579}
\definecolor{loopmodel}{HTML}{2166AC}
\definecolor{loopchoice}{HTML}{A54262}
\DeclareRobustCommand{\querydata}[1]{\textcolor{loopdata}{#1}}
\DeclareRobustCommand{\querymodel}[1]{\textcolor{loopmodel}{#1}}
\DeclareRobustCommand{\querychoice}[1]{\textcolor{loopchoice}{#1}}
\DeclareRobustCommand{\queryref}[1]{\begingroup\colorlet{querystepcolor}{.}%
  \hypersetup{linkcolor=querystepcolor}\hyperlink{query:#1}{\textsf{#1}}\endgroup}
\newcommand{\querycomment}[1]{{\small\itshape #1}\par\vspace{2pt}}
\newcommand{\querycall}[4]{%
  \STATE \hypertarget{query:#1}{\colorbox{#2!7}{%
    \parbox{\dimexpr\linewidth-2\fboxsep\relax}{%
      \textcolor{#2}{\textbf{#1}\quad #3}\\[2pt]
      {\footnotesize #4}}}}%
}
\newcommand{\goodcell}[1]{\cellcolor{cpgreen!20}{#1}}
\newcommand{\badcell}[1]{\cellcolor{cpred!20}{#1}}
\newcommand{\warncell}[1]{\cellcolor{cporange!22}{#1}}

\newcommand{\coresem}[1]{\textcolor{cpblue!80!black}{#1}}
\newcommand{\couplesem}[1]{\textcolor{cporange!80!black}{#1}}
\newcommand{\inputsem}[1]{\textcolor{cpgreen!50!black}{#1}}

\usepackage{pgfplots}
\pgfplotsset{compat=1.17}

\usepackage{tabularx}
\usepackage{float}
\usepackage{multirow}
\usepackage{algorithm}
\usepackage{algorithmic}

\usepackage{amsthm}
\theoremstyle{plain}
\newtheorem{theorem}{Theorem}[section]
\newtheorem{proposition}[theorem]{Proposition}
\newtheorem{lemma}[theorem]{Lemma}
\newtheorem{corollary}[theorem]{Corollary}
\theoremstyle{definition}

\newtheorem{remark}[theorem]{Remark}

\newcommand{\R}{\mathbb{R}}
\newcommand{\half}{\tfrac{1}{2}}
\newcommand{\T}{\top}

\newcommand{\Ham}{H}
\newcommand{\Jmat}{J}
\newcommand{\Rmat}{R}
\newcommand{\Mmat}{M}
\newcommand{\Dmat}{D}

\newcommand{\Cmat}{\mathbf{C}}
\newcommand{\BigO}{\mathcal{O}}
\newcommand{\mat}[1]{\mathbf{#1}}
\renewcommand{\vec}[1]{\boldsymbol{#1}}
\newcommand{\diag}{\mathrm{diag}}
\newcommand{\pd}[2]{\frac{\partial #1}{\partial #2}}

\newcommand{\dt}{\Delta t}

\newcommand{\Bmat}{\mathbf{B}}
\newcommand{\Ctrue}{\mathbf{C}_{\mathrm{true}}}

\newcommand{\lawunk}{\textsc{Law-unknown}}

\usepackage{pifont}

\newcommand{\best}[1]{{\boldmath$#1$}}

\icmltitlerunning{C-PHAST: Compositional Port-Hamiltonian World Models for Structured Dynamics Transfer}

\begin{document}
\onecolumn

\icmltitle{C-PHAST: Compositional Port-Hamiltonian World Models for Structured Dynamics Transfer}

% Author information
\begin{icmlauthorlist}
\icmlauthor{Shubham Bhardwaj}{utexas,mihawk}
\icmlauthor{Chandrajit Bajaj}{utexas}
\end{icmlauthorlist}

\icmlaffiliation{utexas}{Department of Computer Science, Oden Institute for Computational Engineering and Sciences, The University of Texas at Austin, Austin, TX, USA}
\icmlaffiliation{mihawk}{Mihawk.ai}

\icmlcorrespondingauthor{Shubham Bhardwaj}{shubham.bhardwaj@utexas.edu}

\icmlkeywords{Port-Hamiltonian systems, world models, compositional dynamics, structured dynamics transfer, physics-informed machine learning, dissipative dynamics}
\hypersetup{pdfsubject={arXiv preprint, 2026}}

\vskip 0.3in

\printAffiliationsAndNotice{}

% ===========================================================================
% Abstract
% ===========================================================================
\begin{abstract}
Predicting how a physical system behaves after a structural change, such as wiring a new generator into a power grid or reusing a leg model on another robot, is hard because the proposed configuration has no training data and testing it directly risks failure.
We introduce C-PHAST, a compositional port-Hamiltonian world model that separates how components store and dissipate energy from how they interact.
Repeated components share one learned local law, while power-preserving interconnections assemble them into new configurations without retraining and infer hidden starting states from partial measurement histories.
For known linear systems, we establish when one component's damping drains energy from another and when an existing sensor improves estimation of a hidden state elsewhere.
We also derive error margins under which predictions certify which of two proposed configurations scores better.
Across microgrid reconfiguration, partial-sensing forecasting, and zero-shot quadruped transfer, C-PHAST outperforms compositional and black-box baselines.
On real Boston Dynamics Spot recordings, a compact composed model matches far larger unconstrained world models on battery-cost movement selection.
Probing those exact trained models without refitting exposes what trajectory replay conceals.
Unconstrained baselines fit gait correlations and break under direct torque, coasting, or payload changes, whereas C-PHAST learns causal mechanics that stay passive, equivariant, and physically editable without retraining.
\end{abstract}

\begin{center}
\small\textbf{Project page, 3D rollout videos, and interactive demos:} \url{https://shubham-bhardwaj.com/cphast/}
\end{center}

% ===========================================================================
% Figures (physical teaser and decision-loop overview)
% ===========================================================================
% NOTE: the old world_model_pipeline.tex is not input here. A scoped C-PHAST
% critic-interface figure can be added near the Method rollout operator.
% Opening figures are introduced beside their questions in Section 1.

% ===========================================================================
% 1. Introduction
% ===========================================================================
\section{Introduction}
\label{sec:intro}

\begin{figure}[H]
\centering
\includegraphics[width=\textwidth]{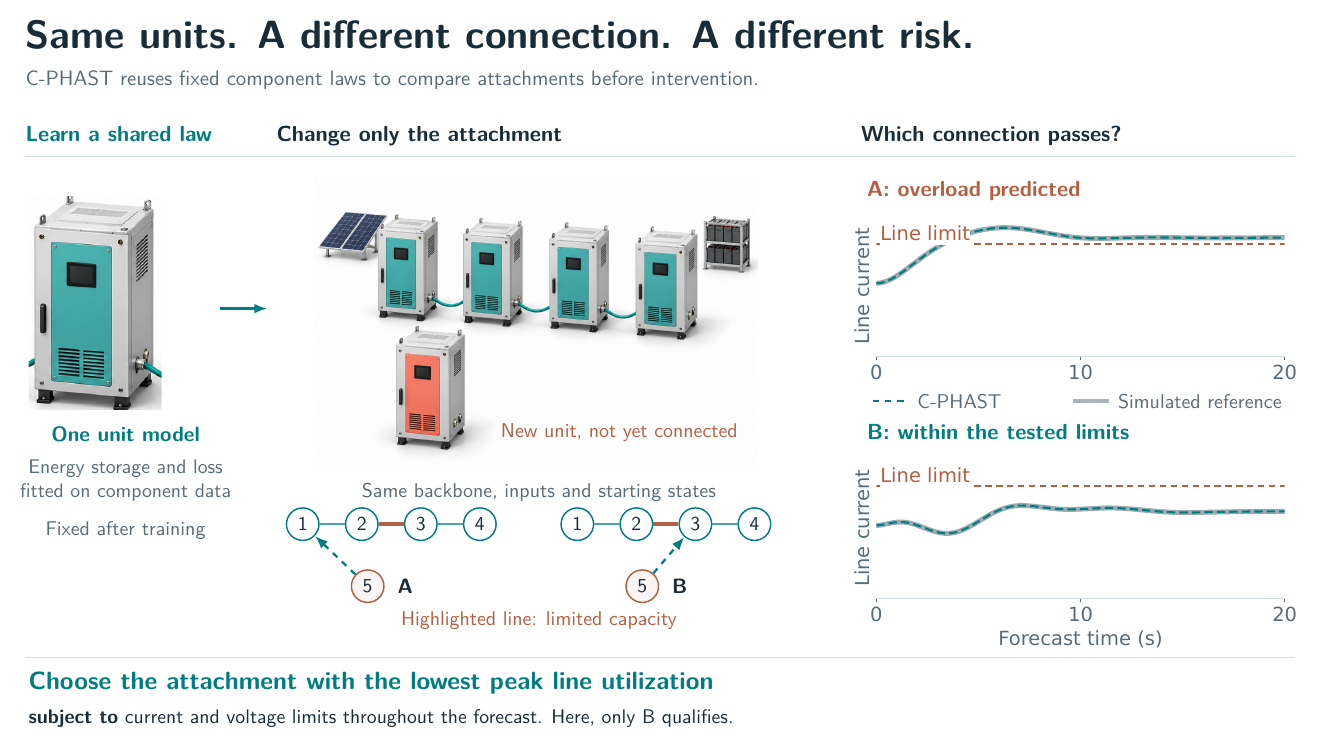}
\caption{\textbf{How attachment location governs overload risk under fixed component laws.}
In this saved simulation starting from supplied states, wiring, and line laws,
connecting unit~5 at bus~A overloads the highlighted line while connecting it
at bus~B stays within the synthetic current and voltage limits, and C-PHAST's
forecast tracks the independent physical reference closely in both cases. The
equipment drawings are schematic while the current traces are simulated data.
Appendix~\ref{app:attachment-screen} defines the peak-current screening rule
and explains how this illustrative scenario is separate from the
headline voltage-error benchmark.}
\label{fig:reconfiguration-question}
\end{figure}

Before adding a distributed generation unit (DGU) to a direct-current (DC) microgrid, an operator must decide where it should attach.
The existing wiring can remain unchanged, yet the new connection can redistribute currents throughout the enlarged network and overload a line (Figure~\ref{fig:reconfiguration-question}).
The unit and line may be familiar; their joint response in this connection has not been observed.
Trying the connection to collect data risks the very failure the operator wants to foresee.
Can we predict how the enlarged network will behave using what we have learned about its components?

Reusing component laws is only part of the prediction.
The network already carries currents and stores energy, but its sensors may reveal only voltages.
A forecast must infer its starting state from these measurements and return physical quantities that can be checked against operating limits.
Underestimating a current can hide an overload; an overly pessimistic forecast can reject a useful connection.
The operator needs a world model, a learned simulator of these candidate futures.

\Needspace{8\baselineskip}
We introduce \textbf{C-PHAST} (Compositional Port-Hamiltonian Architecture for Structured Temporal Dynamics), which extends PHAST to systems assembled from reusable component models.
Components of the same type, such as DGUs or lines, share one law for energy storage and dissipation; we supply known laws and learn the uncertain ones from training trajectories (Table~\ref{tab:cphast-regimes-intro}).
Components exchange power through ports, pairs of variables such as voltage and current whose product is power.
In a power-preserving connection, power leaving one component enters others, and for a fixed connection the assembled system has an equivalent monolithic pH representation~\citep{ehrhardt2025coupling}.

\begin{figure}[H]
\centering
\includegraphics[width=\textwidth]{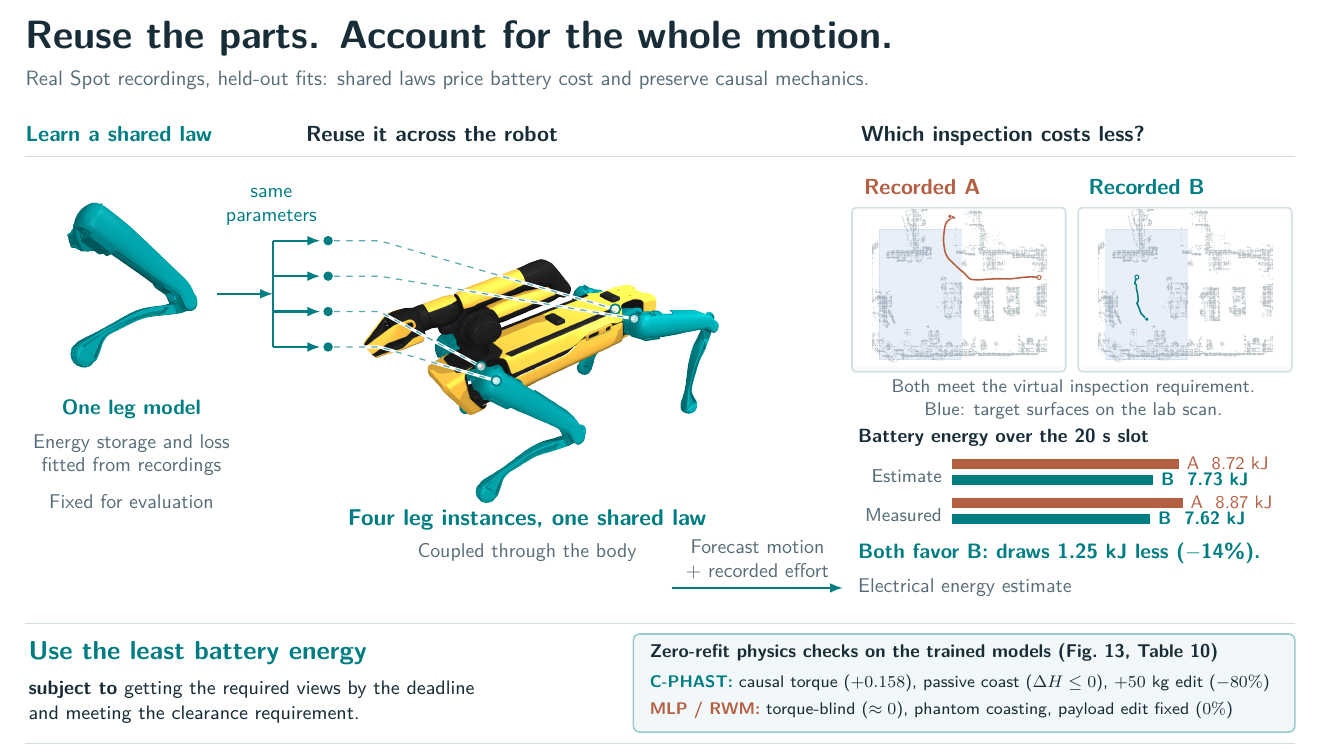}
\caption{\textbf{Reusing one shared leg law across Spot to compare whole-motion battery cost.}
Four instances of a single learned leg law (dashed leaders) are coupled through
the body and driven by recorded body wrenches, raw motor torques, and binary
stance flags through the shared contact port, restarting every second while
recorded arm work enters the electrical readout. Across these two held-out
recordings that both satisfy the virtual lab-scan coverage and clearance
requirements, C-PHAST's retrospective energy estimates and Spot's battery meter
agree that movement~B draws 1.25\,kJ less (14\%) in this held-out comparison
rather than a command-only plan, with each recording scored by its own
leave-one-recording-out fit. The robot rendering illustrates the model, and the
bottom-right panel previews the zero-refit physical-consistency checks detailed
alongside the unified five-model benchmark in Section~\ref{sec:results:spot-energy}
and Tables~\ref{tab:spot-matched-pending}--\ref{tab:spot-perturbation-audit}
(pair selection in Appendix~\ref{app:spot-energy}; linked camera and map views
in Figure~\ref{fig:spot-linked-views}).}
\label{fig:changed-systems}
\end{figure}

\phantomsection\label{sec:intro:study-questions}
Reusing component laws also lets us test whether a compact physical world model can price whole-body motion on real hardware, and whether it does so through causal mechanics rather than replay correlation.
On Boston Dynamics Spot, one shared leg law is instantiated across four legs coupled through the body.
For recorded inspection movements that obtain the required views in time, C-PHAST predicts leg motion from physical wrenches, motor torques, and stance flags, and a calibrated electrical readout ranks candidates by measured battery cost (Figure~\ref{fig:changed-systems}).
We pair this battery-selection benchmark against far larger unconstrained world models with zero-refit physical interventions, including direct torque steps, unforced coasting, left--right reflection, and torso payload edits, to test whether each predictor obeys mechanics out of distribution (Section~\ref{sec:results:spot-energy}).
A separate simulation transfer study asks how much of a learned leg law survives when the body itself changes, reusing a model trained on ANYmal-D directly on Go2 without retraining (Section~\ref{sec:results:isaaclab}).

Connections can also create behavior no component shows alone.
A component that keeps oscillating in isolation may lose energy when a connection carries its disturbance energy toward damping elsewhere.
Similarly, a hidden state may become visible through its effect on an existing sensor in another component.
No damper or sensor has been added; the connection changes what the existing ones can do.
Our known-linear-system analyses establish when these become emergent properties of the assembled system (Section~\ref{sec:method:interconnection-effects}).

Existing methods already learn reusable dynamics or infer hidden states.
Compositional port-Hamiltonian (pH) neural networks learn subsystem models and combine them through known or learned interconnections, integrating from supplied subsystem states~\citep{neary2023compositional}.
N-PHDAE embeds learned electrical laws in differential-algebraic equations and composes subsystems through known circuit constraints~\citep{neary2024nphdae}.
PHAST forecasts a single system with structured energy and damping and estimates its starting state from measurement histories~\citep{phast2025}, and CT-SUBNET estimates the state of a fixed system from its input and output history with a learned encoder~\citep{beintema2023ctsubnet}.
Local models and state estimates also serve voltage control~\citep{tucci2016lineindependent,sadabadi2018plugandplay}, current sharing~\citep{cucuzzella2018robust}, and protection~\citep{liu2018protection}.
Comparing proposed configurations needs these pieces in one predictor: laws reused across instances of a type, a starting state estimated through those same laws, and a test of whether its remaining errors permit a reliable choice.

\begin{figure}[H]
\centering
\begin{tikzpicture}[font=\fontsize{9}{11}\selectfont,
 box/.style={draw,align=center,inner sep=7pt,text width=3.6cm,minimum height=1cm},
 info/.style={-{Latex},thick,loopdata},
 query/.style={-{Latex},thick,dashed,loopmodel},
 act/.style={-{Latex},thick,black!75},
 lab/.style={align=center,inner sep=2pt,font=\fontsize{8}{10}\selectfont}]
\node[box,draw=loopchoice,fill=loopchoice!4] (decision) at (0,0)
 {\textbf{External decision maker}\\Human or controller\\Propose, compare, choose};
\node[box,draw=loopmodel,fill=loopmodel!4] (predictor) at (8.2,0)
 {\textbf{C-PHAST predictor}\\Predict candidate futures};
\node[box,draw=black!65,fill=black!3] (plant) at (0,-2.3)
 {\textbf{Physical system}\\Plant and environment};
\node[box,draw=loopdata,fill=loopdata!4] (history) at (8.2,-2.3)
 {\textbf{Recorded history}\\Measurements and\\known inputs};
\draw[query] (decision.north)--(0,1.35)--node[lab,above=2pt] {Proposed connections\\and inputs} (8.2,1.35)--(predictor.north);
\draw[query] ($(predictor.west)+(0,-.3)$)--node[lab,above=2pt] {Predicted responses\\and possible failures} ($(decision.east)+(0,-.3)$);
\draw[act] (decision.south)--node[lab,right] {Execute chosen\\command} (plant.north);
\draw[info] (plant.east)--node[lab,above=2pt] {Measurements and\\known inputs} (history.west);
\draw[info] (history.north)--(predictor.south);
\end{tikzpicture}
\caption{\textbf{Separating physical prediction from external decision making.}
Given measurement histories and known inputs, C-PHAST forecasts how proposed
configurations and input sequences will evolve, while a human operator or
external controller compares those physical consequences and executes the
chosen action. Dashed arrows carry hypothetical queries and predictions, and
solid arrows carry measurements or executed commands.}
\label{fig:decision-overview}
\end{figure}
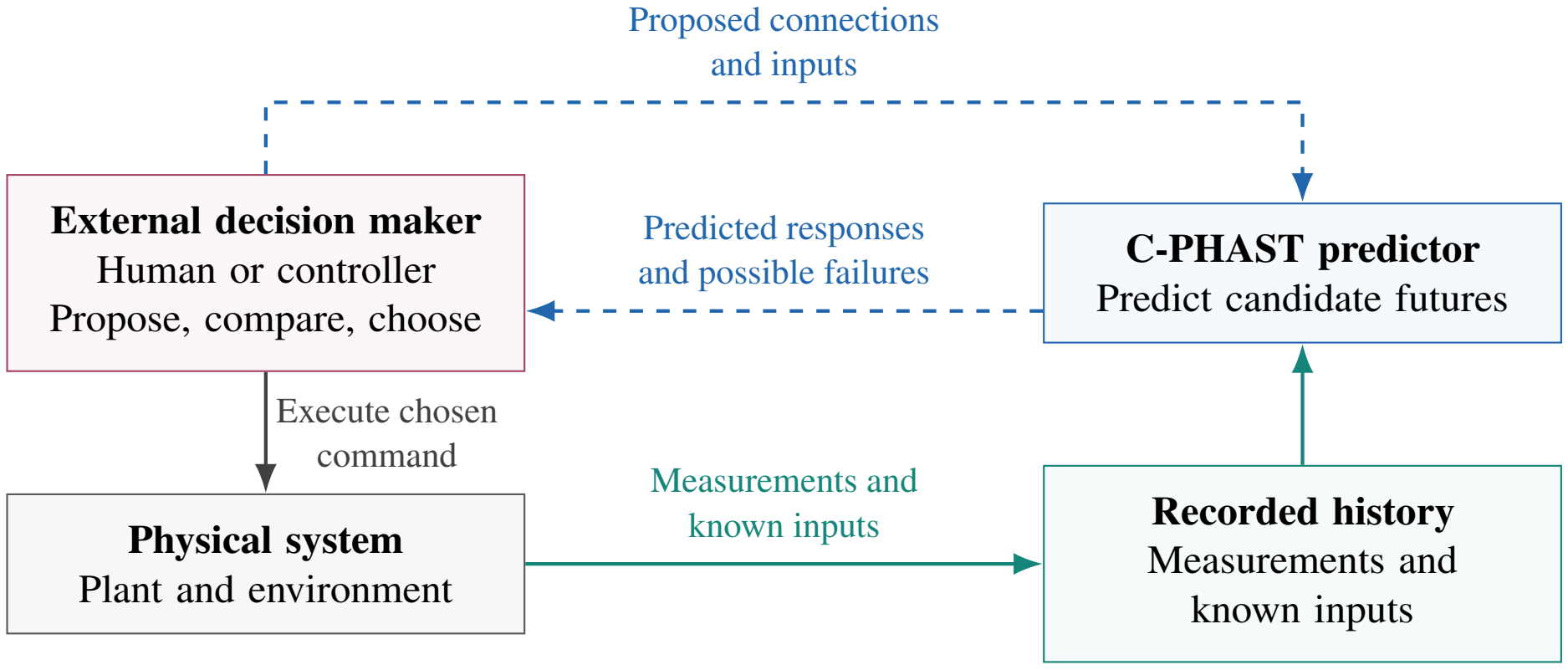

\paragraph{Training and query are separate.}
Training fits the shared component laws to recorded trajectories (Section~\ref{sec:method:calibration}).
A query keeps those laws fixed while estimating the existing system's present state from partial measurement histories.
It retains that estimate for each candidate's existing components and takes supplied starting states for added components (Figure~\ref{fig:candidate-query}).
The assembled model predicts how each candidate evolves, with explicit accounting of stored energy, exchanged power and dissipation.
In the microgrid, the model returns voltages and currents from the learned storage laws, allowing an external operator or controller to check operating limits and compare candidates (Figure~\ref{fig:decision-overview}).
Algorithm~\ref{alg:cphast_query} lists these steps in the order they run, and Section~\ref{sec:method:query} explains each.
Table~\ref{tab:study-changes} maps these capabilities to experiments, listing what each changes and what it holds fixed.

\Needspace{8\baselineskip}
\subsection{Contributions}
\begin{enumerate}
\item \textbf{Predicting proposed systems from reusable laws.}
We extend PHAST from a single-system model to a predictor of proposed configurations, combining history-based state inference with reusable component laws and physical readouts.
The laws stay fixed during a query: existing components retain their estimated states, while additions receive supplied starting states.
The predictions expose candidate responses and possible operating-limit violations before intervention (Section~\ref{sec:method}).

\item \textbf{When interconnection creates emergent properties.}
For known linear--quadratic systems, we establish conditions under which a lossless connection increases expected energy dissipation through existing damping, or improves estimation of a hidden initial state using existing sensors (Sections~\ref{sec:composition-dissipation}--\ref{sec:composition-inference}).
The component laws stay fixed; the results identify when changing their interaction improves these collective properties.

\item \textbf{Reliable comparisons under prediction uncertainty.}
Under stated model, integration and estimation assumptions, we propagate prediction errors into margins for candidate rankings and operating-limit checks (Section~\ref{sec:guarantees}).
For affine state assignments, known affine dynamics and quadratic scores, we retain shared starting-state uncertainty when bounding score differences.
This resolves comparisons that separate candidate bounds can leave undecided (Appendix~\ref{app:paired-candidate-bounds}).

\Needspace{4\baselineskip}
\item \textbf{Evidence of reuse and physical-cost prediction.}
Electrical composition provides the main test: from supplied starting states, fixed learned nonlinear DGU laws predict unseen five-unit networks with \textbf{65-fold} lower mean voltage RMSE (49.7--105.3$\times$ per complete paired fit) than compositional pHNNs (Table~\ref{tab:nonlinear-composition-comparison}), and connected-network-calibrated C-PHAST models screen all \textbf{60/60} proposed attachments without error (Table~\ref{tab:attachment-screen}).
A separate sensing study improves hidden-current prediction from noisy voltage histories and known inputs on a fixed network relative to CT-SUBNET (Table~\ref{tab:ct-subnet-sensing}).
Learned leg dynamics transfer from ANYmal-D to Go2 without retraining (Table~\ref{tab:isaaclab-transfer}).
On real Spot hardware recordings with shared physical inputs, a compact composed model matches an unconstrained MLP in battery-cost movement selection (\textbf{90.5\%} near-best across 4,152 menus) while outperforming parameter-matched monolithic PHAST and far larger recurrent world models (RWM and DreamerV3 RSSM) in selection or mechanical work error (Table~\ref{tab:spot-matched-pending}).
Testing those same trained models under direct physical interventions without refitting separates causal mechanics from replay correlation: whereas MLP and RWM are over three orders of magnitude insensitive to direct motor torques (by mean $|\text{slope}|$), drift during unforced coasting, and ignore structural payload edits, C-PHAST recovers physical torque-to-acceleration mechanics, strictly dissipates unforced energy ($\Delta H\le 0$), preserves left--right equivariance, and adapts directly to $+50$~kg torso payload changes without retraining (Section~\ref{sec:results:spot-energy}, Table~\ref{tab:spot-perturbation-audit}).
\end{enumerate}

We test component reuse, hidden-state estimation and decision quality in separate studies; the certified-ranking results use known laws.

% ===========================================================================
% 2. Related Work
% ===========================================================================
\section{Related Work}
\label{sec:related}

\paragraph{Closest prior art.}
Three methods come closest, and each supplies one of the pieces a predictor of proposed configurations needs.
\emph{Compositional pH neural networks}~\citep{neary2023compositional} learn subsystem models and combine them through known or learned interconnections; with known coupling they need no data from the composite system, and they integrate from supplied subsystem states.
\emph{N-PHDAE}~\citep{neary2024nphdae}, the closest electrical predecessor, learns circuit laws inside differential-algebraic equations and composes subsystems through interface currents and voltage-equality constraints.
\emph{CT-SUBNET}~\citep{beintema2023ctsubnet} estimates the state of a fixed system from its input and output history with a learned encoder.
C-PHAST builds on PHAST~\citep{phast2025}, our single-system model with structured energy and damping and history-based initialization.

\paragraph{What C-PHAST does differently.}
It shares one law among all components of a type, estimates the starting state from incomplete measurements \emph{through} those fixed laws rather than with a separate encoder, and returns physical readouts for a supplied candidate configuration.
Against compositional pHNNs, the difference is the starting state and the shared laws; against N-PHDAE, storage states are connected through power-preserving incidence ports, which avoids independent algebraic coordinates for the circuits we model but does not represent algebraic constraints as N-PHDAE does; against CT-SUBNET, the state estimate can be carried to a network that was not trained on.
Algebraic consistency and state estimation solve different problems: the former finds compatible algebraic variables given storage states; the latter infers hidden states from observations.
We compare with compositional pHNN and N-PHDAE in the electrical studies, and with CT-SUBNET in the sensing study (Tables~\ref{tab:nonlinear-dgu-five-fit}, \ref{tab:nonlinear-composition-comparison}, \ref{tab:attachment-screen} and~\ref{tab:ct-subnet-sensing}).
Neither reusable physical components nor partial observation alone distinguishes C-PHAST: Poisson--Dirac networks~\citep{khosrovian2025podinn} and Dirac-interconnected neural elements~\citep{li2026dine} learn components together with their interconnection, and the latter also study partial observation.

Appendix~\ref{app:related-extended} gives the full account: Hamiltonian and port-Hamiltonian learning, electrical composition, prediction from incomplete measurements, graph simulators and world models, and control and protection of microgrids.
Table~\ref{tab:related_comparison} there compares the closest methods line by line.

% ===========================================================================
% 3. Method
% ===========================================================================
\section{Method: C-PHAST Architecture}
\label{sec:method}

In Figure~\ref{fig:reconfiguration-question}, a new unit can join the existing
network at either of two locations, producing different currents and voltages
and potentially overloading a line. To foresee those consequences before making
the connection, C-PHAST assembles each proposed network from previously fitted
component laws, sharing one law across units of the same type and holding those
laws fixed while varying the wiring and future inputs.

Each candidate therefore pairs a configuration with a sequence of $N_{\mathrm{pred}}$
future physical inputs spaced by $\Delta t$, written
$a=(\kappa,u_{0:{N_{\mathrm{pred}}}-1})$. The system specification
$\mathcal S_\kappa$ records the components, wiring, and observation and
actuation maps for configuration $\kappa$, while candidate starting states
combine estimates for existing components with supplied initial states for
additions. Varying these query inputs selects which candidate future is rolled
out under the frozen component parameters.

\paragraph{The decision needs a dynamics model.}
A useful candidate must reach its goal without unacceptable consequences
along the way. The task score $J_w$ combines a terminal-goal cost with
accumulated costs, weighted by priorities $w$; operating limits are checked
separately. For smooth costs and a fixed configuration $\kappa$, the
continuous-time control formulation is
\begin{equation}
\begin{aligned}
 \min_{u(\cdot)}\quad &\Psi_G(x(T))+
       \int_0^T\ell_w(x(t),u(t))\,dt,\\
 \text{subject to}\quad &\dot x=f^{(\mathcal S_\kappa)}(x,u),
       \qquad x(0)=x_0.
\end{aligned}
\label{eq:control-problem}
\end{equation}
Here $T=N_{\mathrm{pred}}\Delta t$, $x_0$ is the candidate's assigned
starting state, $\Psi_G$ measures terminal-goal error, and $\ell_w$ is a
weighted running cost. The physical vector field $f^{(\mathcal S_\kappa)}$
gives the instantaneous state rate. In this control calculation, $u$ denotes
only adjustable inputs; prescribed loads are held fixed as known forcing
and suppressed from the arguments of $f$.
Equation~\eqref{eq:decision-obj} will specify
the predicted score $\hat J_w$ using the physical consequences returned by
the model, including their units and normalization.

The dynamics enter as a constraint, so a comparison is only as good as $f$.
Appendix~\ref{app:control-to-rollout} writes the necessary conditions with a costate
\citep{pontryagin1962optimal,liberzon2012calculus} and Appendix~\ref{app:control-legendre} their Legendre--Fenchel form.
The control Hamiltonian $\mathcal H_{\mathrm{ctrl}}$ of that derivation combines task cost and dynamics; it is not stored physical energy.

C-PHAST constructs $f$ from reusable component energies and interactions.
We develop these laws, their calibration and query in
Algorithm~\ref{alg:cphast_query}, then give electrical and robotics realizations.
The final two subsections examine emergent dissipation and inference, and
the effect of prediction error on decisions. Selection remains external.

\Needspace{6\baselineskip}
\subsection{Reusable Component Models}
\label{sec:method:components}

A component type fixes its state coordinates, ports, and shared physical laws.
Each instance $i$ has state $x_i$, differentiable stored energy $H_i$, lossless
structure $J_i=-J_i^\top$, dissipation $R_i=R_i^\top\succeq0$, and port matrix
$B_i$. Suppressing the component index, the common port-Hamiltonian (pH) law is
\begin{equation}
\dot{x} = (\Jmat - \Rmat) \nabla \Ham(x) + \Bmat u, \quad y^{\mathrm{port}} = \Bmat^\top \nabla \Ham(x).
\label{eq:ph}
\end{equation}
Here $H$ is energy, $J$ exchanges it without loss, $R$ dissipates it, and
$u^\top y^{\mathrm{port}}$ is the supplied power.
The power-port output $y^{\mathrm{port}}$ need not coincide with the
channels measured by the sensors. This physical Hamiltonian specifies part
of $f$; it is distinct from $\mathcal H_{\mathrm{ctrl}}$, which uses $f$
to express an optimization problem.

For a conservative mechanical block, the action is
$\mathcal S_{\mathrm{plant}}[q]=\int_0^T L_{\mathrm{plant}}(q,\dot q)\,dt$,
where $L_{\mathrm{plant}}(q,v)=\tfrac12v^\top M(q)v-V(q)$.
With $M(q)\succ0$, its Legendre--Fenchel transform in velocity gives
the stored energy \citep{liberzon2012calculus}:
\begin{equation}
 H(q,p)=\sup_v\bigl[p^\top v-L_{\mathrm{plant}}(q,v)\bigr]
       =\tfrac12p^\top M(q)^{-1}p+V(q).
 \label{eq:plant-legendre-main}
\end{equation}
The maximizing velocity satisfies $p=\partial_vL_{\mathrm{plant}}=M(q)v$;
here $p$ is physical momentum.
Appendix~\ref{app:plant-hamiltonian-derivation}
derives the resulting conservative state equations before adding loss and
input. PHAST~\citep{phast2025} uses this physical form,
$H_i(q_i,p_i)=V_i(q_i)+\tfrac12p_i^\top M_i(q_i)^{-1}p_i$ and
$R_i=\operatorname{diag}(0,D_i)$, with $M_i\succ0$ and $D_i\succeq0$, so $H_i$
and $R_i$ arise directly from local physical functions (with
PHAST's port matrix $G$ playing the role of $B_i$). Coordinate and numerical
realizations are collected in Appendix~\ref{app:method-realizations}, with
parameters shared exclusively among instances of the same component type.

\subsection{Compose the Supplied Interconnection}
\label{sec:method:composition}

Connecting components changes how they exchange energy, while preserving
their local physical laws. The exchange takes place through \emph{ports}:
an input and its conjugate output form a power pair. A force paired with
the velocity at its application point gives mechanical power; voltage
paired with current gives electrical power. Neither input nor output alone
is a rate of energy change. Two objects specify the exchange: $B_i$
determines where an interaction acts on component $i$, and $\hat C_{ij}$
determines how its ports connect to component $j$.

For $x_i\in\mathbb R^{n_i}$ and $m_i$ port channels, the matrix
$B_i(x_i)\in\mathbb R^{n_i\times m_i}$ maps a port input into the state
dynamics. Its transpose selects the conjugate output:
\[
 \dot x_i=(J_i-R_i)\nabla H_i+B_i\hat u_i,
 \qquad \hat y_i=B_i^\top\nabla H_i.
\]
Here $\hat y_i=y_i^{\mathrm{port}}$ in the declared coupling-port
coordinates (where the hat denotes an interconnection variable), and
$\hat u_i^\top\hat y_i$ is the power entering through these ports. In canonical
mechanics, the momentum derivative of $H_i$ is velocity; more generally, the
port output selects whichever state combination is power-conjugate to the
input, independently of which channels happen to be sensed. State dependence is
suppressed below.

For two components without external inputs, connect their ports by
\[
 \hat u_1=-\hat C_{12}\hat y_2,
 \qquad \hat u_2=\hat C_{12}^\top\hat y_1.
\]
Substitution makes the interaction explicit:
\begin{equation}
\begin{aligned}
 \dot x_1
 &=\compositionbelow{(J_1-R_1)\nabla H_1}{local dynamics}
   -\compositionbelow[cporange]{B_1\hat C_{12}B_2^\top\nabla H_2}{interaction with component 2},\\[12pt]
 \dot x_2
 &=\compositionbelow{(J_2-R_2)\nabla H_2}{local dynamics}
   +\compositionbelow[cporange]{B_2\hat C_{12}^\top B_1^\top\nabla H_1}{interaction with component 1}.
\end{aligned}
\label{eq:two-component-interaction}
\end{equation}
In this product, $B_j^\top\nabla H_j$ produces the output of $j$,
$\hat C_{ij}$ pairs it with an input at $i$, and $B_i$ inserts that input
into $i$'s dynamics. Changing the connection therefore
changes the joint trajectory without changing either local law.

Homogeneous components share a port layout; heterogeneous components may
have different state and port dimensions, with rectangular
$\hat C_{ij}\in\mathbb R^{m_i\times m_j}$. Both use
\begin{equation}
 \hat C_{ji}=-\hat C_{ij}^\top,\qquad \hat C_{ii}=0,
 \label{eq:topology-coupling}
\end{equation}
with zero blocks for absent connections. This makes the assembled $\hat C$
skew-symmetric; an individual off-diagonal block need not be skew.
The graph supplies the edges; port conventions and connection laws supply
their signs, coefficients and compatible physical units.

For the full network, external inputs $u_i^{\mathrm{ext}}$ include applied
controls and prescribed loads. Interconnection inputs are supplied by the
other modeled components. External-only channels can be included by
appending port columns with zero rows and columns in $\hat C$
(Appendix~\ref{app:method:query-conventions}). Through the declared port
columns, these give
\begin{equation}
 \dot x_i=\compositionbelow{(J_i-R_i)\nabla H_i}{reusable local dynamics}
 -\compositionbelow[cporange]{B_i\sum_j \hat C_{ij}\hat y_j}{interconnection}
 +\compositionabove[cpgreen]{B_i u_i^{\mathrm{ext}}}{external input}.
 \label{eq:port-layered}
\end{equation}
Here the stacked internal inputs and outputs satisfy
\begin{equation}
  \hat u = -\hat{\Cmat}\,\hat y,
  \qquad
  \hat{\Cmat} = -\hat{\Cmat}^\top.
  \label{eq:skew-coupling}
\end{equation}
with $\hat u=[\hat u_1;\ldots;\hat u_s]$ and
$\hat y=[\hat y_1;\ldots;\hat y_s]$. Here $s$ is the number of modeled
components. The system specification $\mathcal S$ records which components
are present and how they are connected; $s$ is one field of this
specification (Appendix~\ref{app:method:query-conventions}).

Port maps may be rectangular, state-dependent or rank-deficient: their
columns specify interaction directions and their rank the number accessible
instantaneously. Using the same $B_i$ for input and output preserves the power pairing:
\[
 \nabla H_i^\top B_i\hat u_i=\hat y_i^\top\hat u_i.
\]
Together with skew pairing, this gives the classical continuous-time
cancellation of internal power
\citep{cervera2007interconnection,vanderschaft2014port,neary2023compositional}.
We assume the modeled total energy is the sum of the component energies,
$H_{\mathrm{total}}(x)=\sum_i H_i(x_i)$, with
$\hat R=\operatorname{diag}(R_1,\ldots,R_s)$.
Appendix~\ref{app:mechanical-attachment-port} gives mechanical port examples
and explains when this energy decomposition is an approximation.

\begin{theorem}[Power-preserving interconnection]
\label{thm:power_preserving}
If $\hat C=-\hat C^\top$, internal coupling contributes zero net power:
\[
 \sum_i\hat u_i^\top\hat y_i
 =-\hat y^\top\hat C\hat y=0.
\]
\end{theorem}
Writing $e_i=\nabla H_i$ and taking $R_i\succeq0$, the assembled model satisfies
\begin{equation}
 \frac{dH_{\mathrm{total}}}{dt}
 =-\sum_i e_i^\top R_i e_i
   +\sum_i \hat y_i^\top u_i^{\mathrm{ext}}.
 \label{eq:energy-layered}
\end{equation}
Assume $H_{\mathrm{total}}\ge H_{\min}$ on the declared operating domain.
The shifted energy $H_{\mathrm{total}}-H_{\min}$ is then a nonnegative
storage function, and Equation~\eqref{eq:energy-layered} establishes passivity
of the composed model at its external ports for trajectories remaining
in this domain (Appendix~\ref{app:phastcore}).

Without external input, the connection redistributes rather than creates
energy. Its own storage or loss must still be modeled: line inductance or
compliant contact contributes storage, while eliminating a resistive link
adds dissipation. Rigid constraints and impacts require additional constraint
and event equations. State-only port outputs with this explicit pairing
introduce no algebraic loop; regularity and bounded-trajectory hypotheses
are in Appendix~\ref{app:passivity-defect}.
For well-posed unforced dynamics, a strict local energy minimum gives a stable
equilibrium. Convergence additionally requires disturbances to reach damping,
as examined in Section~\ref{sec:composition-dissipation}.

\Needspace{6\baselineskip}
Stacking Equation~\eqref{eq:port-layered} under the candidate specification
$\mathcal S_\kappa$ gives the learned vector field
\begin{equation}
 \dot x=f_\theta^{(\mathcal S_\kappa)}(x,u)
 :=\bigl(\hat J-\hat B\hat C_\kappa\hat B^\top-\hat R\bigr)
       \nabla H_{\mathrm{total},\theta}(x)+\hat B u.
 \label{eq:assembled-learned-field}
\end{equation}
Here $\hat J=\operatorname{diag}(J_i)$, $\hat B=\operatorname{diag}(B_i)$,
and $u$ stacks external controls and prescribed loads. The fitted parameters
$\theta$ stay fixed. This models the physical $f^{(\mathcal S_\kappa)}$
in Equation~\eqref{eq:control-problem}; the control Hamiltonian is instead
$\mathcal H_{\mathrm{ctrl},\theta}=\ell_w+\lambda^\top f_\theta^{(\mathcal S_\kappa)}$,
where $\lambda$ is the control costate, not the physical momentum.
With $u$ held over $\Delta t$, the declared integrator advances the assembled dynamics:
\begin{equation}
 \querymodel{x^+=F_{\theta,\Delta t}^{(\mathcal S_\kappa)}(x,u)}.
 \label{eq:query-one-step}
\end{equation}
Here $f_\theta$ gives the instantaneous state rate, while $F$ advances the
state by one time step.
\phantomsection\label{def:query-compose}
We write $\querymodel{F_{\theta,\Delta t}^{(\mathcal S_\kappa)}
=\operatorname{Compose}_\theta(\mathcal S_\kappa,\Delta t)}$ for constructing
this update from the fixed component laws, supplied interconnection and
declared integrator. No second model is learned. Repeated application of $F$
generates the candidate trajectory.

Appendices~\ref{app:method:mechanics} and~\ref{app:method:dgu-numerics} give the
numerical realizations. Finite-step energy properties depend on the
integration scheme; continuous-time power cancellation alone does not
establish them.

\Needspace{6\baselineskip}
\paragraph{State evolution and measurements.}
The state, sensor channels and power-port outputs have different roles.
State evolution is deterministic with zero process noise; let $\tilde q_k$
denote the measured channels at sampling time $\tau_k$, corrupted by
experiment-specified additive sensor noise.
The physical readout $h_{\mathrm{obs}}^{(\mathcal S)}(x,u)$ converts a model
state and input into physical channels; $\Pi_{\mathrm{obs}}^{(\mathcal S)}$
selects those observed by the sensors. Prediction therefore has two steps:
\[
\begin{aligned}
 \hat x_{\ell+1}&=F_{\theta,\Delta t}^{(\mathcal S_\kappa)}(\hat x_\ell,u_\ell),
 &&\text{advance the state},\\
 \hat q_{\ell+1}^{\mathrm{obs}}&=
 \Pi_{\mathrm{obs}}^{(\mathcal S_\kappa)}h_{\mathrm{obs}}^{(\mathcal S_\kappa)}
 (\hat x_{\ell+1},u_\ell),
 &&\text{predict the sensor channels}.
\end{aligned}
\]
The second line is noise-free; the measured channels contain measurement noise.
These predictions provide the training signal below; energy and power readouts
support candidate comparison. Appendix~\ref{app:method:observation-interface}
states the physical and modeled processes together and defines the coordinate
maps. The two realizations below give the concrete states and observations.

\subsection{Calibrate the Reusable Laws}
\label{sec:method:calibration}

PHAST's information contract $\mathcal K$ determines which local laws are
supplied, learned, or corrected. C-PHAST's specification $\mathcal S$ determines
where those laws are used. In the fully law-unknown comparison, numerical
constitutive laws are withheld while component roles and wiring remain supplied.
Table~\ref{tab:cphast-regimes-intro} records the benchmark-specific information
regimes. The amount of supplied physics is distinct from the measurements
available at deployment.

The fitted parameters comprise local laws $\theta_{\mathrm{loc}}$, any learned
coupling parameters $\theta_C$, and the observer/canonicalizer parameters
$\phi,\psi$ when those maps are trained. With
$\mathcal D=\{(\tilde q^{(i)}_{0:T_i},u^{(i)}_{0:T_i-1},\mathcal S^{(i)})\}$
the source trajectories and
$\mathcal I=\{(i,t):L_h-1\le t<T_i\}$ the valid one-step windows
on the data grid, where the history length $L_h$ counts observations
and spans $L_h-1$ intervals,
the observation-supervised term is
\begin{equation}
\mathcal{L}_{\text{data}}
= \frac{1}{|\mathcal{I}|}\sum_{(i,t)\in\mathcal{I}}
\left\lVert \delta_q\!\left(\tilde q^{(i)}_{t+1},\hat q_{t+1}^{\mathrm{obs},(i)}\right)\right\rVert^2.
\label{eq:data_mse_contract}
\end{equation}

Here $\hat q^{\mathrm{obs},(i)}_{t+1}$ is the decoded prediction on the declared
supervised channels. The residual $\delta_q$ is ordinary subtraction in
Euclidean coordinates or the declared chart-aware difference otherwise.
Partial observations used at deployment need not be the full set of source
calibration labels.

The electrical studies use domain-specific prediction and constitutive-consistency
losses, detailed with their calibration data in
Section~\ref{sec:method:electrical-realization}.

Matched mechanical forecasting uses observation prediction loss.
Optional energy, passivity, and rollout terms are defined separately
in Appendix~\ref{app:method:auxiliary-losses}; they are not assumed active in
every benchmark. Observer fitting for electrical deployment likewise has its
own source-only objectives (Appendix~\ref{app:electrical-sensing}).
After calibration, a candidate query changes states, wiring, and inputs, not
the fitted parameters.

\Needspace{6\baselineskip}
\subsection{Predict Candidate Trajectories and Consequences}
\label{sec:method:query}
\label{sec:method:specification}

The actual system $\mathcal S_{\mathrm{now}}$ produced history $h_t$;
$\mathcal S_\kappa$ describes a proposed alternative in
Figure~\ref{fig:reconfiguration-question}. The finite set $\mathcal A$
contains candidates $a=(\kappa,u_{0:N_{\mathrm{pred}}-1})$, with
$N_{\mathrm{pred}}\ge1$ and $\Delta t>0$. Assignment data $\zeta_\kappa$
identify retained states, states for additions and prescribed resets.
The laws remain fixed while the configuration and future inputs change.
In the microgrid, converter commands may vary while loads follow a supplied
demand scenario.

\Needspace{6\baselineskip}
\paragraph{Initialize and assign.}
\phantomsection\label{def:query-initialize}\label{sec:method:state-pipeline}
All candidates share one present-state estimate from past measurements and
known actual inputs, including the input at query time $t$, but no candidate's
future observations. Supplied states need a coordinate conversion; partial
observations need an observer or history fit. In the voltage-only case,
some currents are hidden. The history fit adjusts an earlier model state to
match the actual system's recorded voltages, then advances that state to $t$.
It estimates where the system is now, without relearning how it evolves
(Appendices~\ref{app:method:state-entry} and~\ref{app:electrical-sensing}).

\phantomsection\label{def:query-assignment}
The new system may also need states that the old measurements cannot supply:
an added DGU and line, for example, have their own initial stored energy.
Initialization and candidate assignment are therefore separate:
\begin{equation}
 \querydata{\hat x_t=\mathop{\hyperref[def:query-initialize-map]{\querydata{\operatorname{InitializeState}}}}\nolimits(h_t;\mathcal S_{\mathrm{now}}),
 \qquad
 \hat x_0(a)=\mathop{\hyperref[def:query-assignment-map]{\querydata{\operatorname{AssignState}}}}\nolimits_\kappa(\hat x_t;\zeta_\kappa)}.
 \label{eq:query-state-entry}
\end{equation}
Here $\hat x_t$ is the inferred present state and $\hat x_0(a)$ the assigned
candidate state. Initialization occurs once; assignment occurs for each
candidate. Both model and estimator parameters remain fixed.
Appendix~\ref{app:method:state-entry} gives the history dimensions, sampling
times and assignment map.

\paragraph{Simulate and read out.}
Repeating the assembled step $F$ with $u_\ell$ held over each interval
$\Delta t$ produces the candidate trajectory without future measurements.
Commands require a declared actuation map to become physical port inputs;
a proxy command can condition a forecast but cannot itself supply a work
measurement (Appendix~\ref{app:method:query-conventions}).

The trajectory also reveals how much energy is stored, supplied and lost.
For transition endpoints $x=\hat x_\ell(a)$, $x^+=\hat x_{\ell+1}(a)$ and input
$u=u_\ell$, let $W_\ell$ be external work and $E_{\mathrm{loss},\ell}$ dissipated
energy over the interval. Their accounting defect is
\begin{equation}
 \compositionabove[cppurple]{\epsilon_{H,\ell}}{accounting residual}
 =\compositionbelow{H_{\mathrm{total}}(x^+)-H_{\mathrm{total}}(x)}{stored-energy change}
 -\compositionabove[cpgreen]{W_\ell}{external work}
 +\compositionbelow[cporange]{E_{\mathrm{loss},\ell}}{dissipated energy}.
 \label{eq:query-accounting}
\end{equation}
The powers are $P_{\mathrm{loss}}=\nabla H_{\mathrm{total}}^\top\hat R\nabla H_{\mathrm{total}}$
and $P_{\mathrm{ext}}=\hat y^\top u^{\mathrm{ext}}$, where
$u^{\mathrm{ext}}=[u_1^{\mathrm{ext}};\ldots;u_s^{\mathrm{ext}}]$ collects the
component external inputs.
Endpoint trapezoidal quadrature defines $W_\ell$ and $E_{\mathrm{loss},\ell}$
(Eq.~\eqref{eq:query-quadrature}), so $\epsilon_{H,\ell}$ includes integration
and quadrature error. The returned record is
\begin{equation}
\begin{aligned}
 \rho_{\ell+1}(a)
 &=\mathcal O_{\mathrm{target}}(x,x^+,u;\mathcal S_\kappa,\Delta t)\\
 &:=\Bigl(
 \underbrace{\querymodel{h_{\mathrm{obs}}^{(\mathcal S_\kappa)}(x^+,u)}}_{\substack{\text{physical readouts}\\\text{select sensor channels for }\hat q_{\ell+1}^{\mathrm{obs}}(a)}},\quad
 \underbrace{\textcolor{cpblue!80!black}{H_{\mathrm{total}}(x^+)}}_{\text{stored energy}},\\[4pt]
 &\qquad
 \underbrace{\textcolor{cporange!80!black}{P_{\mathrm{loss}}(x^+)},\,
             \textcolor{cpgreen!80!black}{P_{\mathrm{ext}}(x^+,u)}}_{\text{instantaneous powers}},\quad
 \underbrace{\textcolor{cpgreen!80!black}{W_\ell},\,
             \textcolor{cporange!80!black}{E_{\mathrm{loss},\ell}}}_{\text{interval work and loss}},\quad
 \underbrace{\textcolor{cppurple!80!black}{\epsilon_{H,\ell}}}_{\text{accounting residual}}
 \Bigr).
\end{aligned}
\label{eq:typed-readouts}
\end{equation}
The annotations give each channel's meaning; a \emph{typed} readout also
declares its units. Sensor predictions select from the first block.
The accounting residual $\epsilon_{H,\ell}$ is distinct from measurement
noise $\epsilon_k$. Model energy obeys the pH accounting relation under its
port assumptions; separate estimates of battery cost or sensing quality
require empirical validation.

Algorithm~\ref{alg:cphast_query} collects the procedure. It returns trajectories
and consequences, leaving selection and execution to the external decision
maker. Calls must return finite, valid states and readouts; numerical and
estimator failures are retained separately from rejection by operating limits
(Appendices~\ref{app:method-realizations} and~\ref{app:electrical-sensing}).

\begin{algorithm}[!htbp]
\footnotesize
\setlength{\parskip}{0pt}
\caption{C-PHAST candidate prediction with fixed component models}
\label{alg:cphast_query}
\begin{tabular}{@{}l@{\quad}p{0.85\linewidth}@{}}
\textbf{Inputs:} & $h_t$, $\mathcal S_{\mathrm{now}}$; candidates $a=(\kappa,u_{0:{N_{\mathrm{pred}}}-1})\in\mathcal A$ with $(\mathcal S_\kappa,\zeta_\kappa)$; horizon ${N_{\mathrm{pred}}}$, step size $\Delta t$.\\
\textbf{Fixed:} & Component-model parameters $\theta$ after calibration (Section~\ref{sec:method:calibration}); state initializer $\operatorname{InitializeState}$.\\
\textbf{Outputs:} & Predicted states $\hat x_{0:{N_{\mathrm{pred}}}}(a)$ and consequences $\rho_{1:{N_{\mathrm{pred}}}}(a)$ for each $a\in\mathcal A$.
\end{tabular}
\begin{algorithmic}
\querycall{Q01}{loopdata}{$\hat x_t\gets\mathop{\hyperref[def:query-initialize-map]{\querydata{\operatorname{InitializeState}}}}\nolimits(h_t;\mathcal S_{\mathrm{now}})$}{Estimate the actual state once [Eq.~\eqref{eq:query-state-entry}].}
\FOR{each $a=(\kappa,u_{0:{N_{\mathrm{pred}}}-1})\in\mathcal A$}
\querycall{Q02}{loopdata}{$\hat x_0(a)\gets\mathop{\hyperref[def:query-assignment-map]{\querydata{\operatorname{AssignState}}}}\nolimits_\kappa(\hat x_t;\zeta_\kappa)$}{Retain existing states; assign supplied additions and resets [Eq.~\eqref{eq:query-assignment}].}
\querycall{Q03}{loopmodel}{$F_{\theta,\Delta t}^{(\mathcal S_\kappa)}
 \gets\hyperref[def:query-compose]{\operatorname{Compose}_\theta}(\mathcal S_\kappa,\Delta t)$}{Assemble the fixed laws and construct the numerical step [Section~\ref{sec:method:composition}].}
\FOR{$\ell=0,\ldots,{N_{\mathrm{pred}}}-1$}
\querycall{Q04}{loopmodel}{$\hat x_{\ell+1}(a)\gets
 \hyperref[eq:query-one-step]{F_{\theta,\Delta t}^{(\mathcal S_\kappa)}}(\hat x_\ell(a),u_\ell)$}{Advance by $\Delta t$: Algorithm~\ref{alg:cphast_latent_step} (mechanical), Eq.~\eqref{eq:electrical-midpoint-network} or Appendix~\ref{app:method:dgu-numerics} (electrical).}
\querycall{Q05}{loopmodel}{$\rho_{\ell+1}(a)\gets\mathcal O_{\mathrm{target}}(\hat x_\ell(a),\hat x_{\ell+1}(a),u_\ell;\mathcal S_\kappa,\Delta t)$}{Read physical channels and account for step work and loss [Eqs.~\eqref{eq:query-accounting}--\eqref{eq:typed-readouts}].}
\ENDFOR
\ENDFOR
\querycall{Q06}{loopchoice}{\textbf{return} $\{(a,\hat x_{0:{N_{\mathrm{pred}}}}(a),\rho_{1:{N_{\mathrm{pred}}}}(a)):a\in\mathcal A\}$}{Return trajectories and consequences for external constraint checks and selection (Section~\ref{sec:method:critic-interface}).}
\end{algorithmic}
\end{algorithm}

\paragraph{Compare the returned futures.}
\phantomsection\label{sec:method:critic-interface}
The transition $F$ has produced candidate trajectories; the readout has
converted them into physical consequences $\rho$. We can now evaluate the
task score introduced with Equation~\eqref{eq:control-problem}.
In the electrical example, peak current and voltage range screen operating
limits, while accumulated loss can enter the cost
(Figure~\ref{fig:signals-to-action-cards} in Appendix~\ref{app:method:selection}).
The attachment screen in Section~\ref{sec:results:attachment-screen} ranks
passing candidates directly by peak line utilization, while the Spot study
ranks recorded movements by battery cost subject to inspection requirements
(Section~\ref{sec:method:robotics-realization}); the same physical readouts
support both objectives without refitting the component laws.
For an accumulated consequence cost, let
$\widehat{\mathcal A}_{\mathrm{feas}}\subseteq\mathcal A$ contain candidates satisfying
the specified constraints in prediction. For nonnegative priority weights
$w=(w_k)_k$, define the predicted score and its minimizing candidate by
\begin{equation}
\begin{aligned}
 \hat J_w(a)&=
 \underbrace{\querychoice{\Psi_G}(\querymodel{\hat x_{N_{\mathrm{pred}}}(a)})}
 _{\mathclap{\text{\textcolor{loopchoice}{terminal-goal cost}}}}
 +\underbrace{\Delta t\sum_{\ell=0}^{{N_{\mathrm{pred}}}-1}\sum_k
       \querychoice{w_k\bar\ell_k}(\querymodel{\rho_{\ell+1}(a)})}
 _{\mathclap{\text{\textcolor{loopchoice}{accumulated consequence cost}}}},\\[6pt]
 \querychoice{a_w^\star}&\in
 \querychoice{\operatorname*{arg\,min}_{a\in\widehat{\mathcal A}_{\mathrm{feas}}}}\hat J_w(a).
\end{aligned}
\label{eq:decision-obj}
\end{equation}
Here $\Psi_G$ is a terminal-goal cost and $\bar\ell_k$ is a normalized
consequence cost, such as loss or voltage deviation, weighted by $w_k$.
The hat distinguishes the model's predicted score $\hat J_w$ from the
corresponding physical score $J_w$ used in the error analysis.
The goal, input, and operating constraints are specified in
Appendix~\ref{app:method:selection}; an empty predicted-feasible set leads to
abstention. Predicted feasibility alone is not a safety certificate; the error
analysis distinguishes the true feasible set from its uncertainty-tightened
subset. Selection and
execution remain external. The electrical studies test attachment screening
and partial-sensing prediction without executing a physical switch; the Go2
study independently executes one selected recovery command.

\FloatBarrier
\Needspace{6\baselineskip}
\subsection{Electrical Realization}
\label{sec:method:electrical-realization}

\begin{figure}[!htbp]
\centering
\includegraphics[width=\textwidth]{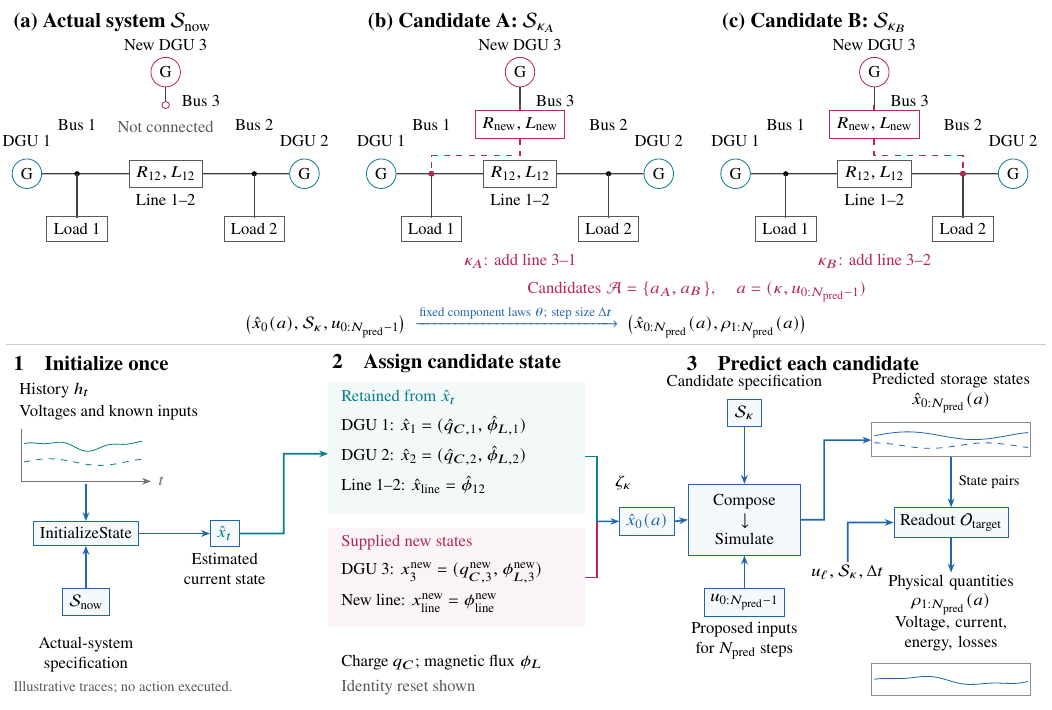}
\caption{\textbf{Inside the C-PHAST predictor: one actual system, two candidate futures.}
Starting from the disconnected configuration $\mathcal S_{\mathrm{now}}$, the new
DGU joins bus~1 in $\mathcal S_{\kappa_A}$ or bus~2 in $\mathcal S_{\kappa_B}$.
In the pipeline below, the predictor from Figure~\ref{fig:decision-overview}
estimates the current state from measurement history, retains existing storage
states, and injects supplied starting states for added components via
$\zeta_\kappa$ (identity reset shown). Rollout step $\querymodel{0}$ begins at
present time $\querydata{t}$, and fixed component laws advance each candidate
trajectory to yield physical readouts and interval energy accounting (shown
schematically; Algorithm~\ref{alg:cphast_query} formalizes the procedure).
Attachment screening (Section~\ref{sec:results:attachment-screen}) supplies
starting states directly, while voltage-history initialization is tested
separately in Section~\ref{sec:results:sensing-qualification}.}
\label{fig:candidate-query}
\end{figure}

The microgrid in Figure~\ref{fig:candidate-query} makes the preceding
construction concrete: DGU and line models supply the local laws, and the
candidate wiring specifies their exchange. We now collect their states,
ports, observations, and calibration in one realization.

\Needspace{7\baselineskip}
\paragraph{Storage and observations.}
For an electrical DGU, the storage state is $x=(q_C,\phi_L)$: capacitor charge
and inductor flux. Charge changes with net current, and flux changes with net
voltage; the energy derivatives supply the voltage and current in these balances.
With input $u=(I_{\mathrm{in}},V_{\mathrm{src}})$, the
effective laws $U_\theta$, $M_\theta>0$, and $D_\theta>0$ give
\phantomsection\label{sec:method:dgu-step}
\begin{equation}
\begin{aligned}
  H_\theta(q_C,\phi_L)&=U_\theta(q_C)+\frac{\phi_L^2}{2M_\theta(q_C)},\\
  i_\theta&=\partial_{\phi_L}H_\theta=\frac{\phi_L}{M_\theta(q_C)},\qquad
  v_\theta=\partial_{q_C}H_\theta
  =U_\theta'(q_C)-\frac{\phi_L^2M_\theta'(q_C)}{2M_\theta(q_C)^2},\\
  \dot q_C&=i_\theta+I_{\mathrm{in}},\qquad
  \dot\phi_L=V_{\mathrm{src}}-v_\theta-D_\theta(q_C)i_\theta.
\end{aligned}
\label{eq:dgu-query-laws}
\end{equation}

Constant $M_\theta$ is
inductance, while $D_\theta i_\theta$ is a resistive voltage drop. A line is a
separate component type with energy $\phi_e^2/(2L_e)$ and current $i_e=\phi_e/L_e$.
In the electrical studies, line resistance and inductance are supplied; the
DGU storage and damping laws are fitted.

Under voltage-only sensing, the observation at physical time $\tau_k$ is
\[
 \tilde v_k=v(\tau_k)+\epsilon_k.
\]
Here $v$ is the physical voltage and $\epsilon_k$ is measurement noise;
$v_\theta$ in Equation~\eqref{eq:dgu-query-laws} predicts the voltage from
the model state. The storage variables $q_C$ and $\phi_L$ remain unmeasured.
This voltage observation is the electrical instance of the general measurement
model in Equation~\eqref{eq:state-measurement-process}.

For the electrical network realization with $n$ DGUs and $m$ lines,
\[
 h_{\mathrm{obs}}^{(\mathcal S)}(x,u)
 =(v_1,i_1,\ldots,v_n,i_n,i_{e,1},\ldots,i_{e,m}).
\]
Here $v_j=v_{\theta,j}$ and $i_j=i_{\theta,j}$ follow the energy derivatives
in Equation~\eqref{eq:dgu-query-laws}, and $i_{e,k}=\phi_{e,k}/L_{e,k}$.
Voltage-only sensing selects
$\Pi_{\mathrm{obs}}h_{\mathrm{obs}}=(v_1,\ldots,v_n)$; it does not remove
charge, flux, or the resulting currents from the model.

\paragraph{Ports and wiring.}
The microgrid instantiates these same port maps and pairings. At a DGU,
an injected current changes capacitor charge and is paired with bus voltage.
At a line, a voltage difference changes flux and is paired with line current.
For the states in Equation~\eqref{eq:dgu-query-laws} and the line energy
$H_e=\phi_e^2/(2L_e)$, the coupling-port maps are
\begin{equation}
\begin{aligned}
 B_i&=\begin{bmatrix}1\\0\end{bmatrix},
 &\hat y_i&=B_i^\top\nabla H_i=\partial_{q_C}H_i=v_i
 &&\text{(DGU)},\\
 B_e&=1,
 &\hat y_e&=\partial_{\phi_e}H_e=i_e
 &&\text{(line)}.
\end{aligned}
\label{eq:electrical-coupling-ports}
\end{equation}
Only coupling-port columns are shown, as the DGU's external source-voltage
input occupies an additional column; $B_i$ therefore specifies where an input
acts on component $i$, while the wiring matrix determines which other component
supplies it.

Wiring supplies that second choice. Let $A_\kappa$ have one row per bus and
one column per line, with $-1$ at a line's sending bus, $+1$ at its receiving
bus, and zero elsewhere. Grouping the coupling outputs into bus voltages
$v$ and line currents $i_e$ gives the pairing
\begin{equation}
 \hat y=\begin{bmatrix}v\\i_e\end{bmatrix},\qquad
 \hat C_\kappa=
 \begin{bmatrix}0&-A_\kappa\\A_\kappa^\top&0\end{bmatrix},\qquad
 -\hat C_\kappa\hat y=
 \begin{bmatrix}A_\kappa i_e\\-A_\kappa^\top v\end{bmatrix}.
 \label{eq:electrical-port-pairing}
\end{equation}
\Needspace{12\baselineskip}
Equation~\eqref{eq:electrical-port-pairing} gives the input at each port.
The local map $B_i$ then places that input into the state equation.
For bus $k$ and line $j$, the coupling contributions are
\begin{equation}
\begin{aligned}
 \left.\begin{bmatrix}\dot q_{C,k}\\\dot\phi_{L,k}\end{bmatrix}\right|_{\mathrm{coupling}}
 &=\underbrace{\begin{bmatrix}1\\0\end{bmatrix}}_{B_k}
   \underbrace{(A_\kappa i_e)_k}_{\text{net injected current}}
   =\begin{bmatrix}(A_\kappa i_e)_k\\0\end{bmatrix},\\[8pt]
 \left.\dot\phi_{e,j}\right|_{\mathrm{coupling}}
 &=\underbrace{1}_{B_e}
   \underbrace{(-A_\kappa^\top v)_j}_{\text{voltage difference}}.
\end{aligned}
\label{eq:electrical-port-to-state}
\end{equation}
The first line acts directly on the DGU's capacitor charge rather than its
internal inductor flux $\phi_{L,k}$, while the second acts on the connecting
line's flux $\phi_{e,j}$. For a line directed from bus 1 to bus 2, positive current
leaves bus 1 and enters bus 2, while $v_1-v_2$ drives the line flux.
Stacking the bus charges as $q$ and line fluxes as $\phi_e$ gives
\begin{equation}
 \dot q_{\mathrm{coupling}}=A_\kappa i_e,\qquad
 \dot\phi_{e,\mathrm{coupling}}=-A_\kappa^\top v.
 \label{eq:electrical-wiring}
\end{equation}
The power entering the buses is $v^\top A_\kappa i_e$; the power entering
the lines through these connections is its negative. Hence
\[
 v^\top A_\kappa i_e-i_e^\top A_\kappa^\top v=0.
\]
This cancellation concerns the connection power; each component still
has its own storage and loss dynamics.
For connections A and B in Figure~\ref{fig:candidate-query}, the
receiving bus changes one incidence column. The same component laws then
predict different voltage and current trajectories.

\paragraph{Physical anchors and calibration.}
Known port geometry and units give learned coupling coefficients a fixed
physical meaning. Without that reference, different attachment and coupling
scalings can reproduce the same motion
(Appendix~\ref{app:port-scale-ambiguity}). In the electrical studies, the
port maps, wiring, and line laws are supplied; the DGU laws are fitted.
Other settings may require learning coupling coefficients or interface laws.

Calibration compares instantaneous voltage, current and resistive relations
at measured storage states, and predicts the next electrical observation.
The isolated-DGU study tests combined-loss training against fitting the
constitutive relations first. A separate network study further calibrates
shared DGU laws on connected source systems before freezing them.
Appendices~\ref{app:method:electrical-calibration}
and~\ref{app:method:source-calibration} give the losses, weights and schedules.
Sections~\ref{sec:experiments:microgrid},
\ref{sec:results:attachment-screen} and~\ref{sec:results:sensing-qualification}
report component reuse, attachment screening and voltage-history prediction
under their respective calibration and initialization protocols.

\subsection{Robotics Realization}
\label{sec:method:robotics-realization}

The electrical example connects generation units and lines. For the recorded
Spot study, we declare four three-joint leg groups and validate their joint
names and types against the URDF robot description. Together with a body block,
these groups give one body model and four instances of a shared leg model.
Separating body and leg inertia blocks, coupling them through lossless
power-conjugate ports, and driving them through a shared equivariant stance
contact port lets the assembled model both price the battery cost of inspection
movements and preserve causal torque response, unforced passivity, left--right
symmetry, and direct mass editability without retraining.

\paragraph{Storage and canonical coordinates.}
The body has six configuration coordinates: three positions and
roll, pitch and yaw, expressed in an inertial heading frame anchored at each
rollout origin ($x_0=y_0=\psi_0=0$). Each leg has three joint angles: hip
abduction, hip flexion and knee flexion. For canonical phase states
$x_b=(q_b,p_b)$ and $x_i=(q_i,p_i)$, the component Hamiltonians are
\begin{equation}
 \begin{aligned}
 H_b(q_b,p_b)&=\tfrac12p_b^\top M_b(q_b)^{-1}p_b+V_b(q_b),\\
 H_\ell(q_i,p_i)&=\tfrac12p_i^\top M_\ell(q_i)^{-1}p_i+V_\ell(q_i).
 \end{aligned}
 \label{eq:spot-component-storage}
\end{equation}
With rigid-body parameters, joint geometry determines how the mass and
inertia of each link contribute to the cost of moving a joint at a given
posture (Appendix~\ref{app:urdf-mass-construction}). We initialize the
positive-definite neural mass blocks $M_b(q_b)$ and $M_\ell(q_i)$ from the
Spot URDF rigid-body inertia prior with spectral bounds
(Appendix~\ref{app:spot-state-coupling}) and learn posture-dependent mass,
potential, and bounded Householder damping laws. All four legs share
the same mass, potential and damping \emph{laws}, evaluated at their own joint
angles. Their assembled storage is
\begin{equation}
 H_{\mathrm{Spot}}(x)
 =\underbrace{H_b(x_b;\theta_b)}_{\text{one body law}}
  +\underbrace{\sum_{i=1}^{4}H_\ell(x_i;\theta_\ell)}_{\text{one leg law, four states}}.
 \label{eq:spot-shared-storage}
\end{equation}
Because the recordings supply configurations and velocities
$(q^{\mathrm{obs}},v^{\mathrm{obs}})$ rather than canonical momenta, at every
restart we encode canonical momentum through the learned mass blocks,
$p_b=M_b(q_b)v_b$ and $p_i=M_\ell(q_i)v_i$, and decode modeled velocities
through $v_\alpha=M_\alpha(q_\alpha)^{-1}p_\alpha$ at readout.
Because the body ($M_b\in\mathbb R^{6\times6}$, translational mass $\approx39$~kg)
and each leg ($M_\ell\in\mathbb R^{3\times3}$, knee inertia $\approx0.017\text{ kg\,m}^2$)
are factorized into separate blocks, the $\sim2{,}300\times$ cross-scale ratio
never enters a single dense matrix solve.

\begin{figure}[!htbp]
\centering
\begin{tikzpicture}[x=1cm,y=1cm,>=Latex,
  block/.style={draw=cpblue!80!black,fill=cpblue!5,minimum width=2.45cm,
    minimum height=.92cm,align=center,font=\small},
  leg/.style={block,draw=loopdata,fill=loopdata!5},
  port/.style={draw=black!55,fill=black!3,rounded corners=2pt,minimum width=10.9cm,
    minimum height=.66cm,align=center,font=\footnotesize},
  exchange/.style={<->,thick,draw=cpblue!85!black},
  pair/.style={<->,dashed,draw=loopdata!90!black},
  extin/.style={->,thick,draw=black!65}]
\node[block,minimum width=3.45cm] (body) at (0,1.95)
  {Body: $H_b(q_b,p_b;\theta_b)$\\$q_b\in\mathbb R^6,\ p_b=M_b(q_b)v_b$};
\draw[extin] (-3.05,1.95) -- (body.west)
  node[midway,above,font=\scriptsize,text=black!75]{$w_b\in\mathbb R^6$};
\node[leg] (fl) at (-4.35,0) {Front left: $x_1$\\$H_\ell(\cdot;\theta_\ell)$};
\node[leg] (fr) at (-1.45,0) {Front right: $x_2$\\$H_\ell(\cdot;\theta_\ell)$};
\node[leg] (hl) at (1.45,0) {Hind left: $x_3$\\$H_\ell(\cdot;\theta_\ell)$};
\node[leg] (hr) at (4.35,0) {Hind right: $x_4$\\$H_\ell(\cdot;\theta_\ell)$};
\foreach \n in {fl,fr,hl,hr}{\draw[exchange] (body.south) -- (\n.north);}
\draw[pair] (fl.south) to[out=-65,in=-115,looseness=.55] (fr.south);
\draw[pair] (fr.south) to[out=-65,in=-115,looseness=.55] (hl.south);
\draw[pair] (hl.south) to[out=-65,in=-115,looseness=.55] (hr.south);
\draw[pair] (fl.south) to[out=-75,in=-105,looseness=.42] (hl.south);
\draw[pair] (fr.south) to[out=-75,in=-105,looseness=.42] (hr.south);
\draw[pair] (fl.south) to[out=-82,in=-98,looseness=.38] (hr.south);
\node[font=\footnotesize,align=left,text=cpblue!85!black] at (-4.2,1.38)
  {Lossless skew coupling\\$\hat C_{ib},\,\hat C_{ij}$ ($v^\top\hat C v=0$)};
\node[font=\footnotesize,align=left,text=loopdata!90!black] at (4.15,1.65)
  {Each $q_i\in\mathbb R^3,\ p_i=M_\ell(q_i)v_i$\\Same $\theta_\ell$, separate states};
\node[font=\footnotesize,text=loopdata!90!black] at (0,-1.72)
  {Leg--leg coupling $\hat C_{ij}$};
\node[port] (cport) at (0,-2.65)
  {\textbf{Equivariant shared stance contact port} $\phi$: \;
   $u_{\ell,i}^{\mathrm{ext}}=\tau_i + s_i\bigl(-\alpha_\phi(\cdot)\odot\tau_i+\delta_\phi(\cdot)\bigr)$ \;
   {\color{black!65}(exact $\tau_i$ in swing $s_i=0$)}};
\foreach \x/\n/\side in {-4.35/fl/left,-1.45/fr/left,1.45/hl/right,4.35/hr/right}{
  \draw[extin] (\x,-2.32) -- (\x,-0.48)
    node[pos=0.18,\side=2pt,font=\scriptsize,text=black!70]{$u_{\ell,\n}^{\mathrm{ext}}$};
}
\end{tikzpicture}
\caption{\textbf{One body law, one shared leg law, and one equivariant stance contact port form the coupled Spot model.}
All four legs share the same storage, inertia, damping, and contact-port
parameters while evolving distinct coupled trajectories. Solid links show
body--leg coupling $\hat C_{ib}$ and dashed links show leg--leg coupling
$\hat C_{ij}$, acting skew-symmetrically on power-conjugate velocities
$v=M(q)^{-1}p$ so interconnection power vanishes ($v^\top\hat C v=0$). External
forcing enters through the body wrench $w_b$ and the shared stance port
$u_{\ell,i}^{\mathrm{ext}}$, which reduces identically to motor torque $\tau_i$
during swing ($s_i=0$).}
\label{fig:robotics-realization}
\end{figure}
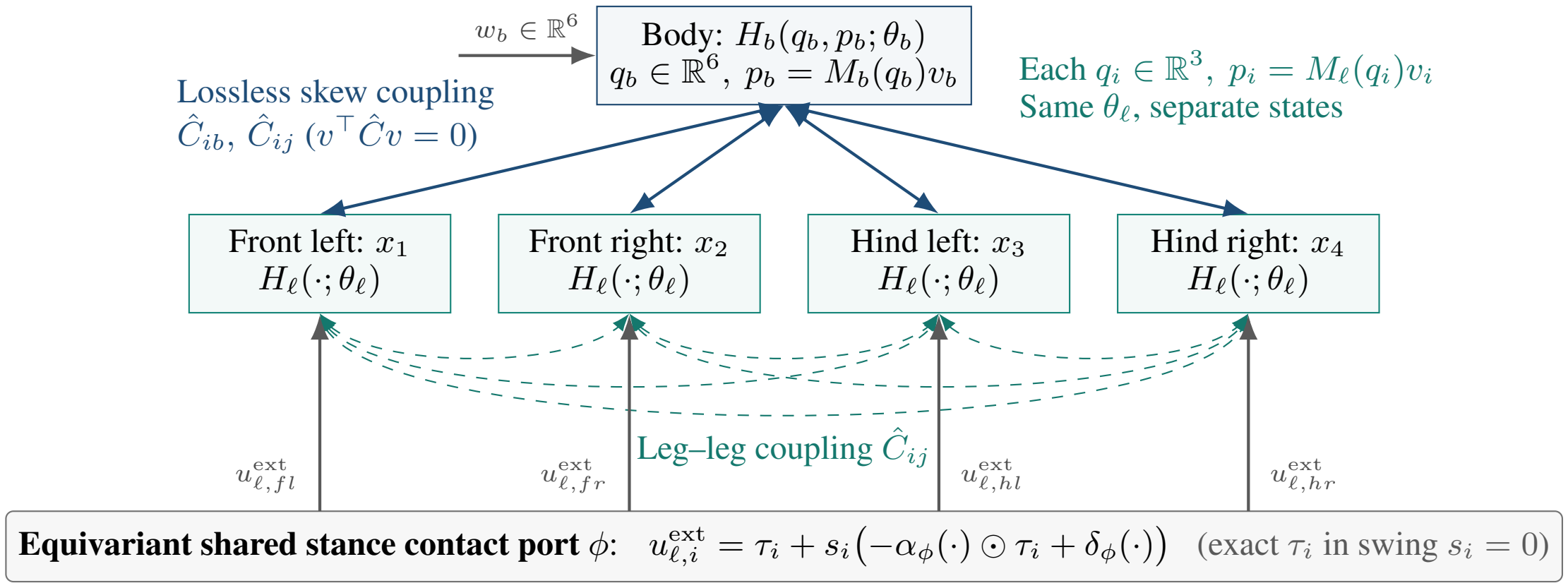

\paragraph{Local motion, power-conjugate coupling, and shared contact port.}
For a body or leg block $\alpha$, let $v_\alpha=M_\alpha(q_\alpha)^{-1}p_\alpha$
be its modeled velocity. The body and leg laws share the port-Hamiltonian form
\begin{equation}
 \dot q_\alpha=v_\alpha,\qquad
 \dot p_\alpha=-\partial_{q_\alpha}H_\alpha-D_\alpha(q_\alpha)v_\alpha
                  +c_\alpha+u_\alpha^{\mathrm{ext}} .
 \label{eq:spot-leg-update}
\end{equation}
The derivative holds $p_\alpha$ fixed: when mass varies with posture,
kinetic as well as potential energy contributes to the force.
The coupling terms $c_b$ and $c_i$ act on the power-conjugate velocities
$v_\alpha=\nabla_{p_\alpha}H_\alpha$ through a skew-symmetric matrix $\hat C$:
\begin{equation}
 \begin{aligned}
 c_b&=-\sum_{i=1}^4\hat C_{bi}v_i,
 &c_i&=-\hat C_{ib}v_b-\sum_{j\ne i}\hat C_{ij}v_j,\\
 \hat C_{bi}&=-\hat C_{ib}^{\top},
 &\hat C_{ji}&=-\hat C_{ij}^{\top},\qquad \hat C_{ii}=0.
 \end{aligned}
 \label{eq:spot-recorded-coupling}
\end{equation}
The $3\times6$ block $\hat C_{ib}$ connects the body to leg $i$;
the $3\times3$ blocks $\hat C_{ij}$ connect pairs of legs.
Skew symmetry guarantees lossless power exchange across blocks,
$v_b^\top c_b+\sum_i v_i^\top c_i=0$, so the unforced system
($u^{\mathrm{ext}}=0$) is strictly dissipative ($\dot H_{\mathrm{Spot}}\le 0$).
Figure~\ref{fig:robotics-realization} shows these learned dynamical links.

For external forcing $u^{\mathrm{ext}}$, the recordings supply the world body
wrench beyond weight $w_b\in\mathbb R^6$ (mapped to generalized body forces via
the Euler-rate Jacobian transpose), raw leg motor torques $\tau_i\in\mathbb R^3$,
and binary foot stance flags $s_i\in\{0,1\}$. Rather than erasing stance motor
torque through static cancellation, an equivariant shared leg contact port
computes the generalized leg effort from the leg state, heading-frame body
state and wrench, equivariant support-polygon flags, and hip mounting signs:
\begin{equation}
 u_{\ell,i}^{\mathrm{ext}}
 =\tau_i + s_i\bigl(-\alpha_\phi(\cdot)\odot\tau_i + \delta_\phi(\cdot)\bigr),
 \label{eq:spot-contact-port}
\end{equation}
with $\alpha_\phi\in(0,1.6)^3$ and bounded ground reaction
$|\delta_\phi|\le 35\text{ N\,m}$. One parameter-shared network $\phi$ runs
identically on all four legs. During swing ($s_i=0$), the port reduces
identically to exact motor torque $u_{\ell,i}^{\mathrm{ext}}=\tau_i$; during
unforced coasting ($\tau_i=0, s_i=0, w_b=0$), external work vanishes identically.
Appendix~\ref{app:spot-state-coupling} gives the full coordinate, actuation,
and integration details.

\paragraph{Calibration and reuse.}
Training fits the body law, the shared leg law, the skew coupling blocks, and
the shared leg contact port together on the training recordings. At evaluation
all parameters remain fixed. Recorded body wrenches, motor torques, and stance
flags drive the rollouts, with measured states supplied at each one-second
restart. Because body-wrench reconstruction uses recorded motion within each forecast
interval, evaluation tests input-conditioned replay of held-out motions on the
same robot rather than a command-only forecast, and the attached arm's motion
is recorded rather than predicted by an arm block.

\Needspace{15\baselineskip}
\paragraph{Inspection objective.}
Which movement gives the camera the views it needs for the least battery
energy? In planning, Spot would choose body and arm commands from a common
starting state, counting each newly seen target only once and respecting a
deadline and clearance limits (Appendix~\ref{app:spot-command-plan}).
The recordings let us test a narrower choice: rank movements that Spot
actually executed and check the choice against its battery meter.

A knee holding the robot up explains why mechanical storage alone cannot
price that choice. The knee delivers no shaft work while stationary, yet
current is needed to sustain its torque. Our readout uses both effects:
torque times predicted leg displacement estimates work, while squared
effort accounts for load even without motion. Recorded arm and gripper
activity and background draw complete the estimate
(Appendix~\ref{app:spot-electrical-readout}).

Let $\mathcal A$ be a supplied menu of recorded movements,
$c_a(t)$ the fraction of target
surfaces seen, and $d_a(t)$ the geometric clearance. The requirements are
coverage $c_{\min}$, deadline $T$ and minimum clearance $d_{\min}$.
Define $t_a=\inf\{t:c_a(t)\ge c_{\min}\}$, with
$t_a=+\infty$ if the requirement is never reached. The decision is
\begin{equation}
 \begin{aligned}
 \hat a\in\operatorname*{arg\,min}_{a\in\mathcal A}\quad
   &\underbrace{\widehat E_{\mathrm{bat}}(a;T)}_{\hat J_w(a):\ \text{battery cost over the time slot}}\\
 \text{subject to}\quad
   &\underbrace{t_a\le T}_{\text{required views by the deadline}},\qquad
    \underbrace{\min_{0\le t\le t_a}d_a(t)\ge d_{\min}}_{\text{clearance until coverage is reached}}.
 \end{aligned}
 \label{eq:spot-method-objective}
\end{equation}
Cost is charged over the whole time slot $T$, even when coverage finishes
earlier. Coverage and clearance are evaluated from recorded camera paths on the
registered scan, framing this benchmark as retrospective selection among
executed movements where each recording is scored by laws and an electrical
readout fitted without that recording. The menu pools these
held-out estimates, rather than using one model and one starting state for
all candidates. Section~\ref{sec:results:spot-energy} tests
whether the selected movement is also inexpensive by measured battery cost;
Appendix~\ref{app:spot-energy} specifies the replay inputs and requirements.

The other robotics studies test reuse at different resolutions.
ANYmal-D--Go2 transfer uses joint-only leg models and position commands;
Go2 recovery also models the body and uses a frozen locomotion policy.
Planar-arm count transfer repeats scalar joint blocks.
Their states, inputs and coupling are specified separately in
Appendix~\ref{app:method:domains}; they do not share one trained robot model.

\Needspace{6\baselineskip}
\subsection{How Interconnection Changes Dissipation and Inference}
\label{sec:method:interconnection-effects}

\begin{figure}[ht]
\centering
% Repeat the same circuit so only the highlighted physical effect changes.
\begin{tikzpicture}[x=1cm,y=1cm,font=\footnotesize\sffamily,
  influence/.style={-{Stealth[length=2mm]},line width=1.2pt}]
 \path[use as bounding box] (-.1,-.68) rectangle (16.3,3.5);
 \ctikzset{bipoles/length=8mm}
 \foreach \offset/\panel in {0/a,8.4/b}{
  \begin{scope}[xshift=\offset cm]
   \draw[black!50,thick] (.45,1.65) -- (3.5,1.65)
                         (.45,.45) -- (3.5,.45);
   \draw[cpblue,thick] (1.45,1.65) to[C] (1.45,.45);
   \if\panel a
    \draw[cporange,thick] (2.65,1.65) to[R] (2.65,.45);
   \else
    \draw[black!45,thick] (2.65,1.65) to[R] (2.65,.45);
   \fi
   \draw[black!50,thick] (.45,1.65) -- (.45,1.29)
                         (.45,.81) -- (.45,.45);
   \if\panel b
    \node[circle,draw=cpgreen!75!black,thick,text=cpgreen!75!black,
      fill=cpgreen!8,minimum size=4.8mm,inner sep=0pt] at (.45,1.05) {V};
   \else
    \node[circle,draw=black!45,text=black!60,thick,
      minimum size=4.8mm,inner sep=0pt] at (.45,1.05) {V};
   \fi
   \draw[cpblue,thick,fill=cpblue!5] (3.5,.30) rectangle (5.2,1.80);
   \node[align=center,text=cpblue!80!black] at (4.35,1.05)
     {Lossless\\port link};
   \draw[black!50,thick] (5.2,1.65) -- (6.8,1.65)
                         (5.2,.45) -- (6.8,.45);
   \draw[cpblue,thick] (6.8,1.65) to[C] (6.8,.45);
   \node at (1.55,1.98) {Circuit 1};
   \node at (6.8,1.98) {Circuit 2};
   \node[font=\scriptsize\sffamily,text=black!70] at (.45,.10) {sensor};
   \node[font=\scriptsize\sffamily,text=cpblue!80!black] at (1.45,.10) {storage};
   \node[font=\scriptsize\sffamily] at (2.65,.10) {resistor};
   \node[font=\scriptsize\sffamily,text=cpblue!80!black] at (6.8,.10) {storage};
  \end{scope}
 }
 \node[anchor=west,font=\small\sffamily\bfseries] at (0,3.30)
   {(a) Reach an existing resistor};
 \node[anchor=west,font=\small\sffamily\bfseries] at (8.4,3.30)
   {(b) Reach an existing sensor};
 \draw[influence,cporange] (6.8,2.18) to[bend right=12]
   node[above] {energy can reach the resistor} (2.65,2.18);
 \draw[influence,cpgreen!75!black] (15.2,2.18) to[bend right=10]
   node[above] {hidden state can affect voltage} (8.85,2.18);
 \node[align=center,text=cporange!75!black] at (3.65,-.44)
   {Routing energy to an existing resistor};
 \node[align=center,text=cpgreen!65!black] at (12.05,-.44)
   {Routing state influence to an existing sensor};
\end{tikzpicture}
\caption{\textbf{How a lossless interconnection creates new routes to dissipation and sensing.}
Linking two unforced capacitor circuits through a fixed, storage-free skew port
(distinct from a direct wire) allows (a) circuit~2's stored energy to drain
through circuit~1's existing resistor, and (b) circuit~2's hidden state to
perturb circuit~1's ideal, zero-power voltage sensor. These are schematic
mechanisms rather than switching transients; under the conditions derived
below, both gains emerge purely from the coupling.}
\label{fig:interconnection-effects}
\end{figure}
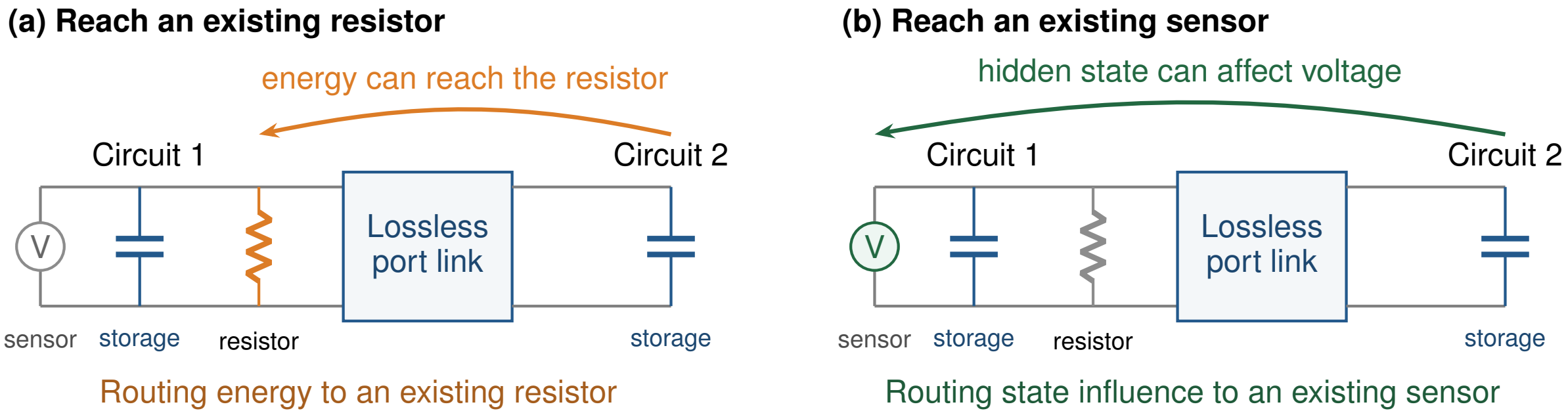

Can a component benefit from damping or sensing located elsewhere in a network?
Consider two unforced capacitor circuits where only circuit~1 carries a
resistor and a voltage sensor: wiring them through a lossless port allows
circuit~2's stored energy to drain through circuit~1's resistor and lets its
hidden state register on circuit~1's sensor
(Figure~\ref{fig:interconnection-effects}). Neither a new damper nor a new
sensor is added; the coupling simply redirects how energy and state influence
flow through the assembly. To isolate these collective mechanisms cleanly, we
analyze known, fixed linear--quadratic dynamics below; these results state
conditions for collective benefit rather than accuracy guarantees for the
learned nonlinear electrical or robot models.

\subsubsection{Dissipation under a fixed interconnection}
\label{sec:composition-dissipation}

In isolation, circuit~2 cannot dissipate its stored energy. With suitable
coupling, that energy can reach circuit~1's resistor and become heat.
The connection adds a route to damping, not damping itself.
Energy can temporarily rise in either circuit as they exchange it;
we compare the total loss over the same interval, keeping the component
energies, damping and initial distribution fixed.

\Needspace{8\baselineskip}
For quadratic storage $H_{\mathrm{total}}(x)=\tfrac12x^\top Qx$,
$Q=\operatorname{diag}(Q_i)\succ0$, use energy coordinates
$x_E=Q^{1/2}x$, so $H_E(x_E)=\tfrac12\|x_E\|^2$.
The fixed, unforced specialization of Equation~\eqref{eq:port-layered} is
\begin{equation}
 \dot x_E=(J_{E,0}+K_\kappa-R_E)x_E,\qquad
 E_\kappa(t)=e^{(J_{E,0}+K_\kappa-R_E)t}.
 \label{eq:dissipation-flow}
\end{equation}
Here $J_{E,0}$ is the isolated skew dynamics, $R_E\succeq0$ is fixed
damping, and the skew matrix $K_\kappa$ is the connection induced by the
supplied ports and wiring; isolation sets $K_0=0$.
Thus $x_E(t)=E_\kappa(t)x_{E,0}$, where $x_{E,0}=x_E(0)$.
There are no inputs, switching or resets.
Appendix~\ref{app:dissipation:coordinates} gives the matrix construction.

For an initial disturbance $v$, the energy removed by time $T>0$ is
$v^\top W_\kappa(T)v$, where
\begin{equation}
 W_\kappa(T)=\int_0^T
 \compositionfocus{E_\kappa(t)^\top}\,
 \compositionabove[cporange]{R_E}{fixed damping}\,
 \compositionbelow{E_\kappa(t)}{flow changed by coupling}\,dt.
 \label{eq:damping-gramian}
\end{equation}
This damping Gramian measures how much of each disturbance reaches loss.
Let $M_0=\mathbb E[x_{E,0}x_{E,0}^\top]$ be the finite second moment
of the common initial distribution, and $\mathcal D_\kappa(T)$ the
expected energy removed.

\begin{theorem}[Finite-time dissipation under composition]
\label{thm:composition-dissipation}
Under this fixed, unforced, linear--quadratic setting,
\begin{equation}
 \underbrace{\mathcal D_\kappa(T)-\mathcal D_0(T)}_{\mathclap{\text{connected loss minus isolated losses}}}
 =\compositionabove{\operatorname{tr}\!\left((W_\kappa(T)-W_0(T))M_0\right)}{positive: greater expected dissipation}.
 \label{eq:dissipation-comparison}
\end{equation}
Here $\mathcal D_0$ sums the isolated components' expected losses with
the same initial component marginals; Gaussianity and independence are
not required.
\end{theorem}

The sign depends on both the connection and the initial distribution.
The following condition makes the expected benefit nonnegative.

\begin{corollary}[Strict expected benefit from mixing damping directions]
\label{cor:composition-dissipation-benefit}
In addition to the theorem's assumptions, suppose
$M_0=\sigma_0^2 I$ with $\sigma_0>0$, and $J_{E,0}R_E=R_EJ_{E,0}$.
Then every admissible lossless interconnection satisfies
$\mathcal D_\kappa(T)\geq\mathcal D_0(T)$ for every $T>0$.
The inequality is strict for every $T>0$ if and only if
$K_\kappa R_E\ne R_EK_\kappa$.
\end{corollary}

In words, the initial disturbances have equal mean squared amplitudes
and zero cross-second moments in energy coordinates, and isolated motion
preserves the damping eigenspaces. Under these conditions,
\textbf{mixing different damping rates increases expected loss without
adding damping}. For two scalar components, unequal damping and nonzero coupling already create
such mixing; this guarantee holds in expectation over the initial distribution
rather than for every individual initial state, and arbitrary isolated dynamics
need not benefit.
Appendix~\ref{app:composition-dissipation} gives the proofs and
counterexample, using \citet{bernstein1988trace,so1992equality}.
It also characterizes the separate strict-decay guarantee: every nonzero
disturbance must reach a damped direction
(Proposition~\ref{prop:composition-dissipation-decay};
\citealp{achleitner2021hypocoercivity}).

\subsubsection{State inference under a fixed interconnection}
\label{sec:composition-inference}

Now observe only circuit~1's voltage. While the circuits are coupled,
circuit~2's hidden state can leave a signature in that voltage history.
Known coupled dynamics can then help infer the hidden state without a
sensor on circuit~2. Measurements taken before coupling do not contain
this new response.
Does this reduce estimation error? We use the known dynamics above,
now with a Gaussian initial state
$x_{E,0}\sim\mathcal N(m_0,P_0)$, $P_0\succ0$. The target is the state at
the \emph{start} of the observed interval, not its endpoint.

At times $0\le s_0<\cdots<s_{L_h-1}\le T$ fixed before observing the data,
sensor $C_{\mathrm{obs}}$ reads
$y_{\kappa,r}=C_{\mathrm{obs}}E_\kappa(s_r)x_{E,0}+\epsilon_{\kappa,r}$.
Stacking the $L_h$ readings gives
\begin{equation}
 \boldsymbol y_\kappa=G_\kappa x_{E,0}+\epsilon_\kappa,\qquad
 (G_\kappa)_r=C_{\mathrm{obs}}E_\kappa(s_r).
 \label{eq:inference-sampled-model}
\end{equation}
Here $(G_\kappa)_r$ denotes block row $r$.
The Gaussian noise $\epsilon_\kappa\sim\mathcal N(0,\Gamma)$ is independent
of $x_{E,0}$, with joint sample covariance $\Gamma\succ0$.
The configurations have the same components, prior, sensor, sample times
and noise law; each history comes from its own configuration.
There is no process noise, switching, reset or unknown input.
Known additive input responses can be subtracted
(Appendix~\ref{app:inference:sampled}).

\begin{theorem}[Initial-state inference under composition]
\label{thm:composition-inference}
Under these assumptions, the posterior covariance is
\begin{equation}
 \Sigma_\kappa=\operatorname{Cov}(x_{E,0}\mid\boldsymbol y_\kappa)
 =\Bigl(
 \compositionbelow[cppurple]{P_0^{-1}}{\shortstack{prior\\precision}}
 +\compositionbelow{G_\kappa^\top\Gamma^{-1}G_\kappa}{\shortstack{information\\from samples}}
 \Bigr)^{-1}.
 \label{eq:inference-posterior}
\end{equation}
For a fixed nonzero target $c_{\mathrm{tar}}^\top x_{E,0}$, the conditional
mean attains the minimum mean-squared error
$\operatorname{MSE}_\kappa(c_{\mathrm{tar}})
=c_{\mathrm{tar}}^\top\Sigma_\kappa c_{\mathrm{tar}}$.
The exact comparison with isolation is
\begin{equation}
 \operatorname{MSE}_0(c_{\mathrm{tar}})
 -\operatorname{MSE}_\kappa(c_{\mathrm{tar}})
 =c_{\mathrm{tar}}^\top(\Sigma_0-\Sigma_\kappa)c_{\mathrm{tar}}.
 \label{eq:inference-comparison}
\end{equation}
The expectation includes initial-state uncertainty and measurement noise.
A connection improves this target's estimation exactly when the
right-hand side is positive.
\end{theorem}

Only the dynamics carrying the hidden state to the sensor change.
These are standard Gaussian-conditioning formulas
\citep{sarkka2013,qian2021}; their proof and the distinction between
improvement over the prior and over isolation are in
Appendix~\ref{app:inference:sampled}.

\begin{corollary}[Strict benefit for an independently initialized hidden mode]
\label{cor:composition-inference-benefit}
Take two scalar components with known finite $d_1,d_2\ge0$ and $k$,
obeying $\dot x_{E,1}=-d_1x_{E,1}-kx_{E,2}$ and
$\dot x_{E,2}=kx_{E,1}-d_2x_{E,2}$.
Measure only the first, $C_{\mathrm{obs}}=[1,0]$, and take
$P_0=\sigma_0^2I_2$, $\sigma_0>0$.
Under the sampled observation assumptions above, for $e_2=(0,1)^\top$,
\begin{equation}
 0<\operatorname{MSE}_k(e_2)<\operatorname{MSE}_0(e_2)=\sigma_0^2
 \quad\Longleftrightarrow\quad G_ke_2\ne0.
 \label{eq:inference-two-mode-benefit}
\end{equation}
Here $G_k$ is formed from this two-component flow.
\end{corollary}

In isolation, measuring the first component reveals nothing about the
independently initialized second state. With a connection,
\textbf{its error decreases exactly when a sampled measurement responds
to it}. Nonzero coupling alone is insufficient: sampling can miss the
response. Unequal damping and full-state observability are unnecessary.
Correlated initial states can already be informative in isolation, and
coupling can then increase error. Independence here is in energy coordinates.

These two emergent properties arise from unchanged component laws.
For C-PHAST's initializer (Algorithm~\ref{alg:cphast_query},
step~\queryref{Q01}), the inference result describes information available
in an actual observed history. The inferred starting state can be
propagated to the present (Appendix~\ref{app:inference:endpoint});
imagined candidate connections supply no new measurements.
Neither result guarantees improved learned nonlinear forecasts or decisions.

\Needspace{13\baselineskip}
\subsection{When Are Predicted Comparisons Reliable?}
\label{sec:scope_assumptions}
\label{sec:guarantees}

The preceding results explain how interconnection can change dissipation and
state inference. Choosing a connection raises another question: could prediction
error hide an overload or reverse the ranking? A predicted current just below
its limit leaves little room for error. A small predicted cost advantage may
also disappear once that error is allowed for.

Let $\Delta_J(a)$ bound the absolute difference between predicted cost $\hat J_w(a)$
and physical cost $J_w(a)$. Write each operating limit as $g_j(a)\le0$;
for example, peak current minus its allowed maximum. If $\Delta_{g_j}(a)$
bounds $|\hat g_j(a)-g_j(a)|$, the sufficient tests are
(Corollary~\ref{cor:query-certificate})
\begin{equation}
\begin{aligned}
 \compositionabove[cporange]{\hat g_j(a)+\Delta_{g_j}(a)}{prediction + error bound}\le0\ \ \forall j
     &\quad\Longrightarrow\quad a\ \text{satisfies the stated limits},\\[5pt]
 \compositionbelow{\hat J_w(a)+\Delta_J(a)}{upper score bound}
 <\compositionbelow[cppurple]{\hat J_w(b)-\Delta_J(b)}{lower score bound}
     &\quad\Longrightarrow\quad J_w(a)<J_w(b).
\end{aligned}
\label{eq:decision-certificate-main}
\end{equation}
The first leaves enough room below every limit; the second places one
candidate's largest possible cost below the other's smallest. A failed test is
inconclusive. The bounds must account for starting-state, dynamics, numerical
and readout errors, and hold jointly over the candidates and times being
compared. They cover the declared region, constraints and horizon; sampled-time
checks alone do not rule out violations between samples.

Comparing alternatives can require less certainty than predicting either cost
alone. The same uncertain starting state affects both futures: their costs may
shift together while their difference changes little. For affine state
assignments, known affine dynamics and quadratic scores,
Proposition~\ref{prop:paired-candidate-enclosure} bounds this difference and can
resolve rankings even when the individual cost intervals overlap. Rewiring
changes each response, so cancellation is not assumed. Each candidate must
still pass its own limit checks.

Appendices~\ref{app:passivity-defect}--\ref{app:decision-reliability} derive the
error bounds and give known-law electrical checks of these decisions, including
the shared-uncertainty comparison. Port-Hamiltonian structure alone does not
supply those bounds. The learned-model studies that follow test prediction
and decision performance; certification additionally requires valid error bounds
across the proposed configurations, which those studies do not establish.

% ===========================================================================
% 4. Experiments and Results
% ===========================================================================
\section{Experiments and Results}
\label{sec:experiments}

We evaluate C-PHAST across electrical networks, simulated quadrupeds, and real
Boston Dynamics Spot hardware (Table~\ref{tab:study-changes}). Three main
findings hold across domains. First, fixed component laws learned solely on
isolated DGUs predict unseen five-unit microgrids with 65-fold lower mean
voltage error (49.7--105.3$\times$ per complete paired fit), while
connected-network-calibrated C-PHAST models screen all 60/60 proposed
attachments without error and recover hidden currents from noisy voltage
histories with 67.6\% lower error than CT-SUBNET.
Second, a shared leg law transfers zero-shot from ANYmal-D to Go2 with lower
target error than recurrent models that fit the source robot nine times tighter.
Third, on real Spot recordings with shared 22-D physical inputs, a
compact composed C-PHAST model matches far larger unconstrained world models on
battery-cost selection while uniquely preserving causal torque response,
strict unforced passivity, left--right equivariance, and zero-refit payload
scaling.

\begin{table}[!htbp]
\centering
\small
\caption{\textbf{What stays fixed, what changes, and why each study is included.}
The studies progress from electrical reconfiguration and hidden-state inference
to cross-robot transfer, culminating on real Boston Dynamics Spot hardware.}
\label{tab:study-changes}
\setlength{\tabcolsep}{5pt}
\renewcommand{\arraystretch}{1.16}
\begin{tabularx}{\linewidth}{@{}>{\raggedright\arraybackslash}p{0.19\linewidth}
>{\raggedright\arraybackslash}p{0.23\linewidth}
>{\raggedright\arraybackslash}p{0.23\linewidth}
>{\raggedright\arraybackslash}X@{}}
\toprule
\textbf{Study} & \textbf{What stays fixed?} & \textbf{What changes?} & \textbf{Question} \\
\midrule
\rowcolor{cpblue!8}
\textbf{Electrical composition \& screening}\newline Sections~\ref{sec:experiments:microgrid}--\ref{sec:results:attachment-screen}
& Existing wiring and learned component laws
& Where the new DGU and line attach
& Can reused component laws predict unseen five-unit grids and screen overloads before connection? \\
\addlinespace[4pt]
\textbf{Partial-sensing forecasting}\newline Section~\ref{sec:results:sensing-qualification}
& Calibrated electrical laws
& Currents hidden (noisy voltages only) and larger unseen grids
& Can voltage histories recover hidden currents through frozen component laws? \\
\addlinespace[4pt]
\textbf{ANYmal-D to Go2}\newline Section~\ref{sec:results:isaaclab}
& Learned predictor and four-leg joint layout
& Robot geometry, inertia, actuation, and contact response
& Does a shared leg law transfer to a new quadruped without retraining? (Appendix~\ref{app:arm-current-comparison} tests four-to-eight joint counts.) \\
\addlinespace[4pt]
\textbf{Go2 recovery}\newline Section~\ref{sec:results:decisions}
& Robot body and interconnection
& Candidate recovery commands
& Do predicted physical consequences improve executed recovery choices? \\
\addlinespace[4pt]
\rowcolor{cpgreen!14}
\textbf{Real Spot hardware}\newline Section~\ref{sec:results:spot-energy}
& Hardware platform and shared 22-D physical inputs
& Held-out inspection walks and physical stress tests (torque, power-off coasting, L$\leftrightarrow$R mirror, $+50$\,kg mass) without retraining
& Can a compact composed model match far larger world models on battery selection while obeying causal mechanics? \\
\bottomrule
\end{tabularx}
\end{table}

\FloatBarrier
\subsection{Learning and Composing Electrical Component Laws}
\label{sec:experiments:microgrid}

\phantomsection\label{sec:results:nonlinear-dgu}
Before composing units into a larger grid, we verify that C-PHAST learns
accurate local responses on an isolated nonlinear-capacitor DGU. Both C-PHAST
training schedules achieve lower five-second voltage and current RMSE than a
fitted-linear control and compositional pHNN~\citep{neary2023compositional} in
all five fits, and outperform N-PHDAE~\citep{neary2024nphdae} across all four
complete comparisons, cutting voltage RMSE by 24.3--90.3\% and current RMSE by
24.0--97.5\% (Table~\ref{tab:nonlinear-dgu-five-fit},
Appendix~\ref{app:dgu-learning}). N-PHDAE's fifth fit fails an initial
consistency solve on one path, whereas C-PHAST and compositional pHNN complete
all 80 rollouts.

\paragraph{Nonlinear composition under proposed connections.}
\label{sec:results:nonlinear-composition}
Fixed component laws learned only from isolated DGU trajectories transfer
directly to unseen five-unit networks, cutting voltage RMSE by 49.7--105.3$\times$
per complete paired fit (65$\times$ on the four-fit mean) and current RMSE by
over 50-fold relative to compositional pHNNs~\citep{neary2023compositional}
(Table~\ref{tab:nonlinear-composition-comparison},
Figure~\ref{fig:electrical-summary}(a)).

We add a fifth DGU and line at two candidate buses of a four-unit network,
supplying wiring, line laws, and full physical starting states while keeping
the learned DGU laws fixed for each two-second rollout (16 starting states
$\times$ 2 candidates $\times$ 5 fits = 160 candidate trajectories per method).
Both models train on 32 isolated local trajectories and 100,000 updates per fit
with no network calibration, keeping their native parameterizations and solvers
as a descriptive comparison (1,188 parameters for compositional pHNN; 2,407 for
C-PHAST; full recipes in Appendix~\ref{app:nonlinear-composition}).

Across the four complete paired fits (fits 1, 2, 4, and 5), C-PHAST achieves
0.124--0.251\,mV voltage RMSE versus 10.43--13.02\,mV for compositional pHNNs,
and cuts DGU-current, line-current, and peak-current errors by 81--301$\times$
on average. In fit 3, compositional pHNN fails initialization on 10/32
trajectories (leaving five candidate pairs unavailable and making its surviving
fit-3 errors conditional on success), whereas C-PHAST completes all 160/160
branches and orders all 80/80 candidate pairs correctly (versus 74/75 valid
pairs for compositional pHNN). Full per-fit results are retained in
Table~\ref{tab:nonlinear-composition-per-fit}
(Appendix~\ref{app:nonlinear-composition}).

% Compact main-text summary of component-only unseen 5-unit composition; per-fit ledger in Appendix I.3.
\begin{table}[!htbp]
\centering\small
\caption{\textbf{Unseen five-unit grid from isolated-unit training: C-PHAST cuts forecast error 65--301$\times$ and completes every run.}
Summary across the four complete paired fits (fits 1, 2, 4, and 5; range in brackets),
plus finished runs and correct candidate rankings across all five fits
(160 candidate trajectories, 80 candidate pairs). Both methods train on 32 isolated
local trajectories with no network calibration, retaining their native formulations
and integrators as a descriptive end-to-end comparison. In fit 3, compositional pHNN
fails initialization on 10/32 branches (excluding five pairs; its surviving-branch errors
are conditional on success) while C-PHAST completes all 32/32 (0.386\,mV voltage error,
0.392\,mA peak error); full per-fit entries are in
Table~\ref{tab:nonlinear-composition-per-fit} (Appendix~\ref{app:nonlinear-composition}).}
\label{tab:nonlinear-composition-comparison}
\setlength{\tabcolsep}{3.0pt}
\renewcommand{\arraystretch}{1.12}
\begin{tabular}{@{}lcccccc@{}}
\toprule
\textbf{Method} & \shortstack{\textbf{Voltage err.}\\(mV) $\downarrow$} & \shortstack{\textbf{DGU curr.}\\(mA) $\downarrow$} & \shortstack{\textbf{Line curr.}\\(mA) $\downarrow$} & \shortstack{\textbf{Peak line err.}\\(mA) $\downarrow$} & \shortstack{\textbf{Finished runs}\\(all 5 fits) $\uparrow$} & \shortstack{\textbf{Correct ranks}\\(all 5 fits) $\uparrow$} \\
\midrule
Compositional pHNN & \shortstack{11.78\\\scriptsize[10.43, 13.02]} & \shortstack{18.83\\\scriptsize[16.01, 21.13]} & \shortstack{14.85\\\scriptsize[14.48, 15.15]} & \shortstack{7.93\\\scriptsize[6.92, 8.93]} & 150/160 & 74/75$^\dagger$ \\[4pt]
\rowcolor{cpgreen!20}
C-PHAST & \shortstack{\textbf{0.181}\\\scriptsize[0.124, 0.251]} & \shortstack{\textbf{0.0626}\\\scriptsize[0.0404, 0.0851]} & \shortstack{\textbf{0.183}\\\scriptsize[0.134, 0.274]} & \shortstack{\textbf{0.086}\\\scriptsize[0.058, 0.107]} & \textbf{160/160} & \textbf{80/80} \\
\bottomrule
\end{tabular}
\par\smallskip
\begin{minipage}{\linewidth}\footnotesize
$^{\dagger}$Five fit-3 compositional pHNN pairs are unavailable due to initialization failures; error columns pool only the four complete paired fits (1, 2, 4, and 5) so failed runs are never silently averaged in.
\end{minipage}
\end{table}

Component laws fitted in isolation therefore remain physically accurate after
reconnection, without network-level retraining.
Appendix~\ref{app:nonlinear-composition-calibrated} retains the separate
source-network-calibrated comparison with modified N-PHDAE variants.

\paragraph{Fixed-network baseline from supplied states.}
On a fixed three-DGU network calibrated with connected-network trajectories and
supplied physical starting states, C-PHAST reduces two-second voltage RMSE from
192.97 to 1.09\,mV and current RMSE from 81.21 to 0.68\,mA relative to
compositional pHNN, while completing all 40/40 rollouts versus 33/40 for
N-PHDAE (Table~\ref{tab:supplied-state-main}). Per-fit errors, N-PHDAE
consistency failures, and the separate linear ten-DGU check are detailed in
Appendices~\ref{app:supplied-state} and~\ref{app:ten-dgu-composition}.

\begin{table}[!htbp]
\centering\small
\caption{\textbf{Fixed three-unit grid from known starting states: C-PHAST cuts error over 100$\times$ with no solver failures.}
Two-second forecasts; RMSE is mean $\pm$ sample standard deviation over five
fit means, with eight episodes per fit. Wiring and line laws are supplied.
Every model receives 10,000 calibration updates, with different objectives
and integrators; C-PHAST uses Euler coupling. A failed forecast makes the
five-fit aggregate unavailable, not zero.}
\label{tab:supplied-state-main}
\begin{tabular}{@{}lrrc@{}}
\toprule
Model & Voltage err.\ (mV) $\downarrow$ & Current err.\ (mA) $\downarrow$ & Finished runs $\uparrow$ \\
\midrule
Compositional pHNN & $192.97\pm42.01$ & $81.21\pm39.44$ & 40/40 \\
N-PHDAE & -- & -- & 33/40 \\
\rowcolor{cpgreen!20}
C-PHAST & $\mathbf{1.09\pm0.25}$ & $\mathbf{0.68\pm0.23}$ & \textbf{40/40} \\
\bottomrule
\end{tabular}
\end{table}

\FloatBarrier
\subsection{Screening Proposed Attachments}
\label{sec:results:attachment-screen}

Lower prediction error translates directly into reliable overload screening.
Using the saved models calibrated on connected three-DGU networks (rather than
component-only fits), C-PHAST completes all 120/120 candidate forecasts across
60 paired attachment decisions near a synthetic 400\,mA bottleneck limit and
agrees with the physical reference on all 60/60 decisions, compared with 55/60
for compositional pHNN and 18/60 for N-PHDAE
(Table~\ref{tab:attachment-screen}).

We hold the four-unit backbone fixed and test attaching a fifth DGU at bus 1 or
bus 3 across 12 loading-and-demand scenarios and five fits over a 20-second
horizon, starting from assigned post-connection states with supplied wiring and
line laws and checking synthetic voltage and current limits at sampled times
without modeling switching transients or protection hardware
(Figure~\ref{fig:reconfiguration-question}; limits and tolerances in
Appendix~\ref{app:attachment-screen}). The selector picks the attachment with
lowest peak line-current utilization among candidates passing all voltage and
current limits, abstaining whenever a candidate forecast fails. In the
illustrative scenario of Figure~\ref{fig:reconfiguration-question} (65\%
loading, $1.45\times$ demand), C-PHAST predicts 457.51\,mA at bus 1 versus
457.58\,mA in the reference (overload) and 330.63\,mA at bus 3 versus
330.56\,mA (pass).

\begin{table}[!htbp]
\centering\small
\caption{\textbf{Overload screening across 60 proposed attachments: C-PHAST matches the reference on all 60/60 decisions.}
Correct decisions include rejecting both attachments when both violate the
400\,mA limit. Missing forecasts cause abstention rather than removal from the
denominator. Methods use their saved network-calibrated models, with different
calibration procedures and budgets.}
\label{tab:attachment-screen}
\begin{tabular}{@{}lrrrr@{}}\toprule
Method & Finished $\uparrow$ & Correct $\uparrow$ & Wrong $\downarrow$ & Failed / abstained $\downarrow$\\\midrule
\rowcolor{cpgreen!20}
C-PHAST & \textbf{120/120} & \textbf{60/60} & \textbf{0/60} & \textbf{0/60}\\
Compositional pHNN & 120/120 & 55/60 & 5/60 & 0/60\\
N-PHDAE & 38/120 & 18/60 & 0/60 & 42/60\\\bottomrule
\end{tabular}
\end{table}

Whereas N-PHDAE abstains on 42/60 decisions due to consistency-solver failures
and compositional pHNN misclassifies five boundary cases, C-PHAST separates
passing and overloading attachments without a single missed or failed screen.
Appendix~\ref{app:attachment-screen} gives the full failure breakdown and
feasible-set comparison.

\FloatBarrier
\Needspace{6\baselineskip}
\subsection{Prediction from Incomplete Measurements}
\label{sec:results:sensing-qualification}

\begin{figure}[!htbp]
\centering
\includegraphics[width=\textwidth]{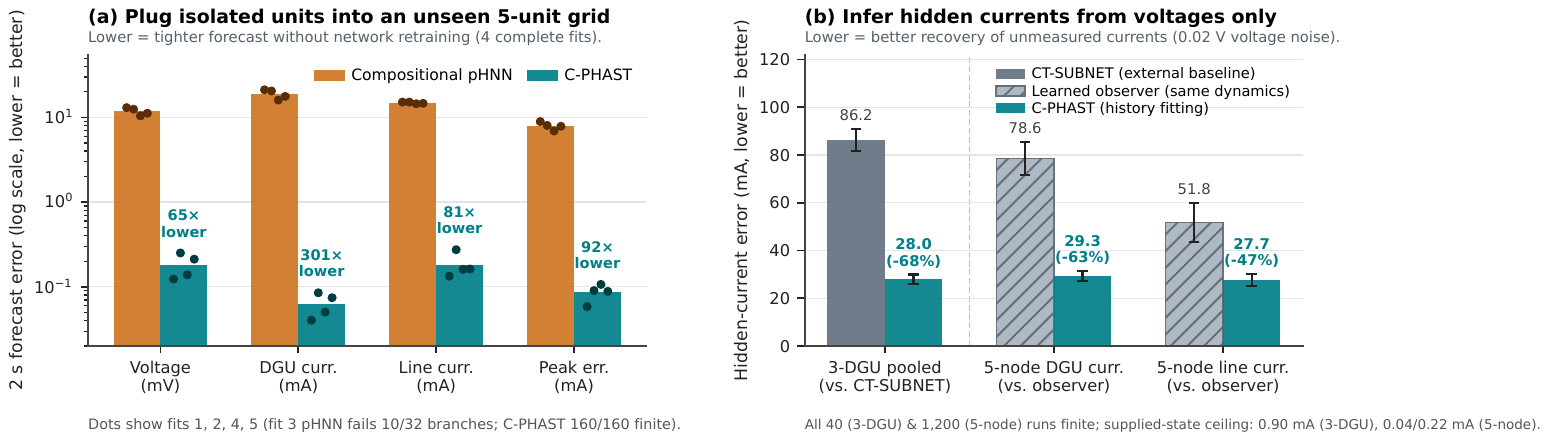}
\caption{\textbf{Electrical composition and hidden-current recovery across unseen wiring and noisy voltage-only sensing.}
(a)~Component-only reuse on unseen five-unit networks across the four complete
paired fits (fits 1, 2, 4, and 5; dots show individual fits;
Table~\ref{tab:nonlinear-composition-comparison}). C-PHAST cuts voltage,
current, and peak-line error by 65--301$\times$ on the four-fit mean while
completing all 160/160 branches.
(b)~Two-second hidden-current RMSE (mean $\pm 1$ sample SD across five fits)
under 0.02\,V Gaussian bus-voltage noise. Left of the dashed divider: external
baseline comparison on a fixed three-DGU chain
(Table~\ref{tab:ct-subnet-sensing}), where C-PHAST cuts pooled hidden-current
RMSE by 67.6\% relative to CT-SUBNET. Right of the divider: same-dynamics
initializer ablation on unseen five-node chains, stars, and heterogeneous cycles
(Table~\ref{tab:electrical-partial-sensing}, Appendix~\ref{app:electrical-sensing}),
where numerical history fitting cuts hidden DGU- and line-current RMSE by 63\%
and 47\% relative to a learned predictive observer.}
\label{fig:electrical-summary}
\end{figure}

When branch and generator currents are hidden at deployment, fitting the
starting physical state through C-PHAST's frozen component laws and supplied
line physics cuts noisy hidden-current RMSE by 67.6\% relative to
CT-SUBNET~\citep{beintema2023ctsubnet} and by up to 63\% relative to a
source-trained predictive observer sharing the exact same frozen dynamics on
unseen five-node topologies (Figure~\ref{fig:electrical-summary}(b),
Table~\ref{tab:ct-subnet-sensing}).

\paragraph{Comparison with CT-SUBNET on a fixed network.}
Five paired fits on a three-DGU chain share richer calibration trajectories
containing voltage, current, storage, and resistor-drop labels (voltage-only
deployment rather than voltage-only system identification). At deployment, both
models receive only 21 bus-voltage samples over one second plus known
source/load inputs, then roll out two seconds open-loop. CT-SUBNET maps the
voltage window to a latent state via a learned encoder, whereas C-PHAST
optimizes a physical starting state through its frozen component laws and
supplied wiring and line physics (Appendix~\ref{app:ct-subnet-sensing}). Under
0.02\,V Gaussian measurement noise, C-PHAST reduces pooled hidden-current RMSE
from 86.25\,mA to 27.98\,mA (67.6\% lower), winning all five paired fits and
completing all 80 forecasts across clean and noisy conditions
(Table~\ref{tab:ct-subnet-sensing}). Supplying the true initial state drops
C-PHAST's hidden-current error to 0.90\,mA, identifying state estimation rather
than dynamics modeling as the main remaining bottleneck.

\begin{table*}[!htbp]
\centering\small
\setlength{\tabcolsep}{4pt}
\caption{\textbf{Predicting hidden currents from voltages alone: C-PHAST cuts noisy current error by 67.6\% vs.\ CT-SUBNET.}
Two-second RMSE on a fixed three-DGU chain, mean $\pm$ sample standard
deviation across five fit means, each averaging eight fresh episodes.
\emph{All hidden curr.} pools three DGU and two line currents; the noisy
condition ($\sigma_v=0.02$\,V) is the primary outcome. All 40 forecasts per row
are finite. Both methods use richer calibration labels and voltage-only
deployment histories. Best RMSEs are bold within each condition.}
\label{tab:ct-subnet-sensing}
% Generated from the audited production_01/report/summary.json; two-second forecasts.
\begin{tabular}{llrrrr}
\toprule
Noise $\sigma_v$ (V) & Method & Voltage (mV) $\downarrow$ & DGU curr.\ (mA) $\downarrow$ & Line curr.\ (mA) $\downarrow$ & All hidden curr.\ (mA) $\downarrow$ \\
\midrule
0.00 & CT-SUBNET & $61.67\pm12.69$ & $63.93\pm11.31$ & $106.77\pm16.31$ & $85.96\pm4.01$ \\
\rowcolor{cpgreen!20}
0.00 & C-PHAST & \best{1.89\pm0.74} & \best{15.17\pm1.88} & \best{16.03\pm3.17} & \best{15.64\pm2.35} \\
\midrule
0.02 & CT-SUBNET & $61.58\pm12.61$ & $63.97\pm11.25$ & $107.50\pm16.13$ & $86.25\pm4.55$ \\
\rowcolor{cpgreen!20}
0.02 & C-PHAST & \best{10.89\pm1.49} & \best{27.83\pm1.94} & \best{27.06\pm2.47} & \best{27.98\pm1.98} \\
\bottomrule
\end{tabular}

\end{table*}

\paragraph{Transfer to unseen five-node networks.}
To isolate the initializer itself on identical frozen dynamics, we calibrate
C-PHAST on a three-node chain and four-node star (with supplied wiring and line
laws) and deploy it on unseen five-node chains, stars, and heterogeneous cycles
under 0.02\,V voltage noise. Numerical history fitting yields 10.0\,mV voltage
RMSE, 29.3\,mA DGU-current RMSE, and 27.7\,mA line-current RMSE, compared with
28.7\,mV, 78.6\,mA, and 51.8\,mA for a source-trained predictive observer
paired with the same frozen dynamics
(Table~\ref{tab:electrical-partial-sensing},
Appendix~\ref{app:electrical-sensing}; all 1,200 evaluations finite).
As predicted by observability theory, a separate known-law control on a
symmetric cycle admits a circulating current invisible to bus voltages
(Appendix~\ref{app:electrical-observability-control}); on the primary
heterogeneous topologies, physics-coupled history fitting recovers hidden
currents cleanly across unseen wiring.

\FloatBarrier
\subsection{Cross-Robot Transfer}
\label{sec:results:isaaclab}

\begin{figure}[!htbp]
\centering
\includegraphics[width=\textwidth]{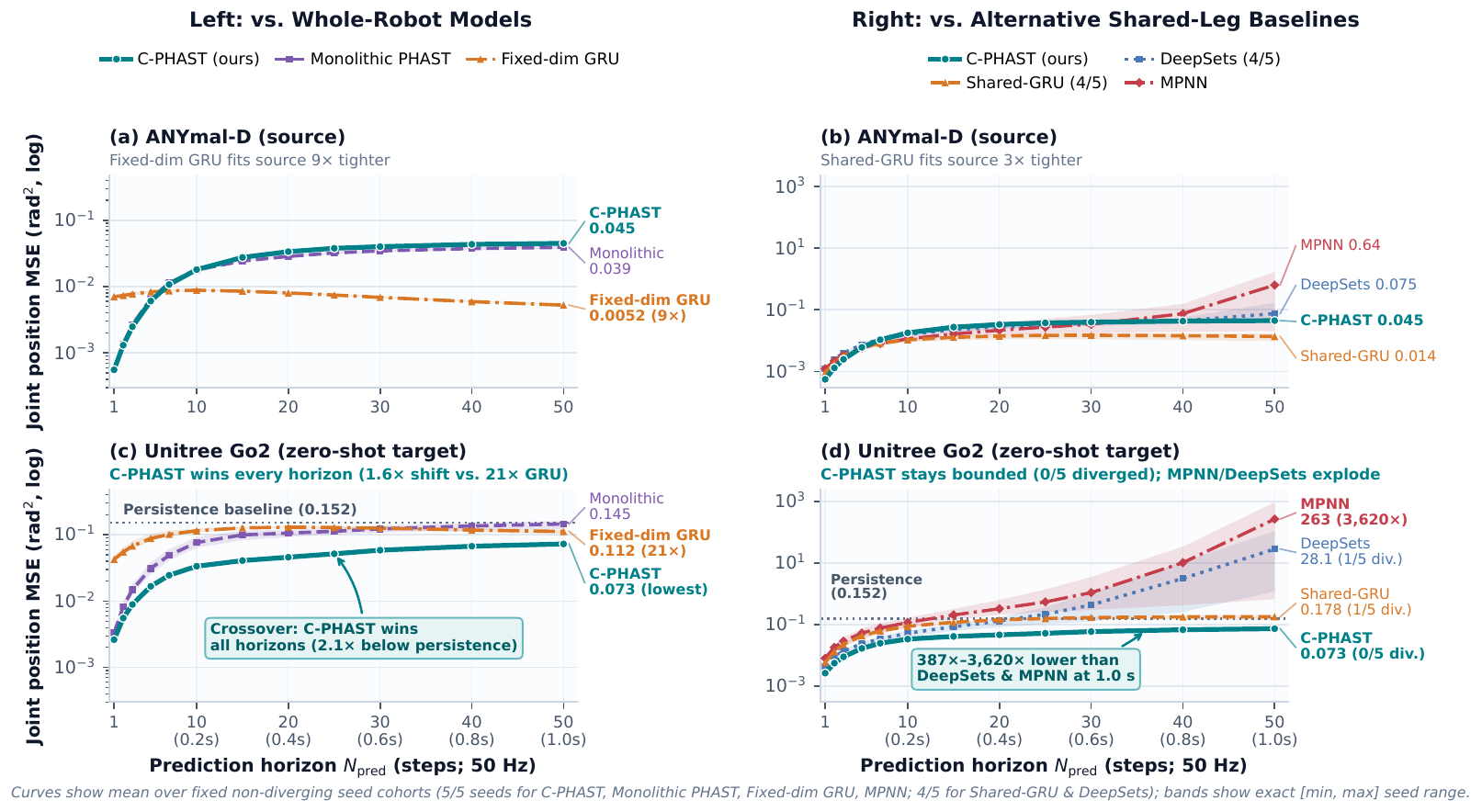}
\caption{\textbf{Zero-shot transfer from ANYmal-D to Go2 across prediction horizons.}
Top: source error on held-out ANYmal-D trajectories; bottom: zero-shot target
error on Go2 without retraining. Left compares C-PHAST with whole-robot models;
right compares C-PHAST with alternative shared-leg models. Although
fixed-dimension GRU and Shared-GRU fit ANYmal-D tighter, C-PHAST achieves the
lowest Go2 error across every horizon while MPNN and DeepSets incur much larger
target errors (with one DeepSets seed diverging). Lines show means and shading
shows exact $[\min, \max]$ ranges across fixed non-diverging cohorts (five seeds
for C-PHAST, monolithic PHAST, fixed-dimension GRU, and MPNN; four for
Shared-GRU and DeepSets; Appendix~\ref{app:canonical-isaac}).}
\label{fig:isaaclab-rollout-horizon}
\end{figure}

Moving from electrical networks to legged locomotion, changing the physical
robot itself reveals a sharp split between source fit and physical
generalization: a shared C-PHAST leg law trained solely on simulated ANYmal-D
achieves the lowest zero-shot one-second rollout error on Unitree Go2
($0.073\,\mathrm{rad}^2$), outperforming a fixed-dimension GRU ($0.112$),
monolithic PHAST ($0.145$), persistence ($0.152$), and Shared-GRU ($0.178$)
even though the fixed-dimension GRU fits ANYmal-D nine times tighter ($0.005$
vs.\ $0.045$; Figure~\ref{fig:isaaclab-rollout-horizon},
Table~\ref{tab:isaaclab-transfer}).

Both quadrupeds share a four-leg, three-joint-per-leg layout but differ in link
geometry, inertia, actuation, and contact dynamics. Five-seed comparisons share
source training trajectories, optimizer schedule, and one-step MSE training
(Appendix~\ref{app:isaac-lab}). At deployment, each model receives five
observed joint-position frames and future normalized position commands (no
measured torques or Go2-specific physical parameters) and forecasts 50 steps
(1\,s) without further measurements.

\begin{table}[!htbp]
\centering
\caption{\textbf{Zero-shot transfer from ANYmal-D to Go2: C-PHAST achieves the lowest unseen-robot error without retraining.}
Matched training across five seeds; fifty-step (1\,s) joint-position MSE in
$\mathrm{rad}^2$, mean $\pm$ population standard deviation. Five context frames
precede an open-loop prediction without new observations. Lower error is better.
\emph{Diverged seeds} counts runs reaching MSE $\ge 10^3$ per robot; exclusions
remain explicit. Persistence holds the last observed position. Lowest MSE per
robot is bold, including ties at displayed precision.}
\label{tab:isaaclab-transfer}
\small
\begin{tabular}{lrccc}
\toprule
Model & Params & \shortstack{ANYmal-D\\(training) $\downarrow$} & \shortstack{Go2\\(unseen robot) $\downarrow$} & \shortstack{Diverged seeds\\ANYmal-D / Go2 $\downarrow$} \\
\midrule
\multicolumn{5}{l}{\textit{Shared leg models}} \\
\rowcolor{cpgreen!20}
C-PHAST & 40{,}034 & $0.045\pm0.000$ & $\mathbf{0.073\pm0.001}$ & $0/0$ \\
Shared-GRU & 60{,}804 & $0.014\pm0.003$ & $0.178\pm0.025$ & $1/1$ \\
MPNN & 42{,}692 & $0.638\pm0.686$ & $263\pm361$ & $0/0$ \\
DeepSets & 26{,}116 & $0.071\pm0.050$ & $28.1\pm45.7$ & $0/1$ \\
\midrule
\multicolumn{5}{l}{\textit{Whole-robot models}} \\
Monolithic PHAST & 34{,}601 & $0.039\pm0.002$ & $0.145\pm0.016$ & $0/0$ \\
Fixed-dimension GRU & 43{,}020 & $\mathbf{0.005\pm0.000}$ & $0.112\pm0.005$ & $0/0$ \\
Neural ODE & 14{,}860 & $357\pm391$ & $18.9\pm13.9$ & $1/3$ \\
\midrule
Hold last position & 0 & $0.045$ & $0.152$ & --- \\
\bottomrule
\end{tabular}

\end{table}

Across the fifty-step horizon, C-PHAST's target-to-source error ratio stays at
$1.6\times$, versus $3.7\times$ for monolithic PHAST, $13\times$ for
Shared-GRU, and $21\times$ for the fixed-dimension GRU (computed from unrounded
means). Although C-PHAST matches holding the last observed position on ANYmal-D
($0.045$, reflecting its smoother trajectories; see the over-smoothing
diagnostic in Appendix~\ref{app:accuracy_transfer:jerk}), it cuts Go2 error to
less than half of persistence ($0.073$ vs.\ $0.152$) and also attains the
lowest Go2 error under refreshed tracking
(Appendix~\ref{app:cross-robot-tracking}). A separate controlled count-transfer
check in Appendix~\ref{app:arm-current-comparison}
(Table~\ref{tab:robot-arm-rollout}) reuses four-joint planar-arm laws on
eight-joint arms without retraining, reducing mean rollout error $3.97\times$
over Shared-GRU under each method's own rollout ($1.29\times$ under a shared
per-step history estimator, where Shared-GRU is lower on two of three seeds).
Together, these studies show that source accuracy alone does not predict
cross-embodiment stability, whereas factorized port-Hamiltonian leg laws
suppress error growth when physical parameters shift.

\FloatBarrier
\subsection{Forecasts for an Executed Recovery Decision}
\label{sec:results:decisions}

\begin{figure}[!htbp]
\centering
\includegraphics[width=\textwidth]{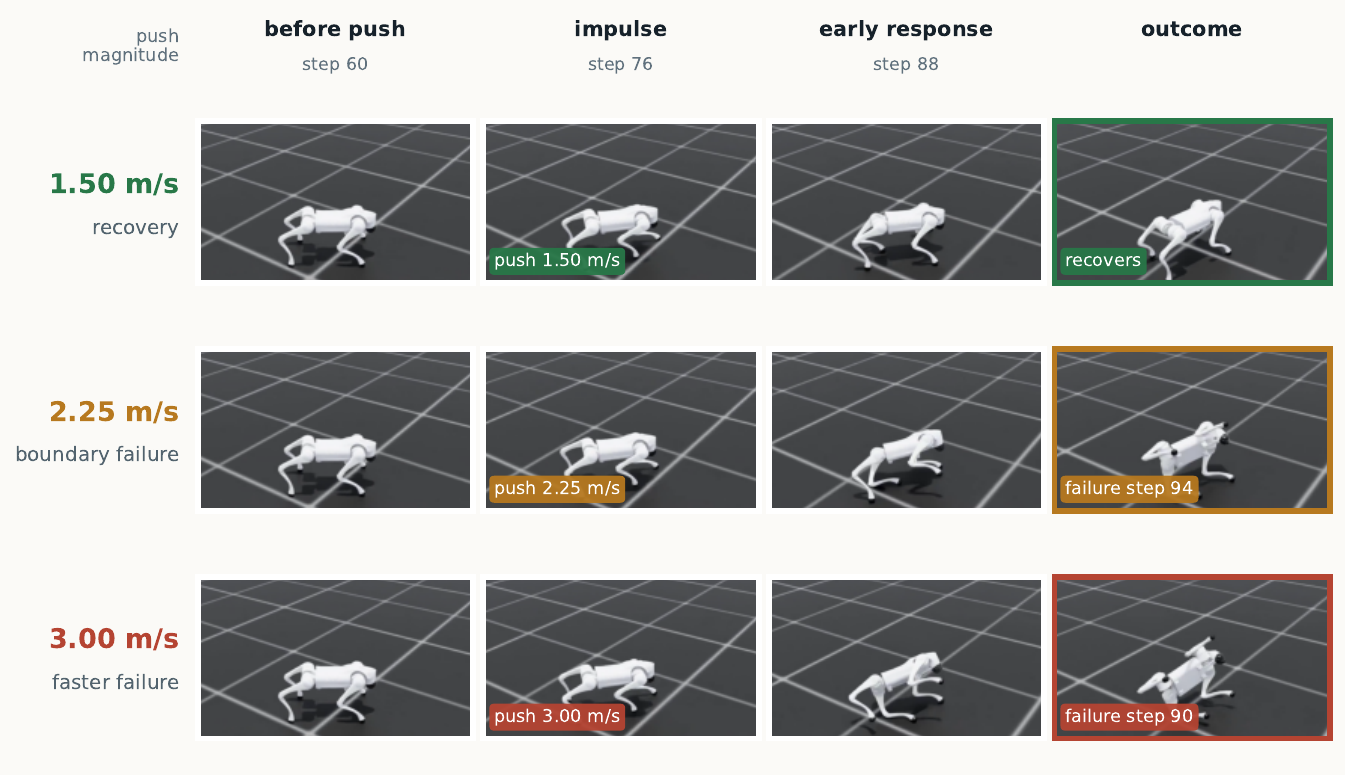}
\caption{\textbf{Go2 response boundary under lateral pushes.}
The same policy-controlled Go2 recovers from a $1.50\,\mathrm{m/s}$ lateral
impulse, reaches a boundary-failure regime at $2.25\,\mathrm{m/s}$, and fails
sooner at $3.00\,\mathrm{m/s}$. This frozen-policy response provides the
perturbation envelope for single-decision command selection.}
\label{fig:go2-push-filmstrip}
\end{figure}

Keeping the robot body and interconnection fixed, we test whether short-horizon
C-PHAST forecasts improve an independently executed recovery choice after a
lateral push on Go2. Across 20 held-out push scenarios (five seeds, two push
directions, normal and low-friction terrain), selecting commands online from
eight-step C-PHAST forecasts raises mean survival from 114.65 steps (nominal
continuation) and 116.55 steps (best fixed command, \emph{right}) to 121.80
steps, a paired gain of $+5.25$ steps ($0.105\,\mathrm{s}$; 95\%
five-seed-cluster bootstrap interval $[2.50,7.05]$;
Figure~\ref{fig:go2-push-filmstrip}, Table~\ref{tab:go2-single-decision}).

\begin{table}[!htbp]
\centering
\caption{\textbf{Executed push recovery on Go2: C-PHAST forecasts extend survival over nominal and best fixed commands.}
Selected commands are independently executed for 0.48\,s by the frozen
locomotion policy before resuming nominal motion. Survival counts control steps
without failure (maximum 140, including 20 settling steps). The best fixed
command is chosen retrospectively on the evaluation set; the outcome oracle
uses simulator outcomes and is not deployable. Best non-oracle values are bold.}
\label{tab:go2-single-decision}
\small
\begin{tabular}{lcc}
\toprule
Decision rule & Recovery $\uparrow$ & Mean survival (steps) $\uparrow$ \\
\midrule
Continue nominal command & $8/20$ & $114.65$ \\
Best fixed command (right) & $\mathbf{10/20}$ & $116.55$ \\
\rowcolor{cpgreen!20}
C-PHAST-guided choice & $\mathbf{10/20}$ & $\mathbf{121.80}$ \\
\rowcolor{black!10}
Outcome oracle & $12/20$ & $129.55$ \\
\bottomrule
\end{tabular}

\end{table}

This test uses a separately trained, frozen body-and-legs model given body
pose, velocities, joint states, contact geometry, and terrain friction
(Appendix~\ref{app:recovery-model}), evaluating nine supplied command labels
without observing the push magnitude. Online selection matches the best fixed
command on full recoveries (10/20 versus 8/20 nominal and 12/20 for the
command-library oracle) while extending survival across failing regimes. In a
separate offline ranking ablation on the saved branches
(Appendix~\ref{app:recovery-ranking}, Table~\ref{tab:go2-recovery-ranking}),
C-PHAST's full physical readout selects a longest-surviving command in 14/20
scenarios (7.7-step mean shortfall) versus 11/20 (12.0 steps) for a state-only
selector, confirming that forward consequence forecasts carry signal beyond
the instantaneous state.

\FloatBarrier
\subsection{Real-Robot Battery Selection and Causal Mechanics on Spot}
\label{sec:results:spot-energy}

\begin{figure}[H]
\centering
\includegraphics[width=0.9\textwidth]{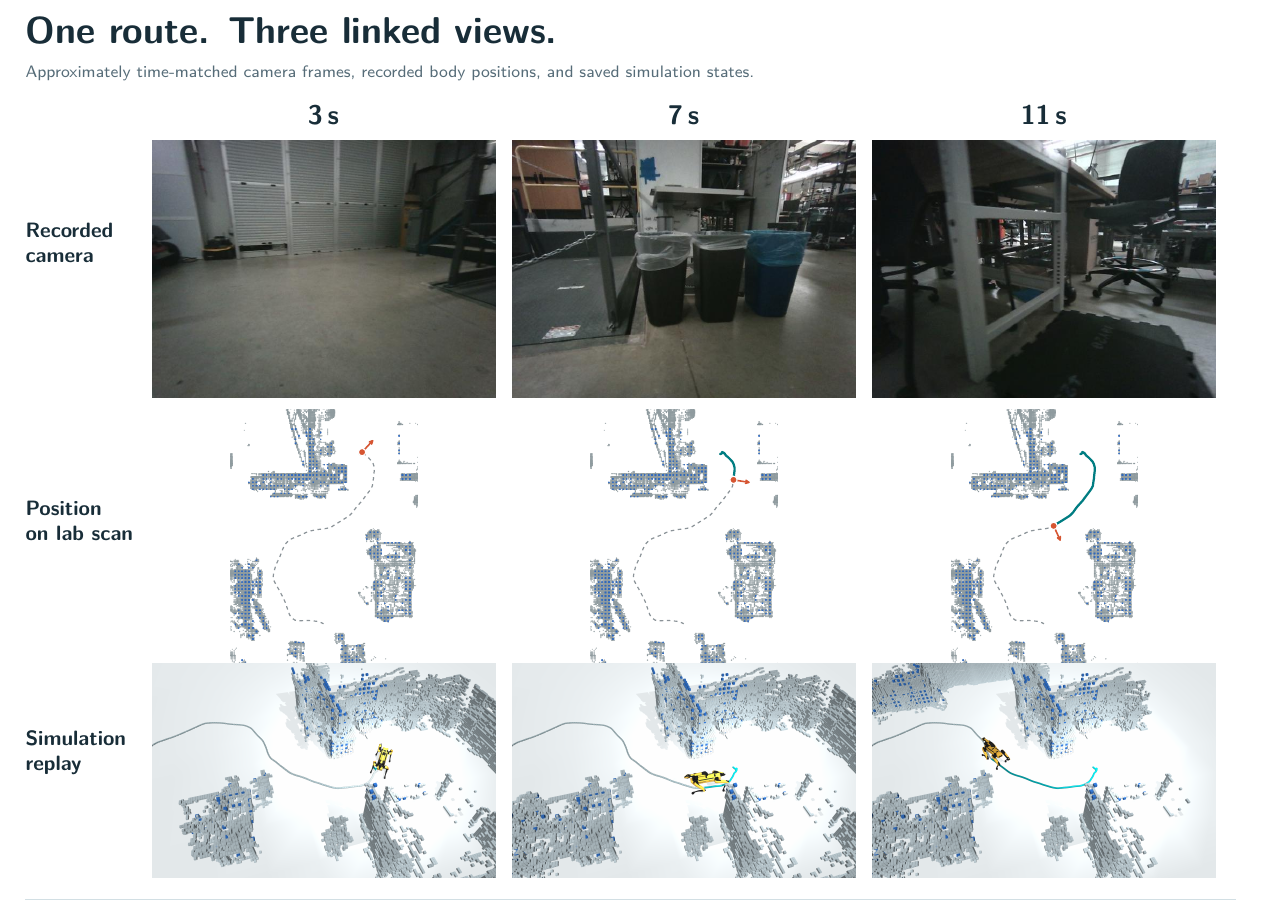}
\caption{\textbf{Grounding the real Spot inspection task across camera, lab scan, and auxiliary simulation views.}
Each column follows approximately the same instant through Spot's onboard
camera, its recorded body path on the registered lab scan (used for virtual
viewing and clearance screening), and an auxiliary simulation replay tracking
those recorded body and arm references for visual context (timing offsets in
Appendix~\ref{app:spot-replay-alignment}).}
\label{fig:spot-linked-views}
\end{figure}

Moving from simulation to real hardware, the robot on Boston Dynamics Spot stays
fixed while its trajectory through the room changes. Two inspection movements can
both meet the viewing deadline and clearance requirement yet draw different
amounts of battery energy. This study asks two coupled questions: (1) can a
compact composed dynamics model price and select low-battery movements on real
hardware as accurately as far larger world models, and (2) when pushed outside
the recorded gait distribution without retraining, does it actually obey causal
mechanics rather than trajectory-replay correlations?
Figure~\ref{fig:spot-linked-views} grounds the inspection geometry by linking
one real recording to the registered lab scan and an auxiliary simulation view.

\begin{figure}[H]
\centering
\includegraphics[width=\textwidth]{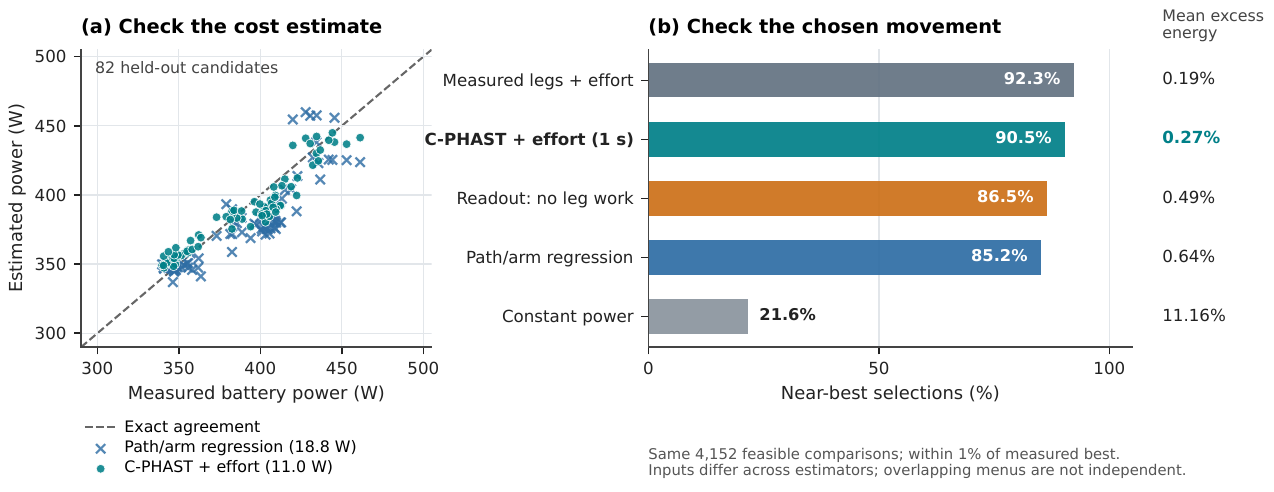}
\caption{\textbf{Predicted leg work improves both absolute power accuracy and movement selection.}
(a) Estimated versus measured mean battery power across the 82 held-out
candidates, with exact agreement shown dashed. (b) Fraction of choices within
1\% of the best feasible measured battery cost and mean excess energy across
the 4,152 discriminating comparisons. Unified C-PHAST tracks the measured-motion
ceiling closely while outperforming path-and-arm regression, no-leg-work
readouts, and constant power (Table~\ref{tab:spot-cost-and-choice}).}
\label{fig:spot-decision-evidence}
\end{figure}

\begin{figure}[H]
\centering
\includegraphics[width=\textwidth]{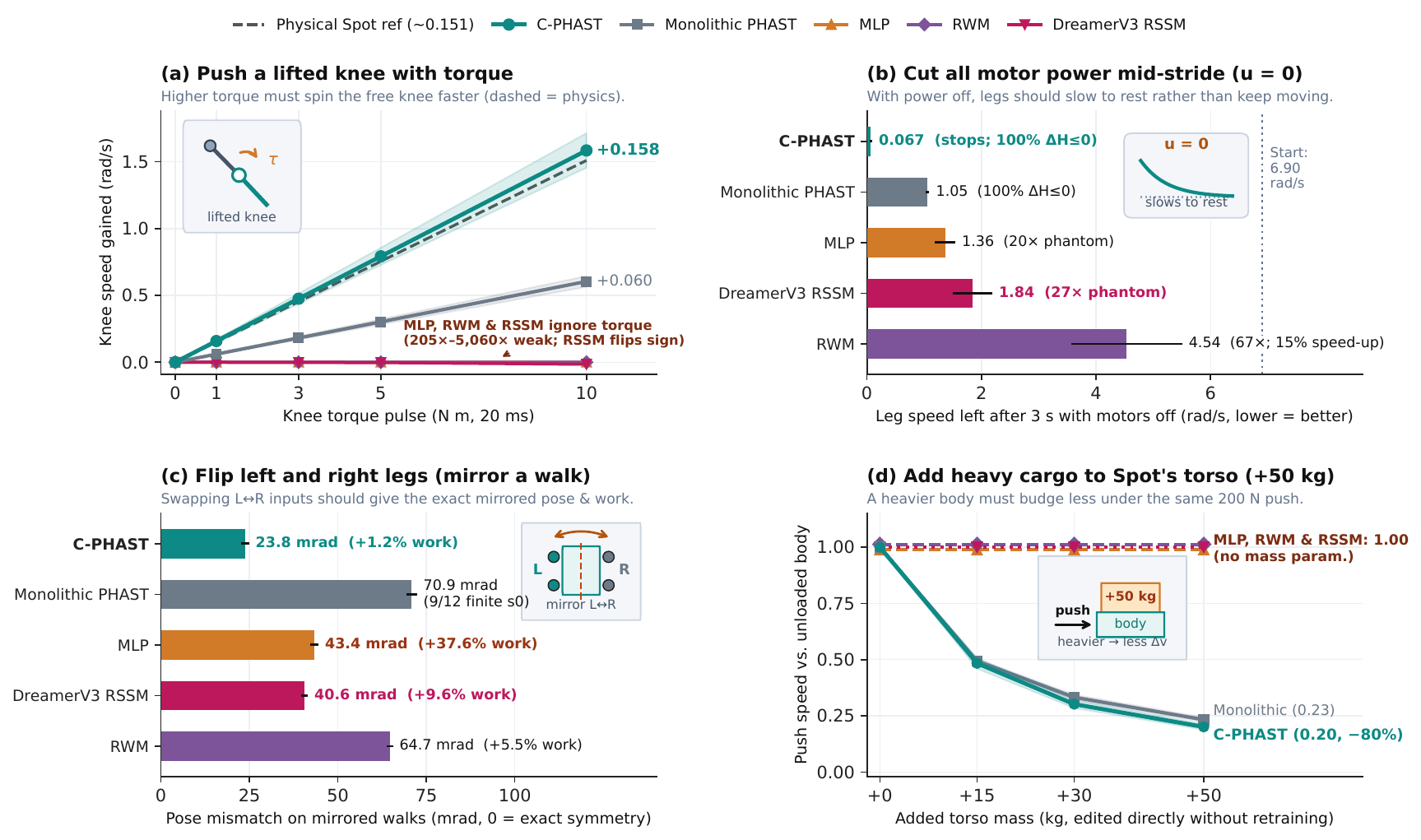}
\caption{\textbf{Four physical stress tests on all five trained Spot models (no retraining) separate causal mechanics from replay correlation.}
Evaluated across seeds 0 and 1 (shaded bands / range ticks) on the exact
trained models without refitting (Table~\ref{tab:spot-perturbation-audit}).
(a)~Pushing a lifted rear-left knee with 20\,ms torque pulses: C-PHAST tracks
the physical Spot reference ($+0.158$ vs.\ $\approx0.151$), whereas MLP, RWM,
and DreamerV3 RSSM ignore torque ($205\times$--$5{,}060\times$ weaker by mean
$|\text{slope}|$, with RSSM flipping to the wrong sign on both seeds).
(b)~Cutting all motor power ($u=0$) mid-stride from $6.90$\,rad/s walking:
C-PHAST strictly dissipates stored energy ($\Delta H\le0$ on every step) and
stops at 0.067\,rad/s, while MLP, DreamerV3 RSSM, and RWM retain phantom motion
($20\times$--$67\times$).
(c)~Flipping left and right legs to mirror 12 walking trajectories: C-PHAST
preserves symmetry closely (23.8\,mrad pose error, $+1.2\%$ work shift vs.\
$+9.6\%$ for RSSM and $+37.6\%$ for MLP).
(d)~Adding $+50$\,kg of torso cargo directly to the mass matrix without
retraining: C-PHAST scales push speed monotonically down to 0.20 ($-80\%$),
while frozen MLP, RWM, and DreamerV3 RSSM have no mass parameter to edit and
stay fixed at 1.00.}
\label{fig:spot-perturbation-evidence}
\end{figure}

\Needspace{3\baselineskip}
The real recordings supply all joint trajectories, torques, camera views, and
measured battery draw, while the registered lab scan supplies the common
viewing and clearance screens. Because total battery draw cannot separate
internal friction from contact losses, an auxiliary simulator reference is used
solely to decompose mechanical loss channels in
Figure~\ref{fig:spot-energy-evidence}(b) (and in a separate closed-loop
continuation study in Appendix~\ref{app:spot-forecast-comparisons}). Every
learned model evaluated in
Tables~\ref{tab:spot-cost-and-choice}--\ref{tab:spot-perturbation-audit} and
Figures~\ref{fig:spot-decision-evidence}--\ref{fig:spot-perturbation-evidence}
is trained strictly on real Spot recordings; no simulator-trained weights enter
the battery-selection or zero-refit perturbation results.

To estimate battery cost, we combine background power, load-holding effort, and
positive joint work using coefficients calibrated against measured battery
voltage and current (treating this readout as an empirical electrical map rather
than isolated motor-loss measurements or the learned Hamiltonian itself).
Figure~\ref{fig:spot-energy-evidence} shows why a distance-only estimate can
miss substantial cost, alongside the mechanical losses exposed by the simulator.

\begin{figure}[H]
\centering
\includegraphics[width=\textwidth]{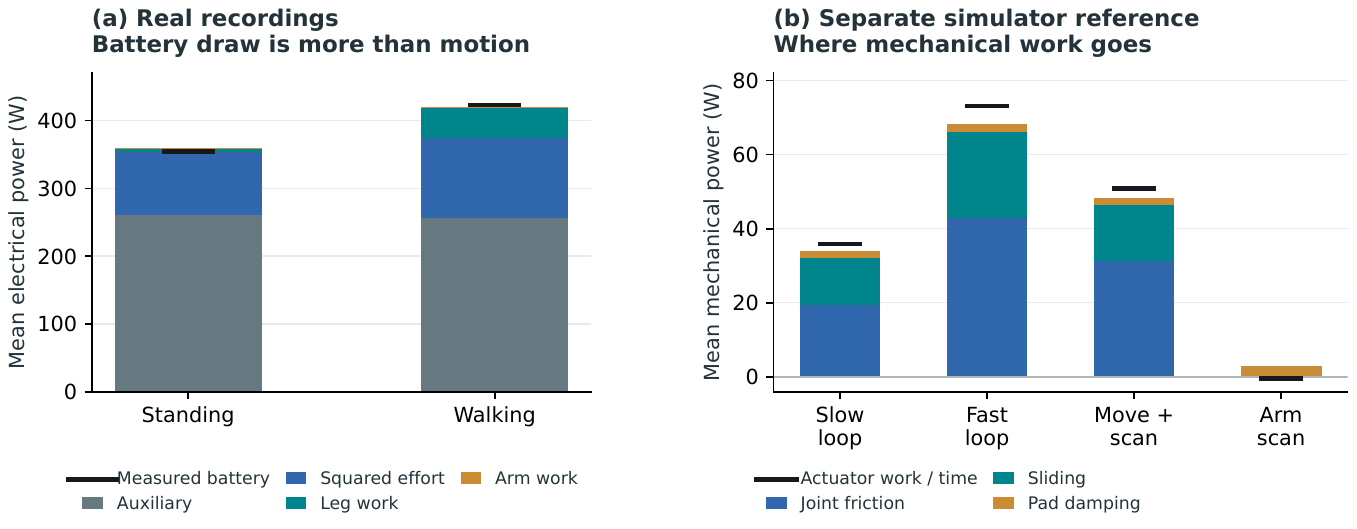}
\caption{\textbf{Standing still also costs energy: electrical draw and mechanical loss channels.}
(a)~Measured battery power (black marks) decomposed into fitted background
draw, squared effort, and positive work using measured joint motion.
(b)~Simulator-reference trajectories breaking down actuator mechanical power
(black marks) into joint friction, foot sliding, and pad damping (omitting
storage changes and residuals so stacked losses need not match the marks).}
\label{fig:spot-energy-evidence}
\end{figure}

We evaluate selection on 82 overlapping, 20-second movements from five
recordings using shared 22-D physical inputs: world body wrench
beyond weight (6-D), raw leg motor torques (12-D), and binary foot stance flags
(4-D), with causally repaired restart states every second and frozen
training-only electrical calibrations (Appendix~\ref{app:spot-matched-results}).
Because body-wrench reconstruction uses recorded motion within each forecast
block, this benchmark ranks already recorded movements rather than demonstrating
command-only planning or newly executed hardware savings.

All estimators choose from the same four-movement menus after the common
coverage and clearance screen, yielding 4,152 overlapping (hence dependent)
comparisons where at least two movements pass and their measured costs differ by
more than 1\%. A choice is near-best if its measured battery cost lies within
1\% of the least costly feasible movement, judged strictly by measured battery
draw.

\paragraph{Predicted leg work improves both power accuracy and movement choice.}
We first ask whether predicting leg work through C-PHAST improves over
non-dynamics baselines based on path kinematics, effort without leg work, or
elapsed time (Figure~\ref{fig:spot-decision-evidence},
Table~\ref{tab:spot-cost-and-choice}).

\begin{table}[!htbp]
\centering\small
\caption{\textbf{Value of predicted leg work on real Spot: C-PHAST cuts power error and excess energy below non-dynamics baselines.}
All estimators are evaluated on the same 82 held-out 20-second walks,
frozen leave-one-recording-out electrical calibrations, and 4,152
energy-discriminating comparisons. \emph{Power err.} measures absolute mean-power
RMSE; \emph{Within 1\% of best} counts choices within 1\% of the lowest feasible
measured battery cost; \emph{Extra energy} is the mean percentage above that
cost. Inputs differ by row: effort-based estimates use recorded torques, whereas
path-and-arm regression and constant power do not. C-PHAST reports the
two-seed mean of the shared-input model in Table~\ref{tab:spot-matched-pending}.}
\label{tab:spot-cost-and-choice}
\setlength{\tabcolsep}{4pt}
\begin{tabular}{@{}lrrr@{}}
\toprule
Energy estimate & \shortstack{Power err.\\(W) $\downarrow$} & \shortstack{Within 1\% of best\\(\%) $\uparrow$} & \shortstack{Extra energy\\(\%) $\downarrow$} \\
\midrule
Measured leg motion + recorded effort (reference) & 9.47 & 92.34 & 0.189 \\
\midrule
\rowcolor{cpgreen!20}
\textbf{C-PHAST (1 s resets) + recorded effort} & \textbf{10.96} & \textbf{90.47} & \textbf{0.266} \\
Electrical readout without leg work & 38.34 & 86.54 & 0.490 \\
Path-and-arm-motion regression & 18.77 & 85.24 & 0.645 \\
Constant-power estimate & 41.97 & 21.58 & 11.157 \\
\bottomrule
\end{tabular}
\end{table}

Under the unified calibration, C-PHAST outperforms path-and-arm regression on
both absolute power error (10.96 vs.\ 18.77~W RMSE) and movement selection
(90.47\% vs.\ 85.24\% near-best), cutting mean excess energy by more than half
(0.266\% vs.\ 0.645\%). Omitting predicted leg work degrades power RMSE to
38.34~W and drops selection to 86.54\%; constant power falls to 21.58\%.
Ranking alone is also not sufficient: fixed assumed coefficients select
near-best movements in 93.95\% of comparisons despite 189.1~W power RMSE
(Appendix~\ref{app:spot-energy}). Because these non-dynamics baselines use
different inputs, they establish the value of predicted leg work rather than a
controlled comparison across dynamics architectures.

\paragraph{Matched five-model dynamics comparison.}
To compare dynamics families directly, we train and evaluate all five learned
models on the exact same 22-D physical inputs, 2 seeds $\times$ 5
leave-one-bag-out folds, and frozen electrical calibrations
(Table~\ref{tab:spot-matched-pending}). The five families are C-PHAST, a
parameter-matched Monolithic PHAST ablation (given the same URDF inertia prior,
heading frame, un-shared contact port, and 30-epoch curriculum), an
unconstrained MLP, a Robotic World Model (RWM, warmed with 32-step GRU
histories), and DreamerV3 RSSM (32-step posterior warmup).

\FloatBarrier
\begin{table}[H]
\centering\small
\setlength{\tabcolsep}{4pt}
\caption{\textbf{Five dynamics models on identical Spot inputs: compact C-PHAST matches far larger models in battery selection.}
Entries are means across seeds 0 and 1, with the seed range below, not
confidence intervals. The top row shows the measured-motion reference ceiling
under the same frozen electrical calibration. Every learned model receives the
exact same 22-D physical inputs (world body wrench beyond weight, raw motor
torques, and foot stance flags) on causally repaired recordings across the same
82 walks and 4,152 discriminating comparisons. C-PHAST, MLP, RWM, and RSSM
have 0/82 failed walks per seed; Monolithic PHAST has 4/82 nonfinite SPD
failures on seed 0 (0/82 on seed 1), giving $0.2514\%^\dagger$ conditional
extra energy over available decisions (1.1965\% with worst-feasible fallback).
Exact counts and per-seed diagnostics are retained in
Appendix~\ref{app:spot-matched-results}.}
\label{tab:spot-matched-pending}
\begin{tabular}{@{}lccccc@{}}
\toprule
Dynamics model & Params & \shortstack{Power err.\\(W) $\downarrow$} & \shortstack{20 s work err.\\(J) $\downarrow$} & \shortstack{Within 1\%\\of best (\%) $\uparrow$} & \shortstack{Extra\\energy (\%) $\downarrow$}\\
\midrule
Measured leg motion (ceiling) & --- & 9.47 & --- & 92.34 & 0.1887\\
\midrule
\rowcolor{cpgreen!20}
C-PHAST & 35.5k & \shortstack{10.96\\\scriptsize[10.73, 11.20]} & \shortstack{64.5\\\scriptsize[63.0, 66.1]} & \shortstack{90.47\\\scriptsize[90.20, 90.75]} & \shortstack{0.2660\\\scriptsize[0.2517, 0.2804]}\\[4pt]
Monolithic PHAST & 35.6k & \shortstack{10.62\\\scriptsize[9.42, 11.81]} & \shortstack{68.2\\\scriptsize[64.8, 71.6]} & \shortstack{82.92\\\scriptsize[75.70, 90.15]} & \shortstack{0.2514$^\dagger$\\\scriptsize[0.2119, 0.2909]}\\[4pt]
MLP & 88.6k & \shortstack{10.36\\\scriptsize[10.16, 10.55]} & \shortstack{40.3\\\scriptsize[39.5, 41.1]} & \shortstack{90.58\\\scriptsize[90.46, 90.70]} & \shortstack{0.2420\\\scriptsize[0.2391, 0.2449]}\\[4pt]
RWM & 1.38M & \shortstack{8.24\\\scriptsize[8.04, 8.44]} & \shortstack{105.8\\\scriptsize[102.7, 108.9]} & \shortstack{91.74\\\scriptsize[91.26, 92.22]} & \shortstack{0.2183\\\scriptsize[0.2006, 0.2360]}\\[4pt]
RSSM & 6.73M & \shortstack{22.75\\\scriptsize[21.33, 24.17]} & \shortstack{361.9\\\scriptsize[340.5, 383.4]} & \shortstack{86.52\\\scriptsize[84.97, 88.08]} & \shortstack{0.4324\\\scriptsize[0.3554, 0.5093]}\\
\bottomrule
\end{tabular}
\end{table}

On identical physical inputs, C-PHAST ($35.5\text{k}$ parameters, $82/82$
finite on both seeds) reaches 90.47\% near-best choices (0.2660\% excess) and
10.96~W power RMSE, within 1.9 percentage points of the 92.34\%
measured-motion ceiling and tied with the $2.5\times$ larger MLP (90.58\%;
C-PHAST leads on seed 1, 90.75\% vs.\ 90.70\%). While the unconstrained MLP
achieves tighter in-distribution replay fit on 20~s mechanical work (40.3 vs.\
64.5~J), factorizing body and leg inertia separates C-PHAST from every other
architecture: Monolithic PHAST ($35.6\text{k}$ parameters) mixes body
($\approx39$~kg) and knee ($\approx0.017\text{ kg\,m}^2$) scales inside a
single dense $18\times18$ solve, triggering 4/82 SPD failures on seed 0
(dropping selection to 82.92\%) and trailing C-PHAST on every metric even on
finite seed 1. DreamerV3 RSSM ($6.73\text{M}$, $190\times$ larger) incurs
361.9~J work RMSE and 22.75~W power RMSE (86.52\% near-best). Against the
$39\times$ larger RWM ($1.38\text{M}$), C-PHAST cuts mechanical work RMSE by
39\% (64.5 vs.\ 105.8~J) and sharpens 1~s leg kinematics (78.5 vs.\ 83.1~mrad);
RWM's apparent power RMSE below the ground-truth ceiling (8.24 vs.\ 9.47~W)
arises from partial bias cancellation between its $+77.2$~J work overestimate
and the frozen readout's negative bias on recording 17:17:19
(Appendix~\ref{app:spot-matched-results}).

\paragraph{Stress-testing causal mechanics without refitting.}
In-distribution replay accuracy alone cannot tell whether MLP's tighter work
fit reflects learned physics or memorized gait correlations. We therefore probe
the exact trained models across all five families (C-PHAST, Monolithic
PHAST, MLP, RWM, and DreamerV3 RSSM) under five physical stress tests with all
weights frozen (Figure~\ref{fig:spot-perturbation-evidence},
Table~\ref{tab:spot-perturbation-audit}).

\FloatBarrier

\FloatBarrier
\begin{table}[H]
\centering\small
\setlength{\tabcolsep}{3.2pt}
\caption{\textbf{Five physical stress tests across all five trained Spot models (no retraining): only C-PHAST passes every causal check.}
Entries are means across seeds 0 and 1 (seed range in brackets) on the exact
trained five-fold models without refitting (visualized in
Figure~\ref{fig:spot-perturbation-evidence}).
\emph{Knee torque}: speed gained per N\,m when a lifted rear-left knee receives
a 20\,ms torque pulse ($\pm\{1,3,5,10\}$\,N\,m; physical Spot reference
$\approx 0.151$\,rad\,s$^{-1}$\,N$^{-1}$\,m$^{-1}$).
\emph{Motors-off coast}: leg speed left after 3\,s with all motors off
($w_b=0,\tau=0,s=0$) from $6.90$\,rad\,s$^{-1}$ walking; both Hamiltonian
models satisfy $\Delta H\le 0$ on 100\% of steps.
\emph{5\,s leg err.}: joint-angle RMSE over 250-step (5\,s) rollouts without
resets (45 windows).
\emph{L$\leftrightarrow$R mirror err.}: pose mismatch when 12 walking
trajectories are reflected left-to-right (Monolithic PHAST is finite on 9/12 on
seed 0, 12/12 on seed 1).
\emph{$+50$\,kg push}: push-speed ratio $\Delta v(+50\text{ kg})/\Delta v(0)$
under a 200\,N, 0.2\,s push after adding 50\,kg directly to body mass (nominal
$+0$\,kg offsets in Appendix~\ref{app:spot-perturbation-details}).}
\label{tab:spot-perturbation-audit}
\begin{tabular}{@{}lccccc@{}}
\toprule
Model & \shortstack{Knee torque\\($\approx 0.151$)} & \shortstack{Motors-off coast\\(rad/s) $\downarrow$} & \shortstack{5 s leg err.\\(rad) $\downarrow$} & \shortstack{L$\leftrightarrow$R mirror err.\\(rad) $\downarrow$} & \shortstack{$+50$ kg push\\speed ratio $\downarrow$}\\
\midrule
\rowcolor{cpgreen!20}
C-PHAST & \shortstack{\textbf{$+$0.158}\\\scriptsize[$+$0.146, $+$0.171]} & \shortstack{\textbf{0.067}\\\scriptsize[0.064, 0.070]} & \shortstack{0.124\\\scriptsize[0.123, 0.124]} & \shortstack{\textbf{0.0238}\\\scriptsize[0.0231, 0.0246]} & \shortstack{\textbf{0.20}\\\scriptsize[0.19, 0.21]}\\[4pt]
Monolithic PHAST & \shortstack{$+$0.060\\\scriptsize[$+$0.056, $+$0.064]} & \shortstack{1.05\\\scriptsize[1.04, 1.07]} & \shortstack{0.539\\\scriptsize[0.517, 0.561]} & \shortstack{0.0709\\\scriptsize[0.0698, 0.0720]} & \shortstack{0.23\\\scriptsize[0.22, 0.24]}\\[4pt]
MLP & \shortstack{$+$0.00001\\\scriptsize[$-$0.00010, $+$0.00012]} & \shortstack{1.36\\\scriptsize[1.21, 1.52]} & \shortstack{\textbf{0.063}\\\scriptsize[0.062, 0.065]} & \shortstack{0.0434\\\scriptsize[0.0425, 0.0442]} & \shortstack{1.00\\\scriptsize[fixed]}\\[4pt]
RWM & \shortstack{$+$0.00003\\\scriptsize[$+$0.00001, $+$0.00005]} & \shortstack{4.54\\\scriptsize[3.60, 5.48]} & \shortstack{0.181\\\scriptsize[0.154, 0.208]} & \shortstack{0.0647\\\scriptsize[0.0642, 0.0652]} & \shortstack{1.00\\\scriptsize[fixed]}\\[4pt]
DreamerV3 RSSM & \shortstack{$-$0.00077\\\scriptsize[$-$0.00151, $-$0.00003]} & \shortstack{1.84\\\scriptsize[1.52, 2.16]} & \shortstack{0.073\\\scriptsize[0.073, 0.073]} & \shortstack{0.0406\\\scriptsize[0.0399, 0.0412]} & \shortstack{1.00\\\scriptsize[fixed]}\\
\bottomrule
\end{tabular}
\end{table}

The perturbation audit resolves the trade-off cleanly. Although MLP and
DreamerV3 RSSM retain tighter in-distribution 5~s leg RMSE (0.063 and 0.073
vs.\ 0.124~rad, where C-PHAST still beats RWM's 0.181~rad and Monolithic
PHAST's 0.539~rad while staying 45/45 finite), their replay fit does not come
from Newtonian actuation: under direct unloaded knee torque pulses, MLP, RWM,
and DreamerV3 RSSM are $205\times$--$5{,}060\times$ weaker by mean
$|\text{slope}|$ (with MLP taking the wrong sign on seed 1 and DreamerV3 RSSM
taking the wrong sign on both seeds, $-0.00077$) because they extrapolate
kinematic correlations rather than $M(q)^{-1}\tau$, whereas C-PHAST matches the
physical Spot reference ($+0.158$ vs.\ $\approx0.151$). When all motors are
switched off ($u=0$), both Hamiltonian models satisfy $\Delta H\le0$ on every
step and C-PHAST slows cleanly to rest (0.067~rad/s), while MLP (1.36),
DreamerV3 RSSM (1.84~rad/s, $27\times$ higher), and RWM (4.54~rad/s, $67\times$
higher and accelerating on 15\% of zero-input trajectories on seed 0) retain
$20\times$--$67\times$ phantom motion. When
walking trajectories are mirrored left-to-right, C-PHAST's shared equivariant
blocks hold pose mismatch to 23.8~mrad ($+1.2\%$ work shift), outperforming
DreamerV3 RSSM (40.6~mrad, $+9.6\%$ work shift), MLP ($+37.6\%$ work shift),
RWM (64.7~mrad), and Monolithic PHAST (9/12 finite on seed 0). Finally, adding
$+50$~kg directly to the body mass matrix scales C-PHAST's push speed
monotonically down to 0.20 ($-80\%$), whereas frozen MLP, RWM, and DreamerV3
RSSM have no physical mass parameter to edit and remain fixed at 1.00. Together,
Tables~\ref{tab:spot-matched-pending}--\ref{tab:spot-perturbation-audit} and
Figure~\ref{fig:spot-perturbation-evidence} show that matching unconstrained
baselines on real-robot replay does not require sacrificing causal physics.

\FloatBarrier
\subsection{What Drives the Gains and Scope of the Evaluation}
\label{sec:results:synthesis}

\paragraph{Three architectural levers explain the gains across domains.}
Across controlled ablations (parameter-matched Spot C-PHAST vs.\ Monolithic
PHAST; five-node numerical history fitting vs.\ a learned observer sharing the
same frozen dynamics) and end-to-end comparisons with external baselines, three
complementary mechanisms account for C-PHAST's behavior:
\begin{enumerate}
\item \textbf{Factorized composition and shared equivariant blocks.}
Separating repeated component blocks avoids ill-conditioned cross-scale solves,
enforces structural symmetry, and sharpens transfer: on real Spot, factorizing
body and leg inertia with a shared leg law and equivariant contact port
eliminates Monolithic PHAST's dense $18\times18$ SPD failures, $4.4\times$
five-second drift, and broken left--right symmetry (23.8 vs.\ 70.9\,mrad
mirror error;
Tables~\ref{tab:spot-matched-pending}--\ref{tab:spot-perturbation-audit}); on
ANYmal-D to Go2 transfer, sharing one leg law cuts target error in half
relative to monolithic PHAST ($0.073$ vs.\ $0.145$,
Table~\ref{tab:isaaclab-transfer}).
\item \textbf{Port-Hamiltonian mechanics and explicit physical parameterization.}
Embedding URDF-initialized canonical momentum, lossless power-conjugate
coupling, bounded dissipation, and explicit mass parameters separates causal
mechanics from trajectory correlation: on Spot, only C-PHAST pairs near-ceiling
battery selection with physical torque-to-velocity response ($+0.158$ vs.\
$1{,}490\times$--$5{,}060\times$ weaker MLP and RWM by mean $|\text{slope}|$),
strict unforced passivity ($\Delta H\le 0$), and zero-refit $+50$~kg payload
scaling ($0.20$, whereas frozen MLP and RWM have no physical mass parameter to
edit and stay fixed at $1.00$; Figure~\ref{fig:spot-perturbation-evidence},
Table~\ref{tab:spot-perturbation-audit}). On Go2, joint-level port-Hamiltonian
leg dynamics likewise cut transfer error $2.4\times$ below Shared-GRU.
\item \textbf{Physics-coupled state inference over black-box encoders.}
Fitting hidden states through frozen component laws cuts noisy hidden-current
error by 67.6\% against CT-SUBNET (Table~\ref{tab:ct-subnet-sensing}) and by
47--63\% against a source-trained predictive observer on identical frozen
five-node dynamics (Figure~\ref{fig:electrical-summary}(b)).
\end{enumerate}

\paragraph{What these comparisons hold fixed.}
Each domain trains its own C-PHAST model using the same compositional
construction. In external comparisons
(Tables~\ref{tab:nonlinear-composition-comparison}--\ref{tab:isaaclab-transfer}),
each baseline retains its published objective and integrator so the results
reflect each method in its native formulation. On real Spot
(Tables~\ref{tab:spot-matched-pending}--\ref{tab:spot-perturbation-audit}),
all five model families receive the exact same 22-D physical inputs, training
splits, and electrical calibration. Because Spot body-wrench reconstruction
uses recorded motion within each forecast block, the hardware study evaluates
input-conditioned replay and controlled physical interventions without
retraining rather than closed-loop command execution, and empirical rollout
stability does not substitute for a formal stability proof. Remaining
limitations and open directions are discussed in Section~\ref{sec:conclusion}.

% ===========================================================================
% 5. Conclusion
% ===========================================================================
\Needspace{9\baselineskip}
\section{Conclusion}
\label{sec:conclusion}
\enlargethispage{\baselineskip}

Predicting a reconfigured system before the change is made requires component models that stay valid under new connections and an estimate of the existing system's current state.
C-PHAST learns one storage-and-dissipation law per component type, estimates that state from partial measurements through those laws, and predicts proposed configurations without retraining.
The clearest evidence of reuse is prediction on systems unseen in training:
fixed DGU laws improve voltage forecasts on new networks, and a leg model
transfers from ANYmal-D to Go2 without retraining. Separate electrical studies
test operating-limit screening from supplied states and hidden-current
prediction from voltage histories. On held-out Spot recordings with shared physical inputs, C-PHAST matches an unconstrained MLP in battery-cost movement selection while surpassing parameter-matched monolithic PHAST and far larger recurrent world models in selection or mechanical work accuracy.
Controlled physical stress tests on those frozen models then confirm that unconstrained baselines rely on gait correlation rather than causal mechanics: they stay nearly blind to direct motor torques, drift during unforced coasting, and ignore physical mass edits, whereas C-PHAST preserves causal actuation, strict passivity, left--right equivariance, and zero-refit payload adaptation.
Our known-linear-system analyses explain two emergent properties: a lossless
connection can route disturbances to existing damping or reveal a hidden
initial state through an existing sensor. Separate error bounds state when
a predicted comparison can be trusted.

Several open questions remain before deployment. Component reuse, voltage-only
state inference, and attachment screening were validated in separate studies;
combining learned-law screening with voltage-only initialization and extending
certified rankings from known linear dynamics to learned nonlinear models are
important next steps. On hardware, command-conditioned prediction, independent
execution of selected movements, and explicit contact-law identification remain
outside the recorded replay benchmark. Future work carries joint uncertainty
over states and learned laws through connections and enlarges the decision from
where a unit joins a fixed network to designing the interconnection topology
itself.

% ===========================================================================
% Acknowledgements
% ===========================================================================
\section*{Acknowledgements}
This research was supported in part by the Peter O'Donnell Foundation, the
Jim Holland--Backcountry Foundation, and in part by a grant from the Army
Research Office accomplished under Cooperative Agreement Number
W911NF-19-2-0333.

% ===========================================================================
% References
% ===========================================================================
\bibliography{references}
\bibliographystyle{icml2026}

% ===========================================================================
% Appendix
% ===========================================================================
\newpage
\appendix
% Appendix: realization, guarantees, then experimental support.

\paragraph{How to read this appendix.}
For the algorithm's state entry, numerical steps and calibration, start with
Appendix~\ref{app:method-realizations}. For emergent damping and observability,
read Appendices~\ref{app:composition-dissipation}--\ref{app:composition-inference};
Appendices~\ref{app:passivity-defect}--\ref{app:decision-reliability} connect
numerical error to prediction and decision margins. Experimental support
begins with shared conventions in Appendix~\ref{app:experiment-details},
followed by electrical studies in
Appendices~\ref{app:dgu-learning}--\ref{app:electrical-sensing} and robotics
studies in Appendices~\ref{app:accuracy_transfer}--\ref{app:spot-energy}.
Appendix~\ref{app:control-to-rollout} derives the control objective's relation
to the physical rollout.

\section{Extended Related Work and Comparison}
\label{app:related-extended}

Reusable physical components are already part of the literature. The question
is how to connect them, start a prediction from available measurements, and
use that prediction to compare proposed systems. Table~\ref{tab:related_comparison}
separates these choices; the discussion below explains where C-PHAST builds
on prior work and where its studies test something different.

\paragraph{Learning and composing physical models.}
Hamiltonian and Lagrangian neural models encode energy or variational structure
in learned dynamics~\citep{greydanus2019hamiltonian,cranmer2020lagrangian,lutter2019deep}.
Port-Hamiltonian (pH) models additionally represent dissipation and external
power exchange~\citep{desai2021port,zhong2020dissipative,duong2024phnnode}.
Generalized Hamiltonian energies, including port-Hamiltonian ones, can be
learned from noisy, sparse trajectories~\citep{mclennan2025learning}, and pH
structure also shapes event-triggered learned optimizers~\citep{wang2026shape}.
LieSPHGP~\citep{rapolu2026stochastic} learns stochastic port-Hamiltonian
rigid-body dynamics on Lie groups using structured Gaussian processes,
with separate models for process and observation noise.
PHAST~\citep{phast2025} combines structured energy and damping with state
initialization from measurement histories. C-PHAST reuses them within
component types and connects their instances to model proposed systems.

Power-preserving composition is classical pH theory
\citep{vanderschaft2014port,cervera2007interconnection}.
More directly, \citet{neary2023compositional} learn compositional pHNNs from
observed subsystem state--input trajectories
and combine them through known or learned interconnections. With known coupling,
composition requires no composite-system training data; unknown coupling can be
fitted while retaining the subsystem models. Their analysis bounds composite
vector-field error through subsystem, energy-gradient, and coupling errors.
Their predictor integrates from supplied subsystem states. We compare this
construction with C-PHAST in both component learning and electrical composition
(Tables~\ref{tab:nonlinear-dgu-five-fit} and~\ref{tab:nonlinear-composition-comparison}).
C-PHAST builds on this foundation: it combines shared component laws with
state initialization from incomplete measurements and physical readouts for
supplied candidate configurations. Under the stated assumptions, our analysis
asks when errors in the initial state and predicted dynamics are small enough
to preserve the ordering of proposed configurations or certify satisfaction of
their stated limits (Section~\ref{sec:guarantees}).
Learning a subsystem while it remains embedded in a larger system, as studied
by \citet{otterdijk2024learning}, is complementary to reusing fitted laws under
new connections.

Poisson--Dirac neural networks (PoDiNNs) learn component characteristics and
their interconnection in a reduced dynamical representation
\citep{khosrovian2025podinn}.
Dirac-interconnected neural elements (DINEs) instead retain algebraic
constraints and jointly learn constitutive relations and a constant separable
Dirac interconnection; they also study partial observation and reuse of learned
elements \citep{li2026dine}.
Thus neither reusable physical components nor partial observation alone
distinguishes C-PHAST across this literature.
Our main electrical studies supply the wiring and line laws,
withhold numerical DGU laws, and evaluate physical readouts under that contract.

\paragraph{N-PHDAE and electrical composition.}
N-PHDAE~\citep{neary2024nphdae} is the closest electrical predecessor.
Its state includes storage variables and algebraic node voltages and source
currents. C-PHAST's electrical model evolves charge and flux and derives voltage
and current from its learned energy (Section~\ref{sec:method:components}).
N-PHDAE derives circuit structure from supplied incidence matrices and learns
inductor energy, capacitor charge--voltage relations, and resistor
voltage--current relations. N-PHDAE composes subsystems by adding interface
currents and voltage-equality constraints, retaining trained subsystem laws
without further fitting. C-PHAST connects storage states through
power-preserving incidence ports. This avoids independent algebraic coordinates
for the modeled circuits, while N-PHDAE explicitly accommodates algebraic
constraints.

Both approaches use supplied electrical topology; our studies also supply line
resistance and inductance. Our DGU energy has positive effective inductance and
is quadratic in flux, a restriction absent from an unrestricted learned
inductor-energy function; damping is nonnegative. N-PHDAE can also use ODE
integration: for regular index-1 systems with an invertible algebraic Jacobian,
differentiating its constraints produces an ODE for training and simulation.
The distinction is therefore the representation of component laws and their
interconnection. Table~\ref{tab:related_comparison} separates these choices from
how each model obtains its starting state.

\begin{table}[!htbp]
    \centering
    \caption{\textbf{Closest model families.} Model representation,
    interconnection, and initialization are separate design choices. C-PHAST
    shares the pH composition principle with prior work. These entries describe
    the reported methods; predictive accuracy is compared in the experiments.}
    \label{tab:related_comparison}
    \small
    \setlength{\tabcolsep}{4pt}
    \renewcommand{\arraystretch}{1.15}
    \begin{tabularx}{\linewidth}{@{}>{\raggedright\arraybackslash}p{.17\linewidth}
        >{\raggedright\arraybackslash}X
        >{\raggedright\arraybackslash}X
        >{\raggedright\arraybackslash}X@{}}
        \toprule
        \textbf{Method} & \textbf{Model} & \textbf{Component interconnection} &
        \textbf{How prediction starts} \\
        \midrule
        \rowcolor{cpblue!8}
        PHAST~\citep{phast2025} &
        Energy, damping, and phase-state maps &
        No separate component interconnection &
        Position history initializes a phase state \\
        Compositional pHNN~\citep{neary2023compositional} &
        Subsystem energy, dissipation, and input maps &
        Supplied or learned coupling &
        Supplied subsystem states \\
        \rowcolor{cpblue!8}
        N-PHDAE~\citep{neary2024nphdae} &
        Circuit laws in a differential--algebraic model &
        Supplied incidence and interface constraints &
        Supplied storage states; consistent algebraic variables \\
        PoDiNNs~\citep{khosrovian2025podinn} &
        Component laws in a reduced ODE &
        Learned Dirac interconnection &
        Observed component states \\
        \rowcolor{cpblue!8}
        DINEs~\citep{li2026dine} &
        Component laws in an unreduced DAE &
        Learned constant separable Dirac constraints &
        State fitted to initial observations or their history \\
        \mbox{CT-SUBNET} \citep{beintema2023ctsubnet} &
        Continuous-time latent dynamics and output map; fixed state/input/output dimensions &
        No separate component interconnection &
        Encoder uses past inputs and measured outputs \\
        \rowcolor{cpgreen!10}
        \textbf{C-PHAST (ours)} &
        pH laws shared by type; physical readouts &
        Supplied candidate layout; power-preserving ports &
        Measured or history-estimated state; supplied states for additions \\
        \bottomrule
    \end{tabularx}
\end{table}

\paragraph{Prediction from incomplete measurements.}
Algebraic consistency and state estimation solve different problems. Given
storage states, a consistency solve recovers compatible algebraic variables;
it does not itself estimate missing storage states from a measurement history.
CT-SUBNET~\citep{beintema2023ctsubnet} jointly learns an encoder, continuous-time
latent dynamics, and an output decoder. Past inputs and measured outputs
initialize the latent state; future inputs drive the predicted trajectory.
The model learns from input/output sequences without requiring measured
physical states or state derivatives.
OE-pHNN~\citep{moradi2025oephnn} jointly learns a continuous-time pH model and
a subspace encoder that initializes it from past inputs and outputs under
measurement noise. CIPHER~\citep{li2026cipher} first learns a causal history
encoder and latent dynamics contrastively, then fits pH dynamics through a
learned invertible coordinate transformation.
These works develop state inference and structured identification for a given
system. C-PHAST studies history-based initialization of a reusable composition
on held-out configurations.

Our electrical comparison with CT-SUBNET tests prediction of unmeasured currents
on a fixed three-unit network (Table~\ref{tab:ct-subnet-sensing}). A separate
C-PHAST study tests transfer to larger networks
(Table~\ref{tab:electrical-partial-sensing}). In the CT-SUBNET comparison, both
procedures receive the same richer calibration measurements, then use only
voltage histories and known inputs at deployment. We restrict CT-SUBNET's encoder
to those observed channels and supervise its decoder with the shared calibration labels.
C-PHAST additionally uses supplied wiring and line physics; the comparison
includes its numerical state estimator and CT-SUBNET's learned encoder.

\paragraph{Graph simulators and world models.}
Graph Network-based Simulators and MeshGraphNets share learned local updates
across particles or mesh nodes and generalize to larger systems
\citep{sanchez2020learning,pfaff2021learning}. This provides a strong precedent
for variable-size prediction. Message passing alone, however, does not impose
an energy balance on exchanged messages. C-PHAST specifies such a balance
through energy-gradient port variables and skew interconnection, with numerical
and estimation errors treated separately. Our graph baselines test this modeling
choice empirically; continuous-time power cancellation alone does not guarantee
accurate or bounded numerical rollouts.

World models such as Dreamer and TD-MPC2 learn predictive representations for
policy learning or trajectory optimization
\citep{hafner2023dreamerv3,hansen2024tdmpc2}. TD-MPC2 also supports multiple
embodiments and action spaces within one agent, so cross-embodiment use is not
unique to compositional physical models. Closer to our cross-robot study, QWM
conditions a quadrupedal world model on scale-invariant morphology features,
such as actuator dynamics and limb lengths, and trains policies inside it that
transfer zero-shot to unseen quadrupeds~\citep{danesh2026qwm}; GenLoco instead
trains locomotion controllers on procedurally randomized quadruped
morphologies~\citep{feng2022genloco}. C-PHAST receives no parameters or
morphology description of the target robot: the four-leg layout is shared,
leg laws learned on ANYmal-D are reused unchanged, and the target's
joint-position history sets only its starting state
(Section~\ref{sec:results:isaaclab}). The distinction here is reuse of
explicit component laws under a supplied reconfiguration, with physical
readouts that can reveal predicted overloads or other failure modes before
an operator or controller selects an action.

\paragraph{Control and protection.}
Plug-and-play microgrid control addresses voltage stabilization as units are
connected~\citep{tucci2016lineindependent}; dynamic-state-estimation protection
uses model--measurement residuals to detect faults~\citep{liu2018protection}.
On the learning side, distributed pH controllers provide closed-loop stability
or finite-gain guarantees under their plant and interconnection assumptions
\citep{furieri2022distributed,zakwan2024neural}.
Pontryagin-based Hamiltonian learning~\citep{bajaj2024physics} and differential
policy optimization~\citep{nguyen2025differential} instead learn controllers
from Hamiltonian formulations of optimal control.
C-PHAST learns a reusable plant model for evaluating candidate futures; it does
not replace these controller or protection designs. Its predicted voltages,
currents, losses, and constraint violations support comparison before acting,
while safe execution requires the downstream control and protection layer.

\FloatBarrier

\FloatBarrier
\Needspace{10\baselineskip}
\section{Domain Realizations and Reproduction Details}
\label{app:method-realizations}
\label{app:method-details}
How does a proposed connection become a trajectory? This appendix fills in
Algorithm~\ref{alg:cphast_query}: assign a starting state, advance connected
components, then read their physical consequences. Mechanical stepping is
specified in Appendix~\ref{app:method:mechanics}; electrical stepping in
Appendix~\ref{app:method:dgu-numerics}. Calibration follows the maps it trains.
Algorithm~\ref{alg:cphast_latent_step} is an assembled mechanical step;
Algorithm~\ref{alg:cphast_dgu_step} is a local component routine. They are not
successive query stages. Voltage-history estimation has its own protocol in
Appendix~\ref{app:electrical-sensing}.

\subsection{Port assembly and query conventions}
\label{app:method:query-conventions}

\subsubsection{Equivalent port-assembly form}
Section~\ref{sec:method:composition} defines the forced component equations.
Let $x=[x_1;\ldots;x_s]$, $H_{\mathrm{total}}=\sum_iH_i$, and let
$\hat B,\hat J,\hat R$ be the corresponding block-diagonal port, structure,
and dissipation matrices. Closing the external ports gives
\begin{equation}
 \dot x=(\hat J-\hat B\hat C^{(s)}\hat B^\top-\hat R)
          \nabla H_{\mathrm{total}}(x).
 \label{eq:composed-ph}
\end{equation}
Here $\hat C^{(s)}$ is the pairing assembled for $s$ components; the count
alone does not specify the wiring. The dense learned constructor used for
count transfer is given in Appendix~\ref{app:coupling-ablation-detail}.
External controls and prescribed loads are collected in $u$, as in the
main text. When external and coupling ports differ, their columns are
concatenated with matching zero-padded inputs. Skew internal pairing cancels
in the power balance of Eq.~\eqref{eq:energy-layered}.

\subsubsection{Mechanical attachment maps}
\label{app:mechanical-attachment-port}
Changing a joint's angle changes the leverage of an applied force.
$B_i(q_i)$ records that change.
The mechanical counterpart of the electrical selectors in
Equation~\eqref{eq:electrical-coupling-ports} follows from attachment geometry.
Let $x_i=(q_i,p_i)$ be canonical mechanical coordinates and let $r_i(q_i)$
give the position of an attachment in the coordinates of an applied force
$F_i$. Virtual work gives
$F_i^\top\delta r_i=\tau_i^\top\delta q_i$, so the generalized force is
$\tau_i=(\partial r_i/\partial q_i)^\top F_i$.
The collocated port construction is therefore
\begin{equation}
 B_i(q_i)=\begin{bmatrix}0\\(\partial r_i/\partial q_i)^\top\end{bmatrix},
 \qquad \hat u_i=F_i,\qquad
 \hat y_i=B_i^\top\nabla H_i
 =\frac{\partial r_i}{\partial q_i}\dot q_i=\dot r_i.
 \label{eq:mechanical-attachment-port}
\end{equation}
Here $\partial_{p_i}H_i=M_i(q_i)^{-1}p_i=\dot q_i$ for the canonical
mechanical model. The input is force, the output is attachment velocity,
and $\hat u_i^\top\hat y_i=F_i^\top\dot r_i=\tau_i^\top\dot q_i$ is power.
Known geometry determines $B_i$ even when the local storage or damping law
is learned. Rectangular maps and loss of rank at particular postures do not
invalidate this power identity; the map is not inverted.

For example, a link of length $\ell$ rotating through an angle $q$ from
horizontal has tip height $r(q)=\ell\sin q$. For a vertical tip force $F$,
$B(q)=[0;\ell\cos q]$, the joint torque is $\ell\cos q\,F$, and the
port output is the vertical tip velocity $\ell\cos q\,\dot q$.
This specifies the force's leverage, not the law generating the force.
Contact stiffness, damping, and contact events require their own interface
model. The identity momentum ports used in the robotics studies are the
special case of directly applied generalized forces, not an implementation
of this full attachment/contact construction. When skew coupling acts on
the power-conjugate velocities, it is gyroscopic: its total coupling power
is zero, with no interface storage or friction. The recorded Spot model
instead couples its $p$ coordinates directly and does not inherit that
cancellation (Section~\ref{sec:method:robotics-realization} and
Appendix~\ref{app:spot-state-coupling}). In the component-count implementation,
the dense rule allows every pair of components to couple; entries beyond the training
count receive no training gradients
(Appendix~\ref{app:coupling-ablation-detail}).

The assumption $H_{\mathrm{total}}(x)=\sum_i H_i(x_i)$ also depends on
the chosen component states. For example, a forearm's speed depends on
both shoulder and elbow motion. Its kinetic energy generally cannot be
split into one function of the shoulder state and another of the elbow
state. Thus a model with independent joint energies approximates this
mechanical coupling. This does not prevent summing physical body energies;
those energies can depend on several joints. Assumption A5 and the
robotics studies state the approximation used here.

\subsubsection{Anchoring attachment and coupling scales}
\label{app:port-scale-ambiguity}
The internal dynamics contain products $B_i\hat C_{ij}B_j^\top$, not
the factors separately. For any constant $\alpha>0$, replacing
$B_1$ by $\alpha B_1$ and $\hat C_{12}$ by $\hat C_{12}/\alpha$
leaves both interaction terms in Equation~\eqref{eq:two-component-interaction}
unchanged:
\[
 (\alpha B_1)(\hat C_{12}/\alpha)B_2^\top
 =B_1\hat C_{12}B_2^\top,\qquad
 B_2(\hat C_{12}/\alpha)^\top(\alpha B_1)^\top
 =B_2\hat C_{12}^\top B_1^\top.
\]
Internal-coupling trajectories alone therefore cannot distinguish these
scalings. Known geometry or separately calibrated forcing can fix this
ambiguity: rescaling $B_1$ also rescales its response to a fixed external
input through the same port. This concerns the physical meaning of the factors, not the
prediction of their unchanged product.

\subsubsection{System specification}
The specification $\mathcal S$ in Section~\ref{sec:method:composition} fixes
component types, their graph, coordinate and input maps, readouts, and
instance metadata. Each type has a fixed local dimension; the assembled
state space is $\mathcal X_{\mathcal S}=\prod_i\mathcal X_i$.
For mechanical blocks with $d_i$ configuration coordinates each,
$N=\sum_i d_i$ is the dimension of the stacked $q$, $p$, and generalized force.
Wiring does not supply unknown storage states. In the observation interface,
$\tilde q$ denotes measured channels; electrical voltage is not capacitor charge.

\subsubsection{State evolution and sensor prediction}
\label{app:method:observation-interface}
For a fixed observed configuration $\mathcal S$, let
$x=[x_1;\ldots;x_s]$ be the stacked state and $u$ the known physical external
input. The physical dynamics $f^{(\mathcal S)}$ and selected sensor response
$h_{\mathrm{meas}}^{(\mathcal S)}$ give
\begin{equation}
\begin{aligned}
 \dot x(\tau)&=f^{(\mathcal S)}(x(\tau),u(\tau)),
 &&\text{state evolution},\\
 \tilde q_k&=h_{\mathrm{meas}}^{(\mathcal S)}
       (x(\tau_k),u(\tau_k))+\epsilon_k,
 &&\text{measurement}.
\end{aligned}
\label{eq:state-measurement-process}
\end{equation}
The measured channels $\tilde q_k\in\mathbb R^{d_{\mathrm{obs}}}$ need not
be mechanical positions or electrical charges. The noise $\epsilon_k$ is
additive in the declared measurement coordinates, with an experiment-specific
law; it introduces no process noise into the state equation.

The readout $h_{\mathrm{obs}}^{(\mathcal S)}$ converts a model state and
physical input into the realization's physical channels. The selector
$\Pi_{\mathrm{obs}}^{(\mathcal S)}$ retains sensor channels in measurement
order, and is the identity when all readout channels are observed. For
candidate $a$, the model advances and predicts the sensor channels by
\begin{equation}
\begin{aligned}
 \hat x_{\ell+1}(a)
 &=\querymodel{F_{\theta,\Delta t}^{(\mathcal S_\kappa)}}
       (\hat x_\ell(a),u_\ell),
 &&\text{predicted state},\\
 \hat q_{\ell+1}^{\mathrm{obs}}(a)
 &=\Pi_{\mathrm{obs}}^{(\mathcal S_\kappa)}
   \querymodel{h_{\mathrm{obs}}^{(\mathcal S_\kappa)}}
       (\hat x_{\ell+1}(a),u_\ell),
 &&\text{predicted sensor channels}.
\end{aligned}
\label{eq:deployed-transition}
\end{equation}
Here $\ell$ counts intervals $\Delta t$ after the query. The input $u_\ell$
is held over the step and used for its endpoint readout. The transition $F$
integrates the learned field in Equation~\eqref{eq:assembled-learned-field},
which models the physical $f^{(\mathcal S_\kappa)}$; the selected readout
$\Pi_{\mathrm{obs}}h_{\mathrm{obs}}$ models $h_{\mathrm{meas}}$.
The prediction $\hat q^{\mathrm{obs}}$ has no added measurement noise and
is not a future observation. Model error, measurement noise and power-port
output $y^{\mathrm{port}}$ remain distinct.

For mechanical positions,
$h_{\mathrm{obs}}^{(\mathcal S)}(x,u)=\chi_{\mathcal S}^{-1}(\Pi_qx)$,
where $\Pi_q$ extracts model-coordinate positions and $\chi_{\mathcal S}^{-1}$
decodes them into observation coordinates. The electrical readout is given
by Equation~\eqref{eq:network-observation}. Sensor predictions supervise
calibration; the additional energy and power channels in
Equation~\eqref{eq:typed-readouts} support comparison of candidate futures.

\subsubsection{State initialization and assignment}
\label{app:method:state-entry}
The query index $t\ge L_{\mathrm{sim}}$ belongs to the integration grid
$\tau_k=\tau_0+k\Delta t$. A configured history has $L_h$ observations at
offsets $0=j_0<\cdots<j_{L_h-1}=L_{\mathrm{sim}}$. Define
\begin{equation}
\begin{aligned}
 Y_t&=(\tilde q_{t-L_{\mathrm{sim}}+j_r})_{r=0}^{L_h-1},\qquad
 U_t^{\mathrm{now}}=(u_k^{\mathrm{now}})_{k=t-L_{\mathrm{sim}}}^{t},\\
 h_t&=(Y_t,U_t^{\mathrm{now}})\in\mathcal H_{\mathrm{now}}
 :=\mathbb R^{L_h\times d_{\mathrm{obs}}}
       \times\mathbb R^{(L_{\mathrm{sim}}+1)\times d_u}.
\end{aligned}
\label{eq:query-history}
\end{equation}
Rows store observation or input vectors. The $d_{\mathrm{obs}}$ measured
channels and $d_u$ physical inputs belong to $\mathcal S_{\mathrm{now}}$.
The first $L_{\mathrm{sim}}$ input rows drive the historical intervals;
the last is the known input at the query endpoint, used by the electrical
voltage-rate lift. It is distinct from a candidate's $u_0$.
The physical query time is $\tau_t$. Candidate step $\ell$ starts at
$\tau_t+\ell\Delta t$ and holds $u_\ell$ on
$[\tau_t+\ell\Delta t,\tau_t+(\ell+1)\Delta t)$; candidate index zero
therefore refers to the same physical time as history index $t$.
Uniform mechanical histories have $L_{\mathrm{sim}}=L_h-1$, $j_r=r$;
the electrical study uses $L_h=21$, $L_{\mathrm{sim}}=100$, $j_r=5r$.

\phantomsection\label{def:query-initialize-map}
For supplied-state entry,
$\operatorname{InitializeState}(h_t;\mathcal S_{\mathrm{now}})
=\chi^x_{\mathrm{now}}(x_t^{\mathrm{meas}})$.
Otherwise the initializer estimates missing variables from $h_t$; a failed
numerical construction yields no initial state.

For mechanical position-only sensing, the chart first converts observations,
then the observer and canonicalizer supply the missing phase coordinates:
\begin{equation}
 z_\tau=\chi_{\mathrm{now}}(\tilde q_\tau),\qquad
 \tilde q_\tau=\chi_{\mathrm{now}}^{-1}(z_\tau).
 \label{eq:deployment-chart}
\end{equation}
\begin{equation}
 \hat x_t=\operatorname{LiftState}_{\phi,\psi}
      (z_{t-L_h+1:t})
 =C_\psi\bigl(z_t,\widehat{\dot z}_t\bigr).
 \label{eq:worldmodel-front-end}
\end{equation}
The observer supplies chart velocity $\widehat{\dot z}_t$ and $C_\psi$ supplies
a phase state. This mechanical specialization does not use past inputs.
In the identity chart, a supplied mass gives $\hat p=M\widehat{\dot q}$;
the identity canonicalizer instead uses a velocity-like latent coordinate.
The causal finite-difference/TCN realization and position decoding are in
Appendix~\ref{sec:qonly}. For voltage-only electrical sensing, initialization
fits the past state through the frozen network and returns the state at time
$t$ (Eq.~\eqref{eq:electrical-evaluation-initializer}); the learned alternative
uses smoothed voltage and its rate
(Eqs.~\eqref{eq:electrical-sensing-learned-rate}--\eqref{eq:electrical-sensing-learned-lift}).
Neither receives measured DGU or line currents at deployment.

\phantomsection\label{def:query-assignment-map}
Assignment data $\zeta_\kappa$ identify retained components through $m_\kappa(i)$,
supply initial states $x_i^{\mathrm{new}}$ for additions, and specify any reset
$\mathcal R_\kappa$. In compatible component coordinates,
\begin{equation}
  \bar x_i=
  \begin{cases}
    (\hat x_t)_{m_\kappa(i)}, & i\text{ retained},\\
    x_i^{\mathrm{new}}, & i\text{ added},
  \end{cases}
  \qquad
  \querydata{\operatorname{AssignState}_\kappa(\hat x_t;\zeta_\kappa)
=\mathcal R_\kappa\!\left(\operatorname{stack}_{i=1}^{s_\kappa}\bar x_i\right)}.
  \label{eq:query-assignment}
\end{equation}

Here $s_\kappa$ is the candidate's component count and
$m_\kappa$ maps retained candidate indices to compatible actual-component
indices. Removed components are omitted and $\mathcal R_\kappa$ is identity when no reset
is specified. The same inferred actual state is used for all candidates; their
assigned initial states can differ when components or resets differ.
Each transition acts on the candidate's assigned state and physical inputs;
their dimensions may differ from those of the actual system. Numerical
failure yields no candidate forecast.

\subsubsection{Actuation and physical readouts}
A raw command $c$ first becomes a physical input through
$c\xrightarrow{\chi^u}\bar c\xrightarrow{\mathcal A(x,\Xi)}u$.
Here $\Xi$ is supplied instance metadata, such as geometry and actuator
parameters, used by the actuation map $\mathcal A$.
Already supplied physical inputs bypass this conversion. A proxy command may
condition a forecast, but its product with a port output is not physical work.
This distinction matters for the normalized position-offset commands in the
Isaac transfer protocol.

For the transition endpoints $x=\hat x_\ell(a)$ and
$x^+=\hat x_{\ell+1}(a)$, and supplied physical input $u=u_\ell$ held over the interval,
the accounting convention in Eq.~\eqref{eq:query-accounting} uses
\begin{equation}
\begin{aligned}
 P_{\mathrm{loss}}(x)&=\nabla H_{\mathrm{total}}^\top\hat R\nabla H_{\mathrm{total}},\\
 P_{\mathrm{ext}}(x,u)&=(y^{\mathrm{port}}(x))^\top u,\\
 W_\ell&=\tfrac{\Delta t}{2}\bigl(P_{\mathrm{ext}}(x,u)+P_{\mathrm{ext}}(x^+,u)\bigr),\\
 E_{\mathrm{loss},\ell}&=\tfrac{\Delta t}{2}
       \bigl(P_{\mathrm{loss}}(x)+P_{\mathrm{loss}}(x^+)\bigr),\\
 \epsilon_{H,\ell}&=H_{\mathrm{total}}(x^+)-H_{\mathrm{total}}(x)
                         -W_\ell+E_{\mathrm{loss},\ell}.
\end{aligned}
\label{eq:query-quadrature}
\end{equation}
If a raw command $c$ is held instead, the actuation map supplies
$u(x;c)=\mathcal A(x,\Xi)\chi^u(c)$ at each endpoint. Evaluate
$P_{\mathrm{ext}}(x,u(x;c))$ and $P_{\mathrm{ext}}(x^+,u(x^+;c))$
in the work formula. A held command can produce different physical forces
as the state changes. The mechanical specialization appears in
Theorem~\ref{thm:passivity-defect}.
Both integration and endpoint-quadrature error contribute to the defect.
A deployment selects the available channels and their units and aggregation
conventions. The state and sensor-prediction pair is
Equation~\eqref{eq:deployed-transition}; its selector $\Pi_{\mathrm{obs}}$
retains channels from the full physical readout defined here.
Mechanical position readout is
$h_{\mathrm{obs}}^{(\mathcal S)}(x,u)=\chi_{\mathcal S}^{-1}(\Pi_q x)$.
For an electrical network it is
\begin{equation}
 h_{\mathrm{obs}}^{(\mathcal S)}(x,u)
 =(v_1,i_1,\ldots,v_n,i_n,i_{e,1},\ldots,i_{e,m}),
 \qquad i_{e,k}=\phi_{e,k}/L_{e,k},
 \label{eq:network-observation}
\end{equation}
where DGU voltages and currents follow Eq.~\eqref{eq:dgu-query-laws}.
For the full physical-readout space $\mathcal Y_\kappa$, the native consequence vector in
Eq.~\eqref{eq:typed-readouts} belongs to $\mathcal Y_\kappa\times\mathbb R^6$:
one physical-readout vector and six scalar accounting quantities.
The selected sensor prediction is $\Pi_{\mathrm{obs}}^{(\mathcal S_\kappa)}
h_{\mathrm{obs}}^{(\mathcal S_\kappa)}(x^+,u)$.
Selecting voltage entries changes the observed channels, not the underlying
state or the full consequence vector. The isolated-DGU measurement ordering is Eq.~\eqref{eq:dgu-query-readout}.
Telemetry targets and learned operational proxies use additional readout maps;
their provenance differs from the model-native accounting channels, as
explained after Eq.~\eqref{eq:typed-readouts}. The finite-step accounting
defect is analyzed in Theorem~\ref{thm:passivity-defect}.

\subsection{Mechanical coordinates and numerical realization}
\label{app:method:mechanics}
\label{app:canonicalization}

The chart in Eq.~\eqref{eq:deployment-chart} maps measurements to model
coordinates; the observer and canonicalizer then supply the state advanced
by PHASTCore. Canonical mechanical momentum is $p=M(q)\dot q$, not velocity.
In these coordinates, geometry and inertia enter the Hamiltonian while the
canonical $J$ retains the same block form. Different robots can therefore
share an equation structure without having identical physical laws.
The identity canonicalizer instead supplies a velocity-like latent coordinate
(Appendix~\ref{sec:qonly}); the recorded Spot realization is specified in
Section~\ref{sec:method:robotics-realization}.

Shared blocks require compatible coordinates and approximately local storage.
A coordinate transformation can expose an additive Hamiltonian
\citep{ehrhardt2025coupling}, but such an exact separation is not guaranteed
for every robot. Independent joint energies approximate cross-joint inertia
(Assumption A5). Electrical storage blocks use their declared
local variables.

\subsubsection{Mechanical PHASTCore and split transition}
\label{app:phastcore}

Each component type shares potential, mass, and damping modules.
Known laws are supplied; missing laws or corrections are learned.
Table~\ref{tab:benchmark-information-contracts} records the actual information
used by each study. Law-unknown does not mean topology-unknown, and supplied
physics is distinct from the measurements available at deployment.

\begin{figure}[H]
\centering
\resizebox{0.96\textwidth}{!}{%
\begin{tikzpicture}[
  >=Stealth,
  box/.style={draw, thick, rounded corners=3pt, align=center, font=\footnotesize, inner sep=5pt},
  module/.style={box, minimum width=2.1cm, minimum height=0.75cm},
  core/.style={box, draw=cpblue!75!black, fill=cpblue!8, minimum width=3.4cm, minimum height=1.1cm},
  port/.style={box, minimum width=2.8cm, minimum height=0.85cm},
  arr/.style={-{Stealth[length=2mm]}, thick, black!55},
  bluearr/.style={-{Stealth[length=2mm]}, thick, cpblue!75!black},
  orangearr/.style={-{Stealth[length=2mm]}, thick, cporange!80!black},
  greenarr/.style={-{Stealth[length=2mm]}, thick, cpgreen!70!black, dashed},
]

% State and local modules
\node[box, fill=black!3, minimum width=1.9cm] (state) at (0,0)
  {$x_i=(q_i,p_i)$};
\node[module, fill=cpblue!8, draw=cpblue!75!black] (V) at (3.0,1.30)
  {$V_{\theta}^{(\alpha_i)}(q_i)$};
\node[module, fill=cpblue!8, draw=cpblue!75!black] (M) at (3.0,0)
  {$\Mmat_{\theta}^{(\alpha_i)}(q_i)\succ0$};
\node[module, fill=cpred!8, draw=cpred!70!black] (D) at (3.0,-1.30)
  {$\Dmat_{\theta}^{(\alpha_i)}(q_i)\succeq0$};

\draw[arr] (state.east) -- ++(0.55,0) |- (V.west);
\draw[arr] (state.east) -- (M.west);
\draw[arr] (state.east) -- ++(0.55,0) |- (D.west);

% Assembly
\node[core] (H) at (6.5,0.80)
  {$\Ham_i = V_i + \frac12 p_i^\top \Mmat_i^{-1}p_i$};
\node[core, fill=cpred!7, draw=cpred!70!black] (R) at (6.5,-0.95)
  {$\Rmat_i=\mathrm{diag}(0,\Dmat_i)$};
\draw[arr] (V.east) -- ++(0.5,0) |- (H.west);
\draw[arr] (M.east) -- ++(0.5,0) |- (H.west);
\draw[arr] (D.east) -- (R.west);

% --- Input sum and ports ----------------------------------------------------
\node[box, fill=black!3, minimum width=3.7cm, minimum height=0.85cm] (usum) at (10.7,0)
  {$u_i^{\mathrm{tot}}=u_i+\hat u_i$};

% top port (local/control) directly above usum
\node[port, fill=cpblue!7, draw=cpblue!75!black] (uloc) at (10.7,2.20)
  {external controls / loads\\[-1pt]$u_i$};

% bottom-left port (skew coupling)
\node[port, fill=cporange!10, draw=cporange!75!black] (ucoup) at (10.7,-2.30)
  {skew coupling port\\[-1pt]$\hat u_i=-\sum_j\hat C_{ij}\hat y_j$};

\draw[bluearr]   (uloc.south) -- (usum.north);
\draw[orangearr] (ucoup.north) -- (usum.south);

% --- pH dynamics, integrator, next state ------------------------------------
\node[core, minimum width=4.4cm, minimum height=1.45cm] (ph) at (15.6,0)
  {$\dot x_i=(\Jmat_i-\Rmat_i)\nabla\Ham_i+\Bmat_i u_i^{\mathrm{tot}}$\\[2pt]
   {\scriptsize $y_i^{\mathrm{port}}=\Bmat_i^\top\nabla\Ham_i$}};
\node[box, fill=black!3, minimum width=2.2cm] (step) at (19.8,0)
  {$\Phi_{\dt}^{\mathrm{PHASTCore}}$};
\node[box, fill=black!3, minimum width=1.8cm] (next) at (22.4,0)
  {$x_i^+$};

% H and R arrows: stay at their natural y above/below usum, drop just past
% usum's right edge, then short horizontal entry into ph (avoids landing at
% ph's corners).
\draw[arr] (H.east) -- (12.97, 0.80) |- ([yshift=0.35cm]ph.west);
\draw[arr] (R.east) -- (12.97,-0.95) |- ([yshift=-0.35cm]ph.west);
\draw[arr] (usum.east) -- (ph.west);
\draw[arr] (ph.east) -- (step.west);
\draw[arr] (step.east) -- (next.west);

% --- Port output feedback to deployed coupling ------------------------------
% Routed below all bottom ports so it does not cross them.
\draw[orangearr]
  ([xshift=-0.4cm]ph.south) -- ++(0,-2.6) -| (ucoup.south);
\node[font=\scriptsize, cporange!80!black, align=center, anchor=north]
  at (12.0,-3.45)
  {output $y_i^{\mathrm{port}}$ to deployed coupling};

\end{tikzpicture}%
}
\caption{\textbf{One reusable PHASTCore block with ports.}
	For a typed subsystem $\alpha_i$, the local modules $V_\theta^{(\alpha_i)}$, $\Mmat_\theta^{(\alpha_i)}$, and $\Dmat_\theta^{(\alpha_i)}\succeq0$ assemble into a mechanical port-Hamiltonian block with port matrix $\Bmat_i$.
	External controls and prescribed loads enter through $u_i$; C-PHAST composes blocks through the orange skew-coupling port $\hat u_i$.
	The continuous-time storage balance is
	$\dot\Ham_i=-v_i^\top\Dmat_i v_i+(y_i^{\mathrm{port}})^\top(u_i+\hat u_i)$.
	This is Eq.~\eqref{eq:local-passivity} instantiated inside the block-level interface of Eq.~\eqref{eq:port-layered}.
	Under skew-symmetric coupling, the orange power terms cancel after summing over blocks, leaving the external input power.
	Algorithm~\ref{alg:cphast_latent_step} calls this block in its blue PHASTCore stage.}
\label{fig:phastcore-port}
\end{figure}
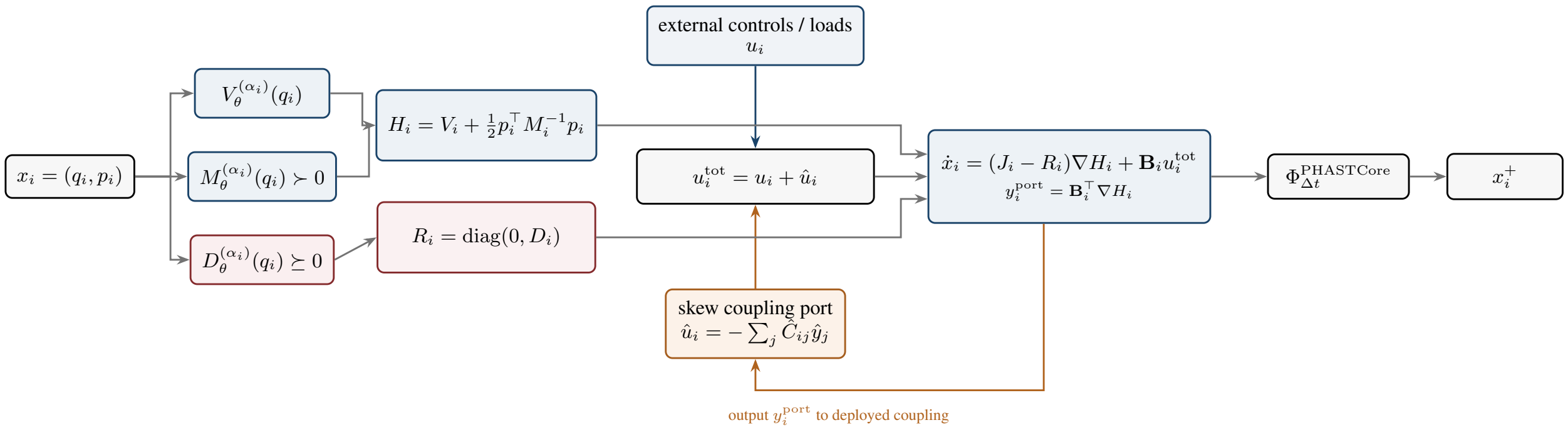

In the mechanical setting with state $x=(q,p)$ (configuration $q$ and momentum $p$, each in $\R^d$ for a $d$-DOF subsystem), we use the mechanical Hamiltonian
\begin{equation}
  \Ham_{\theta_{\mathrm{loc}}}(q,p) = V_{\theta_V}(q) + \half p^\T \Mmat_{\theta_M}(q)^{-1} p,
  \label{eq:local-mechanical-hamiltonian}
\end{equation}
with $\Mmat_{\theta_M}(q)\succ0$ parameterized as $\Mmat_{\theta_M}(q)=L_{\theta_M}(q)L_{\theta_M}(q)^\top+\varepsilon I$ ($\varepsilon>0$) so positive definiteness and a uniform eigenvalue floor $\lambda_{\min}(\Mmat_{\theta_M})\ge\varepsilon$ are architectural; bounded conditioning additionally requires a cap or parameterization controlling $\lambda_{\max}(\Mmat_{\theta_M})$. Equation~\eqref{eq:local-mechanical-hamiltonian} is a \emph{mechanical}, not a standard separable, Hamiltonian once $\Mmat_{\theta_M}$ depends on $q$.
Algorithm~\ref{alg:cphast_latent_step} uses full-Hamiltonian implicit midpoint
for configuration-dependent mass and also admits explicit leapfrog for
constant mass. Theorem~\ref{thm:passivity-defect} gives the energy-balance
bound for both realizations, including numerical solve error.
We then choose a dissipation matrix that acts on momenta, $\Rmat_{\theta_D}=\diag(0,\Dmat_{\theta_D}(q))$ with $\Dmat_{\theta_D}(q)\succeq 0$.
With total port input $u_i^{\mathrm{tot}}=u_i+\hat u_i$, this yields the continuous-time power balance
\begin{equation}
  \frac{d\Ham_{\theta_{\mathrm{loc}}}}{dt}
  =
  - v^\T \Dmat_{\theta_D}(q)\,v
  +
  (y_i^{\mathrm{port}})^\top u_i^{\mathrm{tot}}
  \le
  (y_i^{\mathrm{port}})^\top u_i^{\mathrm{tot}},
  \qquad v := \pd{\Ham_{\theta_{\mathrm{loc}}}}{p} = \Mmat_{\theta_M}(q)^{-1}p.
  \label{eq:local-passivity}
\end{equation}
When all ports are closed, this reduces to monotone energy dissipation.
Passivity additionally requires a lower-bounded Hamiltonian, as specified
after Eq.~\eqref{eq:energy-layered}. Positive mass does not by itself bound
the learned potential below.
Continuity of the Hamiltonian on a compact operating domain supplies a
lower bound. The domain-restricted passivity statement applies while
trajectories remain in that domain; forward invariance under admissible
inputs is a separate condition. A global passivity certificate using the
Hamiltonian as storage requires a lower bound on the full state domain.
Figure~\ref{fig:phastcore-port} shows this single-block interface explicitly: the same PHASTCore block exposes external and internal coupling ports.

\paragraph{Positive-semidefinite damping.}
The low-rank outer-product parameterization
\begin{equation}
 \Dmat(q)=d_0I+\sum_{i=1}^{r}\beta_i(q)k_i(q)k_i(q)^\T,
 \qquad d_0\ge0,\quad\beta_i(q)\ge0,\quad\|k_i(q)\|_2=1
 \label{eq:householder-damping-app}
\end{equation}
guarantees $\Dmat(q)\succeq0$ and $O(nr)$ matrix-vector products.
The optional cap satisfies
\begin{equation}
 \sum_i\beta_i(q)\le\bar\beta
 \quad\Rightarrow\quad\lambda_{\max}(\Dmat(q))\le d_0+\bar\beta.
 \label{eq:app-damping-bound}
\end{equation}
It limits compensation for errors in the other model blocks and improves
conditioning; it is not required for Cayley nonexpansion. With
$M\succeq m_{\min}I$, the stiff-mode rate
$\dt\,\lambda_{\max}(M^{-1/2}DM^{-1/2})$ is at most
$\dt(d_0+\bar\beta)/m_{\min}$.

The same Hamiltonian mass $\Mmat(q)$ determines both local kinetic energy
and the velocity read by the coupling ports. Algorithm~\ref{alg:cphast_latent_step}
uses this mass at the configuration of each coupling substep.

\paragraph{Structure-preserving integration (Strang splitting).}
To advance dissipative dynamics we use Strang splitting
\citep{strang1968construction,hairer2006geometric}:
\begin{equation}
  \Phi_{\dt}=\Phi_D^{\dt/2}\circ\Phi_H^{\dt}\circ\Phi_D^{\dt/2},
  \label{eq:strang-splitting}
\end{equation}
where $\Phi_H^{\dt}$ is a conservative (symplectic) update and $\Phi_D^{\dt/2}$ is a half-step of damping.
For the constant-mass mechanical kernel, the conservative map is the
kick--drift--kick St\"ormer--Verlet update:
\begin{equation}
\begin{aligned}
 p^{1/2}&=p-\tfrac{\dt}{2}\nabla V(q),\\
 q^+&=q+\dt M^{-1}p^{1/2},\\
 p^+&=p^{1/2}-\tfrac{\dt}{2}\nabla V(q^+),\qquad
 \Phi_H^{\dt}(q,p)=(q^+,p^+).
\end{aligned}
\label{eq:mechanical-conservative-step}
\end{equation}
\phantomsection
\label{par:mechanical-midpoint-core}
For configuration-dependent mass, use implicit midpoint on the full
Hamiltonian $H(q,p)=V(q)+\tfrac12p^\top M(q)^{-1}p$
\citep{hairer2006geometric}:
\[
 \begin{aligned}
 q^+&=q+\dt\,\partial_p H(\bar q,\bar p),&
 p^+&=p-\dt\,\partial_q H(\bar q,\bar p),\\
 (\bar q,\bar p)&=\tfrac12\bigl((q,p)+(q^+,p^+)\bigr).&&
 \end{aligned}
\]
In particular, for each coordinate $q_a$,
\[
 \partial_{q_a}H
 =\partial_{q_a}V-\tfrac12v^\top(\partial_{q_a}M)v,
 \qquad v=M(q)^{-1}p.
\]
The mass-derivative term accounts for the changing kinetic geometry.
This is the conservative stage of
$\hyperref[alg:cphast_dgu_step]{\operatorname{LocalStep}}$ in
Algorithm~\ref{alg:cphast_dgu_step}. With the mechanical damping map below,
$u=0$, and $n_{\mathrm{sub}}=1$, that routine realizes the local $\Phi_{\dt}$;
the external-input kicks remain in Algorithm~\ref{alg:cphast_latent_step}.
The implicit equations use the branch continuous from $\dt=0$.
The superscript in $\Phi_{\dt}^{(i)}$ identifies a component. Surrounding
these local storage/damping updates with input kicks and connection steps
gives the assembled $F_{\theta,\Delta t}^{(\mathcal S)}$.
The dissipative half-step integrates $\dot{\vec p}=-A_D\vec p$ with $A_D=\Dmat(q)\Mmat(q)^{-1}$ and position frozen, whose exact flow is $\exp(-A_D\tau)\vec p$ ($\tau=\dt/2$). We use the Cayley (trapezoidal / $[1/1]$-Pad\'e) step
\begin{equation}
  \Phi_D^{\tau}:\ \vec p\ \longmapsto\ (I+c\,A_D)^{-1}(I-c\,A_D)\,\vec p,
  \qquad A_D=\Dmat(q)\Mmat(q)^{-1},\quad c=\tfrac{\tau}{2}=\tfrac{\dt}{4},
  \label{eq:damping-half-step}
\end{equation}
which matches $\exp(-A_D\tau)$ to $\BigO(\tau^3)$. Together with a
second-order conservative map, it gives a second-order local split step.
Why can this damping step never add kinetic energy? Although $A_D$ is
generally nonnormal, $M^{-1}A_D=M^{-1}DM^{-1}$ is symmetric positive
semidefinite. Thus $A_D$ is self-adjoint in the inner product
$\langle p,r\rangle_{M^{-1}}=p^\top M^{-1}r$, with eigenvalues $\lambda\ge0$.
Each mode is multiplied by $(1-c\lambda)/(1+c\lambda)$, whose magnitude is
at most one for every step size. Kinetic energy therefore cannot increase.
This is a mass-metric statement, not Euclidean contraction inferred from a
spectral radius. The step is A-stable but not L-stable: very stiff modes
approach a factor of $-1$, so momentum may change sign without decaying
strongly. The per-block linear solve includes the learned $D(q)$ and $M(q)$
at the frozen position.
Algorithm~\ref{alg:cphast_latent_step} assembles these local updates with the
port and coupling steps to realize Q04 of Algorithm~\ref{alg:cphast_query}.
Here $\bar{\vec u}\in\R^N$ is the total external generalized force,
including prescribed loads. The implemented step holds this mapped physical force
fixed and reuses it in both input half-kicks.
For identity momentum ports, define the Cayley half-step at fixed $q$ by
\begin{equation}
  \mathcal{C}_{\dt/2}(A)\vec p
  :=
  \left(I + \tfrac{\dt}{4}A\right)^{-1}
  \left(I - \tfrac{\dt}{4}A\right)\vec p,
  \qquad
  A_p(q) := \hat{\Cmat}^{(s)}(q)\Mmat(q)^{-1}.
  \label{eq:cayley-half-step}
\end{equation}
This is implicit midpoint for the linear connection subflow
$\dot{\vec p}=-\hat{\Cmat}^{(s)}(q)\Mmat(q)^{-1}\vec p$, with $q$
frozen and coefficients independent of momentum
\citep{hairer2006geometric}. Writing $K=\Mmat(q)^{-1}$ gives
\[
 A_p^\top K+KA_p=0,\qquad
 \bigl(\mathcal C_{\dt/2}(A_p)\vec p\bigr)^\top
 K\bigl(\mathcal C_{\dt/2}(A_p)\vec p\bigr)=\vec p^\top K\vec p.
\]
Thus each coupling substep preserves its frozen-position kinetic energy
(up to linear-solve error), including for full, non-diagonal mass.
The factor order matters: the momentum generator is $\hat C M^{-1}$,
whereas the velocity-coordinate generator is $M^{-1}\hat C$.
They agree only when mass and coupling commute; a diagonal mass alone
does not ensure this. Metric preservation of this momentum-only substep
is distinct from canonical symplecticity of the local conservative map.
Algorithm~\ref{alg:cphast_latent_step} assumes that the observation front end has already produced phase-space subsystem states.
Its chronological sequence is
\[
 \underbrace{\text{input}}_{\dt/2}
 \;\longrightarrow\;
 \underbrace{\text{coupling}}_{\dt/2}
 \;\longrightarrow\;
 \underbrace{\text{local evolution}}_{\dt}
 \;\longrightarrow\;
 \underbrace{\text{coupling}}_{\dt/2}
 \;\longrightarrow\;
 \underbrace{\text{input}}_{\dt/2}.
\]

The coupling constructor $\mathrm{SkewCouple}_{\theta_C}(\mathcal S)$ returns
a supplied operator in compatible momentum-port coordinates, or the
homogeneous count-transfer construction in
Eq.~\eqref{eq:count-transfer-coupling} with its stated $\otimes I_d$ lift.
The component laws and coupling constructor are fixed before the transition;
their values may depend on $q$. Skew-symmetry alone does not specify a constructor.

\phantomsection
\label{par:momentum-port-reduction}
\paragraph{From port maps to momentum coupling.}
The port maps in Eq.~\eqref{eq:composed-ph} enter the mechanical update
through their momentum blocks. For $x_i=(q_i,p_i)$, write
$B_i(q_i)=[0;B_{p,i}(q_i)]$ and set
$B_p(q)=\operatorname{diag}(B_{p,1}(q_1),\ldots,B_{p,s}(q_s))$ and
$M(q)=\operatorname{diag}(M_1(q_1),\ldots,M_s(q_s))$.
For the additive mechanical Hamiltonian, the port outputs and the
coupling contribution to momentum are
\[
 \hat y=B_p(q)^\top M(q)^{-1}\vec p,\qquad
 \dot{\vec p}_{\mathrm{coupling}}
 =B_p(q)\hat u
 =-\underbrace{B_p(q)}_{\text{apply port inputs}}
   \underbrace{\hat C^{(s)}(q)}_{\text{pair ports}}
   \underbrace{B_p(q)^\top M(q)^{-1}\vec p}_{\text{read port outputs}}.
\]
For inputs that are already generalized forces, $B_{p,i}=I_{d_i}$,
hence $B_i=[0;I_{d_i}]$. Only the momentum block is identity, giving
\[
 \dot{\vec p}_{\mathrm{coupling}}
 =-\underbrace{\hat C^{(s)}(q)M(q)^{-1}}_{A_p(q)}\vec p.
\]
The mass model may be supplied or learned; fixed parameters can still
give a posture-dependent $M(q)$. During a momentum-only coupling substep,
$q$ is held fixed, so its mass metric is fixed for that substep.
Local evolution changes $q$ and retains the mass dependence in $H$.
Algorithm~\ref{alg:cphast_latent_step} uses the same $M(q)$ in the local
Hamiltonian and the coupling generator; no separate mass approximation is introduced.
For attachment-point forces, the factors $B_p$ and $B_p^\top$ remain;
Appendix~\ref{app:mechanical-attachment-port} gives their geometric construction.
The opening and closing half-steps evaluate the same coupling law at
$q_k$ and $q_{k+1}$; these names do not denote changes in the graph.

\begin{algorithm}[H]
\footnotesize
\setlength{\parskip}{0pt}
\caption{Symmetric mechanical realization of Q04 of Algorithm~\ref{alg:cphast_query}}
\label{alg:cphast_latent_step}
\begin{tabular}{@{}l@{\quad}p{0.85\linewidth}@{}}
\textbf{Inputs:} & Subsystem states $\coresem{\{(q_i,p_i)\}_{i=1}^s}$; step size $\dt$; total generalized force $\inputsem{\bar{\vec u}\in\R^N}$, mapped before the step and held fixed.\\
\textbf{Ports:} & Identity momentum blocks: $B_i=[0;I_{d_i}]$. Coupling inputs are generalized forces; outputs are $\hat y_i=M_i(q_i)^{-1}p_i=\dot q_i$ (\hyperref[par:momentum-port-reduction]{derivation above}).\\
\textbf{Local laws:} & Fixed component parameters; smooth positive-definite $M_i(q_i)$, $H_i=V_i+\tfrac12p_i^\top M_i(q_i)^{-1}p_i$, and $D_i(q_i)\succeq0$; local split map $\coresem{\Phi_{\dt}^{(i)}}$ in Eq.~\eqref{eq:strang-splitting} with a declared conservative solver.\\
\textbf{Coupling:} & $\couplesem{A_p(q):=\hat{\Cmat}^{(s)}(q)M(q)^{-1}}$, $M(q)=\operatorname{diag}(M_i(q_i))$, and $\hat{\Cmat}^{(s)}(q)=-\hat{\Cmat}^{(s)}(q)^\top$.\\
\textbf{Substeps:} & Hold $q$ fixed during each input kick and coupling update. Reuse $\bar{\vec u}$ in both kicks; refresh $M(q)$ and $\hat{\Cmat}^{(s)}(q)$ after local evolution.\\
\textbf{Outputs:} & Updated subsystem states $\coresem{\{(q_i,p_i)\}_{i=1}^s}$.
\end{tabular}
\begin{algorithmic}
\querycall{M01}{cpblue}{$\coresem{q_k\gets[q_1,\ldots,q_s],\quad\vec p\gets[p_1,\ldots,p_s]}$, \quad $\couplesem{A_{\mathrm{open}}\gets A_p(q_k)}$}{\querycomment{Assemble the state; evaluate coupling and mass at $q_k$.}Eq.~\eqref{eq:cayley-half-step}.}
\querycall{M02}{cpgreen}{$\coresem{\vec{p}} \gets \coresem{\vec{p}} + \frac{\dt}{2}\,\inputsem{\bar{\vec{u}}}$}{\querycomment{Opening input half-kick with the held physical force.}}
\querycall{M03}{cporange}{$\begin{aligned}[t]
 &\textstyle\coresem{\vec{p}} \gets \couplesem{\mathcal{C}_{\dt/2}(A_{\mathrm{open}})}\coresem{\vec{p}}\\
 &\textstyle\coresem{(p_1,\ldots,p_s)} \coresem{\gets \vec{p}}
\end{aligned}$}{\querycomment{Opening coupling half-step.}}
\FOR{$i=1$ to $s$}
\querycall{M04}{cpblue}{$\coresem{(q_i,p_i)} \gets \coresem{\Phi_{\dt}^{(i)}(q_i,p_i)}$}{\querycomment{Local component evolution: damping around the declared conservative solver.}Constant-mass leapfrog: Eq.~\eqref{eq:mechanical-conservative-step}; full $M(q)$ midpoint: \hyperref[par:mechanical-midpoint-core]{local solver above}.}
\ENDFOR
\querycall{M05}{cporange}{$\begin{aligned}[t]
 &\textstyle\coresem{q_{k+1}\gets[q_1,\ldots,q_s],\quad\vec p\gets[p_1,\ldots,p_s]}\\
 &\textstyle\couplesem{A_{\mathrm{close}}\gets A_p(q_{k+1})},\quad
 \coresem{\vec{p}} \gets \couplesem{\mathcal{C}_{\dt/2}(A_{\mathrm{close}})}\coresem{\vec{p}}
\end{aligned}$}{\querycomment{Reevaluate coupling and mass at $q_{k+1}$; take the closing half-step.}}
\querycall{M06}{cpgreen}{$\begin{aligned}[t]
 &\textstyle\coresem{\vec{p}} \gets \coresem{\vec{p}} + \frac{\dt}{2}\,\inputsem{\bar{\vec{u}}}\\
 &\textstyle\coresem{(p_1,\ldots,p_s)} \coresem{\gets \vec{p}}
\end{aligned}$}{\querycomment{Closing input half-kick with the same held force; return component momenta.}}
\STATE \textbf{return} updated $\coresem{\{(q_i,p_i)\}_{i=1}^s}$
\end{algorithmic}
\end{algorithm}

\paragraph{Constant mass as a special case.}
Set $M_i(q_i)\equiv M_i$. Then $\partial_qM_i=0$,
$\partial_qH_i=\nabla V_i$, and the explicit leapfrog step in
Eq.~\eqref{eq:mechanical-conservative-step} is available.
Implicit midpoint remains an alternative; it does not become leapfrog
when mass is constant. The notation $M_{\mathrm{eff}}$ denotes this same
constant Hamiltonian mass, not a second mass model.
If the coupling is also fixed, the algorithm recovers
$A_{\mathrm{open}}=A_{\mathrm{close}}=\hat C^{(s)}M_{\mathrm{eff}}^{-1}$;
constant mass alone does not imply this equality.
The registered arm implementation uses this ordering with a constant scalar
mass and leapfrog locally. The full-$M(q)$ midpoint realization uses the same
stepping routine with its declared local solver and mass-aware Cayley coupling;
it does not relabel the archived planar-arm results. The typed composition API also
retains its coupling--input--local--input--coupling default. Selecting the
ordering shown here is explicit; the two orderings need not give the same
finite-step state.

\paragraph{Accuracy and energy accounting.}
With smooth split fields, uniformly positive-definite mass, held controls,
and exact implicit and linear solves on the small-step branch, the symmetric
composition is second order within a fixed mode. Coupling substeps preserve
their frozen-position energy. The assembled step with the midpoint core
has an $\BigO(\dt^3)$ local energy-balance defect under the regularity and
power-quadrature hypotheses of Appendix~\ref{app:passivity-defect}.
A full-step solver perturbation of $\BigO(\dt^3)$ retains this order.
For forces depending on momentum or another variable evolving during the
port subflow, replace the kicks by a second-order port-subflow solver or
an appropriate adjoint pair.
Theorem~\ref{thm:passivity-defect} establishes the bound for this algorithm:
full-Hamiltonian midpoint for $M(q)$, or explicit leapfrog for constant mass.
For general nonlinear storage, discrete-gradient and splitting constructions
can instead enforce a discrete passivity balance
\citep{celledoni2017energy}.

\subsection{Mechanical State Inference and Position Decoding}
\label{sec:qonly}
Position history must supply the missing motion state before the mechanical
step can run. The observer estimates velocity; the canonicalizer maps it to
the model's momentum coordinates (Q01). Q02 then assigns that state to each
candidate. The infer-once rollout below uses no later measurements; protocols
that rerun the observer on predictions or fresh measurements are stated separately.
\paragraph{Observer for velocity estimation.}
We infer velocities from position history using a causal observer.
Following the state pipeline, after the deployment chart is applied we write $q_\tau=z_\tau$ for the generalized coordinate used by the local mechanical pH block.
For the window ending at $t$, write $a=t-L_h+1$.
We first compute finite-difference velocities over that window:
\begin{equation}
  \dot q^{\mathrm{fd}}_a=0,\qquad
  \dot q^{\mathrm{fd}}_\tau
  =
  \frac{\Delta(q_\tau,q_{\tau-1})}{\dt},
  \quad
  \tau=a+1,\ldots,t,
\end{equation}
where $\Delta(\cdot,\cdot)$ is the coordinate-aware difference induced by $\chi_{\text{target}}$: standard subtraction for Euclidean charts and the wrapped difference for periodic charts.
A learned residual corrects finite-difference errors:
\begin{equation}
  \hat{\dot q}_{a:t}
  =
  \dot q^{\mathrm{fd}}_{a:t}
  +
  o_\phi\!\left(q_{a:t},\dot q^{\mathrm{fd}}_{a:t}\right),
\label{eq:observer}
\end{equation}
where $o_\phi$ is a temporal convolutional network (TCN) that outputs a per-timestep correction; its value at index $\tau$ is causal in the prefix ending at $\tau$.
The observer is \emph{shared per subsystem}: the same TCN weights process each joint's (or leg's) position history independently, making the observer compositional and compatible with variable $N$.

\paragraph{Canonicalization and rollout.}
The canonicalizer $C_\psi$ maps $(q, \hat{\dot{q}}) \mapsto (q, \hat{p})$.
In practice we use either a diagonal-mass canonicalizer, $\hat{p} = \Mmat \hat{\dot{q}}$, when an effective mass model is specified, or the identity map $\hat{p} = \hat{\dot{q}}$ when no reliable mass model is available.
This is the lift from model-coordinate evidence to the latent pH state \(\hat x_t=(q_t,\hat p_t)\) that the dynamics can advance.
Given the inferred initial state at the end of burn-in, write that end time as $t_0$.
We roll out open-loop in the latent state while applying the known input sequence:
\begin{equation}
  \hat{x}_{t_0} = C_\psi(q_{t_0}, \hat{\dot{q}}_{t_0}), \quad
  \hat{x}_{\tau+1} = F_{\theta,\Delta t}^{(\mathcal{S}_{\text{target}})}(\hat{x}_\tau, u_\tau), \quad
  \hat{q}^{\mathrm{obs}}_\tau = \chi_{\text{target}}^{-1}\!\left(\Pi_q(\hat{x}_\tau)\right), \quad \tau \geq t_0,
  \label{eq:takeover}
\end{equation}
where $\Pi_q(q, p) = q$ extracts model-coordinate positions and $\hat{q}^{\mathrm{obs}}_\tau$ is the decoded observation-space prediction.

This is \emph{takeover}: infer once, then integrate open-loop. Sharing the
observer within a block type permits reuse at other counts or layouts;
accuracy still depends on history and coordinate conventions. The specification
partitions $\hat x_t$ and maps inputs to $\bar{\vec u}_t$. A changed layout
additionally needs Q02 assignment, not an observer call on a nonexistent
candidate history.

\subsection{Local component update and electrical realization}
\label{app:method:dgu-numerics}
Algorithm~\ref{alg:cphast_dgu_step} advances one component using supplied
substep maps: $\operatorname{Kick}_\tau$ for the input field $B(x)u$,
$\operatorname{Damp}_\tau$ for dissipation $-R(x)\nabla H_\theta(x)$,
and $\operatorname{Midpoint}_\tau$ for the conservative field
$J(x)\nabla H_\theta(x)$. The last map approximates implicit midpoint;
the component realization specifies each map and its solver settings.
The loop uses $n_{\mathrm{sub}}$ substeps per sampling interval.
Connections are advanced separately by the assembled transition in \queryref{Q04}
of Algorithm~\ref{alg:cphast_query}.

\begin{algorithm}[H]
\caption{Local component evolution with an implicit-midpoint core
(Algorithm~\ref{alg:cphast_query}, step~\queryref{Q04}):
\(\operatorname{LocalStep}_\theta(x,u;\Delta t,n_{\mathrm{sub}})\)}
\label{alg:cphast_dgu_step}
\begin{algorithmic}
\REQUIRE Component state $x$, held input $u$; supplied maps $\operatorname{Kick}$, $\operatorname{Damp}$, $\operatorname{Midpoint}$ with fixed component parameters $\theta$; sampling interval $\Delta t$ and integer $n_{\mathrm{sub}}\ge1$
\ENSURE Next component state $x^+$
\STATE $\delta\gets\Delta t/n_{\mathrm{sub}}$
\FOR{$r=1,\ldots,n_{\mathrm{sub}}$}
\querycall{L01}{loopmodel}{$x\gets\operatorname{Kick}_{\delta/2}(x;u)$}{Advance the input subflow by a half-step.}
\querycall{L02}{loopmodel}{$x\gets\operatorname{Damp}_{\delta/2}(x)$}{Advance the dissipative subflow by a half-step.}
\querycall{L03}{loopmodel}{$x\gets\operatorname{Midpoint}_{\delta}(x)$}{Advance the conservative subflow using the declared implicit solve.}
\querycall{L04}{loopmodel}{$x\gets\operatorname{Damp}_{\delta/2}(x)$}{Evaluate the damping map at the updated state; take its closing half-step.}
\querycall{L05}{loopmodel}{$x\gets\operatorname{Kick}_{\delta/2}(x;u)$}{Evaluate the input map at the updated state; take its closing half-step.}
\ENDFOR
\STATE \textbf{return} $x^+\gets x$
\end{algorithmic}
\smallskip\noindent{\footnotesize
Network calls: Eq.~\eqref{eq:electrical-midpoint-network} and
Appendix~\ref{app:electrical-sensing:numerics}; calibration call:
Eq.~\eqref{eq:calibration:local-training-data}.
Electrical maps: Eqs.~\eqref{eq:dgu-query-split-maps}--\eqref{eq:dgu-query-midpoint}.\par}
\end{algorithm}

\paragraph{Electrical realization.}
For a DGU, $x=(q_C,\phi_L)$ and $u=(I_{\mathrm{in}},V_{\mathrm{src}})$;
the fitted energy and state rates are Eq.~\eqref{eq:dgu-query-laws}.
The isolated-component transition uses $n_{\mathrm{sub}}=2$, hence
$\delta=\Delta t/2$, with the inputs held fixed. Its input and damping maps are
\begin{equation}
\begin{aligned}
 \querymodel{\operatorname{Kick}_{\tau}(q_C,\phi_L;u)}
   &=(q_C+\tau I_{\mathrm{in}},\ \phi_L+\tau V_{\mathrm{src}}),\\
 \querymodel{\operatorname{Damp}_{\tau}(q_C,\phi_L)}
   &=\left(q_C,\frac{1-\tau D_\theta(q_C)/(2M_\theta(q_C))}
                    {1+\tau D_\theta(q_C)/(2M_\theta(q_C))}\phi_L\right).
\end{aligned}
\label{eq:dgu-query-split-maps}
\end{equation}
The damping call freezes charge and applies the scalar Cayley update to flux.
The conservative call $\operatorname{Midpoint}_{\delta}$ approximates the simultaneous equations
\begin{equation}
 \querymodel{q_C^+=q_C+\delta\,\partial_{\phi_L}H_\theta(\bar q_C,\bar\phi_L)},
 \qquad
 \querymodel{\phi_L^+=\phi_L-\delta\,\partial_{q_C}H_\theta(\bar q_C,\bar\phi_L)},
 \quad
 (\bar q_C,\bar\phi_L)=\tfrac12(q_C+q_C^+,\phi_L+\phi_L^+).
 \label{eq:dgu-query-midpoint}
\end{equation}
Its initial iterate is the explicit-Euler prediction from the input state.
Each Picard iteration evaluates the right-hand sides at the midpoint formed with the preceding iterate.
The implementation stops when successive charge and flux iterates each change by less than $10^{-6}$ in their stored coordinates, or after ten iterations; it returns the last iterate at the cap without a convergence exception.
Thus this is an approximate implicit step, not an assumption of an exact nonlinear solve.

The local-learning comparison uses
$\hyperref[alg:cphast_dgu_step]{\operatorname{LocalStep}_\theta}(x,u;\Delta t,2)$ with these electrical maps.
Its finite-iteration
midpoint evaluation need not retain the symplecticity of an exact implicit
solve, and neither evaluation conserves a general nonlinear Hamiltonian exactly.

\paragraph{Assembled electrical transition.}
For $n$ DGUs and $m$ lines, write $x=(q,\phi,\phi_e)\in\mathbb R^{2n+m}$.
The supplied incidence matrix $A_\kappa\in\mathbb R^{n\times m}$ is negative
at a line's sending bus and positive at its receiving bus. The voltage and
current efforts are $v_i=\partial_{q_i}\Ham_\theta(q_i,\phi_i)$,
$i_i=\partial_{\phi_i}\Ham_\theta(q_i,\phi_i)$, and
$i_{e,k}=\phi_{e,k}/L_{e,k}$. Define
\begin{equation}
\begin{aligned}
 \Ham(x)&=\sum_{i=1}^{n}\Ham_\theta(q_i,\phi_i)
             +\sum_{k=1}^{m}\frac{\phi_{e,k}^2}{2L_{e,k}},\\
 f_{\mathrm c,\kappa}(x)&=(A_\kappa i_e,\ 0,\ -A_\kappa^\top v),\\
 \mathcal E_\tau^{\mathrm{mp}}(x)
   &=x+\tau f_{\mathrm c,\kappa}
          \left(x+\tfrac{\tau}{2}f_{\mathrm c,\kappa}(x)\right).
\end{aligned}
\label{eq:electrical-midpoint-coupling}
\end{equation}
This explicit-midpoint coupling step recomputes the full Hamiltonian efforts
at the intermediate state, including any kinetic contribution to
$\partial_q\Ham_\theta$. The continuous coupling power cancels,
$v^\top A_\kappa i_e-i_e^\top A_\kappa^\top v=0$; this cancellation does not
imply exact energy preservation by the finite step.

For held inputs, let $\mathcal L_\delta$ apply
$\hyperref[alg:cphast_dgu_step]{\operatorname{LocalStep}_\theta}(x_i,u_i;\delta,1)$ to each DGU with the
electrical maps above: \emph{one} pass \queryref{L01}--\queryref{L05} of
Algorithm~\ref{alg:cphast_dgu_step} over duration $\delta$.
It also multiplies each line flux by
$[(1-\delta R_{e,k}/(4L_{e,k}))/(1+\delta R_{e,k}/(4L_{e,k}))]^2$.
The midpoint network transition is
\begin{equation}
 F_{\theta,\Delta t}^{(\mathcal S_\kappa),\mathrm{mp}}
 =\biggl(
 \underbrace{\mathcal E_{\delta/2}^{\mathrm{mp}}}_{\substack{\text{connection half-step}\\\text{explicit midpoint}}}
 \circ\underbrace{\mathcal L_\delta}_{\text{local component evolution}}
 \circ\underbrace{\mathcal E_{\delta/2}^{\mathrm{mp}}}_{\substack{\text{connection half-step}\\\text{explicit midpoint}}}
 \biggr)^{\circ2},
 \qquad \delta=\Delta t/2,
\label{eq:electrical-midpoint-network}
\end{equation}
where the exponent denotes two repetitions, covering one sampling interval.
Each repetition advances the connections around a local component update.
Within the DGU pass, implicit midpoint advances the conservative dynamics;
the surrounding connection steps use explicit midpoint.
Proposition~\ref{prop:electrical-midpoint-defect} bounds the resulting
energy-accounting defect under its stated hypotheses, including error from
the local implicit solves.
The nonlinear component-only composition study uses this transition.
Network calibration and partial-sensing experiments use the same local
implicit-midpoint core with Euler connection steps; their first-order
transition is specified in Appendix~\ref{app:electrical-sensing:numerics}.

\paragraph{Electrical readouts (Q05).}
For one DGU with state $x=(q_C,\phi_L)$, the observation part of
$\mathcal O_{\mathrm{target}}$ in the benchmark's incidence orientation is
\begin{equation}
 \querymodel{\mathcal O_{\mathrm{DGU}}(x,u)
 =\left(q_C,\phi_L,
 \underbrace{V_{\mathrm{src}}}_{e_1},
 \underbrace{V_{\mathrm{src}}-D_\theta(q_C)i_\theta}_{e_2},
 \underbrace{v_\theta}_{e_3},
 \underbrace{-i_\theta}_{j_V}\right)}.
 \label{eq:dgu-query-readout}
\end{equation}
Here $e_1,e_2,e_3$ are node voltages relative to ground, and $j_V$ is the signed voltage-source current.
These are constitutive readouts, not extra networks or independently advanced states.
The corresponding instantaneous energy accounting is
$\dot H_\theta=v_\theta I_{\mathrm{in}}+i_\theta V_{\mathrm{src}}-D_\theta i_\theta^2$.
When read out along a discrete trajectory, its integrated balance can have a numerical defect.
Equation~\eqref{eq:typed-readouts} specifies how such domain channels enter the generic consequence vector returned by \queryref{Q05}.

\subsection{Local electrical calibration}
\label{app:method:electrical-calibration}
An isolated DGU provides two complementary tests of its laws: do the measured
storage and electrical quantities agree at one instant, and does a numerical
step predict the next observation? Write a calibration sample as
$(\tilde y_j,u_j,\tilde y_j^+)$, where
\[
 \tilde y_j=(\tilde q_{C,j},\tilde\phi_{L,j},
            \tilde e_{1,j},\tilde e_{2,j},\tilde e_{3,j},\tilde j_{V,j}),
 \qquad \tilde x_j=(\tilde q_{C,j},\tilde\phi_{L,j}).
\]
Tildes denote calibration measurements and $+$ denotes the next sample.
All six channels and both inputs are available during this calibration.
They need not all be measured at deployment.

At the measured storage state, evaluate $i_\theta,v_\theta$ from
Eq.~\eqref{eq:dgu-query-laws} and
$D_\theta$ at the measured charge. The instantaneous residual is
\begin{equation}
 r_\theta^{\mathrm{loc}}(\tilde y)=
 \begin{pmatrix}
  i_\theta(\tilde x)+\tilde j_V\\
  (\tilde e_2-\tilde e_1)/D_\theta(\tilde q_C)-\tilde j_V\\
  v_\theta(\tilde x)-\tilde e_3
 \end{pmatrix}.
 \label{eq:calibration:local-training-residual}
\end{equation}
The entries test current balance at the source, the resistive relation,
and capacitor-node voltage, respectively. They use measured channels, not
channels synthesized by $\mathcal O_{\mathrm{DGU}}$; otherwise the constructed
readout relations would cancel by definition.

For $N$ samples, the two data terms are
\begin{equation}
\begin{aligned}
 \mathcal L_{\mathrm{constraint}}^{\mathrm{loc}}
   &:=\frac1N\sum_{j=1}^{N}
          \|r_\theta^{\mathrm{loc}}(\tilde y_j)\|_2^2,\\
 \hat y_j^+
   &:=\mathcal O_{\mathrm{DGU}}\bigl(
       \hyperref[alg:cphast_dgu_step]{\operatorname{LocalStep}_\theta}(\tilde x_j,u_j;\Delta t,2),u_j\bigr),\\
 \mathcal L_{\mathrm{step}}^{\mathrm{loc}}
   &:=\frac1N\sum_{j=1}^{N}\|\hat y_j^+-\tilde y_j^+\|_2^2.
\end{aligned}
\label{eq:calibration:local-training-data}
\end{equation}
The first term fits local laws without a timestep; the second differentiates
through the electrical realization of Algorithm~\ref{alg:cphast_dgu_step}
and its readout
in Eq.~\eqref{eq:dgu-query-readout}. Both sum squared channels
before averaging samples. The residual channels in Eq.~\eqref{eq:calibration:local-training-residual}
have units A, A, V; the transition term mixes charge, flux, voltage, and
current in the stored calibration units. These are the executed unwhitened
objectives, so their relative channel weighting depends on those units.

Let $\theta_{\mathrm{opt}}$ contain the optimized parameters of $U_\theta$,
$M_\theta$, and $D_\theta$, excluding fixed scalar settings. The two schedules use
\begin{equation}
\begin{aligned}
 \mathcal L_{\mathrm{reg}}&:=10^{-8}\|\theta_{\mathrm{opt}}\|_2^2,\\
 \mathcal L_{\mathrm{pre}}&:=\mathcal L_{\mathrm{constraint}}^{\mathrm{loc}}
                              +\mathcal L_{\mathrm{reg}},\\
 \mathcal L_{\mathrm{joint}}^{\mathrm{loc}}
   &:=\mathcal L_{\mathrm{step}}^{\mathrm{loc}}
      +0.01\mathcal L_{\mathrm{constraint}}^{\mathrm{loc}}
      +\mathcal L_{\mathrm{reg}}.
\end{aligned}
\label{eq:calibration:local-training-objective}
\end{equation}
Constraint-first fitting uses 25,000 updates of $\mathcal L_{\mathrm{pre}}$
followed by 75,000 combined-loss updates. Combined-loss fitting uses that
objective for all 100,000 updates. Both optimize all three eligible local function groups from the
same data-fitted linear warm start, with Adam at $10^{-4}$ and batch size
128. The warm start fits parameters to training data without reference
constitutive coefficients. The nonlinear family remains active: a learned quadratic
potential plus a neural residual, a positive charge-dependent storage factor,
and positive neural resistance. Fixed final checkpoints are evaluated;
validation is diagnostic rather than a checkpoint selector. This comparison
isolates the training schedule.

\subsubsection{Calibration on source networks}
The call $\operatorname{NetworkStep}_{\Delta t}$ below uses the network
transition $F$ defined in Appendix~\ref{app:electrical-sensing}, with the DGU
laws trainable during calibration and fixed at deployment.

\label{app:method:source-calibration}
The source-network stage asks whether the same DGU laws remain predictive
when components exchange power. It initializes from a local checkpoint and
shares one DGU parameter set across the nodes of two supplied source graphs.
Known line laws and incidence matrices are not optimized.

For graph $g\in\{1,2\}$, let $n_g$ and $m_g$ count DGUs and lines and set
$d_g=2n_g+m_g$. Each of its $N_g$ calibration samples provides measured
storage $\tilde x_{g,j}$, input $u_{g,j}$, present and next physical
voltage/current vectors $\tilde y^{\mathrm{phys}}_{g,j}$ and
$\tilde y^{\mathrm{phys},+}_{g,j}$, and the measured resistor drop
$\Delta\tilde e_{g,j,i}=\tilde e_{2,g,j,i}-V_{\mathrm{src},g,j,i}$.
The physical vectors follow the network ordering in
Eq.~\eqref{eq:network-observation}, with $d_g$ channels.
Define the source prediction and present-state residual by
\begin{equation}
\begin{aligned}
 \hat y_{g,j}^{\mathrm{phys},+}
  &:=h_{\mathrm{obs}}^{(\mathcal S_g)}\bigl(
       \operatorname{NetworkStep}_{\Delta t}(\tilde x_{g,j},u_{g,j};\mathcal S_g),
       u_{g,j}\bigr),\\
 r_{g,j}^{\mathrm{src}}
  &:=\operatorname{stack}_{i=1}^{n_g}
    \begin{pmatrix}
      v_{\theta,i}(\tilde x_{g,j})-\tilde v_{g,j,i}\\
      i_{\theta,i}(\tilde x_{g,j})-\tilde i_{g,j,i}\\
      \Delta\tilde e_{g,j,i}
        +D_\theta(\tilde q_{g,j,i})\tilde i_{g,j,i}
    \end{pmatrix}.
\end{aligned}
\label{eq:calibration:source-training-residual}
\end{equation}
The last residual uses the \emph{measured} DGU current in the resistive drop.
Unlike the local residual in Eq.~\eqref{eq:calibration:local-training-residual},
it is a voltage-drop error, not a resistor-current error. The source objective
also averages over channels rather than summing them:
\begin{equation}
\begin{aligned}
 \mathcal L_{\mathrm{step}}^{\mathrm{src}}
  &:=\frac12\sum_{g=1}^{2}\frac{1}{N_gd_g}
      \sum_{j=1}^{N_g}
       \|\hat y_{g,j}^{\mathrm{phys},+}-\tilde y_{g,j}^{\mathrm{phys},+}\|_2^2,\\
 \mathcal L_{\mathrm{constraint}}^{\mathrm{src}}
  &:=\frac12\sum_{g=1}^{2}\frac{1}{3N_gn_g}
      \sum_{j=1}^{N_g}\|r_{g,j}^{\mathrm{src}}\|_2^2,\\
 \mathcal L_{\mathrm{joint}}^{\mathrm{src}}
  &:=\mathcal L_{\mathrm{step}}^{\mathrm{src}}
      +0.01\mathcal L_{\mathrm{constraint}}^{\mathrm{src}}
      +\mathcal L_{\mathrm{reg}}.
\end{aligned}
\label{eq:calibration:source-training-objective}
\end{equation}
The factor $1/2$ weights the two graphs equally. The stage performs 10,000
updates of the shared DGU parameters with Adam at $10^{-4}$ and batch size
128, and retains the fixed final checkpoint. Both local-only and
source-calibrated variants use rich source measurements for calibration
and fixed laws for voltage-only target-state estimation.

\subsection{Forecasting objectives and training settings}
\label{app:method:auxiliary-losses}
\label{app:training-objective}
\label{app:training}
The chart-aware next-step position loss is Eq.~\eqref{eq:data_mse_contract}.
The rollout objective uses a nonempty horizon set
$\mathcal H_{\mathrm{train}}\subset\mathbb N_{>0}$ and only windows with every
required target available:
\[
 \mathcal I_{\mathrm{roll}}
 =\{(i,t):L_h-1\le t,\quad
            t+\max\mathcal H_{\mathrm{train}}\le T_i\}.
\]
For nonempty $\mathcal I_{\mathrm{roll}}$, it unrolls from the same burn-in state:
\begin{equation}
  \mathcal{L}_{\mathrm{roll}}
  =
  \frac{1}{|\mathcal{I}_{\mathrm{roll}}|\,|\mathcal{H}_{\mathrm{train}}|}
  \sum_{(i,t)\in\mathcal{I}_{\mathrm{roll}}}\sum_{h\in\mathcal{H}_{\mathrm{train}}}
  \left\lVert
  \delta_q\!\left(\tilde q^{(i)}_{t+h},\hat q_{t+h|t}^{\mathrm{obs},(i)}\right)
  \right\rVert^2.
  \label{eq:loss-rollout}
\end{equation}

Where activated by a benchmark, the passivity hinge uses
$\Delta\hat H_t=\Ham(\hat x_{t+1})-\Ham(\hat x_t)$ and
$\hat P_t^{\mathrm{ext}}=u_t^\top y_t^{\mathrm{port}}$:
\begin{equation}
  \mathcal{L}_{\mathrm{pass}}
  =
  \frac{1}{|\mathcal{I}|}\sum_{(i,t)\in\mathcal{I}}
  \mathrm{ReLU}\!\left(
    \Delta\hat H_t^{(i)}-\dt\,\hat P_{t}^{\mathrm{ext},(i)}
  \right),
  \label{eq:loss-passivity}
\end{equation}
The energy-budget surrogate uses the same windows:
\[
 \mathcal L_{\mathrm{energy}}=\frac1{|\mathcal I|}
 \sum_{(i,t)\in\mathcal I}
 \left|\frac{\Delta\hat H_t^{(i)}}{\dt}
       -(\hat P_t^{\mathrm{diss},(i)}+\hat P_t^{\mathrm{ext},(i)})\right|,
 \qquad \hat P_t^{\mathrm{diss}}=-\hat v_t^\top D(\hat q_t)\hat v_t,
 \quad \hat v_t=\partial_pH(\hat x_t).
\]
Both use start-of-step power, not the trapezoidal accounting of
Theorem~\ref{thm:passivity-defect}; these are training surrogates, not
finite-step certificates.

Training settings belong to the corresponding study rather than one generic
recipe. The matched cross-robot comparison uses 50 epochs of position-loss
training (Appendix~\ref{app:accuracy_transfer}). The arm comparison distinguishes
one-step and rollout-aligned training, including different energy and passivity
penalties; its protocol is specified in
Appendix~\ref{app:count-transfer-protocols}. Recovery uses its separate protocol
(Appendix~\ref{app:single-decision-commands}). Spot uses eight-step forecasts
and a positive-work loss before separate electrical calibration
(Appendix~\ref{app:spot-energy}). Electrical objectives and schedules are
given above and in Appendix~\ref{app:dgu-learning}.

\subsection{Using the predicted consequences}
\label{app:method:selection}
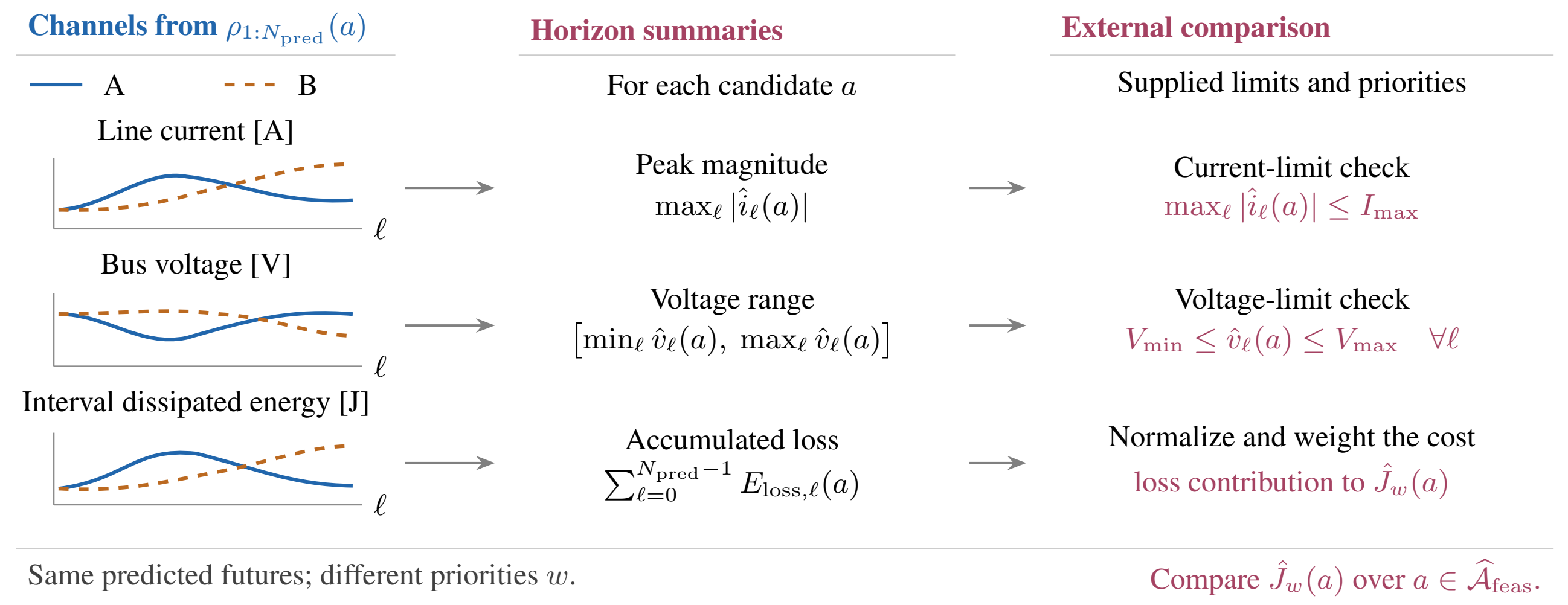
\begin{figure}[H]
\centering
\resizebox{\textwidth}{!}{%
\begin{tikzpicture}[
  font=\small,
  heading/.style={font=\bfseries\small, anchor=west},
  labeltext/.style={font=\footnotesize, align=center},
  flow/.style={-{Stealth[length=2mm]}, draw=black!50, line width=0.7pt},
  traceA/.style={draw=loopmodel, line width=1.1pt},
  traceB/.style={draw=cporange!85!black, dashed, line width=1.1pt},
  axes/.style={draw=black!45, line width=0.45pt},
]
\path[use as bounding box] (0,-0.65) rectangle (16.5,5.6);

\node[heading,text=loopmodel] at (0.15,5.35) {Channels from $\rho_{1:N_{\mathrm{pred}}}(a)$};
\node[heading,text=loopchoice] at (5.45,5.35) {Horizon summaries};
\node[heading,text=loopchoice] at (11.05,5.35) {External comparison};
\draw[black!20] (0.15,5.08) -- (4.15,5.08);
\draw[black!20] (5.45,5.08) -- (10.05,5.08);
\draw[black!20] (11.05,5.08) -- (16.35,5.08);

\draw[traceA] (0.3,4.77) -- (0.85,4.77);
\node[labeltext,anchor=west] at (0.95,4.77) {A};
\draw[traceB] (2.35,4.77) -- (2.9,4.77);
\node[labeltext,anchor=west] at (3.0,4.77) {B};
\node[labeltext] at (7.7,4.77) {For each candidate $a$};
\node[labeltext] at (13.6,4.77) {Supplied limits and priorities};

% Each row reduces a different channel from the same returned trajectory.
\node[labeltext] at (2.05,4.27) {Line current [A]};
\draw[axes] (0.55,3.25) -- (3.8,3.25);
\draw[axes] (0.55,3.25) -- (0.55,4.0);
\draw[traceA] (0.6,3.45) .. controls (1.1,3.47) and (1.5,3.88) .. (1.95,3.8)
  .. controls (2.55,3.73) and (2.9,3.51) .. (3.7,3.55);
\draw[traceB] (0.6,3.45) .. controls (1.2,3.43) and (1.65,3.51) .. (2.15,3.65)
  .. controls (2.8,3.8) and (3.25,3.94) .. (3.7,3.93);
\node[labeltext,anchor=west] at (3.8,3.25) {$\ell$};
\node[labeltext] at (7.7,3.9) {Peak magnitude};
\node at (7.7,3.5) {$\max_\ell |\hat i_\ell(a)|$};
\node[labeltext] at (13.6,3.9) {Current-limit check};
\node[text=loopchoice] at (13.6,3.5) {$\max_\ell |\hat i_\ell(a)|\le I_{\max}$};

\node[labeltext] at (2.05,2.85) {Bus voltage [V]};
\draw[axes] (0.55,1.8) -- (3.8,1.8);
\draw[axes] (0.55,1.8) -- (0.55,2.57);
\draw[traceA] (0.6,2.35) .. controls (1.1,2.35) and (1.45,2.0) .. (1.95,2.1)
  .. controls (2.65,2.3) and (3.05,2.4) .. (3.7,2.35);
\draw[traceB] (0.6,2.35) .. controls (1.2,2.35) and (1.75,2.42) .. (2.3,2.35)
  .. controls (2.9,2.31) and (3.2,2.14) .. (3.7,2.12);
\node[labeltext,anchor=west] at (3.8,1.8) {$\ell$};
\node[labeltext] at (7.7,2.48) {Voltage range};
\node at (7.7,2.07) {$\bigl[\min_\ell\hat v_\ell(a),\ \max_\ell\hat v_\ell(a)\bigr]$};
\node[labeltext] at (13.6,2.48) {Voltage-limit check};
\node[text=loopchoice] at (13.6,2.07) {$\displaystyle V_{\min}\le\hat v_\ell(a)\le V_{\max}\quad\forall\ell$};

\node[labeltext] at (2.05,1.4) {Interval dissipated energy [J]};
\draw[axes] (0.55,0.34) -- (3.8,0.34);
\draw[axes] (0.55,0.34) -- (0.55,1.1);
\draw[traceA] (0.6,0.51) .. controls (1.3,0.6) and (1.4,0.95) .. (2.05,0.88)
  .. controls (2.7,0.72) and (3.05,0.55) .. (3.7,0.54);
\draw[traceB] (0.6,0.51) .. controls (1.35,0.47) and (1.8,0.6) .. (2.35,0.7)
  .. controls (2.9,0.81) and (3.25,0.96) .. (3.7,0.96);
\node[labeltext,anchor=west] at (3.8,0.34) {$\ell$};
\node[labeltext] at (7.7,1.03) {Accumulated loss};
\node at (7.7,0.59) {$\sum_{\ell=0}^{N_{\mathrm{pred}}-1}E_{\mathrm{loss},\ell}(a)$};
\node[labeltext] at (13.6,1.03) {Normalize and weight the cost};
\node[text=loopchoice] at (13.6,0.59) {loss contribution to $\hat J_w(a)$};

\foreach \y in {3.68,2.23,0.78}{
  \draw[flow] (4.25,\y) -- (5.2,\y);
  \draw[flow] (10.2,\y) -- (10.8,\y);
}
\draw[black!20] (0.15,-0.12) -- (16.35,-0.12);
\node[labeltext,anchor=west,text=black!75] at (0.15,-0.43)
  {Same predicted futures; different priorities $w$.};
\node[labeltext,anchor=east,text=loopchoice] at (16.35,-0.43)
  {Compare $\hat J_w(a)$ over $a\in\widehat{\mathcal A}_{\mathrm{feas}}$.};
\end{tikzpicture}%
}
\caption{\textbf{From predicted consequences to candidate comparison.}
For connections A and B in Figure~\ref{fig:candidate-query}, current
$\hat i_\ell(a)$, voltage $\hat v_\ell(a)$, and loss channels from the returned
sequence $\rho_{1:N_{\mathrm{pred}}}(a)$ provide summaries with distinct roles:
operating-limit checks and an objective cost. Checks apply to every relevant
bus and line at the predicted steps; one of each is shown. The summaries form
an action card for each candidate. Changing priorities reuses the predictions,
while selection remains external to C-PHAST. Traces are schematic, not measured
results; passing predicted limits is not an uncertainty certificate.}
\label{fig:signals-to-action-cards}
\end{figure}

Figure~\ref{fig:signals-to-action-cards} connects forecast channels to the
objective in Eq.~\eqref{eq:decision-obj}: current and voltage can constrain
admission, while interval losses accumulate into an energy cost.
For a terminal goal region $\mathcal X_G$, admissible inputs $\mathcal U$,
and operating limits $c_j$, the predicted-feasible candidates satisfy
\[
\begin{aligned}
\widehat{\mathcal A}_{\mathrm{feas}}
=\bigl\{a\in\mathcal A:\;&\hat x_{N_{\mathrm{pred}}}(a)\in\mathcal X_G,
\quad u_\ell\in\mathcal U,\\
&c_j(\rho_{\ell+1}(a))\le0\quad\forall j,\ell\bigr\},
\qquad \ell=0,\ldots,N_{\mathrm{pred}}-1.
\end{aligned}
\]
Only the task's declared constraints are included. A terminal-goal cost
$\Psi_G$ penalizes error; membership in $\mathcal X_G$ is a hard requirement.
If no hard terminal goal is imposed, take $\mathcal X_G$ to be the whole
candidate state space. Horizon budgets instead constrain sums of the
corresponding interval quantities. Appendix~\ref{app:decision-reliability}
gives the error margins needed to relate these predicted tests to physical
outcomes.
Numerical failure or an empty admitted set requires an external abstention
or fallback policy.

The electrical study screens proposed attachments without executing a switch
(Appendix~\ref{app:attachment-screen}). Go2 early warning thresholds predicted
envelopes; its recovery study instead uses a learned pairwise selector and
makes one command choice, without repeated replanning
(Appendix~\ref{app:single-decision-commands}). Spot ranks recorded inspection
movements by estimated battery cost under coverage, deadline, and clearance
requirements (Appendix~\ref{app:spot-energy}). These are different downstream
uses of predicted consequences, not one universal selector. Predicted
feasibility is not a physical certificate; the required error margins are
given in Section~\ref{sec:scope_assumptions}.

\FloatBarrier
\subsection{Transfer scope and guarantee status}
\label{app:method:domains}
\label{app:method:scope-details}
Table~\ref{tab:benchmark-information-contracts} collects each study's blocks,
supplied information, and sensing conditions. Parameters are shared within
type: joints, legs, or DGUs; electrical line laws are supplied.
Recovery and Spot include body states, while Spot's arm work is recorded,
not predicted. Changing the modeling resolution itself is not an evaluated
transfer operation.

The assumptions below specify what may change while local laws are reused.
Repeated joints instantiate one type; microgrids combine DGU and line types.
The Spot study keeps its hardware fixed and is not a count/topology-transfer
test. Additional observer training must be distinguished from frozen-law reuse.
The known linear-system theorems also require their own damping, prior and
sensor conditions; they do not bound the achieved error of a learned observer.

\begin{enumerate}
\item \textbf{A1. Finite typed block library.} Each system instance is composed from either one repeated block type or a fixed finite library $\mathcal{T}$ of typed local blocks. Parameter sharing is within type, not across unrelated types.
\item \textbf{A2. Within-type local dimension is fixed.} Every block type $\alpha\in\mathcal{T}$ has a fixed local state dimension $n_\alpha$; a mechanical block with $d_\alpha$ configuration coordinates has $n_\alpha=2d_\alpha$. Transfer may change components of the deployment specification $\mathcal{S}_{\text{target}}$, such as subsystem count, typed layout, topology, observation interface, or instance metadata, but it does not change the internal dimension of an existing type.
\item \textbf{A3. Transfer respects the typed decomposition.} In repeated-block settings, transfer resizes a family of same-type blocks, as in planar-arm joint-count transfer. In fixed-layout embodiment transfer, the typed layout is reused while instance metadata changes, as in ANYmal-D to Go2. In heterogeneous settings, transfer reuses the same type library while changing only declared components of $\mathcal{S}_{\text{target}}$, such as typed layout, topology, observation interface, or instance metadata.
\item \textbf{A4. Mechanical rollout state restriction.} In the arm and joint-position transfer benchmarks, the learned pH rollout state contains actuated coordinates only; floating-base pose is excluded. Identity canonicalization gives velocity-like latent coordinates rather than identified physical momenta. The Go2 recovery study includes body pose and velocity in a separately trained body-plus-legs model (Section~\ref{sec:results:decisions}; Appendix~\ref{app:robot-decision-interface}). The Spot energy study also includes body and leg states, with recorded effort, estimated ground inputs and periodic state resets (Appendix~\ref{app:spot-energy}).
\item \textbf{A5. Approximate separability.} The per-subsystem decomposition is exact when the Hamiltonian is separable after canonicalization ($\Ham = \sum_i \Ham_i$); for systems with strongly configuration-dependent cross-coupling mass, it is an approximation whose quality we verify empirically.
\item \textbf{A6. Continuous-time vs.\ deployed rollout gap.} Internal power cancellation is exact in continuous time for collocated ports and skew interconnection. A metric-preserving coupling substep preserves its associated kinetic energy, but the complete discrete rollout retains the integration, boundary-accounting, and state-estimation defects quantified in the finite-step analysis (Appendix~\ref{app:passivity-defect}); we treat the balance as a structural prior and report coupling-power diagnostics (Table~\ref{tab:coupling-diag}). Joint constraints, impacts, and interface storage or dissipation require their corresponding physical laws.
\end{enumerate}

Table~\ref{tab:guarantee-ledger} records the assumptions and certification status
of the guarantees summarized in Section~\ref{sec:guarantees}. The detailed
proofs and constant constructions are in Appendices~\ref{app:composition-dissipation},
\ref{app:composition-inference},
\ref{app:passivity-defect},
\ref{app:transfer-bound}, and~\ref{app:decision-reliability}.
\begin{table}[H]
\centering
\small
\setlength{\tabcolsep}{4pt}
\caption{Guarantee status under the stated assumptions. Internal power cancellation is architectural. The remaining results are conditional theorems, instantiated in selected analytic cases; the trained prediction and recovery experiments do not establish the candidate-wide error envelopes required for certified learned reconfiguration.}
\label{tab:guarantee-ledger}
\begin{tabular}{@{}lllll@{}}
\toprule
\textbf{Claim} & \textbf{Result} & \textbf{Required assumptions} & \textbf{\textsc{known} cases} & \textbf{Trained cases} \\
\midrule
Internal power cancellation & Thm~\ref{thm:power_preserving} & exact ports, skew coupling & exact & architectural \\
Interval energy decay & Prop~\ref{prop:composition-dissipation-decay} & \begin{tabular}[t]{@{}l@{}}fixed quadratic, unforced;\\damping rank (\ref{eq:app-damping-rank})\end{tabular} & analytic & not established \\[2pt]
Expected dissipation benefit & Cor~\ref{cor:composition-dissipation-benefit} & \begin{tabular}[t]{@{}l@{}}fixed quadratic, unforced;\\$J_{E,0}R_E=R_EJ_{E,0}$,\\$K_\kappa R_E\ne R_EK_\kappa$, isotropy\end{tabular} & analytic & not established \\[2pt]
Initial-state inference & Thm~\ref{thm:composition-inference} & \begin{tabular}[t]{@{}l@{}}known linear dynamics;\\Gaussian prior and sample noise\end{tabular} & analytic & not established \\[2pt]
Hidden-mode inference benefit & Cor~\ref{cor:composition-inference-benefit} & \begin{tabular}[t]{@{}l@{}}two scalar modes;\\$P_0=\sigma_0^2I_2$, $G_ke_2\ne0$\end{tabular} & analytic & not established \\[2pt]
Finite-step energy balance & Thm~\ref{thm:passivity-defect} & smooth fixed mode, 2nd-order step & verified/certified & diagnostic \\
Horizon tube & Thm~\ref{thm:transfer-bound}/\ref{thm:prob-transfer} & regional contraction, model defect & selected certificates & bounds required \\
Decision margin & Thm~\ref{thm:decision-margins} & valid state/readout/map bounds & conditional certificate & envelopes required \\
\bottomrule
\end{tabular}
\end{table}

\FloatBarrier
\Needspace{10\baselineskip}
\section{Dissipation under Fixed Linear--Quadratic Composition}
\label{app:composition-dissipation}

Can a component lose energy through damping elsewhere? A lossless connection
can carry its motion into a damped direction without adding damping.
Theorem~\ref{thm:composition-dissipation} compares the resulting energy loss
with isolation; Corollary~\ref{cor:composition-dissipation-benefit} gives a
condition for strict expected improvement. Component energies, damping,
state space and initial distribution stay fixed; only the connection changes.
We derive the energy identity, establish decay, and then distinguish expected
benefit from improvement for every initial state. All flows are exact
continuous-time flows of the specified linear--quadratic systems.

\subsection{From port interconnection to energy coordinates}
\label{app:dissipation:coordinates}

Stack the physical component states as $x=[x_1;\ldots;x_s]$.
The component state space and count $s$ are fixed across configurations.
Each component has constant matrices $J_i=-J_i^\top$, $R_i\succeq0$,
$Q_i\succ0$ and a compatible coupling-port matrix $B_i$.
For constant quadratic component energies,
$\nabla H_{\mathrm{total}}(x)=Qx$, with
$Q=\operatorname{diag}(Q_1,\ldots,Q_s)\succ0$.
Write $\hat J=\operatorname{diag}(J_i)$,
$\hat R=\operatorname{diag}(R_i)$ and $\hat B=\operatorname{diag}(B_i)$.
In energy coordinates, the corresponding matrices are
\begin{equation}
\begin{aligned}
 J_{E,0}&=Q^{1/2}\hat JQ^{1/2},&
 R_E&=Q^{1/2}\hat RQ^{1/2},\\
 K_\kappa&=-Q^{1/2}\hat B\hat C_\kappa\hat B^\top Q^{1/2},&
 J_{E,\kappa}&=J_{E,0}+K_\kappa.
\end{aligned}
\label{eq:dissipation-normalization}
\end{equation}
Close the external ports in Equation~\eqref{eq:composed-ph}, and let
$\hat C_\kappa$ be the supplied skew interconnection selected by
$\mathcal S_\kappa$. Substituting $x_E=Q^{1/2}x$ gives
\begin{align}
 \dot x_E
 &=Q^{1/2}(\hat J-\hat B\hat C_\kappa\hat B^\top-\hat R)Q^{1/2}x_E
 \nonumber\\
 &=(J_{E,0}+K_\kappa-R_E)x_E=(J_{E,\kappa}-R_E)x_E,
 \label{eq:app-dissipation-normalized}
\end{align}
using the definitions in Equation~\eqref{eq:dissipation-normalization}.
Congruence by the symmetric matrix $Q^{1/2}$ preserves skew symmetry
and positive semidefiniteness, so $J_{E,\kappa}^\top=-J_{E,\kappa}$ and
$R_E \succeq0$. The transformation also preserves the physical energy:
\[
 H_{\mathrm{total}}(x)=\tfrac12x^\top Qx
 =\tfrac12x_E^\top x_E=H_E(x_E).
\]
The initial states satisfy $x_{E,0}=Q^{1/2}x_0$, where $x_0=x(0)$.
Substituting $x_E(t)=E_\kappa(t)x_{E,0}$ into $x(t)=Q^{-1/2}x_E(t)$
gives the physical-coordinate flow
\begin{equation}
 x(t)=Q^{-1/2}E_\kappa(t)Q^{1/2}x_0.
 \label{eq:dissipation-physical-flow}
\end{equation}
Within this unforced quadratic specialization, the numerical transition
$F$ in Equation~\eqref{eq:query-one-step} approximates this flow over a
step $\Delta t$; Algorithm~\ref{alg:cphast_query} assembles it at
step~\queryref{Q03} and applies it at step~\queryref{Q04}.
The energy identities below use the exact flow $E_\kappa$ in energy coordinates.
The matrices $J_{E,0}$ and $R_E$ are block diagonal in the component partition;
$K_\kappa$ has zero diagonal component blocks. Isolation sets
$\hat C_0=K_0=0$. No arbitrary skew matrix is presumed realizable through
fixed ports: the corollary applies to the $K_\kappa$ admitted by
Equation~\eqref{eq:dissipation-normalization}.
All four normalized matrices are in $\mathbb R^{n_x\times n_x}$.
For a common initial distribution with finite second moment
$M_0=\mathbb E[x_{E,0}x_{E,0}^\top]$, the expected energy loss is
\begin{equation}
 \mathcal D_\kappa(T)=\mathbb E\!\left[
 H_E(x_{E,0})-H_E(E_\kappa(T)x_{E,0})\right].
 \label{eq:expected-dissipation}
\end{equation}
The entries of $M_0$ are mean squared coordinates and cross-products;
Gaussianity and independence are not assumed.

\subsection{Energy accounting, strict decay, and the exact comparison}
\label{app:dissipation:general-proof}

For clarity, the exact flow and damping Gramian used below are
\[
 E_\kappa(t)=e^{(J_{E,\kappa}-R_E)t},\qquad
 W_\kappa(T)=\int_0^T E_\kappa(t)^\top R_E E_\kappa(t)\,dt.
\]
The flow tells us where a disturbance travels; the Gramian accumulates how
much damping it encounters. Equation~\eqref{eq:app-expected-gramian} then
averages that loss over the same initial distribution in each configuration.
Strict decay of one configuration and improvement over isolation are
different conclusions.

\begin{proposition}[Energy accounting and strict decay]
\label{prop:composition-dissipation-decay}
Under the fixed, unforced, linear--quadratic assumptions above, for every
$T>0$,
\begin{equation}
 E_\kappa(T)^\top E_\kappa(T)=I-2W_\kappa(T),\qquad
 0\preceq W_\kappa(T)\prec\tfrac12 I.
 \label{eq:dissipation-identity}
\end{equation}
Let $\eta_\kappa(T)=\lambda_{\min}(W_\kappa(T))$.
Then $\eta_\kappa(T)>0$ if and only if no nonzero
$J_{E,\kappa}$-invariant subspace lies in $\ker R_E$.
In that case, for every initial state and integer $\ell\ge0$,
\begin{equation}
 H_E(x_E(\ell T))
 \le[1-2\eta_\kappa(T)]^\ell H_E(x_{E,0}).
 \label{eq:dissipation-interval-decay}
\end{equation}
\end{proposition}

\begin{proof}[Proof of Proposition~\ref{prop:composition-dissipation-decay}
and Theorem~\ref{thm:composition-dissipation}]
Fix a configuration $\kappa$ and a horizon $T>0$. Within the proof, abbreviate
$J_E=J_{E,\kappa}$, $E(t)=E_\kappa(t)$, and $W(T)=W_\kappa(T)$.

For an initial state $v$, the trajectory is $x_E(t)=E(t)v$. Its energy satisfies
\begin{align}
 \frac{d}{dt}H_E(x_E(t))
 &=x_E(t)^\top(J_E-R_E)x_E(t)\label{eq:dissipation-energy-rate}\\
 &=-x_E(t)^\top R_E x_E(t).
 \label{eq:app-dissipation-energy-rate}
\end{align}
The second equality uses skew symmetry: the scalar $a^\top J_Ea$ equals
its transpose, which is $-a^\top J_Ea$, and hence vanishes. Substituting
 the trajectory and integrating yields
\begin{align}
 H_E(v)-H_E(E(T)v)
 &=\int_0^T v^\top
 \compositionfocus{E(t)^\top}\,
 \compositionabove[cporange]{R_E}{fixed damping}\,
 \compositionbelow{E(t)}{flow changed by coupling}v\,dt\label{eq:dissipation-accumulated-loss}\\[4pt]
 &=v^\top W(T)v\nonumber\\
 &=\int_0^T\lVert R_E^{1/2}E(t)v\rVert^2\,dt,
 \label{eq:app-gramian-energy}
\end{align}
where $R_E^{1/2}$ is the symmetric positive semidefinite square root of $R_E$.

Since $H_E(v)=\tfrac12\lVert v\rVert^2$, this equality holds for every $v$
precisely when
\[
 E(T)^\top E(T)=I-2W(T).
\]
Each integrand defining $W(T)$ is positive semidefinite, so $W(T)\succeq0$.
The matrix exponential $E(T)$ is invertible, giving $E(T)^\top E(T)\succ0$
and therefore $0\preceq W(T)\prec\tfrac12I$.

To determine when every nonzero disturbance loses energy, consider a vector
satisfying $v^\top W(T)v=0$. The energy-loss integrand is continuous and
nonnegative. If it were positive at any time, it would have a positive
integral over a neighboring interval. Thus
\[
 \begin{aligned}
 v^\top W(T)v=0
 &\quad\Longleftrightarrow\quad R_E^{1/2}E(t)v=0\\
 &\hspace{35mm}\text{for every }t\in[0,T].
 \end{aligned}
\]
Because $R_E$ and $R_E^{1/2}$ have the same kernel, such a trajectory remains
in $\ker R_E$. Along it, the dynamics reduce to $\dot x_E=J_Ex_E$, so
uniqueness gives $E(t)v=e^{J_Et}v$. Conversely, if
$R_E^{1/2}e^{J_Et}v=0$ throughout the interval, then $e^{J_Et}v$ also solves
the full dynamics and equals $E(t)v$.

We can therefore test for zero loss using the lossless trajectory.
Analyticity implies that $R_E^{1/2}e^{J_Et}v=0$ throughout $[0,T]$ if and
only if every Taylor coefficient $R_E^{1/2}J_E^jv$ vanishes. By the
Cayley--Hamilton theorem, powers with $j\ge n_x$ are linear combinations
of the first $n_x$ powers. Consequently,
\begin{equation}
 \ker W(T)=\bigcap_{j=0}^{n_x-1}\ker(R_E^{1/2}J_E^j).
 \label{eq:app-gramian-kernel}
\end{equation}
Equivalently, $W(T)\succ0$ if and only if
\begin{equation}
 \operatorname{rank}\mathcal O_{R_E}(J_E)=n_x,\qquad
 \mathcal O_{R_E}(J_E):=
 \begin{bmatrix}
 R_E^{1/2}\\R_E^{1/2}J_E\\\vdots\\R_E^{1/2}J_E^{n_x-1}
 \end{bmatrix}.
 \label{eq:app-damping-rank}
\end{equation}
This is the observability form of the classical Kalman rank condition in
\citet[Lemma~3]{achleitner2021hypocoercivity}; their Proposition~1 connects
the absence of undamped modes to hypocoercive decay.

A nonzero vector $v$ in this kernel generates the subspace
\[
 \operatorname{span}\{v,J_Ev,\ldots,J_E^{n_x-1}v\}.
\]
Every vector in the span lies in $\ker R_E$, and Cayley--Hamilton makes
the span invariant under $J_E$. Conversely, a nonzero $J_E$-invariant
subspace contained in $\ker R_E$ supplies a nonzero vector whose lossless
trajectory never leaves that kernel. This proves the invariant-subspace
criterion. The criterion does not depend on the positive horizon:
$W(T)$ is positive definite for one $T>0$ if and only if it is positive
definite for every $T>0$.

Let $\eta=\lambda_{\min}(W(T))$. The energy identity now gives, for every $v$,
\begin{align}
 H_E(E(T)v)
 &=H_E(v)-v^\top W(T)v\nonumber\\
 &\le H_E(v)-\eta\lVert v\rVert^2\nonumber\\
 &=(1-2\eta)H_E(v).
 \label{eq:app-one-interval-decay}
\end{align}
When $\eta>0$, the previously established bounds on $W(T)$ imply
$0<\rho:=1-2\eta<1$. Thus every interval of duration $T$ removes at least
the fraction $1-\rho$ of the energy present at its start. The estimate
holds for every starting state, including the state reached after an
earlier interval. Since the dynamics remain fixed,
\[
 \begin{aligned}
 H_E(x_E((\ell+1)T))
 &=H_E(E(T)x_E(\ell T))\\
 &\le\rho H_E(x_E(\ell T)).
 \end{aligned}
\]
Induction therefore yields
\[
 H_E(x_E(\ell T))\le\rho^\ell H_E(x_{E,0}),\qquad \ell=0,1,2,\ldots.
\]
This proves the interval-decay conclusion. Positive definite instantaneous
damping is unnecessary: lossless transport can make $W(T)$ positive
definite even when $R_E$ is singular.

The same argument gives a bound at every time. Write
\[
 t=\ell T+r,\qquad \ell=\lfloor t/T\rfloor,\qquad 0\le r<T.
\]
Energy is nonincreasing, so
\[
 H_E(x_E(t))\le H_E(x_E(\ell T))
 \le\rho^{\lfloor t/T\rfloor}H_E(x_{E,0}).
\]
For this fixed configuration and $T$, define
$\alpha=-\log(\rho)/T>0$. Then
\[
 \rho^\ell=e^{-\alpha(t-r)}
 \le e^{\alpha T}e^{-\alpha t}=\rho^{-1}e^{-\alpha t},
\]
and hence
\begin{equation}
 H_E(x_E(t))\le\rho^{-1}e^{-\alpha t}H_E(x_{E,0}),\qquad t\ge0.
 \label{eq:app-all-time-energy-decay}
\end{equation}
The prefactor accounts for the incomplete interval; the contraction
estimate does not require energy to decrease at a constant rate within
each interval.

Taking square roots gives
\begin{equation}
 \lVert x_E(t)\rVert
 \le\rho^{-1/2}e^{-\alpha t/2}\lVert x_{E,0}\rVert.
 \label{eq:app-energy-state-decay}
\end{equation}
In physical coordinates, use
\[
 \lambda_{\min}(Q)\lVert x\rVert^2
 \le x^\top Qx\le\lambda_{\max}(Q)\lVert x\rVert^2
\]
to obtain
\begin{equation}
 \lVert x(t)\rVert
 \le\sqrt{\frac{\lambda_{\max}(Q)}{\rho\,\lambda_{\min}(Q)}}\,
 e^{-\alpha t/2}\lVert x_0\rVert.
 \label{eq:app-physical-state-decay}
\end{equation}
These are bounds on the energy and state of a single configuration.
A comparison with isolation requires the corresponding energy losses
in both configurations.

Restore the configuration subscripts and let the initial state be random
with finite second moment $M_0$. Since $W_\kappa(T)$ is fixed, the identity
\[
 x_{E,0}^\top W_\kappa(T)x_{E,0}
 =\operatorname{tr}\bigl(W_\kappa(T)x_{E,0}x_{E,0}^\top\bigr)
\]
places all dependence on the random initial state in its outer product.
Linearity of expectation and trace gives
\begin{align}
 \mathcal D_\kappa(T)
 &=\mathbb E[x_{E,0}^\top W_\kappa(T)x_{E,0}]\nonumber\\
 &=\operatorname{tr}\!\left(W_\kappa(T)\mathbb E[x_{E,0}x_{E,0}^\top]\right)
 \nonumber\\
 &=\operatorname{tr}(W_\kappa(T)M_0).
 \label{eq:app-expected-gramian}
\end{align}
Subtracting the same expression for isolation proves
Equation~\eqref{eq:dissipation-comparison}. In isolation, $J_{E,0}-R_E$,
$E_0(t)$, and $W_0(T)$ are block diagonal. The quadratic form
$x_{E,0}^\top W_0(T)x_{E,0}$ is therefore the sum of the isolated component
losses. Taking its expectation gives their sum under the same component
marginals, even when the component initial states are correlated.
\end{proof}

The initial distribution determines how the comparison weights different
disturbance directions. If $u_i$ are orthonormal eigenvectors of
$W_\kappa(T)-W_0(T)$, with eigenvalues $\lambda_i$, then
\begin{equation}
 \mathcal D_\kappa(T)-\mathcal D_0(T)
 =\sum_{i=1}^{n_x}\lambda_i\,\mathbb E[(u_i^\top x_{E,0})^2].
 \label{eq:app-directional-dissipation-benefit}
\end{equation}
When the Gramian difference has eigenvalues of both signs, changing the
initial distribution can reverse the expected benefit. Its second moment
includes both variation and a systematic initial displacement: if
$m_0=\mathbb E[x_{E,0}]$ and $P_0=\operatorname{Cov}(x_{E,0})$, then
$M_0=P_0+m_0m_0^\top$.

A nonnegative benefit for every deterministic initial state requires
$W_\kappa(T)-W_0(T)\succeq0$; strict benefit for every nonzero initial
state requires positive definiteness. A positive expected benefit does
not imply either matrix condition. Likewise, $W_\kappa(T)\succ0$
establishes decay of the connected configuration without ordering it
relative to isolation.

\subsection{A structural condition for strict expected benefit}
\label{app:dissipation:trace-proof}

We use the following classical matrix-exponential trace inequality and
its equality case \citep{bernstein1988trace,so1992equality}: for a real
square matrix $X$,
\begin{equation}
 \operatorname{tr}(e^{X^\top}e^X)
 \leq\operatorname{tr}(e^{X^\top+X}),
 \label{eq:bernstein-trace}
\end{equation}
with equality if and only if $X$ is normal, meaning
$X^\top X=XX^\top$. We apply this classical bound to the port-assembled
generator.

\begin{proof}[Proof of Corollary~\ref{cor:composition-dissipation-benefit}]
For any skew matrix $J_E$, apply Equation~\eqref{eq:bernstein-trace}
with $X=T(J_E -R_E)$. Since $X^\top+X=-2TR_E$,
\begin{equation}
 \operatorname{tr}\bigl(e^{(J_E -R_E)^\top T}e^{(J_E -R_E)T}\bigr)
 \leq\operatorname{tr}(e^{-2R_E T}).
 \label{eq:app-residual-trace-bound}
\end{equation}
The equality condition has a direct damping interpretation:
\begin{align*}
 (J_E -R_E)^\top(J_E -R_E)&=-J_E^2+J_E R_E -R_E J_E+R_E^2,\\
 (J_E -R_E)(J_E -R_E)^\top&=-J_E^2-J_E R_E +R_E J_E+R_E^2.
\end{align*}
Their difference is $2(J_E R_E -R_E J_E)$. Because $T>0$, $X$ is normal
if and only if $J_E R_E=R_E J_E$.

The assumption $J_{E,0} R_E=R_E J_{E,0}$ therefore makes the isolated flow attain
the upper bound in Equation~\eqref{eq:app-residual-trace-bound}:
\[
 \operatorname{tr}(E_0(T)^\top E_0(T))
 =\operatorname{tr}(e^{-2R_E T}).
\]
The connected flow is bounded above by the same quantity. Since
$M_0=\sigma_0^2I$, the expected residual energy is
\begin{equation}
 \mathbb E H_E(E_\kappa(T)x_{E,0})
 =\frac{\sigma_0^2}{2}
 \operatorname{tr}(E_\kappa(T)^\top E_\kappa(T)).
 \label{eq:app-isotropic-residual}
\end{equation}
The initial expected energy is common to both configurations, hence
\begin{align}
 \mathcal D_\kappa(T)-\mathcal D_0(T)
 &=\frac{\sigma_0^2}{2}\Bigl[
 \compositionbelow{\operatorname{tr}(E_0(T)^\top E_0(T))}{isolated}\nonumber\\[3pt]
 &\hspace{28mm}-\compositionbelow{\operatorname{tr}(E_\kappa(T)^\top E_\kappa(T))}{connected}\Bigr]
 \geq0.
 \label{eq:app-isotropic-gain}
\end{align}
Equality holds exactly when $J_{E,\kappa} R_E=R_E J_{E,\kappa}$. Since
$J_{E,\kappa}=J_{E,0}+K_\kappa$ and $J_{E,0} R_E=R_E J_{E,0}$, this is equivalent to
$K_\kappa R_E=R_E K_\kappa$. Thus a noncommuting connection gives strict
benefit for every $T>0$; a commuting connection gives equality for
every $T>0$.
\end{proof}

The hypothesis $M_0=\sigma_0^2 I$ specifies the second moment, not
necessarily a centered Gaussian distribution. If a covariance is used
instead, it equals this second moment only for zero mean. The commutation
condition on the baseline is essential to this argument: when isolated
components already mix different damping directions, both traces may be
strictly below the common upper bound, which does not order them.
Section~\ref{app:dissipation:counterexample} gives an explicit reversal.

The isotropic second moment in energy coordinates is equivalent to
$\mathbb E[x_0x_0^\top]=\sigma_0^2Q^{-1}$ in physical coordinates.
The condition $J_{E,0}R_E=R_EJ_{E,0}$ means that isolated dynamics preserve
the damping eigenspaces. In a basis where
$R_E=\operatorname{diag}(d_1,\ldots,d_{n_x})$,
$(K_\kappa R_E-R_EK_\kappa)_{ij}=(d_j-d_i)(K_\kappa)_{ij}$;
strict benefit therefore requires coupling different damping rates.
For example, two scalar components with $d_1>d_2\ge0$ and nonzero skew
coupling satisfy the corollary at every positive horizon, as shown next.
The all-time energy and state bounds are
Equations~\eqref{eq:app-all-time-energy-decay}--\eqref{eq:app-physical-state-decay}.

\subsection{Two scalar components: the complete finite-time comparison}
\label{app:dissipation:two-mode}

Consider two scalar energy coordinates, with damping rates
$d_1>d_2\geq0$ and coupling strength $k\in\R$. Set
\begin{equation}
 L_k=\begin{bmatrix}-d_1&-k\\ k&-d_2\end{bmatrix},
 \qquad E_k(t)=e^{L_kt},\qquad
 M_0=\sigma_0^2I_2,
 \label{eq:app-two-mode-generator}
\end{equation}
where $\sigma_0>0$. Here $L_k$ is the continuous generator, while
$E_k(t)$ is its exact flow. Let
$\overline H_k(t)=\mathbb E H_E(E_k(t)x_{E,0})$.
The isolated baseline is $k=0$.

\begin{proposition}[Two-mode expected dissipation]
\label{prop:two-mode-dissipation}
For $d_1>d_2\geq0$, $k\ne0$, and every $t>0$,
$\overline H_k(t)<\overline H_0(t)$. Equivalently, the connected
system has strictly greater expected dissipated energy over $[0,t]$.
\end{proposition}

\begin{proof}
Put $m=(d_1+d_2)/2$ and $\delta=(d_1-d_2)/2>0$. Then
\begin{equation}
 L_k=-mI+B_k,\qquad
 B_k=\begin{bmatrix}-\delta&-k\\ k&\delta\end{bmatrix},
 \qquad B_k^2=(\delta^2-k^2)I.
 \label{eq:app-two-mode-square}
\end{equation}
Separating the even and odd powers in the exponential series gives
\begin{equation}
 E_k(t)=e^{-mt}(c_k(t)I+s_k(t)B_k),
 \label{eq:app-two-mode-flow}
\end{equation}
where
\begin{equation}
\begin{array}{c|c|c}
 \text{regime}&c_k(t)&s_k(t)\\ \hline
 |k|<\delta&\cosh(\beta t)&\sinh(\beta t)/\beta\\
 |k|=\delta&1&t\\
 |k|>\delta&\cos(\omega t)&\sin(\omega t)/\omega
\end{array}
\label{eq:app-two-mode-cs}
\end{equation}
with $\beta=\sqrt{\delta^2-k^2}$ in the first row and
$\omega=\sqrt{k^2-\delta^2}$ in the last. Each row satisfies
\begin{equation}
 c_k(t)^2+(k^2-\delta^2)s_k(t)^2=1.
 \label{eq:app-two-mode-identity}
\end{equation}
Since $\operatorname{tr}(B_k+B_k^\top)=0$ and
$\operatorname{tr}(B_k^\top B_k)=2(\delta^2+k^2)$,
\begin{align}
 \operatorname{tr}(E_k(t)^\top E_k(t))
 &=e^{-2mt}\operatorname{tr}\!\left[
 c_k^2I+c_ks_k(B_k+B_k^\top)+s_k^2B_k^\top B_k\right]
 \nonumber\\
 &=2e^{-2mt}\bigl[c_k^2+(\delta^2+k^2)s_k^2\bigr]
 \nonumber\\
 &=2e^{-2mt}\bigl[1+2\delta^2s_k(t)^2\bigr].
 \label{eq:app-two-mode-trace}
\end{align}
The last equality substitutes
$c_k^2=1-(k^2-\delta^2)s_k^2$ from
Equation~\eqref{eq:app-two-mode-identity}.
Equation~\eqref{eq:app-isotropic-residual} now gives
\begin{equation}
 \overline H_k(t)=\sigma_0^2e^{-2mt}
 \bigl[1+2\delta^2s_k(t)^2\bigr].
 \label{eq:app-two-mode-energy}
\end{equation}
For isolation $s_0(t)=\sinh(\delta t)/\delta$, so
\begin{align}
 \overline H_0(t)
 &=\sigma_0^2e^{-2mt}\bigl[1+2\sinh^2(\delta t)\bigr]
 \nonumber\\
 &=\tfrac{\sigma_0^2}{2}(e^{-2d_1t}+e^{-2d_2t}).
 \label{eq:app-two-mode-isolated}
\end{align}
We compare $s_k(t)^2$ with $s_0(t)^2$ in all three regimes.

If $0<|k|<\delta$, then $0<\beta<\delta$. For fixed $t>0$, the function
$a\mapsto\sinh(at)/a$ is strictly increasing for $a>0$.
Its derivative has numerator $at\cosh(at)-\sinh(at)$; this numerator
vanishes at $a=0$ and has derivative $at^2\sinh(at)>0$ for $a>0$.
Therefore $0<s_k(t)<s_0(t)$.

If $|k|=\delta$, then $s_k(t)=t$. Since
$\sinh r>r$ for $r>0$, $t<\sinh(\delta t)/\delta=s_0(t)$.

If $|k|>\delta$, the inequality $|\sin r|\leq|r|$ gives
$|s_k(t)|\leq t<s_0(t)$. In every case with $k\ne0$,
$s_k(t)^2<s_0(t)^2$, so
\begin{equation}
 \overline H_0(t)-\overline H_k(t)
 =2\sigma_0^2e^{-2mt}
 \bigl[\sinh^2(\delta t)-\delta^2s_k(t)^2\bigr]>0.
 \label{eq:app-two-mode-gain}
\end{equation}
The expected initial energy is the same in both configurations.
Subtracting residual energy from it proves the dissipation claim.
\end{proof}

The strict comparison disappears for $k=0$ or $t=0$.
If $d_1=d_2=d$, then $E_k(t)=e^{-dt}e^{kJ_2t}$ with
$J_2=\left[\begin{smallmatrix}0&-1\\1&0\end{smallmatrix}\right]$;
the second factor is orthogonal, so every trajectory has the same energy
as in isolation. This is the commuting case of the corollary.

For $|k|>\delta$, the horizon
\begin{equation}
 T_* = \frac{\pi}{\sqrt{k^2-\delta^2}}
 \label{eq:app-matched-horizon}
\end{equation}
makes $s_k(T_*)=0$ and $E_k(T_*)=-e^{-mT_*}I$. Thus the strict
gap takes the particularly simple form
\begin{equation}
 \overline H_0(T_*)-\overline H_k(T_*)
 =\frac{\sigma_0^2}{2}
 \bigl(e^{-d_1T_*}-e^{-d_2T_*}\bigr)^2.
 \label{eq:app-matched-gap}
\end{equation}
This special horizon is not needed for the all-horizon result.
It also shows why an expected comparison is different from a statewise
one. For the deterministic initial state $x_{E,0}=(1,0)^\top$, the isolated
residual energy at $T_*$ is $\tfrac12e^{-2d_1T_*}$, whereas the
connected residual energy is $\tfrac12e^{-2mT_*}$.
Because $m<d_1$, coupling dissipates \emph{less} for this initial state.

When $d_2=0$, isolation retains energy in its second coordinate.
For $k\ne0$, no nonzero $kJ_2$-invariant subspace lies in
$\ker\operatorname{diag}(d_1,0)$, so Proposition~\ref{prop:composition-dissipation-decay}
implies decay to zero
for the connected system. When $d_2>0$, both systems decay to zero;
the positive finite-time gap tends to zero as $t\to\infty$.
The proposition compares finite-time energy removal, not a universal
strict gain in total energy dissipated over an infinite horizon.

\subsection{Counterexample when isolated components already mix damping directions}
\label{app:dissipation:counterexample}

The condition $J_{E,0} R_E=R_E J_{E,0}$ in the corollary cannot be dropped.
Consider two identical two-coordinate components $a,b\in\R^2$, already
in energy coordinates, with
\begin{equation}
 J_2=\begin{bmatrix}0&-1\\1&0\end{bmatrix},\qquad
 R_{E,*} = \operatorname{diag}(d_1,d_2),\qquad
 d_1>d_2\geq0.
 \label{eq:app-counterexample-blocks}
\end{equation}
Their common energy is
$H_E(a,b)=\tfrac12(\lVert a\rVert^2+\lVert b\rVert^2)$.
Let $\delta=(d_1-d_2)/2$, $m=(d_1+d_2)/2$, and choose $k>\delta$.
The isolated and added interconnection matrices are
\begin{equation}
 J_{E,0}=\begin{bmatrix}kJ_2&0\\0&kJ_2\end{bmatrix},\quad
 R_E=\begin{bmatrix}R_{E,*}&0\\0&R_{E,*}\end{bmatrix},\quad
 K=\begin{bmatrix}0&kJ_2\\kJ_2&0\end{bmatrix}.
 \label{eq:app-counterexample-assembly}
\end{equation}
Here $K^\top=-K$ and its diagonal component blocks are zero, so
it is a genuine lossless connection between the unchanged components.
It is realizable by the paper's port equation with $Q=I_4$,
$\hat B=I_4$, and $\hat C_\kappa=-K$.
The connected equations are
\begin{align}
 \dot a&=(kJ_2-R_{E,*})a+kJ_2b,\nonumber\\
 \dot b&=(kJ_2-R_{E,*})b+kJ_2a.
 \label{eq:app-counterexample-dynamics}
\end{align}
The cross power is $a^\top kJ_2b+b^\top kJ_2a=0$.
Neither the component energies nor their damping has changed.

\begin{proposition}[Reduced dissipation under lossless coupling]
\label{prop:dissipation-counterexample}
For the preceding assembly, let
$\mathbb E[(a_0,b_0)(a_0,b_0)^\top]=\sigma_0^2I_4$ with
$\sigma_0>0$, where $(a_0,b_0)$ denotes the stacked vector.
At the positive horizon $T_*$ in Equation~\eqref{eq:app-matched-horizon},
the connected system has strictly higher expected residual energy and
strictly lower expected dissipated energy than the isolated components.
\end{proposition}

\begin{proof}
Introduce the sum and difference coordinates
\begin{equation}
 u=\frac{a+b}{\sqrt2},\qquad v=\frac{a-b}{\sqrt2},\qquad
 P=\frac{1}{\sqrt2}\begin{bmatrix}I_2&I_2\\I_2&-I_2\end{bmatrix}.
 \label{eq:app-counterexample-transform}
\end{equation}
Since $P^\top P=I_4$, this transformation preserves both energy and
the isotropic second moment. Adding and subtracting
Equation~\eqref{eq:app-counterexample-dynamics} yields
\begin{equation}
 \dot u=(2kJ_2-R_{E,*})u,\qquad \dot v=-R_{E,*}v.
 \label{eq:app-counterexample-modes}
\end{equation}
Thus the connection doubles mixing in the sum mode and cancels it in
the difference mode. The connected residual energy is the sum of a
two-mode block with strength $2k$ and one with strength $0$.
Isolation has two identical blocks with strength $k$.
Use $s_q(t)$ from Equation~\eqref{eq:app-two-mode-cs} with coupling
argument $q$. At $T_*$, $s_k(T_*)=0$, so
Equation~\eqref{eq:app-two-mode-energy} gives
\begin{align}
 \overline H_{\mathrm{iso}}(T_*)&=2\overline H_k(T_*)
 =2\sigma_0^2e^{-2mT_*},\nonumber\\
 \overline H_{\mathrm{conn}}(T_*)&=\overline H_{2k}(T_*)+\overline H_0(T_*)
 \nonumber\\
 &=2\sigma_0^2e^{-2mT_*}
 \left[1+\delta^2\bigl(s_{2k}(T_*)^2+s_0(T_*)^2\bigr)\right].
 \label{eq:app-counterexample-energies}
\end{align}
Here $\overline H_{\mathrm{iso}}$ and $\overline H_{\mathrm{conn}}$
denote the expected four-coordinate residual energies.
Because $\delta>0$ and $s_0(T_*)=\sinh(\delta T_*)/\delta>0$,
\begin{equation}
 \overline H_{\mathrm{conn}}(T_*)-\overline H_{\mathrm{iso}}(T_*)
 =2\sigma_0^2e^{-2mT_*}\delta^2
 \bigl(s_{2k}(T_*)^2+s_0(T_*)^2\bigr)>0.
 \label{eq:app-counterexample-gap}
\end{equation}
The initial expected energy is common, so the difference in expected
dissipated energy is the negative of this strictly positive quantity.
\end{proof}

In this example $J_{E,0} R_E \ne R_E J_{E,0}$: each isolated component already
transports energy between unequal damping rates. A lossless connection
can undo some of that transport. The example refutes a universal
connected-versus-isolated benefit, while preserving the energy identity,
the decay criterion of Proposition~\ref{prop:composition-dissipation-decay},
and the exact trace comparison of Theorem~\ref{thm:composition-dissipation}.
It makes no claim that the
reversal occurs at every horizon.

\FloatBarrier
\Needspace{10\baselineskip}
\section{State Inference under Fixed Composition}
\label{app:composition-inference}

Can an existing sensor reveal an unmeasured component once the two are
connected? Coupling can carry that component's motion into the measured
signal. Theorem~\ref{thm:composition-inference} quantifies the information
about the initial state, and Corollary~\ref{cor:composition-inference-benefit}
compares connection with isolation. Prior correlations matter: an unmeasured
coordinate may already be partly predictable. We therefore separate gain
over the prior from gain over isolation, and initial-state inference from
propagation to the present. These results use known dynamics and exact
linear flows, not a fitted nonlinear initializer.

\subsection{Sampled observations and the Gaussian posterior}
\label{app:inference:sampled}

Write $J_{E,\kappa}=J_{E,0}+K_\kappa$, where $J_{E,0}$ is the isolated
skew dynamics and $K_\kappa$ the admissible skew connection.
The fixed damping is $R_E\succeq0$, and the exact flow is
$E_\kappa(t)=e^{(J_{E,\kappa}-R_E)t}$; Appendix~\ref{app:dissipation:coordinates}
constructs these matrices from the component ports.

The initial-state prior is
\begin{equation}
 x_{E,0}\sim\mathcal N(m_0,P_0),\qquad P_0\succ0.
 \label{eq:inference-prior}
\end{equation}
Here $m_0\in\mathbb R^{n_x}$ is the mean and
$P_0\in\mathbb R^{n_x\times n_x}$ is the covariance; $P_0^{-1}$ is
the prior precision. The second moment used in the dissipation comparison is
$M_0=P_0+m_0m_0^\top$, equal to $P_0$ only for zero mean.
Initial coordinates may be correlated.
Let $L_h\ge1$ be the number of samples and $d_{\mathrm{obs}}\ge1$ the
number of measured channels. The known sensor matrix
$C_{\mathrm{obs}}\in\mathbb R^{d_{\mathrm{obs}}\times n_x}$ maps energy
coordinates to measurements, not power-port outputs. For
$0\le s_0<\cdots<s_{L_h-1}\le T<\infty$, $T>0$, selected before
observing the data, the unforced specialization of
Equation~\eqref{eq:state-measurement-process} is
\begin{equation}
\begin{aligned}
 \dot x_E(s)&=(J_{E,\kappa}-R_E)x_E(s),\\
 y_{\kappa,r}&=C_{\mathrm{obs}}x_E(s_r)+\epsilon_{\kappa,r}.
\end{aligned}
\label{eq:inference-state-measurement}
\end{equation}
There is no process noise, switching, reset or unknown input.
Compared configurations have the same components, prior, sensor, prescribed
sample times and noise law; their histories are generated under their
respective configurations.

A known prescribed additive input
extends the unforced dynamics to
\begin{equation}
 \dot x_E=(J_{E,\kappa}-R_E)x_E+f_{E,\kappa}(s).
 \label{eq:app-inference-forced-model}
\end{equation}
Here $f_{E,\kappa}$ is deterministic and integrable over the observation
interval. Variation of constants gives
\begin{align}
 x_E(s)&=E_\kappa(s)x_{E,0}+r_\kappa(s),\nonumber\\
 r_\kappa(s)&=\int_0^s E_\kappa(s-v)f_{E,\kappa}(v)\,dv.
 \label{eq:app-inference-known-response}
\end{align}
Thus the known input changes the mean response without changing the
linear map from the initial state. At the prescribed elapsed times
$s_r$, $r=0,\ldots,L_h-1$, the block rows of $G_\kappa$ are
$C_{\mathrm{obs}}E_\kappa(s_r)$, and the corresponding blocks of
$b_\kappa$ are $C_{\mathrm{obs}}r_\kappa(s_r)$. Explicitly,
\begin{equation}
\begin{aligned}
 \boldsymbol y_\kappa&=b_\kappa+G_\kappa x_{E,0}+\epsilon_\kappa,\\
 G_\kappa&=
 \begin{bmatrix}
 C_{\mathrm{obs}}E_\kappa(s_0)\\
 \vdots\\
 C_{\mathrm{obs}}E_\kappa(s_{L_h-1})
 \end{bmatrix},\qquad
 \epsilon_\kappa\sim\mathcal N(0,\Gamma).
\end{aligned}
\label{eq:app-inference-stacked-model}
\end{equation}
Here $\boldsymbol y_\kappa,b_\kappa,\epsilon_\kappa\in\mathbb R^{L_hd_{\mathrm{obs}}}$,
$G_\kappa\in\mathbb R^{L_hd_{\mathrm{obs}}\times n_x}$ and
$\Gamma\in\mathbb R^{L_hd_{\mathrm{obs}}\times L_hd_{\mathrm{obs}}}\succ0$.
The noise is independent of $x_{E,0}$ and $b_\kappa=0$ in the unforced case.
Subtracting $b_\kappa$ gives the model in
Equation~\eqref{eq:inference-sampled-model}. The matrix
$C_{\mathrm{obs}}$ measures energy coordinates; a physical linear sensor
$C_{\mathrm{phys}}x$ has $C_{\mathrm{obs}}=C_{\mathrm{phys}}Q^{-1/2}$.
The prior describes the state at the start of this observed interval,
and the sample model must be the one that generated the observations.

Define the observation information matrix
\begin{equation}
 W_\kappa^{\mathrm{obs}}=G_\kappa^\top\Gamma^{-1}G_\kappa.
 \label{eq:inference-information}
\end{equation}
It measures sensor response relative to noise; $W_\kappa(T)$ instead
measures energy loss.
For a fixed nonzero $c_{\mathrm{tar}}\in\mathbb R^{n_x}$, the target risk is
\begin{equation}
\begin{aligned}
 \operatorname{MSE}_\kappa(c_{\mathrm{tar}})
 &:=\inf_{\widehat z}\mathbb E\!\left[
  (\widehat z(\boldsymbol y_\kappa)-c_{\mathrm{tar}}^\top x_{E,0})^2
 \right]\\
 &=c_{\mathrm{tar}}^\top\Sigma_\kappa c_{\mathrm{tar}},
\end{aligned}
\label{eq:inference-target-risk}
\end{equation}
where the infimum is over square-integrable estimators using these samples.
The expectation includes both initial-state uncertainty and measurement noise.
The conditional mean attains the minimum.

\begin{proposition}[Strict improvement over the prior]
\label{prop:inference-prior-gain}
Under the assumptions of Theorem~\ref{thm:composition-inference},
\begin{equation}
 \operatorname{MSE}_\kappa(c_{\mathrm{tar}})
 <c_{\mathrm{tar}}^\top P_0c_{\mathrm{tar}}
 \quad\Longleftrightarrow\quad G_\kappa P_0c_{\mathrm{tar}}\ne0.
 \label{eq:inference-prior-gain}
\end{equation}
This comparison with the prior does not determine whether connection
improves estimation relative to isolation.
\end{proposition}

\begin{proof}[Proof of Theorem~\ref{thm:composition-inference}
and Proposition~\ref{prop:inference-prior-gain}]
Fix a configuration $\kappa$ and abbreviate
$G=G_\kappa$, $b=b_\kappa$,
$\boldsymbol y=\boldsymbol y_\kappa$, and
$\epsilon=\epsilon_\kappa$ within this proof.
The assumptions are
\[
 x_{E,0}\sim\mathcal N(m_0,P_0),\qquad P_0\succ0,\qquad
 \boldsymbol y=b+Gx_{E,0}+\epsilon,\qquad
 \epsilon\sim\mathcal N(0,\Gamma),\quad \Gamma\succ0,
\]
with $\epsilon$ independent of $x_{E,0}$. The matrices, known response,
and sampling times are fixed rather than selected from the realized
observations. For $v\in\mathbb R^{n_x}$, the quadratic form
$v^\top W_\kappa^{\mathrm{obs}}v=\|\Gamma^{-1/2}G_\kappa v\|^2$
is the squared sensor response relative to noise. The Gaussian likelihood times the prior density has
exponent, up to a term independent of a candidate initial state $x$,
\[
 -\tfrac12(x-m_0)^\top P_0^{-1}(x-m_0)
 -\tfrac12(\boldsymbol y-b-Gx)^\top
                  \Gamma^{-1}(\boldsymbol y-b-Gx).
\]
Set $u=x-m_0$ and $d=\boldsymbol y-b-Gm_0$. Expanding the second
quadratic gives
\begin{equation}
 -\tfrac12u^\top\Bigl(
 \compositionbelow[cppurple]{P_0^{-1}}{\shortstack{prior\\precision}}
 +\compositionbelow{G^\top\Gamma^{-1}G}{\shortstack{information\\from samples}}
 \Bigr)u
 +u^\top G^\top\Gamma^{-1}d+\text{constant}.
 \label{eq:app-inference-square}
\end{equation}
Since $P_0^{-1}\succ0$ and $G^\top\Gamma^{-1}G\succeq0$, the precision
matrix is positive definite even if $G$ is rank deficient. Completing
the square proves that $x_{E,0}\mid\boldsymbol y_\kappa$ is Gaussian with
\begin{align}
 \Sigma_\kappa
   &=(P_0^{-1}+W_\kappa^{\mathrm{obs}})^{-1},\nonumber\\
 m_\kappa
   &=m_0+\Sigma_\kappa G_\kappa^\top\Gamma^{-1}
          (\boldsymbol y_\kappa-b_\kappa-G_\kappa m_0).
 \label{eq:app-inference-posterior-mean}
\end{align}
These are the usual Gaussian-conditioning formulas
\citep{sarkka2013,qian2021}. In particular, the observed values enter the
posterior mean, whereas the posterior covariance depends only on the
specified prior, observation map, and noise covariance.

For a fixed target $c_{\mathrm{tar}}^\top x_{E,0}$, let
$a(\boldsymbol y_\kappa)$ be any square-integrable estimator.
The posterior residual has conditional mean zero, so expanding the
squared error and taking expectations gives
\begin{align}
 &\mathbb E\!\left[
   (a(\boldsymbol y_\kappa)-c_{\mathrm{tar}}^\top x_{E,0})^2
   \right]\nonumber\\
 &\quad=\mathbb E\!\left[
   (a(\boldsymbol y_\kappa)-c_{\mathrm{tar}}^\top m_\kappa)^2
   \right]+c_{\mathrm{tar}}^\top\Sigma_\kappa c_{\mathrm{tar}}.
 \label{eq:app-inference-risk-decomposition}
\end{align}
Both expectations include initial-state and measurement-noise
randomness. Thus the posterior mean of the target attains the minimum
in Equation~\eqref{eq:inference-target-risk}. The proper prior and finite,
positive-definite noise covariance also imply
$\Sigma_\kappa\succ0$, so every nonzero target retains positive
uncertainty after these finite samples.

To characterize strict improvement over the prior, put
\[
 \mathcal B=P_0^{1/2}W_\kappa^{\mathrm{obs}}P_0^{1/2}\succeq0,
 \qquad v=P_0^{1/2}c_{\mathrm{tar}}.
\]
Factoring the posterior precision by $P_0^{-1/2}$ yields
\begin{align}
 c_{\mathrm{tar}}^\top(P_0-\Sigma_\kappa)c_{\mathrm{tar}}
 &=v^\top\bigl[I-(I+\mathcal B)^{-1}\bigr]v\nonumber\\
 &=v^\top\mathcal B(I+\mathcal B)^{-1}v.
 \label{eq:app-inference-prior-reduction}
\end{align}
In an eigenbasis of $\mathcal B$, each coefficient is
$\lambda/(1+\lambda)$ with $\lambda\geq0$. The expression is therefore
nonnegative, and it is positive exactly when $\mathcal Bv\ne0$.
This condition is equivalent to
$W_\kappa^{\mathrm{obs}}P_0c_{\mathrm{tar}}\ne0$.
Moreover,
\[
 \ker(G_\kappa^\top\Gamma^{-1}G_\kappa)=\ker G_\kappa,
\]
because the corresponding quadratic form is
$\|\Gamma^{-1/2}G_\kappa v\|^2$.
Consequently strict prior-risk reduction is equivalent to
$G_\kappa P_0c_{\mathrm{tar}}\ne0$, as asserted in
Equation~\eqref{eq:inference-prior-gain}.

Finally, applying Equation~\eqref{eq:inference-target-risk} to both
configurations under the same prior and target gives
Equation~\eqref{eq:inference-comparison} by subtraction.
The criterion for gain relative to the prior does not establish the
sign of this configuration comparison.
\end{proof}

\subsection{The two-mode benefit and the sampling condition}
\label{app:inference:two-mode}

The two scalar equations in Corollary~\ref{cor:composition-inference-benefit}
have the matrix form
\begin{equation}
\begin{gathered}
 \dot x_E=L_kx_E,\qquad
 L_k=\begin{bmatrix}-d_1&-k\\k&-d_2\end{bmatrix},\\
 C_{\mathrm{obs}}=\begin{bmatrix}1&0\end{bmatrix},\qquad
 P_0=\sigma_0^2I_2,\quad \sigma_0>0.
\end{gathered}
\label{eq:inference-two-mode}
\end{equation}
The flow $E_k(s)=e^{L_ks}$ is given in
Equation~\eqref{eq:app-two-mode-generator}; the unmeasured target is
$e_2=(0,1)^\top$.
For this inference result, any finite $d_1,d_2\geq0$ are allowed;
unequal damping is not required.

\begin{proof}[Proof of Corollary~\ref{cor:composition-inference-benefit}]
Set $P_0=\sigma_0^2I_2$, $\sigma_0>0$, and let the Gaussian sample
noise have the specified covariance $\Gamma\succ0$, independently
of the initial state. Theorem~\ref{thm:composition-inference}
gives the posterior covariance and the target risk for
$c_{\mathrm{tar}}=e_2$. In isolation,
\[
 C_{\mathrm{obs}}E_0(s_r)=[e^{-d_1s_r},0],
\]
so $G_0e_2=0$. Independence of the two initial coordinates then gives
$\operatorname{MSE}_0(e_2)=\sigma_0^2$.
For any $k$, Proposition~\ref{prop:inference-prior-gain} reduces to
$G_ke_2\ne0$. Since $\Sigma_k\succ0$, this proves the two-sided
inequality in Equation~\eqref{eq:inference-two-mode-benefit}.

The scalar inversion also quantifies the benefit. Write
$w_{ij,k}$ for the entries of $W_k^{\mathrm{obs}}$ and set
$\alpha=\sigma_0^{-2}$. Then
\begin{align}
 \iota_k
   &=w_{22,k}-\frac{w_{12,k}^2}{\alpha+w_{11,k}},\nonumber\\
 \operatorname{MSE}_k(e_2)
   &=\frac1{
      \compositionbelow[cppurple]{\alpha}{\shortstack{prior\\precision}}
      \qquad+\qquad\compositionbelow{\iota_k}{\shortstack{additional measurement\\precision}}
      },\nonumber\\[4pt]
 \operatorname{MSE}_0(e_2)-\operatorname{MSE}_k(e_2)
   &=\frac{\iota_k}{\alpha(\alpha+\iota_k)}.
 \label{eq:app-inference-independent-schur}
\end{align}
Here $\iota_k$ is the additional marginal precision for the hidden
coordinate. If the first coordinate were known exactly, the measurement
contribution would instead be $w_{22,k}$; the subtracted term accounts
for the uncertainty in that first coordinate when both starts affect
the same measurements. Positive semidefiniteness gives
$w_{12,k}^2\leq w_{11,k}w_{22,k}$, hence
\begin{equation}
 \iota_k\geq
 \frac{\alpha w_{22,k}}{\alpha+w_{11,k}},\qquad
 w_{22,k}=\|\Gamma^{-1/2}G_ke_2\|^2.
 \label{eq:app-inference-schur-positive}
\end{equation}
Thus $\iota_k>0$ exactly when $G_ke_2\ne0$.
When $G_ke_2=0$, both $w_{22,k}$ and $w_{12,k}$ vanish.
\end{proof}

Nonzero coupling alone does not suffice for arbitrary sample times.
Put $m=(d_1+d_2)/2$, $\delta=(d_1-d_2)/2$, and suppose
$k^2>\delta^2$, with $\omega=\sqrt{k^2-\delta^2}$.
The two-mode exponential in Equation~\eqref{eq:app-two-mode-flow}
gives
\begin{equation}
 C_{\mathrm{obs}}E_k(s)e_2
 =-k e^{-ms}\frac{\sin(\omega s)}{\omega}.
 \label{eq:app-inference-aliasing}
\end{equation}
The same exponential calculation holds regardless of the sign of
$d_1-d_2$. If every sampled $s_r$ is an integer multiple of
$\pi/\omega$, then $G_ke_2=0$: the samples miss the hidden coordinate
even though the continuous system is observable.
Conversely, $C_{\mathrm{obs}}E_k(s)e_2=-ks+O(s^2)$ near zero, so
every nonzero $k$ admits a sufficiently early positive sample time
with a nonzero response. Full column rank of $G_k$ is sufficient but
not necessary for this particular target's risk to decrease. A single
mixed measurement can reduce its uncertainty because the other
initial coordinate already has a finite prior variance.

\subsection{The continuous-observation counterpart}
\label{app:inference:continuous}

An entire noisy observation record has a different noise convention
from finite point samples. After subtracting any known deterministic
input response, let
\begin{equation}
 dY_\kappa^c(s)
 =C_{\mathrm{obs}}E_\kappa(s)x_{E,0}\,ds
   +\Gamma_c^{1/2}\,dB_{\mathrm{obs}}(s),
 \qquad Y_\kappa^c(0)=0.
 \label{eq:app-inference-continuous-model}
\end{equation}
Here $0<T<\infty$, $C_{\mathrm{obs}}$ has $d_{\mathrm{obs}}$ rows,
$\Gamma_c\in\R^{d_{\mathrm{obs}}\times d_{\mathrm{obs}}}$ is a known
positive-definite noise intensity, and $B_{\mathrm{obs}}$ is standard
$d_{\mathrm{obs}}$-dimensional Brownian
motion independent of $x_{E,0}\sim\mathcal N(m_0,P_0)$.
There is no process noise or unknown input. Define
\begin{align}
 W_\kappa^{\mathrm{obs},c}
 &=\int_0^T
 \compositionfocus{E_\kappa(s)^\top C_{\mathrm{obs}}^\top}\,
 \compositionabove[cporange]{\Gamma_c^{-1}}{noise-intensity weighting}\,
 \compositionbelow{C_{\mathrm{obs}}E_\kappa(s)}{continuous sensor response}\,ds,\nonumber\\[4pt]
 \nu_\kappa^c
 &=\int_0^T E_\kappa(s)^\top C_{\mathrm{obs}}^\top
       \Gamma_c^{-1}\,dY_\kappa^c(s).
 \label{eq:app-inference-continuous-statistics}
\end{align}
The integrand in the stochastic integral is deterministic. The first
quantity determines the posterior covariance; the second carries
the realized record into the posterior mean.

\begin{proposition}[Inference from a continuous noisy history]
\label{prop:inference-continuous}
Under the preceding assumptions, the initial state conditional on the
entire record $Y_\kappa^c|_{[0,T]}$ is Gaussian, with
\begin{align}
 \Sigma_\kappa^c
   &=(P_0^{-1}+W_\kappa^{\mathrm{obs},c})^{-1},\nonumber\\
 m_\kappa^c
   &=\Sigma_\kappa^c(P_0^{-1}m_0+\nu_\kappa^c).
 \label{eq:app-inference-continuous-posterior}
\end{align}
The minimum expected squared error for $c_{\mathrm{tar}}^\top x_{E,0}$
is $c_{\mathrm{tar}}^\top\Sigma_\kappa^c c_{\mathrm{tar}}$, with strict
reduction from its prior variance if and only if
$W_\kappa^{\mathrm{obs},c}P_0c_{\mathrm{tar}}\ne0$.
\end{proposition}

\begin{proof}
For a fixed candidate initial state $x$, the whitened observation
$\Gamma_c^{-1/2}Y_\kappa^c$ is standard Brownian motion plus deterministic
drift $\Gamma_c^{-1/2}C_{\mathrm{obs}}E_\kappa(s)x$.
This drift has finite squared integral on $[0,T]$.
The deterministic-drift Brownian likelihood
\citep[Corollary~7.6, Eq.~(7.42)]{sarkka-solin2019} gives
\begin{align}
 \log\mathcal L_\kappa(x;Y_\kappa^c)
 &=\int_0^T
   (\Gamma_c^{-1/2}C_{\mathrm{obs}}E_\kappa(s)x)^\top
       d(\Gamma_c^{-1/2}Y_\kappa^c(s))\nonumber\\
 &\quad-\tfrac12\int_0^T
   \|\Gamma_c^{-1/2}C_{\mathrm{obs}}E_\kappa(s)x\|^2\,ds\nonumber\\
 &=x^\top\nu_\kappa^c
   -\tfrac12x^\top W_\kappa^{\mathrm{obs},c}x.
 \label{eq:app-inference-path-likelihood}
\end{align}
The likelihood is relative to the zero-drift observation law.
The finite drift energy is required for each fixed $x$; no additional
unconditional exponential-moment assumption on the Gaussian prior
is needed here.
Multiplying by the prior density gives
\[
 -\tfrac12x^\top(P_0^{-1}+W_\kappa^{\mathrm{obs},c})x
 +x^\top(P_0^{-1}m_0+\nu_\kappa^c)+\text{constant}.
\]
Completing the square proves
Equation~\eqref{eq:app-inference-continuous-posterior}.
The conditional-mean decomposition in
Equation~\eqref{eq:app-inference-risk-decomposition} applies to
estimators measurable with respect to this record and proves the
optimal risk. Finally, the argument in
Equation~\eqref{eq:app-inference-prior-reduction}, with
$W_\kappa^{\mathrm{obs},c}$ in place of
$W_\kappa^{\mathrm{obs}}$, proves the strict target criterion.
\end{proof}

For the two-mode model, set $C_{\mathrm{obs}}=[1,0]$,
$\Gamma_c=\sigma_y^2>0$, and $P_0=\sigma_0^2I_2$, with
$\sigma_0>0$. Write
$\operatorname{MSE}_k^c(e_2)=e_2^\top\Sigma_k^c e_2$.
The continuous observability matrix is
\begin{equation}
 \begin{bmatrix}C_{\mathrm{obs}}\\C_{\mathrm{obs}}L_k\end{bmatrix}
 =\begin{bmatrix}1&0\\-d_1&-k\end{bmatrix}.
 \label{eq:app-inference-continuous-rank}
\end{equation}
It has full rank exactly when $k\ne0$.
To see directly why this implies a positive-definite observation
Gramian on every positive interval, suppose
$v^\top W_k^{\mathrm{obs},c}v=0$. Continuity and nonnegativity imply
$C_{\mathrm{obs}}E_k(s)v=0$ throughout $[0,T]$.
The value and derivative at zero give $v_1=0$ and
$-d_1v_1-kv_2=0$. If $k\ne0$, then $v=0$, proving
$W_k^{\mathrm{obs},c}\succ0$.
At $k=0$, the entire record depends only on the independent first
coordinate and observation noise. Proposition~\ref{prop:inference-continuous}
therefore yields
\begin{equation}
 0<\operatorname{MSE}_k^c(e_2)
   <\operatorname{MSE}_0^c(e_2)=\sigma_0^2
 \qquad(k\ne0,\ T>0).
 \label{eq:app-inference-continuous-benefit}
\end{equation}
The Schur formulas and positivity lower bound in
Equations~\eqref{eq:app-inference-independent-schur}--%
\eqref{eq:app-inference-schur-positive} also apply with entries of the
continuous Gramian, whose hidden-coordinate diagonal entry is now
\[
 w_{22,k}
 =\sigma_y^{-2}\int_0^T
       (C_{\mathrm{obs}}E_k(s)e_2)^2\,ds.
\]
This is the continuous two-mode statement; finite
samples additionally require the response condition in
Corollary~\ref{cor:composition-inference-benefit}.

The process $Y_\kappa^c$ records an accumulated sensor signal.
An increment over duration $\Delta s$ has noise covariance
$\Gamma_c\Delta s$, and its interval average has covariance
$\Gamma_c/\Delta s$. This is distinct from point measurements with
fixed per-sample noise covariance $\Gamma$. Adding independent point
samples while retaining the original samples cannot increase posterior
risk, but does not by itself approximate a fixed-intensity Brownian
observation. Likewise, full continuous observability does not prevent
the finite-sample failure in Equation~\eqref{eq:app-inference-aliasing}.

\subsection{Configuration comparisons with a correlated prior}
\label{app:inference:correlated}

For a common prior and target, either observation convention gives the
exact comparison
\begin{equation}
 \operatorname{MSE}_0(c_{\mathrm{tar}})
 -\operatorname{MSE}_\kappa(c_{\mathrm{tar}})
 =c_{\mathrm{tar}}^\top(\Sigma_0-\Sigma_\kappa)c_{\mathrm{tar}}.
 \label{eq:app-inference-configuration-risk}
\end{equation}
For the continuous convention, all MSEs and covariances in this
equation carry the superscript $c$. Each configuration is observed
separately under its specified dynamics; proposed future
configurations do not supply additional observations to the actual
system's initializer.

The two-dimensional case shows explicitly why correlation changes the
comparison. Write, locally in this subsection,
\[
 P_0^{-1}=
 \begin{bmatrix}\alpha&\beta\\\beta&\gamma\end{bmatrix}\succ0.
\]
Let $w_{ij,k}$ denote the entries of the observation Gramian for the
coupled system, using either $W_k^{\mathrm{obs}}$ for sampled data or
$W_k^{\mathrm{obs},c}$ for continuous data throughout a comparison.
Observing only coordinate 1 in isolation gives the corresponding
observation Gramian $\operatorname{diag}(w_0,0)$.
Both posterior precision matrices are positive definite.
Their hidden-coordinate marginal precisions are
\begin{align}
 \lambda_k
 &=\gamma+w_{22,k}
   -\frac{(\beta+w_{12,k})^2}{\alpha+w_{11,k}},\nonumber\\
 \lambda_0
 &=\gamma-\frac{\beta^2}{\alpha+w_0}.
 \label{eq:app-inference-correlated-precision}
\end{align}
For completeness, if a centered posterior has precision
$\left[\begin{smallmatrix}a&b\\b&c\end{smallmatrix}\right]$, then
\[
 au^2+2buv+cv^2
 =a\left(u+\frac ba v\right)^2
   +\left(c-\frac{b^2}{a}\right)v^2.
\]
Integrating over the uncertain first coordinate $u$ leaves precision
$c-b^2/a$ for the second coordinate. Thus $c$ is its precision
conditional on knowing the first coordinate exactly; the subtraction
accounts for marginalizing that uncertainty. It is not a separate
negative-information measurement.

Since the MSEs are the reciprocals of the positive marginal precisions,
the necessary and sufficient comparison is
\begin{equation}
 \operatorname{MSE}_k(e_2)<\operatorname{MSE}_0(e_2)
 \quad\Longleftrightarrow\quad
 w_{22,k}>
 \frac{(\beta+w_{12,k})^2}{\alpha+w_{11,k}}
 -\frac{\beta^2}{\alpha+w_0}.
 \label{eq:app-inference-correlated-threshold}
\end{equation}
Equality gives equal MSE; reversing the inequality gives higher MSE
under coupling. The same equivalence holds with superscript $c$ for
continuous records. A simpler sufficient condition is
\begin{equation}
 w_{22,k}>0,\qquad
 \frac{(\beta+w_{12,k})^2}{\alpha+w_{11,k}}
 \leq\frac{\beta^2}{\alpha+w_0}.
 \label{eq:app-inference-correlated-sufficient}
\end{equation}
It is not necessary: an increase in the marginalization correction
can still be outweighed by $w_{22,k}$.

For example, with
$P_0=v\left[\begin{smallmatrix}1&\rho\\\rho&1\end{smallmatrix}\right]$,
$v>0$ and $|\rho|<1$, disconnection gives
\begin{equation}
 \operatorname{MSE}_0(e_2)
 =v-\frac{\rho^2v^2w_0}{1+vw_0}.
 \label{eq:app-inference-correlated-baseline}
\end{equation}
Under the jointly Gaussian prior, the second coordinate can be written
as $\rho$ times the first plus an independent residual of variance
$v(1-\rho^2)$. Observing the first coordinate reduces uncertainty in
the correlated part even without a physical connection.
Consequently positive information about the second coordinate under
coupling must be compared with this already informative baseline,
not merely with its prior variance.

\subsection{An observable coupling with higher target MSE}
\label{app:inference:counterexample}

Take the known two-mode model with
\[
 d_1=1,\quad d_2=0,\quad T=1,\quad \sigma_y^2=1,\qquad
 x_{E,0}\sim\mathcal N\!\left(0,
 \begin{bmatrix}1&1/2\\1/2&1\end{bmatrix}\right).
\]
Use the continuous sensor in
Equation~\eqref{eq:app-inference-continuous-model} with
$C_{\mathrm{obs}}=[1,0]$, no input or process noise, and the same prior
and noise law in both configurations. The prior is positive definite.
For $k=1/2$, put $r=e^{-1}$. The exponential in
Equation~\eqref{eq:app-two-mode-flow} is in its critical case and gives
\begin{equation}
 E_{1/2}(1)=e^{-1/2}
 \begin{bmatrix}1/2&-1/2\\1/2&3/2\end{bmatrix}.
 \label{eq:app-inference-counterexample-flow}
\end{equation}
Here $C_{\mathrm{obs}}^\top C_{\mathrm{obs}}=R_E=\operatorname{diag}(1,0)$
and $\sigma_y^2=1$. The energy identity
in Equation~\eqref{eq:dissipation-identity} therefore evaluates the
observation Gramian exactly:
\begin{equation}
 W_{1/2}^{\mathrm{obs},c}
 =\frac{I-E_{1/2}(1)^\top E_{1/2}(1)}2
 =\begin{bmatrix}
 1/2-r/4&-r/4\\-r/4&1/2-5r/4
 \end{bmatrix}.
 \label{eq:app-inference-counterexample-gramian}
\end{equation}
The prior precision is
$P_0^{-1}=\left[\begin{smallmatrix}4/3&-2/3\\-2/3&4/3\end{smallmatrix}\right]$.
Adding the Gramian gives
\[
 P_0^{-1}+W_{1/2}^{\mathrm{obs},c}
 =\frac1{12}
 \begin{bmatrix}22-3r&-8-3r\\-8-3r&22-15r\end{bmatrix}.
\]
Its determinant is $(35-37r+3r^2)/12>0$, and inversion yields
\begin{equation}
 \operatorname{MSE}_{1/2}^c(e_2)
 =\frac{22-3r}{35-37r+3r^2}.
 \label{eq:app-inference-counterexample-coupled-risk}
\end{equation}
In isolation,
$W_0^{\mathrm{obs},c}=\operatorname{diag}((1-r^2)/2,0)$, since
$\int_0^1e^{-2s}\,ds=(1-r^2)/2$.
Equation~\eqref{eq:app-inference-correlated-baseline} then gives
\begin{equation}
 \operatorname{MSE}_0^c(e_2)
 =\frac{11-3r^2}{12-4r^2}.
 \label{eq:app-inference-counterexample-isolated-risk}
\end{equation}
Subtracting the two exact expressions,
\begin{align}
 &\operatorname{MSE}_{1/2}^c(e_2)
       -\operatorname{MSE}_0^c(e_2)\nonumber\\
 &\quad=
 \frac{9r^4-99r^3-16r^2+371r-121}
 {(35-37r+3r^2)(12-4r^2)}>0.
 \label{eq:app-inference-counterexample-gap}
\end{align}
The denominator is positive. For an analytic sign check of the
numerator, the elementary bounds $8/3<e<11/4$ imply
$4/11<r<3/8$, so
\begin{align*}
 9r^4-99r^3-16r^2+371r-121
 &>-121+371\frac4{11}
       -16\left(\frac38\right)^2-99\left(\frac38\right)^3\\
 &=\frac{36261}{5632}>0.
\end{align*}
Nevertheless the observability matrix in
Equation~\eqref{eq:app-inference-continuous-rank} has determinant
$-1/2\ne0$. The connected system is fully observable, but its optimal
hidden-initial-state MSE at this horizon exceeds the disconnected
value. Both MSEs remain below the prior variance: the coupled Gramian
is positive definite, and the disconnected record informs the target
through the nonzero prior correlation.

The same prior can also favor the opposite admissible coupling.
Changing $k$ to $-1/2$ while holding the original coordinates and prior
fixed preserves the two diagonal Gramian entries and changes the sign
of its off-diagonal entry. In the notation of
Equation~\eqref{eq:app-inference-correlated-precision}, its
marginalization correction and that of isolation are
\[
 \frac{(8-3r)^2}{12(22-3r)}
 \quad\text{and}\quad
 \frac8{3(11-3r^2)},
\]
respectively. The first is smaller, because cross-multiplication gives
\[
 32(22-3r)-(8-3r)^2(11-3r^2)
 =r(432+93r-144r^2+27r^3)>0
 \quad(0<r<1).
\]
Also $w_{22,-1/2}=1/2-5r/4>0$ since $r<3/8$.
The sufficient condition
in Equation~\eqref{eq:app-inference-correlated-sufficient} applies,
and direct inversion gives
\begin{equation}
 \operatorname{MSE}_{-1/2}^c(e_2)
 =\frac{22-3r}{35-29r+3r^2}
 <\operatorname{MSE}_0^c(e_2).
 \label{eq:app-inference-counterexample-negative-coupling}
\end{equation}
This is a physical sign change of the coupling with the prior fixed.
A coordinate relabeling of the second state would also change the
prior correlation. The example establishes neither an ordering for
every horizon nor improvement for every target.

\subsection{Relation to the state at the prediction time}
\label{app:inference:endpoint}

The inference target above is the state at the beginning of the observed
interval. For a physical initial-state target $c_{\mathrm{phys}}^\top x_0$,
use $c_{\mathrm{tar}}=Q^{-1/2}c_{\mathrm{phys}}$.
For Algorithm~\ref{alg:cphast_query}, step~\queryref{Q01}, the relevant history
is that of the actual system. Within this linear specialization,
$\boldsymbol y_{\mathrm{now}}$ stacks the observation rows of $Y_t$.
With the grid and offsets defined in Appendix~\ref{app:method:state-entry},
the correspondence is
\begin{equation}
\begin{gathered}
 s_r=j_r\Delta t,\qquad T=L_{\mathrm{sim}}\Delta t,\\
 x_{E,0}=Q^{1/2}x(\tau_{t-L_{\mathrm{sim}}}).
\end{gathered}
\label{eq:inference-history-time}
\end{equation}
Here $t$ is the discrete query index, $\tau_t$ its physical time, and
$L_{\mathrm{sim}}$ counts the historical integration intervals.

Under known deterministic dynamics and inputs,
Equation~\eqref{eq:app-inference-known-response} gives the endpoint
posterior mean and covariance in energy coordinates as
\[
 E_\kappa(T)m_\kappa+r_\kappa(T),
 \qquad E_\kappa(T)\Sigma_\kappa E_\kappa(T)^\top.
\]
Returning to physical coordinates gives
\begin{equation}
 \Sigma_{\kappa,T}^{\mathrm{phys}}
 =Q^{-1/2}E_\kappa(T)\Sigma_\kappa E_\kappa(T)^\top Q^{-1/2}.
 \label{eq:inference-endpoint-covariance}
\end{equation}
An initial-coordinate risk comparison does not automatically compare
endpoint risks: the propagation maps also change with configuration.
All candidate predictions use the actual recorded history; hypothetical
connections supply no additional observations.

The Gaussian posterior mean is an optimal estimator under the stated
known linear model. The implemented nonlinear initialization routines
need not return it, and these formulas do not establish their achieved
error. Unknown laws, unknown inputs, or process noise require an
observation model that accounts for the resulting uncertainty; the
independent-measurement-noise likelihood cannot be reused without that accounting.

\FloatBarrier
\Needspace{10\baselineskip}
\section{Finite-Step Passivity Defect of the Structure-Preserving Rollout}
\label{app:passivity-defect}

Does a numerical rollout preserve the continuous energy account?
The continuous-time interconnection satisfies the exact power balance
$\dot\Ham=y^\top u-e^\top\Rmat e$, with $e=\nabla\Ham$.
Theorem~\ref{thm:power_preserving} cancels the internal coupling power;
external ports and dissipation supply the remaining terms.
The energy ledger records
$\Ham(x_{t+1})-\Ham(x_t)-(W^{\mathrm{port}}_t-D_t)$, not energy change alone.
The theorem separates its discretization defect from numerical solve error.

\begin{theorem}[Finite-step energy-balance defect]
\label{thm:passivity-defect}
Consider Algorithm~\ref{alg:cphast_latent_step} with additive mechanical
storage $\Ham=\sum_i H_i$, positive-definite component masses $M_i(q_i)$,
positive-semidefinite damping, and skew momentum-port coupling.
Use full-Hamiltonian implicit midpoint for the local conservative step;
for constant mass, Eq.~\eqref{eq:mechanical-conservative-step} is also allowed.
Damping and coupling use the same Hamiltonian mass, evaluated at each
substep's current frozen configuration. Algorithm~\ref{alg:cphast_latent_step}
holds the mapped generalized force fixed over $[t,t+\dt]$.
The same result covers position-dependent forces $\bar{\vec u}(q;c_t)$:
hold the command $c_t$ fixed and evaluate the opening and closing kicks
at $q_t$ and $q_{t+1}$, respectively. In either case, the force is
independent of momentum and each frozen-position kick is an exact
translation. Write the total generalized force and physical input power as
\[
 \bar{\vec u}(q;c_t)=\bar{\vec u}^{\mathrm{loc}}(q;c_t)
                    +\bar{\vec u}^{\mathrm{dom}}(q;c_t),\qquad
 P_{\mathrm{ext}}(x;c_t)
   =\underbrace{\bigl(M(q)^{-1}p\bigr)^\top}_{\text{velocity}}
    \underbrace{\bar{\vec u}(q;c_t)}_{\text{physical force}}.
\]
For a collocated command port $\bar{\vec u}=B_p(q)c_t$, this equals
$\bigl(B_p(q)^\top M(q)^{-1}p\bigr)^\top c_t$.

Assume the masses are uniformly positive definite and the split vector
fields have bounded derivatives through order two on a common neighborhood
containing the exact trajectory, numerical stages, and solver iterates.
Assume $\Ham\in C^3$ has bounded derivatives there, $\Ham$ and
$P(x;c_t)=P_{\mathrm{ext}}(x;c_t)-e^\top\Rmat e$ are Lipschitz in $x$
with constants $L_{\Ham}$ and $L_P$, and
$s\mapsto P(x(s);c_t)$ has bounded second derivative along the exact flow.
No mode or contact switch occurs. Account work and dissipation by
\begin{equation}
\begin{aligned}
W^{\mathrm{port}}_t&=\tfrac{\dt}{2}\bigl(P_{\mathrm{ext}}(x_t;c_t)
                                   +P_{\mathrm{ext}}(x_{t+1};c_t)\bigr),\\
D_t&=\tfrac{\dt}{2}\bigl(e_t^\top\Rmat\,e_t
                         +e_{t+1}^\top\Rmat\,e_{t+1}\bigr)\ge 0 .
\end{aligned}
\end{equation}
Evaluate the force, velocity $v=M(q)^{-1}p$ and $\Rmat$ at their corresponding endpoints.
For a held physical force $u_t$, the work reduces to
$\tfrac{\dt}{2}(v_t+v_{t+1})^\top u_t$; the command-dependent formula also
covers forces that vary with position.
Let $x_{t+1}^{\mathrm{alg}}$ be the endpoint of
Algorithm~\ref{alg:cphast_latent_step} with all implicit and linear equations
solved exactly on the branch continuous from $\dt=0$.
For the returned endpoint $x_{t+1}$, define the full-step solve perturbation
in Euclidean norm by
\[
 \varepsilon_{\mathrm{solve},t}
 :=\lVert x_{t+1}-x_{t+1}^{\mathrm{alg}}\rVert.
\]
For sufficiently small $\dt$, a constant $C$ independent of $\dt$ satisfies
\begin{equation}
\left|\Ham(x_{t+1})-\Ham(x_t)-(W^{\mathrm{port}}_t-D_t)\right|
\le C\dt^3+\left(L_{\Ham}+\tfrac{\dt}{2}L_P\right)
\varepsilon_{\mathrm{solve},t}.
\label{eq:passivity-defect}
\end{equation}
Thus exact solves, or a full-step perturbation of order $\dt^3$, give
the cubic local energy-balance defect for either conservative core.
The constant depends on the fixed component laws, topology, held commands,
and neighborhood bounds, not on step size.

For observer/chart estimates $\hat x_t,\hat x_{t+1}$ with state errors
$\eta_s=\lVert\hat x_s-x_s\rVert\le\epsilon_{\mathrm{obs}}+\epsilon_{\mathrm{chart}}$
in the same neighborhood, the estimated-state ledger satisfies
\begin{equation}
\begin{aligned}
&\left|\Ham(\hat{x}_{t+1})-\Ham(\hat{x}_t)
      -(\widehat W^{\mathrm{port}}_t-\widehat D_t)\right|\\
&\qquad\le C\dt^3+\bigl(L_{\Ham}+\tfrac{\dt}{2}L_P\bigr)
  (\varepsilon_{\mathrm{solve},t}+\eta_t+\eta_{t+1}).
\end{aligned}
\end{equation}
The hatted work and dissipation use the same trapezoidal rule at the
estimated endpoints. With left-endpoint power accounting, the
discretization term is instead $\BigO(\dt^2)$; solve and observation
contributions remain Lipschitz-controlled.
\end{theorem}

\begin{proof}
We establish the local state order of the assembled map, then compare
its energy ledger with the continuous power balance.

\emph{Step 1 (assembled state error).}
Each port kick is an exact translation. At frozen $q$, the Cayley damping
and coupling maps approximate their matrix-exponential subflows to
$\BigO(\tau^3)$ and satisfy $\Phi_{-\tau}=\Phi_\tau^{-1}$ for sufficiently
small $\tau$. The exact-solve implicit-midpoint core is symmetric and
second order for the full Hamiltonian, including its mass derivatives;
constant-mass leapfrog has the same order and symmetry
\citep{hairer2006geometric,strang1968construction}.
Evaluating coefficients at each substep's current configuration makes the
palindromic sequence in Algorithm~\ref{alg:cphast_latent_step} a second-order
splitting of the specified vector fields. Consequently,
\[
 \lVert x_{t+1}-x(t+\dt)\rVert
 \le \underbrace{\lVert x_{t+1}^{\mathrm{alg}}-x(t+\dt)\rVert}
                 _{\le C_{\mathrm{st}}\dt^3}
       +\varepsilon_{\mathrm{solve},t}.
\]
This uses the momentum generator $\hat C(q)M(q)^{-1}$ and does not require
$M(q)$ to commute with $\hat C(q)$. During coupling $q$ is fixed, whereas
the local midpoint equations include $\partial_qM$.

\emph{Step 2 (continuous balance and quadrature).}
Skew coupling cancels internal power, so $\dot\Ham=P$.
Integrating along the exact flow and applying trapezoidal quadrature gives
\[
 \Ham(x(t+\dt))-\Ham(x_t)
 =\tfrac{\dt}{2}\bigl(P(x_t;c_t)+P(x(t+\dt);c_t)\bigr)
   +\BigO(\dt^3).
\]

\emph{Step 3 (returned endpoint).}
Replacing the exact terminal state by $x_{t+1}$ perturbs energy by at most
$L_{\Ham}\lVert x_{t+1}-x(t+\dt)\rVert$ and the terminal power contribution
by at most $\tfrac{\dt}{2}L_P\lVert x_{t+1}-x(t+\dt)\rVert$. Hence
\[
 \left|\Ham(x_{t+1})-\Ham(x_t)-(W^{\mathrm{port}}_t-D_t)\right|
 \le C_P\dt^3+\left(L_{\Ham}+\tfrac{\dt}{2}L_P\right)
       \left(C_{\mathrm{st}}\dt^3+\varepsilon_{\mathrm{solve},t}\right).
\]
Absorbing the bounded step-size factor into $C$ proves Eq.~\eqref{eq:passivity-defect}.
This uses consistency and power quadrature, not canonical symplecticity
of the full coupled, dissipative map.

\emph{Step 4 (observations and accounting rule).}
Perturbing the initial and returned states by $\eta_t$ and $\eta_{t+1}$
adds at most $(L_{\Ham}+\tfrac{\dt}{2}L_P)(\eta_t+\eta_{t+1})$ to the
trapezoidal ledger error, giving the observed-state bound.
Left-endpoint quadrature changes the Step-2 term to $\BigO(\dt^2)$;
its state perturbation is bounded by
$L_{\Ham}(\eta_t+\eta_{t+1})+\dt L_P\eta_t$.
\end{proof}

\paragraph{When the step is passive.}
Discrete passivity additionally requires dissipation to cover the defect:
$D_t\ge C\dt^3+(L_{\Ham}+\tfrac{\dt}{2}L_P)\varepsilon_{\mathrm{solve},t}$
is sufficient for $\Ham(x_{t+1})-\Ham(x_t)\le W_t^{\mathrm{port}}$.
For estimated states, add
$(L_{\Ham}+\tfrac{\dt}{2}L_P)(\eta_t+\eta_{t+1})$ to the threshold and
use $\widehat D_t$. Conservative steps and damping nullspaces need not
satisfy this condition. A bounded-below storage is required to interpret
the energy inequality as passivity.

\paragraph{Empirical validation.}
Table~\ref{tab:c3-validation} tests the constant-mass leapfrog specialization
on an analytically specified, \emph{untrained} harmonic-oscillator pH block.
It reports the measured log--log slope of the one-step residual over a
geometric $\dt$ sweep in double precision. The conservative case isolates
the integration defect; the driven, damped case tests boundary-power quadrature.
The measured slopes resolve the quadratic left-endpoint and cubic trapezoidal
scaling for this realization.

\begin{table}[t]
\centering\small
\caption{\textbf{Finite-step defect scaling (measured).} Log--log slope of the one-step energy-balance residual versus $\dt$ on an untrained harmonic-oscillator pH block with constant mass and a leapfrog core, double precision. Slopes match this specialization of Theorem~\ref{thm:passivity-defect}. The trapezoidal driven slope is the resolved-regime value ($\dt\in[0.02,0.16]$; below $\dt{=}0.02$ the residual reaches the $\sim\!10^{-9}$ numerical floor).}
\label{tab:c3-validation}
\setlength{\tabcolsep}{6pt}
\begin{tabular}{@{}llcc@{}}
\toprule
\textbf{System} & \textbf{Boundary-power rule} & \textbf{Measured slope} & \textbf{Theorem} \\
\midrule
conservative ($u{=}0,\,\Rmat{=}0$) & --- (no boundary terms) & $2.99$ & $\BigO(\dt^3)$ \\
driven $+$ damped & left-endpoint (rectangle) & $1.98$ & $\BigO(\dt^2)$ \\
driven $+$ damped & trapezoidal (implementation) & ${\approx}\,3.0\text{--}3.4$ & $\BigO(\dt^3)$ \\
\bottomrule
\end{tabular}
\end{table}

\paragraph{Electrical midpoint composition.}
The electrical transition in Equation~\eqref{eq:electrical-midpoint-network}
uses explicit midpoint for the additive coupling and approximate implicit
midpoint for the local conservative dynamics. Its energy accounting depends
on the accuracy of both operations.

\begin{proposition}[Electrical energy-balance defect with solver error]
\label{prop:electrical-midpoint-defect}
Fix the component laws, topology, and held inputs over one electrical step.
Use the assembled Hamiltonian in Equation~\eqref{eq:electrical-midpoint-coupling}
and the trapezoidal work and dissipation of
Theorem~\ref{thm:passivity-defect}, evaluated with the electrical boundary
ports and damping. Assume the split vector fields have bounded derivatives
through order two on a common neighborhood containing the exact trajectory,
all split stages, and solver iterates. Assume $\Ham$ and the net boundary
power $P$ are Lipschitz there, with constants $L_{\Ham}$ and $L_P$, and
$s\mapsto P(x(s),u_t)$ has bounded second derivative along the exact flow.
There are no switches within the step.

Let $x_{t+1}^{\mathrm{imp}}$ be the endpoint of the same split scheme with
every local implicit-midpoint equation solved exactly, on its small-step
solution branch, and define the full-step solver perturbation in Euclidean norm by
\[
 \varepsilon_{\mathrm{solve},t}
 :=\lVert x_{t+1}-x_{t+1}^{\mathrm{imp}}\rVert.
\]
For sufficiently small $\Delta t$, a constant $C$ independent of $\Delta t$
satisfies
\begin{equation}
\begin{aligned}
 &\left|\Ham(x_{t+1})-\Ham(x_t)
          -(W_t^{\mathrm{port}}-D_t)\right|\\
 &\qquad\le C\Delta t^3
       +\left(L_{\Ham}+\tfrac{\Delta t}{2}L_P\right)
          \varepsilon_{\mathrm{solve},t}.
\end{aligned}
\label{eq:electrical-midpoint-defect}
\end{equation}
Thus a solver perturbation of order $\Delta t^3$ preserves the third-order
local energy-accounting defect. The constant depends on the fixed component
laws, topology, held input, and neighborhood bounds.
\end{proposition}

\begin{proof}
The input translations are exact. The frozen-charge Cayley damping map,
the exactly solved local implicit midpoint, and the explicit-midpoint
coupling each approximate their respective subflows with local error
$\BigO(\delta^3)$. Their Strang placement and the two fixed substeps therefore
give $\lVert x_{t+1}^{\mathrm{imp}}-x(t+\Delta t)\rVert\le
C_{\mathrm{st}}\Delta t^3$. This order argument does not require the
explicit-midpoint map to be time symmetric or energy preserving.

Internal coupling has zero continuous power, so the exact assembled flow
obeys $\dot\Ham=P$. Integrating this balance and applying the trapezoidal
rule at the exact endpoints incurs at most $C_P\Delta t^3$ error.
Replacing the exact terminal state by the numerical endpoint changes
terminal energy by at most $L_{\Ham}\lVert x_{t+1}-x(t+\Delta t)\rVert$
and terminal boundary accounting by at most
$\tfrac{\Delta t}{2}L_P\lVert x_{t+1}-x(t+\Delta t)\rVert$.
Finally,
\[
 \lVert x_{t+1}-x(t+\Delta t)\rVert
 \le C_{\mathrm{st}}\Delta t^3+\varepsilon_{\mathrm{solve},t}.
\]
Substitution proves Equation~\eqref{eq:electrical-midpoint-defect}.
\end{proof}

The solver term can be bounded from local equation residuals. For a
conservative substep starting at $z$, write its vector field as $f_H$ and
the returned state as $\tilde z$. Its implicit-midpoint residual is
$r=\tilde z-z-\delta f_H((z+\tilde z)/2)$.
If $f_H$ has Lipschitz constant $L_f$ with $\delta L_f/2<1$, comparison
with the exact implicit solution gives a state error of at most
$\lVert r\rVert/(1-\delta L_f/2)$. The Lipschitz constants of subsequent
substeps propagate these local errors to $\varepsilon_{\mathrm{solve},t}$.

The Picard routine in Equation~\eqref{eq:dgu-query-midpoint} starts with
Euler and performs at least one correction. Its first correction is explicit
midpoint; for any of the one to ten corrections, Taylor expansion gives
\[
 \tilde z=z+\delta f_H(z)
       +\tfrac{\delta^2}{2}Df_H(z)f_H(z)+\BigO(\delta^3).
\]
The expansion holds uniformly over this bounded iteration count under the
stated smoothness and small-step assumptions, in exact arithmetic. Hence
finite Picard iteration need not destroy second order. The $10^{-6}$
successive-iterate stopping threshold alone, however, is not a bound on
the implicit-equation residual or a finite-step energy certificate.
Neither the proposition nor this expansion asserts exact energy preservation;
discrete passivity additionally requires dissipation to dominate the defect.

%==============================================================================
% Observer-aware deployment-transfer bound (C-1)
%==============================================================================
\section{Observer-Aware Deployment-Transfer Bound}
\label{app:transfer-bound}

Section~\ref{sec:guarantees} asks whether prediction error can change a
candidate decision. Here we bound the state error that feeds those tests.
Equation~\eqref{eq:c1-mainbound} separates propagated initialization error
from accumulated per-step model mismatch. Its contraction factor must be
established on the operating region; passivity alone does not supply it.

\paragraph{Setup.}
Fix a deployment $\mathcal S$. Let $F_k:\mathcal X_{\mathcal S}\to\mathcal X_{\mathcal S}$ be the true one-step flow over $[t_k,t_{k+1}]$ (step $\dt$) under a fixed input $(u_k)$ and mode schedule, $\widehat F_k:\mathcal Z_{\mathcal S}\to\mathcal Z_{\mathcal S}$ the deployed structure-preserving rollout, and $\Pi_{\mathcal S}:\mathcal X_{\mathcal S}\to\mathcal Z_{\mathcal S}$ an alignment map (physical and learned states may use different charts, coordinates, or dimensions). Let $\Omega_{\mathcal S}\subset\mathcal Z_{\mathcal S}$ be a forward-invariant operating region and $M$ a \emph{fixed} symmetric positive-definite metric on $\Omega_{\mathcal S}$ inducing the norm $\lVert v\rVert_M=(v^\top Mv)^{1/2}$. This $M$ is a Lyapunov metric for the deployed map, which for nonlinear systems is a region-local choice constructed as in the discrete-Lyapunov solve below. Write $e_k=\lVert\Pi_{\mathcal S}x_k-\hat z_k\rVert_M$ and $\Omega^{X}_{\mathcal S}=\Pi_{\mathcal S}^{-1}(\Omega_{\mathcal S})$.

For the C-PHAST deployment under these hypotheses,
$\widehat F_k(z)=F_{\theta,\Delta t}^{(\mathcal S)}(z,u_k)$: the hat distinguishes
the modeled numerical step from the true physical step $F_k$. The generic
numerical map $\Psi_{\dt}$ in the lemma below is this same deployed step when
instantiated with C-PHAST, not a second learned transition.

The bound has two sources: error already present at initialization and mismatch
introduced at each step. We state their recurrence first, then derive the
one-step defect $\delta_k$ in Lemma~\ref{lem:one-step-commutation-defect} from
transported vector-field mismatch and numerical consistency. Here
$M=M_{\mathcal S}$ is fixed for one deployment. Bounds uniform across a family
of deployments require the lemma's family-uniform assumptions; RMS
normalization alone is insufficient.

\begin{theorem}[Observer-aware deployment transfer]\label{thm:transfer-bound}
Assume
\emph{(A1)} incremental contraction, $\lVert\widehat F_k(z)-\widehat F_k(z')\rVert_M\le q_k\lVert z-z'\rVert_M$ on $\Omega_{\mathcal S}$ with $q_k\le q\in(0,1]$;
\emph{(A2)} state-map consistency, $\lVert\Psi_{\dt}(z,u)-\varphi_{\dt}(z,u)\rVert_M\le K_\Psi\dt^3$;
\emph{(A3)} commutation defect: $\delta_k=\sup_{x\in\Omega^{X}_{\mathcal S}}\lVert\Pi_{\mathcal S}F_k(x)-\widehat F_k(\Pi_{\mathcal S}x)\rVert_M$ obeys the bound of Lemma~\ref{lem:one-step-commutation-defect}, $\delta_k\le\dt\,e^{L_f\dt}\bigl(\delta_{\mathrm{loc}}+\lVert K(\mathcal S)\rVert_{N\to M}\,\delta_{\mathrm{edge}}+\delta_{\mathrm{port}}\bigr)+K_\Psi\dt^3$, which is \emph{derived} (not assumed) from a pointwise transported field mismatch (its hypotheses H2--H4) together with (A2). For the edge-explicit microgrid, $\lVert K(\mathcal S)\rVert_{N\to M}=\lVert B_{\mathrm{inc}}(\mathcal S)\rVert_2$ only in the matched coordinates and common RMS metric of Eq.~\eqref{eq:C0-incidence-norm}; with constitutive or coordinate conversions, use $\lVert K(\mathcal S)\rVert_{N\to M}\le C_{\mathrm{inc}}\lVert B_{\mathrm{inc}}(\mathcal S)\rVert_2$;
\emph{(A4)} observer initialization $e_0\le\epsilon_{\mathrm{lift}}$ (see Remark~\ref{rem:lift-source});
\emph{(A5)} a matched mode/contact schedule with both trajectories in $\Omega_{\mathcal S}$.
Then for every horizon $h$,
\begin{equation}
e_h\;\le\;\Bigl(\textstyle\prod_{j=0}^{h-1}q_j\Bigr)e_0+\sum_{k=0}^{h-1}\Bigl(\textstyle\prod_{j=k+1}^{h-1}q_j\Bigr)\delta_k
\;\le\;q^{h}\,\epsilon_{\mathrm{lift}}+S_h(q)\,\bar\delta,
\label{eq:c1-mainbound}
\end{equation}
with $\bar\delta=\max_k\delta_k$ and $S_h(q)=\tfrac{1-q^{h}}{1-q}$ for $q<1$ (and $h$ for $q=1$). If $q<1$ the bound is uniform in $h$: $\limsup_h e_h\le\bar\delta/(1-q)$.
\end{theorem}

\begin{proof}
By (A5), $\Pi_{\mathcal S}x_k\in\Omega_{\mathcal S}$, so the triangle inequality and (A1) give
$e_{k+1}=\lVert\Pi_{\mathcal S}F_k x_k-\widehat F_k\hat z_k\rVert_M
\le\lVert\Pi_{\mathcal S}F_k x_k-\widehat F_k(\Pi_{\mathcal S}x_k)\rVert_M
+\lVert\widehat F_k(\Pi_{\mathcal S}x_k)-\widehat F_k\hat z_k\rVert_M
\le\delta_k+q_k e_k$.
Unrolling the scalar recursion $e_{k+1}\le q_k e_k+\delta_k$ gives the product-and-sum form; $q_j\le q$, $\delta_k\le\bar\delta$, and $\sum_{k=0}^{h-1}q^{h-1-k}=S_h(q)$ give the closed form.
\end{proof}

\subsection{Deriving the one-step mismatch}
\begin{lemma}[One-step commutation defect]
\label{lem:one-step-commutation-defect}
Fix a deployment $\mathcal S$, a step size $\dt>0$, and an admissible input
$u_k\in\mathcal U_{\mathcal S}$ held fixed on the step.  Let
$f_{\mathcal S}$ and $\widehat f_{\mathcal S}$
generate unique flows on $\mathcal X_{\mathcal S}$ and
$\mathcal Z_{\mathcal S}$, respectively.  Write
$\widehat\varphi_t(z;u)=
\varphi_t^{\widehat f_{\mathcal S}}(z;u)$ and set
\[
  F_k(x)=\varphi_{\dt}^{f_{\mathcal S}}(x;u_k),
  \qquad
  \widehat F_k(z)=\Psi_{\dt}(z,u_k).
\]
Let $\Pi_{\mathcal S}:\mathcal X_{\mathcal S}\to
\mathcal Z_{\mathcal S}$ be $C^1$, let
$\Omega_{\mathcal S}\subset\mathcal Z_{\mathcal S}$, and write
$\Omega^X_{\mathcal S}=\Pi_{\mathcal S}^{-1}(\Omega_{\mathcal S})$.
For this deployment let $M_{\mathcal S}\succ0$ be a constant (state-independent)
metric and let
\[
  \lVert v\rVert_{M_{\mathcal S}}
  =(v^\top M_{\mathcal S}v)^{1/2},
  \qquad
  \langle v,w\rangle_{M_{\mathcal S}}=v^\top M_{\mathcal S}w.
\]
Assume the following.
\begin{enumerate}
\item[\emph{(H1)}] \emph{State-map consistency (A2).}  For some
      $K_{\Psi,\mathcal S}\ge0$,
      \[
        \sup_{z\in\Omega_{\mathcal S}}
        \bigl\lVert
          \widehat\varphi_{\dt}(z;u_k)-\Psi_{\dt}(z,u_k)
        \bigr\rVert_{M_{\mathcal S}}
        \le K_{\Psi,\mathcal S}\dt^3.
      \]
\item[\emph{(H2)}] \emph{Pointwise transported-field mismatch.}  For
      $x\in\Omega^X_{\mathcal S}$ define, without requiring an inverse of
      $\Pi_{\mathcal S}$,
      \begin{equation}
        d_{\mathcal S}(x,u)
        :=D\Pi_{\mathcal S}(x)f_{\mathcal S}(x,u)
          -\widehat f_{\mathcal S}(\Pi_{\mathcal S}x,u).
        \label{eq:C0-transported-defect}
      \end{equation}
      Suppose there are defect fields $r_{\mathrm{loc}}$, $r_{\mathrm{edge}}$,
      and $r_{\mathrm{port}}$, an edge-residual metric
      $N_{\mathcal S}\succ0$,
      and a linear deployed interconnection operator
      $K(\mathcal S)$ such that
      \[
      d_{\mathcal S}
        =r_{\mathrm{loc}}+K(\mathcal S)r_{\mathrm{edge}}
          +r_{\mathrm{port}},
      \]
      and nonnegative constants such that, uniformly over the stated
      operating region and admissible inputs,
      \[
      \lVert r_{\mathrm{loc}}\rVert_{M_{\mathcal S}}
        \le\delta_{\mathrm{loc},\mathcal S},\qquad
      \lVert r_{\mathrm{edge}}\rVert_{N_{\mathcal S}}
        \le\delta_{\mathrm{edge},\mathcal S},\qquad
      \lVert r_{\mathrm{port}}\rVert_{M_{\mathcal S}}
        \le\delta_{\mathrm{port},\mathcal S}.
      \]
      Thus, with the induced operator norm,
      \begin{equation}
      \sup_{x\in\Omega^X_{\mathcal S},\,u\in\mathcal U_{\mathcal S}}
      \lVert d_{\mathcal S}(x,u)\rVert_{M_{\mathcal S}}
      \le
      \delta_{\mathrm{vf},\mathcal S}
      :=\delta_{\mathrm{loc},\mathcal S}
       +\lVert K(\mathcal S)\rVert_{N_{\mathcal S}\to M_{\mathcal S}}
          \delta_{\mathrm{edge},\mathcal S}
       +\delta_{\mathrm{port},\mathcal S}.
      \label{eq:C0-vf-defect}
      \end{equation}
      If $\Pi_{\mathcal S}$ is a $C^1$ diffeomorphism onto its image,
      \eqref{eq:C0-transported-defect} is equivalently the $Z$-space field
      $D\Pi_{\mathcal S}(\Pi_{\mathcal S}^{-1}z)
      f_{\mathcal S}(\Pi_{\mathcal S}^{-1}z,u)
      -\widehat f_{\mathcal S}(z,u)$ used in the main-text notation.
\item[\emph{(H3)}] \emph{Incremental bound.}  There is a nonnegative
      $L_{f,\mathcal S}$ such that, for all relevant $z,z'$ and
      $u\in\mathcal U_{\mathcal S}$,
      \begin{equation}
      \bigl\langle z-z',
        \widehat f_{\mathcal S}(z,u)-
        \widehat f_{\mathcal S}(z',u)
      \bigr\rangle_{M_{\mathcal S}}
      \le L_{f,\mathcal S}\lVert z-z'\rVert_{M_{\mathcal S}}^2.
      \label{eq:C0-osl}
      \end{equation}
      An $M_{\mathcal S}$-Lipschitz bound with constant
      $L_{f,\mathcal S}$ is sufficient.  When the field is differentiable,
      a uniform logarithmic-norm bound on a convex neighborhood containing
      the relevant line segments,
      $\mu_{M_{\mathcal S}}(D\widehat f_{\mathcal S})\le
      L_{f,\mathcal S}$, is also sufficient.  A negative available upper
      bound may be relaxed to $L_{f,\mathcal S}=0$ for the estimate below.
\item[\emph{(H4)}] \emph{Within-step invariance.}  For every
      $x_0\in\Omega^X_{\mathcal S}$, both
      $\Pi_{\mathcal S}\varphi_t^{f_{\mathcal S}}(x_0;u_k)$ and
      $\widehat\varphi_t(\Pi_{\mathcal S}x_0;u_k)$ remain in
      $\Omega_{\mathcal S}$ for $0\le t\le\dt$.  In particular, there is no
      unmatched mode or contact event within the step.
\end{enumerate}
Define
\[
  \alpha(L,\dt)=
  \begin{cases}
  (e^{L\dt}-1)/L,&L>0,\\[2pt]
  \dt,&L=0.
  \end{cases}
\]
Then the one-step commutation defect satisfies
\begin{align}
\delta_k
&:=\sup_{x\in\Omega^X_{\mathcal S}}
  \bigl\lVert
    \Pi_{\mathcal S}F_k(x)-
    \widehat F_k(\Pi_{\mathcal S}x)
  \bigr\rVert_{M_{\mathcal S}}
\notag\\
&\le
  \delta_{\mathrm{vf},\mathcal S}
  \alpha(L_{f,\mathcal S},\dt)+K_{\Psi,\mathcal S}\dt^3
\notag\\
&\le
  \dt e^{L_{f,\mathcal S}\dt}
  \left(
    \delta_{\mathrm{loc},\mathcal S}
    +\lVert K(\mathcal S)\rVert_{N_{\mathcal S}\to M_{\mathcal S}}
       \delta_{\mathrm{edge},\mathcal S}
    +\delta_{\mathrm{port},\mathcal S}
  \right)
  +K_{\Psi,\mathcal S}\dt^3.
\label{eq:C0-one-step-bound}
\end{align}
In particular, $\dt e^{L_{f,\mathcal S}\dt}=\dt(1+\BigO(\dt))$ for fixed
$L_{f,\mathcal S}$.

For a family of deployments with $b_{\mathcal S}$ explicit blocks, take the
RMS metric
\begin{equation}
M_{\mathcal S}=\frac{1}{b_{\mathcal S}}
  \operatorname{blockdiag}(M_{\mathcal S,1},\ldots,
                            M_{\mathcal S,b_{\mathcal S}}),
\qquad
0<m_-I\preceq M_{\mathcal S,i}\preceq m_+I,
\label{eq:C0-rms-metric}
\end{equation}
with $m_-,m_+$ independent of $\mathcal S$, and use analogous per-edge and
per-port RMS metrics.  If the block, edge, and port RMS defects are bounded
uniformly by $\bar\delta_{\mathrm{loc}}$,
$\bar\delta_{\mathrm{edge}}$, and $\bar\delta_{\mathrm{port}}$, and if
\begin{equation}
\sup_{\mathcal S}L_{f,\mathcal S}\le\bar L_f,
\quad
\sup_{\mathcal S}K_{\Psi,\mathcal S}\le\bar K_\Psi,
\quad
\sup_{\mathcal S}
\lVert K(\mathcal S)\rVert_{N_{\mathcal S}\to M_{\mathcal S}}
\le\bar K,
\label{eq:C0-uniform-assumptions}
\end{equation}
then
\begin{equation}
  \sup_{\mathcal S}\delta_k
  \le \dt e^{\bar L_f\dt}
  \bigl(\bar\delta_{\mathrm{loc}}
       +\bar K\bar\delta_{\mathrm{edge}}
       +\bar\delta_{\mathrm{port}}\bigr)
       +\bar K_\Psi \dt^3,
\label{eq:C0-size-uniform}
\end{equation}
which is independent of $b_{\mathcal S}$ and of the number of edges or
ports.
\end{lemma}

\begin{proof}
The defect $\delta_k$ compares the exact projected flow $\Pi_{\mathcal S}F_k$ with the numerical map $\widehat F_k=\Psi_{\dt}$. We split it into a \emph{flow-versus-flow} error, controlled by the vector-field mismatch through a one-sided Gr\"onwall estimate, and a \emph{flow-versus-map} error, controlled directly by the state-map consistency (H1); the RMS metric then removes the dependence on the block count.

\emph{Step 1 (transported dynamics).} Fix $x_0\in\Omega^X_{\mathcal S}$ and write
\[
x(t)=\varphi_t^{f_{\mathcal S}}(x_0;u_k),
\qquad
w(t)=\Pi_{\mathcal S}x(t),
\qquad
\widehat z(t)=
\widehat\varphi_t(\Pi_{\mathcal S}x_0;u_k)
\]
for the exact trajectory, its projection, and the reduced flow from the same projected start. The chain rule and the transported-defect definition~\eqref{eq:C0-transported-defect} give
\[
\dot w(t)
=D\Pi_{\mathcal S}(x(t))f_{\mathcal S}(x(t),u_k)
=\widehat f_{\mathcal S}(w(t),u_k)
 +d_{\mathcal S}(x(t),u_k),
\]
so the projected exact flow follows the reduced field \emph{plus} the mismatch $d_{\mathcal S}$.

\emph{Step 2 (Gr\"onwall on the flow-versus-flow error).} Let $e(t)=w(t)-\widehat z(t)$; then $e(0)=0$ and
\[
\dot e(t)=
  \widehat f_{\mathcal S}(w(t),u_k)
  -\widehat f_{\mathcal S}(\widehat z(t),u_k)
  +d_{\mathcal S}(x(t),u_k).
\]
Differentiating the metric norm and applying the incremental bound (H3) to the field difference and the vector-field bound~\eqref{eq:C0-vf-defect} of (H2) to the mismatch, both valid along the step because (H4) keeps $w(t)$ and $\widehat z(t)$ in $\Omega_{\mathcal S}$, gives
\begin{align*}
\frac12\frac{d}{dt}\lVert e(t)\rVert_{M_{\mathcal S}}^2
&=\bigl\langle e(t),
  \widehat f_{\mathcal S}(w(t),u_k)
  -\widehat f_{\mathcal S}(\widehat z(t),u_k)
  \bigr\rangle_{M_{\mathcal S}}
  +\langle e(t),d_{\mathcal S}(x(t),u_k)\rangle_{M_{\mathcal S}}\\
&\le L_{f,\mathcal S}\lVert e(t)\rVert_{M_{\mathcal S}}^2
  +\delta_{\mathrm{vf},\mathcal S}
   \lVert e(t)\rVert_{M_{\mathcal S}}.
\end{align*}
Writing $r(t)=\lVert e(t)\rVert_{M_{\mathcal S}}$ and using the upper Dini derivative $D^+$ where $r=0$, this is
\[
D^+r(t)\le L_{f,\mathcal S}r(t)+
\delta_{\mathrm{vf},\mathcal S},
\qquad r(0)=0,
\]
and Gr\"onwall's comparison inequality yields
\begin{equation}
\lVert e(\dt)\rVert_{M_{\mathcal S}}
\le\delta_{\mathrm{vf},\mathcal S}
  \alpha(L_{f,\mathcal S},\dt).
\label{eq:C0-gronwall}
\end{equation}

\emph{Step 3 (add the flow-versus-map error via A2).} The exact projected flow and the numerical map differ only through the reduced flow $\widehat\varphi_{\dt}$ at the endpoint, so
\begin{align*}
&\Pi_{\mathcal S}F_k(x_0)-
  \Psi_{\dt}(\Pi_{\mathcal S}x_0,u_k)\\
&\quad=
\underbrace{\Pi_{\mathcal S}F_k(x_0)-
  \widehat\varphi_{\dt}(\Pi_{\mathcal S}x_0;u_k)}_{e(\dt),\ \text{Step 2}}
+
\underbrace{\widehat\varphi_{\dt}(\Pi_{\mathcal S}x_0;u_k)-
  \Psi_{\dt}(\Pi_{\mathcal S}x_0,u_k)}_{\le\,K_{\Psi,\mathcal S}\dt^3\ \text{by (H1)}}.
\end{align*}
The first bracket is $e(\dt)$, bounded by~\eqref{eq:C0-gronwall}; the second is exactly the state-map consistency of (H1)/A2, at most $K_{\Psi,\mathcal S}\dt^3$. Taking norms and the supremum over $x_0$ gives the first inequality of~\eqref{eq:C0-one-step-bound}, and the envelope follows from
\[
  \alpha(L,\dt)=\int_0^{\dt} e^{L(\dt-s)}\,ds\le \dt e^{L\dt}
  \qquad(L\ge0).
\]

\emph{Step 4 (size-uniformity via the RMS metric).} For the RMS metric~\eqref{eq:C0-rms-metric}, a stacked defect
$r=(r_1,\ldots,r_{b_{\mathcal S}})$ has
\[
  \lVert r\rVert_{M_{\mathcal S}}^2
  =\frac1{b_{\mathcal S}}
   \sum_{i=1}^{b_{\mathcal S}}
   \lVert r_i\rVert_{M_{\mathcal S,i}}^2,
\]
so a uniform per-block bound is an RMS bound of the \emph{same} magnitude, not a
$\sqrt{b_{\mathcal S}}$ multiple; the edge and port channels are
identical. Substituting the uniform bounds~\eqref{eq:C0-uniform-assumptions} into~\eqref{eq:C0-one-step-bound} gives the size-independent~\eqref{eq:C0-size-uniform}.
\end{proof}

\paragraph{First-order realizations.}
\phantomsection\label{par:first-order-consistency}
If (H1) is replaced by a uniform local state-error bound
$K_{\Psi,1,\mathcal S}\dt^2$, Step~3 of the proof instead gives
\[
 \delta_k\le
 \delta_{\mathrm{vf},\mathcal S}\alpha(L_{f,\mathcal S},\dt)
 +K_{\Psi,1,\mathcal S}\dt^2.
\]
The error recurrence and horizon bound of Theorem~\ref{thm:transfer-bound}
are unchanged when (A2)--(A3) use this local term and all remaining
hypotheses hold. This variant accommodates Euler-coupled transitions;
it does not establish contraction or a numerical constant for a saved fit.

\paragraph{Incidence corollary (edge-explicit node--edge composition).}
Let $B=B_{\mathrm{inc}}(\mathcal S)\in\mathbb R^{n\times m}$ be an
oriented incidence matrix.  In compatible whitened port coordinates, the
two off-diagonal mismatch channels are routed by
\[
  \mathcal K_B
  \begin{bmatrix}r_N\\r_E\end{bmatrix}
  =
  \begin{bmatrix}B r_E\\-B^\top r_N\end{bmatrix},
  \qquad
  \mathcal K_B=
  \begin{bmatrix}0&B\\-B^\top&0\end{bmatrix}.
\]
With the same total-block RMS metric $N=M=(n+m)^{-1}I$ on the residual
and output stacks, the scalar normalization cancels in the induced norm and
\begin{equation}
\lVert\mathcal K_B\rVert_{N\to M}^2
=\lambda_{\max}(\mathcal K_B^\top\mathcal K_B)
=\max\!\left\{
  \lambda_{\max}(BB^\top),
  \lambda_{\max}(B^\top B)
\right\}
=\lVert B\rVert_2^2.
\label{eq:C0-incidence-norm}
\end{equation}
The same identity holds for $B\otimes I_d$; here the concatenated
$r_N,r_E$ vector is the RMS edge-channel defect appearing in (H2).
For linear capacitor and inductor laws, residuals measured before the
constitutive conversions are routed by
\begin{align*}
\mathcal K_{B,C,L}
&=\begin{bmatrix}
0&B L_E^{-1}\\-B^\top C_N^{-1}&0
\end{bmatrix},\\
\lVert\mathcal K_{B,C,L}\rVert_{N\to M}
&\le\lVert B\rVert_2
\max\!\left\{\lVert L_E^{-1}\rVert_2,
               \lVert C_N^{-1}\rVert_2\right\}.
\end{align*}
For general positive-definite metrics the norm is
\[
 \lVert K(\mathcal S)\rVert_{N\to M}
 =\lVert M^{1/2}K(\mathcal S)N^{-1/2}\rVert_2.
\]
Constitutive and coordinate conversions contribute their induced-norm
factors, collected in $C_{\mathrm{inc}}$. For nonlinear storage, measure
residuals in effort coordinates or bound the constitutive derivatives on
the operating region; constant capacitance inverses do not describe a
general learned Hamiltonian. Size-uniform conclusions require these factors
to be uniformly bounded across deployments.
For an unweighted simple undirected graph of maximum degree $d_{\max}$,
$BB^\top$ is its graph Laplacian and
$\lVert B\rVert_2\le\sqrt{2d_{\max}}$; hence
$\lVert K(\mathcal S)\rVert_{N\to M}
\le C_{\mathrm{inc}}\lVert B\rVert_2
\le C_{\mathrm{inc}}\sqrt{2d_{\max}}$.
In the matched coordinates with the common RMS metric above,
$C_{\mathrm{inc}}=1$, so
\eqref{eq:C0-one-step-bound} contains the microgrid term
$\lVert B_{\mathrm{inc}}(\mathcal S)\rVert_2
\delta_{\mathrm{edge},\mathcal S}$ to the first power.  A Laplacian power
$B\operatorname{diag}(\cdot)B^\top$ would arise only after eliminating the
explicit edge state and is not the operator considered here.

\subsection{Initialization and repeated measurements}
\begin{remark}[Source of the lift error]\label{rem:lift-source}
The initialization $\epsilon_{\mathrm{lift}}$ (A4) is a hypothesis of the deterministic bound, supplied by the deployed observer; we keep Theorem~\ref{thm:transfer-bound} deterministic and source $\epsilon_{\mathrm{lift}}$ at the observer layer rather than folding the observer's stochastics into the transfer bound. For a bounded-error (set-membership) observer, or under a declared bounded-noise assumption, $\epsilon_{\mathrm{lift}}$ is a genuine deterministic bound. For a linear-Gaussian observer it is not: Gaussian errors have unbounded support, so a covariance gives no almost-sure finite bound. Instead, if the zero-bias initialization error $\Pi_{\mathcal S}x_0-\hat z_0$ is Gaussian with stationary Kalman covariance $P^\ast$ (the solution of the observer's algebraic Riccati equation), then, for its vector dimension $d=\dim(\Pi_{\mathcal S}x_0-\hat z_0)$,
\[
  e_0\le r(\alpha):=\sqrt{\chi^2_{d,\,1-\alpha}\,\lambda_{\max}\!\bigl(M^{1/2}P^\ast M^{1/2}\bigr)}
  \quad\text{with probability}\ \ge 1-\alpha .
\]
Note that $r(\alpha)$ scales as a standard deviation $\sqrt{\lambda_{\max}(P^\ast)}$, not as the covariance $P^\ast$ itself: in the scalar random-walk model with identity observation, $P^\ast=\sqrt{Q_\theta R}+\BigO(Q_\theta)$ (process noise $Q_\theta$, observation noise $R$), so the radius is $(Q_\theta R)^{1/4}$, whereas the general linear case solves a matrix Riccati equation with no universal square-root form. Under repeated q-only refresh the single-step bound does not simply carry over: the faithful object is a stochastic recursion $e_{k+1}\le q_k e_k+\delta_k+\nu_k$ with $\nu_k$ the stepwise reset error, and its bounded-in-probability analysis is Theorem~\ref{thm:prob-transfer} below. Theorem~\ref{thm:transfer-bound} is thus the deterministic transfer bound with an assumed initialization, and Theorem~\ref{thm:prob-transfer} its probabilistic instantiation for a refreshing Gaussian observer.
\end{remark}

\begin{theorem}[Probabilistic deployment transfer under refreshed observation]
\label{thm:prob-transfer}
Assume the hypotheses of Theorem~\ref{thm:transfer-bound} with $q_k\le q\in(0,1)$ and $\delta_k\le\bar\delta$, and replace the fixed initialization (A4) by a \emph{refreshed}-observation recursion
\begin{equation}
  e_{k+1}\le q_k e_k+\delta_k+\nu_k,\qquad e_0=\nu_{-1},
  \label{eq:prob-recursion}
\end{equation}
in which each step injects a stochastic reset error $\nu_k=\lVert\xi_k\rVert_{M}$ (the observer correction, gain included, mapped into the state metric) obeying the individual tail bound
\[
  \Pr\bigl[\nu_k>r(\alpha')\bigr]\le\alpha',
  \qquad
  r(\alpha')=\sqrt{\chi^2_{d,\,1-\alpha'}\,\lambda_{\max}\!\bigl(M^{1/2}\Sigma M^{1/2}\bigr)},
\]
for $k=-1,0,\dots,h-1$, where $\xi_k\sim\mathcal N(0,\Sigma)$ with zero bias and $d=\dim\xi_k$. Here $\Sigma$ describes the injected error; it is not generally the observer's stationary posterior covariance. Then for every $\alpha\in(0,1)$ and horizon $h$, with $\alpha'=\alpha/(h+1)$,
\begin{equation}
  \Pr\!\left[\ \max_{0\le j\le h}e_j\ \le\ S_h(q)\,\bar\delta+r\!\bigl(\tfrac{\alpha}{h+1}\bigr)\,S_{h+1}(q)\ \right]\ \ge\ 1-\alpha.
  \label{eq:prob-transfer}
\end{equation}
For an infinite trajectory, assume the same recursion and marginal tail bound
hold for every $k\ge-1$. Choose $\alpha_j>0$ with
$\sum_{j=0}^{\infty}\alpha_j\le\alpha$, assigning $\alpha_0$ to the initial
error $\nu_{-1}$ and $\alpha_j$ to $\nu_{j-1}$ for $j\ge1$. With probability
at least $1-\alpha$, simultaneously for every $k\ge0$,
\begin{equation}
 e_k\le S_k(q)\bar\delta+
       \sum_{j=0}^{k}q^{k-j}r(\alpha_j)
 \le S_k(q)\bar\delta+R_kS_{k+1}(q),
 \qquad R_k:=\max_{0\le j\le k}r(\alpha_j).
 \label{eq:prob-transfer-infinite}
\end{equation}
If $\alpha_j$ is nonincreasing, $R_k=r(\alpha_k)$. No temporal independence
is required for these bounds. The envelope holds simultaneously over time,
but need not have a finite, time-independent upper bound.
\end{theorem}

\begin{proof}
By the union (Boole) bound over the $h+1$ events $\{\nu_k>r(\alpha')\}$, $k=-1,\dots,h-1$,
\[
  \Pr\!\bigl[\exists\,k:\ \nu_k>r(\alpha')\bigr]\le(h+1)\alpha'=\alpha.
\]
On the complementary event every $\nu_k\le r(\alpha')$. Unrolling~\eqref{eq:prob-recursion} with $q_j\le q$, $\delta_j\le\bar\delta$, and $e_0\le r(\alpha')$ gives, for each $j\le h$,
\[
  e_j\ \le\ q^{j}e_0+\sum_{i=0}^{j-1}q^{\,j-1-i}\bigl(\delta_i+\nu_i\bigr)
  \ \le\ S_j(q)\,\bar\delta+r(\alpha')\Bigl(q^{j}+\textstyle\sum_{i=0}^{j-1}q^{\,j-1-i}\Bigr).
\]
Since $q^{j}+S_j(q)=q^{j}+\tfrac{1-q^{j}}{1-q}=\tfrac{1-q^{j+1}}{1-q}=S_{j+1}(q)$ and $S_j,S_{j+1}$ are nondecreasing in $j$, each $e_j\le S_h(q)\bar\delta+r(\alpha')S_{h+1}(q)$; the maximum over $j\le h$ obeys the same bound, which is~\eqref{eq:prob-transfer}.
For the infinite-horizon statement, the countable union bound gives
\[
 \Pr\!\left[\exists j\ge0:\nu_{j-1}>r(\alpha_j)\right]
 \le\sum_{j\ge0}\alpha_j\le\alpha.
\]
On its complement, unrolling the recursion includes the initial contribution
$q^kr(\alpha_0)$ and the refresh contributions
$\sum_{j=1}^{k}q^{k-j}r(\alpha_j)$. Adding the deterministic defect sum gives
the first bound in~\eqref{eq:prob-transfer-infinite}; replacing each radius by
$R_k$ gives the second. The marginal Gaussian assumption alone does not imply
an almost-sure unbounded supremum: setting $\xi_k=\xi$ for a single Gaussian
draw is a counterexample. Such a conclusion would require an additional
dependence assumption and is not used here.
\end{proof}

\begin{remark}[Tighter constant under independent refreshes]
\label{rem:prob-transfer-concentration}
If the $\xi_k$ are independent, $\nu_k=\lVert\xi_k\rVert_M$ is sub-Gaussian about its mean $\mu=\mathbb E\lVert\xi_0\rVert_M$ with variance proxy $\sigma_M^2=\lambda_{\max}(M^{1/2}\Sigma M^{1/2})$, because $\lVert\cdot\rVert_M$ is $1$-Lipschitz in the $M$-metric and $M^{1/2}\xi_k$ is Gaussian (Gaussian concentration). The geometric sum $W_h=\sum_{i=0}^{h-1}q^{\,h-1-i}\nu_i$ then concentrates,
\[
  \Pr\!\bigl[W_h>\mu\,S_h(q)+\sigma_M\sqrt{2\,T_h\,\log(1/\alpha)}\bigr]\le\alpha,
  \qquad T_h=\tfrac{1-q^{2h}}{1-q^{2}},
\]
for a fixed endpoint $h$; the deterministic $S_h(q)\bar\delta$ and $q^h e_0$ terms are unchanged. This endpoint statement does not itself bound the maximum over time.

If initialization also has $e_0=\|\xi_{-1}\|_M$, with
$\xi_{-1},\ldots,\xi_{h-1}$ independent and identically distributed, a simultaneous version is
\[
 \Pr\!\left[\max_{0\le j\le h}e_j\le
 S_h(q)\bar\delta+\mu S_{h+1}(q)
 +\sigma_M\sqrt{2T_{h+1}}
 \left(\sqrt{\log(h+1)}+\sqrt{\log(1/\alpha)}\right)\right]\ge1-\alpha.
\]
Indeed, the centered weighted sums through each endpoint have variance proxy
at most $\sigma_M^2T_{h+1}$, so their expected maximum is at most
$\sigma_M\sqrt{2T_{h+1}\log(h+1)}$. Their maximum is itself
$\sigma_M\sqrt{T_{h+1}}$-Lipschitz in the stacked standard Gaussian variables;
Gaussian concentration supplies the second deviation term. Simultaneous
coverage thus retains a horizon-dependent term even under independence.
\end{remark}

\paragraph{Empirical grounding of the probabilistic transfer bound.}
We evaluate Theorem~\ref{thm:prob-transfer} on the affine damped oscillator with
$k=2$, $d=3$, and step size $0.05$. The numerical metric used for this coverage
study is distinct from the exact witness in
Remark~\ref{rem:certified-linear-contraction}; both use the same reported
contraction factor. A stationary-gain, q-only Kalman
observer uses $Q_\theta=10^{-6}I$ and $R=I$. Writing its gain as $K$ and
position-observation matrix as $C$, the signed error evolves through
\[
 A_e=(I-KC)A,\qquad
 \Sigma=(I-KC)Q_\theta(I-KC)^\top+KRK^\top.
\]
The implementation checks $\|A_e\|_M\le q$ before applying the recursion.
Initialization is an independent draw from $\mathcal N(0,\Sigma)$, as are
the subsequent injections; it is not drawn from the stationary posterior
covariance. We use $N=3000$ independent rollouts of horizon $h=200$.
The table reports coverage of
$\max_{0\leq j\leq h}e_j$ and the ratio of the bound to its empirical
$(1-\alpha)$-quantile.  The \ref{rem:prob-transfer-concentration}-max columns use the simultaneous-max extension
of Remark~\ref{rem:prob-transfer-concentration}, including both its
$\sqrt{\log(h+1)}$ and $\sqrt{\log(1/\alpha)}$ terms. Every measured coverage was one,
above the required Monte-Carlo lower band, but this is an empirical check and
not a certificate.  The envelope in Theorem~\ref{thm:prob-transfer} is conservative: its ratio is
$17$--$18\times$ on the oscillator.  Independent-refresh concentration is tighter,
reducing this range to $6$--$7\times$, while retaining
the same measured coverage; neither result supports a claim of tightness.

\begin{center}
\setlength{\tabcolsep}{4pt}
\begin{tabular}{@{}lrrrrrr@{}}
\toprule
Deployment & $q$ & $\alpha$ & \ref{thm:prob-transfer} cov. & \ref{thm:prob-transfer} ratio & \ref{rem:prob-transfer-concentration}-max cov. & \ref{rem:prob-transfer-concentration}-max ratio \\
\midrule
damped oscillator, $d_{\rm base}=3$
  & 0.977848100 & 0.10 & 1.000 & $18.35\times$ & 1.000 & $7.10\times$ \\
  &             & 0.05 & 1.000 & $17.84\times$ & 1.000 & $6.75\times$ \\
  &             & 0.01 & 1.000 & $16.99\times$ & 1.000 & $6.12\times$ \\
\bottomrule
\end{tabular}
\end{center}

\subsection{Establishing the constants}
\paragraph{The contraction factor is verified, not structural.}
(A1) does \emph{not} follow from passivity or symplecticity: preserving a
two-form does not imply contraction in a positive-definite norm. For the
specific conservative linear oscillator, the step has spectral radius one,
precluding $q<1$ in any fixed metric. The damped linear deployments admit
the certificates in Remark~\ref{rem:certified-linear-contraction}.
For the nonlinear pendulum, the reported $0.987$--$0.999$ values are
\emph{equilibrium-Jacobian} norms in metrics constructed from a discrete
Lyapunov equation. They do not certify contraction throughout the operating
region; that requires a common-metric supremum over the region.

The size-uniform result in Lemma~\ref{lem:one-step-commutation-defect} uses
the deployment-normalized RMS metric $M_{\mathcal S}$: uniform per-block
error is $\BigO(1)$ there but $\BigO(\sqrt{b_{\mathcal S}})$ in the stacked
Euclidean norm. For edge-explicit microgrids, incidence enters once in each
node--edge coupling block, giving $\|B_{\mathrm{inc}}\|$ rather than the
Laplacian obtained by eliminating line dynamics. Both this structural scaling
and the numerical consistency constant remain subject to the lemma's
uniformity assumptions; a strongly configuration-dependent, nonseparable
mass lies outside the separable leapfrog constants below.

\begin{remark}[Exact contraction certificates for the linear oscillators]
\label{rem:certified-linear-contraction}
For the identity-mass oscillator $\dot q=p$, $\dot p=-kq-dp$, the
Cayley--leapfrog step in Appendix~\ref{app:method-realizations} is linear,
with exact matrix
\[
 A(h;k,d)=\begin{pmatrix}a&hr\\br&ar^2\end{pmatrix},\qquad
 a=1-\frac{kh^2}{2},\quad b=-kh+\frac{k^2h^3}{4},\quad
 r=\frac{1-dh/4}{1+dh/4}.
\]
Here $h$ is one full integration step; the two damping stages each have
duration $h/2$. For $h=0.05$, $k=2$, and the damping coefficients below,
all matrix entries are rational. For each listed $q_{\rm cert}$, we solve
$q_{\rm cert}^2P-A^\top PA=I$ in exact arithmetic and set
$M=20P/\operatorname{tr}P$. Positivity of the leading principal minors
verifies $I\prec M\prec20I$ and
\[
 q_{\rm cert}^2M-A^\top MA\succeq\underline\lambda_C I\succ0.
\]
Exact upper and lower eigenvalue bounds similarly certify the displayed
condition-number bounds. The same witnesses and margins also pass with
the materialized binary64 values of $h,k,d$ treated as exact coefficients;
native forecast calls agree with the analytic map to rounding precision.
Thus coefficient extraction is part of the certificate, not an unchecked
automatic-differentiation step.

\begin{center}
\setlength{\tabcolsep}{8pt}
\begin{tabular}{@{}rrrr@{}}
\toprule
$d$ & $q_{\rm cert}$ & $\operatorname{cond}(M)\leq$ & $\underline\lambda_C$ \\
\midrule
0.1 & 0.998751560550 & 2.025 & 0.02191703 \\
0.3 & 0.996264009963 & 2.080 & 0.06473047 \\
1.0 & 0.987654320988 & 2.730 & 0.18873362 \\
3.0 & 0.977848100000 & 12.489 & 0.25223598 \\
\bottomrule
\end{tabular}
\end{center}

Since $\widehat F(z)-\widehat F(z')=A(z-z')$, these inequalities establish
$\|\widehat F(z)-\widehat F(z')\|_M\le q_{\rm cert}\|z-z'\|_M$
globally, discharging (A1) for these analytic deployments. They certify
the mathematical split map, not state-dependent floating-point roundoff.
For the conservative oscillator with $k=1$, $h=0.05$, $\rho(A)=1$;
no $q<1$ is possible because contraction would imply $\rho(A)\le q$.
Neither trained modules nor a regional nonlinear-pendulum contraction
claim is included in this certificate.
\end{remark}

\begin{remark}[Certified state-consistency constants]
\label{rem:certified-KPsi}
For identity mass on $\Omega=[-1,1]^2$ and $0<h\le h_0=0.16$, outward-rounded interval evaluation certifies the Euclidean state-map constants $K_\Psi=0.197$ for $\dot q=p,\ \dot p=-q$ and $0.240$ for $\dot q=p,\ \dot p=-\sin q$, both undamped.
For the separate damped instance $\dot p=-0.7q-0.35p$, the Cayley--leapfrog map has $K_\Psi=0.187$. To obtain this constant, first replace each damping half-step by $t=1-dh/2+d^2h^2/8$: the interval Taylor-remainder enclosure is $0.184h^3$. The exact Cayley multiplier satisfies
\[
 r-t=-\frac{d^3h^3}{32(1+dh/4)}.
\]
On the stated box, changing both half-steps from $t$ to $r$ adds at most $c_qh^3$ and $c_ph^3$ in the two coordinates, with $c_q=d^3h_0/32=0.000214375$ and $c_p=d^3(kh_0+2)/32=0.00282975$. Thus $\sqrt{c_q^2+c_p^2}<0.002838$ and $0.184+0.002838<0.187$. These constants are specific to the three stated vector fields, not to the $k=2$ contraction examples or a gravity-scaled pendulum. Configuration-dependent mass and trained modules are not covered.

\emph{Metric reconciliation.} These $K_\Psi$ are certified in the Euclidean metric of their analytic instances ($M=I_2$), whereas (A2) uses the deployment metric $M_{\mathcal S}$; the conversion is $K_{\Psi,M_{\mathcal S}}\le\sqrt{\lambda_{\max}(M_{\mathcal S})}\,K_{\Psi,2}$. Likewise, Theorem~\ref{thm:transfer-bound} bounds the state error in $M_{\mathcal S}$ while the readout constants of Lemma~\ref{lem:certified-readout-constants} use a reliability metric $M_{\mathrm{rel}}$; composing them carries the factor $c_{M_{\mathrm{rel}}\leftarrow M_{\mathcal S}}=\sqrt{\lambda_{\max}(M_{\mathcal S}^{-1/2}M_{\mathrm{rel}}M_{\mathcal S}^{-1/2})}$, so the per-channel bound of Proposition~\ref{prop:channel-reliability} reads $\lvert\hat r-r\rvert\le L_m^{x}\,c_{M_{\mathrm{rel}}\leftarrow M_{\mathcal S}}\,\beta_k+\epsilon_m^{\mathrm{map}}$. Choosing $M_{\mathrm{rel}}=M_{\mathcal S}$ removes only the readout conversion. The Euclidean consistency factor remains unless the constant is certified directly in the deployment metric or that factor also equals one.
\end{remark}

%==============================================================================
% Typed-consequence decision reliability (C-2)
%==============================================================================
\section{Decision Reliability Under Prediction Error}
\label{app:decision-reliability}

An underestimated current can hide an overload; an underestimated cost can
make the wrong connection look preferable. We derive bounds on currents and
costs from the state-error bound of Theorem~\ref{thm:transfer-bound}, then use
them to check feasibility and compare choices. This gives the two tests in
Eq.~\eqref{eq:decision-certificate-main}. Appendix~\ref{app:end-to-end-certificate}
combines their assumptions for a complete query.

The bounds must hold throughout the operating region. The known-law
electrical example in Appendix~\ref{app:certificate-validation} shows when
they can certify a decision; Appendix~\ref{app:paired-candidate-bounds} shows
how shared uncertainty can sharpen a comparison between connections.
For learned or hybrid models, a probabilistic guarantee instead requires
error bounds that hold jointly across candidates and times. Prediction
accuracy or a calibrated warning threshold alone is insufficient.

\paragraph{Setup.}
For candidate $a$, channel $m$, step $k$: truth $r_{m,k}^a=o_{m,\mathcal S}(x_k^a,u_k^a)$ and prediction $\hat r_{m,k}^a=\hat o_{m,\mathcal S}(\hat z_k^a,u_k^a)$; Theorem~\ref{thm:transfer-bound} gives $\lVert\Pi_{\mathcal S}x_k^a-\hat z_k^a\rVert_M\le\beta_k^a$.

\begin{proposition}[Channel and horizon reliability]\label{prop:channel-reliability}
Assume
\emph{(B1)} per-channel $\lvert\hat r_{m,k}^a-r_{m,k}^a\rvert\le L_{m}^{x}\beta_k^a+\epsilon_{m}^{\mathrm{map}}$ for the paired states $x_k^a\in\Pi_{\mathcal S}^{-1}(\Omega_{\mathcal S})$ and $\hat z_k^a\in\Omega_{\mathcal S}$ (with $\lVert\Pi_{\mathcal S}x_k^a-\hat z_k^a\rVert_M\le\beta_k^a$), where $L_m^x$ is a certified readout-Lipschitz constant (Lemma~\ref{lem:certified-readout-constants}) and $\epsilon_m^{\mathrm{map}}$ the learned-vs-physical readout error;
\emph{(B2)} channels smooth or mode-conditioned (energy, dissipation, port power, voltage/current directly; interval work uses the two-endpoint extension below; contact/switching identities only within a fixed mode or via a smooth surrogate);
\emph{(B3)} a $\kappa_{m,{N_{\mathrm{pred}}}}$-Lipschitz ($\ell_p$) horizon aggregator $\rho_m^a=A_{m,{N_{\mathrm{pred}}}}(r_{m,0:{N_{\mathrm{pred}}}}^a)$.
Then
\begin{equation}
\bigl|\hat\rho_m^a-\rho_m^a\bigr|\;\le\;\kappa_{m,{N_{\mathrm{pred}}}}\bigl\lVert\bigl(L_m^x\beta_k^a+\epsilon_m^{\mathrm{map}}\bigr)_{k=0}^{{N_{\mathrm{pred}}}}\bigr\rVert_p\;=:\;\Delta_m(a).
\end{equation}
\end{proposition}
\begin{proof}
Apply (B1) pointwise in $k$, then the $\kappa_{m,{N_{\mathrm{pred}}}}$-Lipschitz aggregator (B3) to the horizon vector; $\beta_k^a$ is the state tube of Theorem~\ref{thm:transfer-bound}.
\end{proof}

\begin{theorem}[Decision margins]
\label{thm:decision-margins}
Let $\mathcal A$ be a nonempty candidate set on which the displayed extrema
and minimizers exist.  Suppose Proposition~\ref{prop:channel-reliability}
gives, for every $a\in\mathcal A$ and channel $m=1,\ldots,M$,
\begin{equation}
  |\hat\rho_m(a)-\rho_m(a)|\leq\Delta_m(a).
  \label{eq:D2-channel-envelope}
\end{equation}
Write
\[
  \Delta_\rho(a):=(\Delta_m(a))_{m=1}^{M}\in\R_+^M.
\]
Set
\[
  J_w(a)=w^\top\rho(a),
  \qquad
  \hat J_w(a)=w^\top\hat\rho(a),
  \qquad
  \Delta_J(a)=\sum_{m=1}^{M}|w_m|\,\Delta_m(a).
\]
Assume in addition
\emph{(B4)} for every hard-constraint index $j$ there is a candidate-level
map $\mathsf g_j(a,\cdot)$ such that
\[
  g_j(a)=\mathsf g_j(a,\rho(a)),
  \qquad
  \hat g_j(a)=\mathsf g_j(a,\hat\rho(a)),
\]
and, uniformly over $a\in\mathcal A$, this map is $L_{g_j}$-Lipschitz in its
consequence argument in $\ell_p$ on a set containing the relevant true and
predicted consequence vectors:
\begin{equation}
  |\mathsf g_j(a,r)-\mathsf g_j(a,r')|
  \leq L_{g_j}\|r-r'\|_p.
  \label{eq:D2-B4-constraint-lipschitz}
\end{equation}
Define
\begin{equation}
  \Delta_{g_j}(a):=L_{g_j}\|\Delta_\rho(a)\|_p.
  \label{eq:D2-constraint-envelope}
\end{equation}
Then $|\hat J_w(a)-J_w(a)|\leq\Delta_J(a)$, and
\emph{(i)} the ranking of $a,b$ is preserved if
$|\hat J_w(a)-\hat J_w(b)|>\Delta_J(a)+\Delta_J(b)$;
\emph{(ii)} the predicted minimizer has true regret at most
$2\max_a\Delta_J(a)$;
\emph{(iii)} on a finite candidate set the predicted and true argmin coincide
if the true best-vs-second gap exceeds $2\max_a\Delta_J(a)$;
\emph{(iv)} a constraint $g_j(a)\leq0$ is certified by
$\hat g_j(a)\leq-\Delta_{g_j}(a)$.
\end{theorem}

\begin{proof}
The coordinatewise envelope~\eqref{eq:D2-channel-envelope} gives
\begin{equation}
  \|\hat\rho(a)-\rho(a)\|_p
  \leq\|\Delta_\rho(a)\|_p.
  \label{eq:D2-vector-envelope}
\end{equation}
Consequently,
\[
  |\hat J_w(a)-J_w(a)|
  \leq\sum_{m=1}^{M}|w_m|\,
       |\hat\rho_m(a)-\rho_m(a)|
  \leq\Delta_J(a).
\]

For (i), set
$\hat d=\hat J_w(a)-\hat J_w(b)$ and
$d=J_w(a)-J_w(b)$.  The score envelope implies
\[
  |d-\hat d|\leq\Delta_J(a)+\Delta_J(b).
\]
Thus $|\hat d|>\Delta_J(a)+\Delta_J(b)$ forces $d$ and $\hat d$ to
have the same sign.

For (ii), let
$\hat a\in\operatorname*{arg\,min}_{a\in\mathcal A}\hat J_w(a)$ and
$a^\star\in\operatorname*{arg\,min}_{a\in\mathcal A}J_w(a)$.  Predicted
optimality and the two endpoint envelopes give
\begin{align*}
  J_w(\hat a)-J_w(a^\star)
  &\leq \hat J_w(\hat a)+\Delta_J(\hat a)
       -\hat J_w(a^\star)+\Delta_J(a^\star)\\
  &\leq \Delta_J(\hat a)+\Delta_J(a^\star)
  \leq 2\max_{a\in\mathcal A}\Delta_J(a).
\end{align*}
For (iii), let $a^\star$ be the unique true minimizer and let the true
best-vs-second gap exceed $2D$, where
$D=\max_{a\in\mathcal A}\Delta_J(a)$.  For every $a\neq a^\star$,
\[
  \hat J_w(a)-\hat J_w(a^\star)
  \geq J_w(a)-J_w(a^\star)-\Delta_J(a)-\Delta_J(a^\star)>0,
\]
so $a^\star$ is also the unique predicted minimizer.

Finally, (B4) and~\eqref{eq:D2-vector-envelope} give the
constraint-error bound
\begin{equation}
  |\hat g_j(a)-g_j(a)|
  \leq L_{g_j}\|\hat\rho(a)-\rho(a)\|_p
  \leq\Delta_{g_j}(a).
  \label{eq:D2-constraint-error-bound}
\end{equation}
Hence
$\hat g_j(a)\leq-\Delta_{g_j}(a)$ implies
$g_j(a)\leq\hat g_j(a)+\Delta_{g_j}(a)\leq0$, proving (iv).
\end{proof}

\begin{corollary}[Lipschitz full-objective margins]
\label{cor:lipschitz-full-objective-margins}
Let $\mathcal J:\mathcal R\subset\R^M\to\R$ be $L_J$-Lipschitz in
$\ell_p$ on a set containing $\rho(a)$ and $\hat\rho(a)$ for every
$a\in\mathcal A$, and define
\[
  J(a)=\mathcal J(\rho(a)),
  \qquad
  \hat J(a)=\mathcal J(\hat\rho(a)),
  \qquad
  \Delta_J(a):=L_J\|\Delta_\rho(a)\|_p.
\]
Under the channel envelope~\eqref{eq:D2-channel-envelope},
\begin{equation}
  |\hat J(a)-J(a)|\leq\Delta_J(a).
  \label{eq:D2-lipschitz-objective-envelope}
\end{equation}
Therefore the ranking and argmin conclusions in
Theorem~\ref{thm:decision-margins}(i)--(iii) hold verbatim for this full
objective after using the displayed $\Delta_J$.

In particular, the full objective in Eq.~\eqref{eq:decision-obj} is covered
channel by channel as follows.  For the terminal channel, set
\begin{equation}
  \rho_G(a):=\Psi_G(x_{N_{\mathrm{pred}}}(a)),
  \qquad
  \hat\rho_G(a):=\Psi_G(\hat x_{N_{\mathrm{pred}}}(a)).
\end{equation}
If the terminal readout has a uniform constant $L_G^x$ satisfying
Lemma~\ref{lem:certified-readout-constants} on the declared operating region
and a uniform readout-map error $\epsilon_G^{\mathrm{map}}$, then the terminal
aggregator has $\kappa_{G,{N_{\mathrm{pred}}}}=1$.  Because this selector uses only the final
coordinate, the direct (B1) bound gives the valid, sharper envelope
\begin{equation}
  \Delta_G(a):=L_G^x\beta_{N_{\mathrm{pred}}}^a+\epsilon_G^{\mathrm{map}}.
  \label{eq:D2-terminal-channel-envelope}
\end{equation}
The generic Proposition-\ref{prop:channel-reliability} $\ell_p$ envelope over a
padded endpoint sequence is also valid but can be looser.
For each normalized factor $q$, retain both endpoints of the interval
readout in Eq.~\eqref{eq:typed-readouts}. Fix the candidate specification and
step size, suppress these two arguments, and write
\begin{equation}
\begin{aligned}
  o_q(x^-,x^+,u)
  &:=\bar\ell_q\!\left(\mathcal O_{\mathrm{target}}^{\mathrm{phys}}
       (x^-,x^+,u)\right),\\
  \hat o_q(z^-,z^+,u)
  &:=\bar\ell_q\!\left(\mathcal O_{\mathrm{target}}
       (z^-,z^+,u)\right).
\end{aligned}
  \label{eq:D2-factor-readout}
\end{equation}
Here $\mathcal O_{\mathrm{target}}$ is the model readout defined in Methods;
$\mathcal O_{\mathrm{target}}^{\mathrm{phys}}$ denotes its physical comparator.
Let $z_\ell=\Pi_{\mathcal S_\kappa}x_\ell$ be the aligned true state, and
let $\hat z_\ell$ denote the predicted state (written $\hat x_\ell$ in
Methods). Assume that the predicted factor is smooth on a declared,
mode-conditioned convex product region containing all aligned and predicted
endpoint pairs. For each matched input, require uniformly on that region
\begin{align}
 |\hat o_q(z^-,z^+,u)-\hat o_q(\tilde z^-,\tilde z^+,u)|
 &\le L_q^-\|z^--\tilde z^-\|_M
       +L_q^+\|z^+-\tilde z^+\|_M,\label{eq:D2-factor-endpoint-lipschitz}\\
 |o_q(x^-,x^+,u)-\hat o_q(\Pi_{\mathcal S_\kappa}x^-,
                           \Pi_{\mathcal S_\kappa}x^+,u)|
 &\le\epsilon_q^{\mathrm{map}}.\label{eq:D2-factor-map-error}
\end{align}
The constants $L_q^-,L_q^+$ can be bounded by the corresponding partial
gradient suprema, using Lemma~\ref{lem:certified-readout-constants} in each
endpoint variable and converting to the state-envelope metric $M$ when
needed. These are uniform assumptions, not consequences of the architecture.
Define the rectangle-integrated factor channels by
\begin{align}
  \rho_q^{\mathrm{obj}}(a)
  &:=\Delta t\sum_{\ell=0}^{{N_{\mathrm{pred}}}-1}
       o_q(x_\ell(a),x_{\ell+1}(a),u_\ell),
  \\
  \hat\rho_q^{\mathrm{obj}}(a)
  &:=\Delta t\sum_{\ell=0}^{{N_{\mathrm{pred}}}-1}
       \hat o_q(\hat z_\ell(a),\hat z_{\ell+1}(a),u_\ell).
\end{align}
For $1\le p\le\infty$ and dual exponent $p^\ast$, the per-factor envelope is
\begin{equation}
  \Delta_q(a):=
  \Delta t\,N_{\mathrm{pred}}^{1/p^\ast}
  \left\|
    \bigl(L_q^-\beta_\ell^a+L_q^+\beta_{\ell+1}^a
          +\epsilon_q^{\mathrm{map}}\bigr)
    _{\ell=0}^{{N_{\mathrm{pred}}}-1}
  \right\|_p.
  \label{eq:D2-factor-channel-envelope}
\end{equation}
An endpoint-only factor has $L_q^-=0$; interval work, losses, and accounting
residuals generally require both terms, including $\beta_0^a$ in the first
interval.
Thus, for the augmented consequence vector
\[
  \rho^{\mathrm{obj}}(a)
  :=\bigl(\rho_G(a),(\rho_q^{\mathrm{obj}}(a))_q\bigr),
  \qquad
  \Delta_\rho^{\mathrm{obj}}(a)
  :=\bigl(\Delta_G(a),(\Delta_q(a))_q\bigr),
\]
the true objective and its predicted counterpart are exactly
\begin{equation}
  J_w(a)=\rho_G(a)+\sum_q w_q\rho_q^{\mathrm{obj}}(a),
  \qquad
  \hat J_w(a)=\hat\rho_G(a)+\sum_q w_q\hat\rho_q^{\mathrm{obj}}(a).
  \label{eq:D2-full-objective-channelized}
\end{equation}
Here $\hat J_w$ is the predicted score in Eq.~\eqref{eq:decision-obj}, and
$J_w$ is its true-trajectory comparator.
After evaluating the terminal and running costs, the full objective is a
weighted sum of these channels. This sum has $\ell_p$ Lipschitz modulus
$L_J=\|(1,w)\|_{p^\ast}$, so~\eqref{eq:D2-lipschitz-objective-envelope}
applies with $\Delta_\rho^{\mathrm{obj}}$.  The componentwise linear bound
\begin{equation}
  |\hat J_w(a)-J_w(a)|
  \leq\Delta_G(a)+\sum_q|w_q|\Delta_q(a)
  \label{eq:D2-full-objective-linear-envelope}
\end{equation}
is also available and can be sharper.  Hard constraints are not absorbed into
this scalar objective; they are handled by (B4) and
Proposition~\ref{prop:robust-constrained-regret} below.
\end{corollary}

\begin{proof}
The Lipschitz hypothesis and~\eqref{eq:D2-vector-envelope} give
\[
  |\hat J(a)-J(a)|
  \leq L_J\|\hat\rho(a)-\rho(a)\|_p
  \leq L_J\|\Delta_\rho(a)\|_p.
\]
Theorem~\ref{thm:decision-margins}(i)--(iii) uses only such a pointwise
objective-error envelope, so its arguments apply unchanged. The terminal
channel follows from Proposition~\ref{prop:channel-reliability} with selector
constant $\kappa_{G,{N_{\mathrm{pred}}}}=1$.
For each interval factor, add and subtract
$\hat o_q(z_\ell,z_{\ell+1},u_\ell)$, where
$z_k=\Pi_{\mathcal S_\kappa}x_k$. The map-error bound, the two endpoint
Lipschitz bounds, and $\|z_k-\hat z_k\|_M\le\beta_k^a$ give
\[
 |o_q(x_\ell,x_{\ell+1},u_\ell)
    -\hat o_q(\hat z_\ell,\hat z_{\ell+1},u_\ell)|
 \le L_q^-\beta_\ell^a+L_q^+\beta_{\ell+1}^a
       +\epsilon_q^{\mathrm{map}}.
\]
Summing with rectangle weights and applying H\"older's inequality yields
Eq.~\eqref{eq:D2-factor-channel-envelope}, since the dual norm of the
weight vector is $\Delta t\,N_{\mathrm{pred}}^{1/p^\ast}$.
Finally, the triangle inequality applied to
Eq.~\eqref{eq:D2-full-objective-channelized} gives
Eq.~\eqref{eq:D2-full-objective-linear-envelope}.
\end{proof}

\Needspace{12\baselineskip}
\begin{proposition}[Robust feasibility and constrained regret]
\label{prop:robust-constrained-regret}
Let $\mathcal A$ be a nonempty finite candidate set.  Assume the pointwise
objective envelope
\begin{equation}
  |\hat J(a)-J(a)|\leq\Delta_J(a)
  \label{eq:D2-objective-envelope-for-constrained}
\end{equation}
and the constraint envelopes~\eqref{eq:D2-constraint-error-bound}.  The
objective envelope may come from Theorem~\ref{thm:decision-margins} or from
Corollary~\ref{cor:lipschitz-full-objective-margins}.  Define
\begin{align}
  \mathcal A_{\mathrm{feas}}
  &:=\{a\in\mathcal A:g_j(a)\leq0\ \text{for every }j\},
  \\
  \widehat{\mathcal A}_{\mathrm{safe}}
  &:=\{a\in\mathcal A:
       \hat g_j(a)+\Delta_{g_j}(a)\leq0\ \text{for every }j\}.
  \label{eq:D2-robust-safe-set}
\end{align}
Then every $a\in\widehat{\mathcal A}_{\mathrm{safe}}$ is truly feasible;
equivalently,
\begin{equation}
  \widehat{\mathcal A}_{\mathrm{safe}}
  \subseteq\mathcal A_{\mathrm{feas}}.
  \label{eq:D2-robust-subset}
\end{equation}
If $\widehat{\mathcal A}_{\mathrm{safe}}\neq\varnothing$ and
\begin{align*}
  \hat a_{\mathrm{safe}}
  &\in\operatorname*{arg\,min}_{a\in\widehat{\mathcal A}_{\mathrm{safe}}}
       \hat J(a),
  &
  a_{\mathrm{safe}}^\star
  &\in\operatorname*{arg\,min}_{a\in\widehat{\mathcal A}_{\mathrm{safe}}}
       J(a),
\end{align*}
then the constrained regret relative to the best candidate in the same robust
set satisfies
\begin{equation}
  J(\hat a_{\mathrm{safe}})-J(a_{\mathrm{safe}}^\star)
  \leq 2\max_{a\in\widehat{\mathcal A}_{\mathrm{safe}}}\Delta_J(a)
  \leq 2\max_{a\in\mathcal A}\Delta_J(a).
  \label{eq:D2-safe-set-regret}
\end{equation}

For comparison with the optimum over the complete true feasible set, assume
there exists
\begin{equation}
  a_{\mathrm{feas}}^\star
  \in\operatorname*{arg\,min}_{a\in\mathcal A_{\mathrm{feas}}}J(a)
  \label{eq:D2-true-feasible-optimum}
\end{equation}
satisfying the true optimum-retention margin
\begin{equation}
  g_j(a_{\mathrm{feas}}^\star)
  \leq-2\Delta_{g_j}(a_{\mathrm{feas}}^\star)
  \qquad\text{for every }j.
  \label{eq:D2-optimum-margin-assumption}
\end{equation}
Then $a_{\mathrm{feas}}^\star\in
\widehat{\mathcal A}_{\mathrm{safe}}$, and
\begin{equation}
  J(\hat a_{\mathrm{safe}})-J(a_{\mathrm{feas}}^\star)
  \leq 2\max_{a\in\widehat{\mathcal A}_{\mathrm{safe}}}\Delta_J(a).
  \label{eq:D2-true-optimum-regret}
\end{equation}
Without membership of at least one true optimum in
$\widehat{\mathcal A}_{\mathrm{safe}}$, for example without
\eqref{eq:D2-optimum-margin-assumption}, no $2\Delta_J$ regret bound relative
to the optimum over all of $\mathcal A_{\mathrm{feas}}$ follows: safety
tightening may exclude every true optimum.  If
$\widehat{\mathcal A}_{\mathrm{safe}}$ is empty, the proposition certifies no
selectable candidate.
\end{proposition}

\begin{proof}
If $a\in\widehat{\mathcal A}_{\mathrm{safe}}$, then for every $j$,
\[
  g_j(a)
  \leq\hat g_j(a)+\Delta_{g_j}(a)
  \leq0,
\]
which proves~\eqref{eq:D2-robust-subset}.  Predicted optimality within the
fixed set $\widehat{\mathcal A}_{\mathrm{safe}}$ and the two endpoint
objective envelopes give
\begin{align*}
  J(\hat a_{\mathrm{safe}})-J(a_{\mathrm{safe}}^\star)
  &\leq
  \hat J(\hat a_{\mathrm{safe}})+\Delta_J(\hat a_{\mathrm{safe}})
  -\hat J(a_{\mathrm{safe}}^\star)+\Delta_J(a_{\mathrm{safe}}^\star)\\
  &\leq
  \Delta_J(\hat a_{\mathrm{safe}})+\Delta_J(a_{\mathrm{safe}}^\star),
\end{align*}
which proves~\eqref{eq:D2-safe-set-regret}.

Under~\eqref{eq:D2-optimum-margin-assumption}, the symmetric constraint
envelope yields
\[
  \hat g_j(a_{\mathrm{feas}}^\star)
  +\Delta_{g_j}(a_{\mathrm{feas}}^\star)
  \leq
  g_j(a_{\mathrm{feas}}^\star)
  +2\Delta_{g_j}(a_{\mathrm{feas}}^\star)
  \leq0.
\]
Thus the true optimum belongs to the robust set.  Together with
$\widehat{\mathcal A}_{\mathrm{safe}}\subseteq\mathcal A_{\mathrm{feas}}$,
this means the best true objective value on the two sets is the same, so
\eqref{eq:D2-safe-set-regret} gives~\eqref{eq:D2-true-optimum-regret}.
\end{proof}

\paragraph{Scope of the constants.}
The constants $L_{g_j}$ and $L_J$ must bound the sensitivity of constraints
and costs; for a fixed weighted sum they follow from its coefficients.
The channel bounds $\Delta_m$ then follow from
Proposition~\ref{prop:channel-reliability} and
Lemma~\ref{lem:certified-readout-constants}.
Appendix~\ref{app:certificate-validation} constructs these bounds directly
for a known-law electrical query. A
normalized factor must have a denominator bounded away from zero and a
uniform endpoint-gradient enclosure on its declared region before its
$L_q^-$ and $L_q^+$ can be used. Contact, switching, discrete support-count, and unmatched-mode channels
remain mode-conditional as in Proposition~\ref{prop:channel-reliability}.
Sampled slopes or average errors cannot replace uniform bounds.

\subsection{Constructing and checking the margins}
\begin{lemma}[Certified Lipschitz constants for smooth readouts and horizon aggregators]
\label{lem:certified-readout-constants}
Let $\Omega\subset\mathbb{R}^{n}$ be a nonempty compact convex box, let
$U\subset\mathbb{R}^{r}$ be a compact input box, and let
$M_{\mathrm{rel}}\succ0$ be a fixed reliability metric.  Write
\[
  \|v\|_{M_{\mathrm{rel}}}:=(v^{\top}M_{\mathrm{rel}}v)^{1/2},
  \qquad
  \|a\|_{M_{\mathrm{rel}}^{-1}}
  :=(a^{\top}M_{\mathrm{rel}}^{-1}a)^{1/2}.
\]
This $M_{\mathrm{rel}}$ is not the configuration-dependent physical mass
$\mathcal{M}(q)$ appearing in a Hamiltonian.  If $o(z,u)$ is continuously
differentiable on a neighbourhood of $\Omega\times U$, then any outward-rounded
interval enclosure
\begin{equation}
  L^{x}_{o,\mathrm{cert}}
  \;\geq\;
  \sup_{(z,u)\in\Omega\times U}
  \|\nabla_z o(z,u)\|_{M_{\mathrm{rel}}^{-1}}
  \label{eq:certified-readout-sup}
\end{equation}
is a uniform constant satisfying, for every $z,z'\in\Omega$ and every $u\in U$,
\[
  |o(z,u)-o(z',u)|
  \leq L^{x}_{o,\mathrm{cert}}\|z-z'\|_{M_{\mathrm{rel}}}.
\]
In particular, the following are valid smooth-channel certificates.
\begin{enumerate}
  \item If $H(z)=\tfrac12 z^{\top}Qz$ with
  $Q=Q^{\top}=\nabla^2H$, then
  \[
    L^{x}_{H,\mathrm{cert}}\geq
    L_{H,\star}^x:=\sup_{z\in\Omega}\|Qz\|_{M_{\mathrm{rel}}^{-1}},
    \qquad
    L_{H,\star}^x\leq
    \|M_{\mathrm{rel}}^{-1/2}QM_{\mathrm{rel}}^{-1/2}\|_2
    \sup_{z\in\Omega}\|z\|_{M_{\mathrm{rel}}}.
  \]
  Here and below $\|A\|_2:=\sup_{v\neq0}\|Av\|_2/\|v\|_2$
  is the spectral norm (largest singular value); in particular, an unqualified
  $\|Q\|$ means $\|Q\|_2$.  The Hessian norm alone is not a Lipschitz
  constant for the scalar readout $H$ on an unbounded domain.

  \item Let $e(z):=\nabla H(z)$, $Q(z):=\nabla^2H(z)$, and let
  $R(z)=R(z)^{\top}\succeq0$.  For
  $d(z):=e(z)^{\top}R(z)e(z)$,
  \[
    \nabla d(z)=2Q(z)^{\top}R(z)e(z)+r_R(z),
    \qquad
    [r_R(z)]_i=e(z)^{\top}(\partial_iR(z))e(z),
  \]
  and hence
  \[
    L^{x}_{d,\mathrm{cert}}
    \geq \sup_{z\in\Omega}
    \|2Q(z)^{\top}R(z)e(z)+r_R(z)\|_{M_{\mathrm{rel}}^{-1}}.
  \]
  Thus a dissipation certificate generally depends on $\nabla^2H$, $R$, and
  $\nabla R$.

  \item For the port-power readout
  $P(z,u):=e(z)^{\top}B(z)u$, define
  $[b_B(z,u)]_i:=e(z)^{\top}(\partial_iB(z))u$.  Then
  \[
    \nabla_zP(z,u)=Q(z)^{\top}B(z)u+b_B(z,u),
  \]
  and
  \[
    L^{x}_{P,\mathrm{cert}}
    \geq\sup_{(z,u)\in\Omega\times U}
    \|Q(z)^{\top}B(z)u+b_B(z,u)\|_{M_{\mathrm{rel}}^{-1}}.
  \]
  State dependence of $B$ and the declared input set $U$ therefore cannot be
  omitted. For trapezoidal interval work at fixed input, the two endpoint
  constants are each $\Delta t L^{x}_{P,\mathrm{cert}}/2$
  (Corollary~\ref{cor:lipschitz-full-objective-margins}). For a linear electrical channel
  $o(z,u)=c^{\top}z+b(u)$, the global valid constant is
  $L^{x}_{o}=\|c\|_{M_{\mathrm{rel}}^{-1}}$.
\end{enumerate}

For completeness, let a horizon contain ${N_{\mathrm{pred}}}\geq1$ transitions, let
$r_{1:{N_{\mathrm{pred}}}}$ denote its ${N_{\mathrm{pred}}}$ stage readouts, let $h_{0:{N_{\mathrm{pred}}}}$ denote its ${N_{\mathrm{pred}}}+1$
endpoint readouts, and measure perturbations in $\ell_p$, $1\leq p\leq\infty$.
Let $p^{\ast}$ be the dual exponent,
$1/p+1/p^{\ast}=1$ (with the usual endpoint conventions).  The exact
aggregator constants are as follows.  For the ledger row, use the explicit
signature
\[
\begin{aligned}
  \mathcal{R}_{N_{\mathrm{pred}}}(h_0,h_{N_{\mathrm{pred}}},d_{1:{N_{\mathrm{pred}}}},w_{1:{N_{\mathrm{pred}}}})
  :={}&h_{N_{\mathrm{pred}}}-h_0+\sum_{k=1}^{N_{\mathrm{pred}}} d_k-\sum_{k=1}^{N_{\mathrm{pred}}} w_k.
\end{aligned}
\]
{
\small
\[
\begin{array}{lll}
\hline
\text{aggregator} & \text{explicit signature} & \kappa_{m,{N_{\mathrm{pred}}}}\text{ in }\ell_p\\
\hline
\text{terminal} & h_{0:{N_{\mathrm{pred}}}}\mapsto h_{N_{\mathrm{pred}}} & 1\\
\text{weighted linear} & r_{1:{N_{\mathrm{pred}}}}\mapsto\sum_{k=1}^{N_{\mathrm{pred}}} w_kr_k & \|w\|_{p^{\ast}}\\
\text{sum} & r_{1:{N_{\mathrm{pred}}}}\mapsto\sum_{k=1}^{N_{\mathrm{pred}}} r_k & {N_{\mathrm{pred}}}^{1/p^{\ast}}\\
\text{rectangle integral} & r_{1:{N_{\mathrm{pred}}}}\mapsto\Delta t\sum_{k=1}^{N_{\mathrm{pred}}} r_k
  & \Delta t\,{N_{\mathrm{pred}}}^{1/p^{\ast}}\\
\text{mean} & r_{1:{N_{\mathrm{pred}}}}\mapsto {N_{\mathrm{pred}}}^{-1}\sum_{k=1}^{N_{\mathrm{pred}}} r_k & {N_{\mathrm{pred}}}^{-1/p}\\
\text{maximum or minimum} & r_{1:{N_{\mathrm{pred}}}}\mapsto\max_k r_k\ \text{or}\ \min_k r_k & 1\\
\text{energy change} & h_{0:{N_{\mathrm{pred}}}}\mapsto h_{N_{\mathrm{pred}}}-h_0 & 2^{1/p^{\ast}}\\
\text{ledger residual} & \mathcal{R}_{N_{\mathrm{pred}}} & (2+2{N_{\mathrm{pred}}})^{1/p^{\ast}}\\
\hline
\end{array}
\]
}
If an equal-weight sum, rectangle integral, or mean consumes all ${N_{\mathrm{pred}}}+1$
endpoint values $r_{0:{N_{\mathrm{pred}}}}$
rather than ${N_{\mathrm{pred}}}$ stage values, every occurrence of ${N_{\mathrm{pred}}}$ in that row is replaced
by ${N_{\mathrm{pred}}}+1$ (the maximum/minimum constant remains $1$).
The same $2^{1/p^{\ast}}$ bound applies after an absolute-value or positive-part
map of the energy change.  For trapezoidal quadrature on ${N_{\mathrm{pred}}}$ intervals,
\[
  \kappa_{m,{N_{\mathrm{pred}}}}=\Delta t\bigl({N_{\mathrm{pred}}}-1+2^{1-p^{\ast}}\bigr)^{1/p^{\ast}}
  \quad(p^{\ast}<\infty),
\]
while for $p^{\ast}=\infty$ it is $\Delta t$ when ${N_{\mathrm{pred}}}\geq2$ and
$\Delta t/2$ when ${N_{\mathrm{pred}}}=1$.  In particular, the sum has $\kappa=1$ in
$\ell_1$, $\sqrt {N_{\mathrm{pred}}}$ in $\ell_2$, and ${N_{\mathrm{pred}}}$ in $\ell_\infty$; if every stage
error is bounded by the same scalar, its accumulated sum still grows linearly
in ${N_{\mathrm{pred}}}$.  If the ledger accepts already-aggregated scalars $(h_0,h_{N_{\mathrm{pred}}},D,W)$,
its constant is instead $4^{1/p^{\ast}}$. Summing additional channels changes
the input vector and its coefficients; the bound must use that full vector.

All claims above concern differentiable readouts within one smooth mode.
Contact, switching, and discrete support-count channels are excluded and
require mode-conditional treatment.  No bound on $\varepsilon^{\mathrm{map}}$
is asserted here.
\end{lemma}

\begin{proof}
For fixed $u$, convexity of $\Omega$ and the line-segment fundamental theorem of
calculus give
\[
  o(z,u)-o(z',u)
  =\int_0^1\nabla_z o(z'+t(z-z'),u)^{\top}(z-z')\,dt.
\]
Cauchy--Schwarz in the dual pair
$(\|\cdot\|_{M_{\mathrm{rel}}^{-1}},
\|\cdot\|_{M_{\mathrm{rel}}})$ proves
\eqref{eq:certified-readout-sup}.  Direct differentiation gives the displayed
energy, dissipation, and port-power gradients.  The numerical bounds are
outward interval enclosures of every operation in those symbolic gradients;
therefore they bound the continuum boxes, not merely sampled points.  Finally,
Hölder's inequality gives $\|a\|_{p^{\ast}}$ for every linear aggregator with
coefficient vector $a$, and the constants are sharp by duality.  The
maximum/minimum maps are $1$-Lipschitz because
$|\max r-\max s|\leq\|r-s\|_\infty\leq\|r-s\|_p$, with the same argument for
the minimum.
\end{proof}

The lemma bounds how a readout changes with state. It does not bound the
readout-map error $\varepsilon^{\mathrm{map}}$: a model can predict its own
energy accurately yet assign the wrong physical energy. Semi-synthetic
perturbations can diagnose this error but do not certify a uniform bound;
no such map-error certificate is asserted here. Likewise, a linear
voltage or current readout does not make nonlinear dynamics affine.

\subsection{From a query to a simultaneous decision certificate}
\label{app:end-to-end-certificate}

Choosing the best forecast also chooses its prediction error. The bounds
must therefore cover every candidate that could be selected. The following
corollary combines initialization, rollout and readout errors for the finite
query set of Algorithm~\ref{alg:cphast_query}.

\begin{corollary}[Simultaneous candidate certificate]
\label{cor:query-certificate}
Fix a nonempty finite candidate set $\mathcal A$ and horizon ${N_{\mathrm{pred}}}$. For each
$a\in\mathcal A$, assume the operating-region, alignment, and matched-mode
hypotheses of Theorem~\ref{thm:transfer-bound}. Let
$\epsilon_{\mathrm{lift}}^a$ bound the initial error \emph{after}
$\operatorname{AssignState}_{\kappa}$, including supplied new-component
states and any reset or coordinate conversion. Suppose the candidate's
one-step contraction factors and defects are bounded by $q_a\in(0,1]$ and
$\bar\delta_a$, with $\bar\delta_a$ obtained as in
Lemma~\ref{lem:one-step-commutation-defect}. Set
\[
 \beta_k^a=q_a^k\epsilon_{\mathrm{lift}}^a+S_k(q_a)\bar\delta_a,
 \qquad 0\le k\le {N_{\mathrm{pred}}}.
\]
Under the channel and aggregation hypotheses of
Proposition~\ref{prop:channel-reliability}, with the readout constants expressed
in the state-envelope metric, define
\[
 \Delta_m(a)=\kappa_{m,{N_{\mathrm{pred}}}}
   \left\|\left(L_m^x\beta_k^a+
                     \epsilon_m^{\mathrm{map}}\right)_{k=0}^{{N_{\mathrm{pred}}}}\right\|_p.
\]
When readout and state metrics differ, include the conversion factor of
Remark~\ref{rem:certified-KPsi} in $L_m^x$. Use the actual endpoint or stage indices of each aggregator; unused
coordinates have zero coefficients. For factors depending on both interval
endpoints, use Eq.~\eqref{eq:D2-factor-channel-envelope}, which includes both
$\beta_\ell^a$ and $\beta_{\ell+1}^a$. Let the objective and constraint
envelopes $\Delta_J(a),\Delta_{g_j}(a)$ be those of
Theorem~\ref{thm:decision-margins} or
Corollary~\ref{cor:lipschitz-full-objective-margins}. Define
\[
 \widehat{\mathcal A}_{\mathrm{safe}}
 =\{a\in\mathcal A:
       \hat g_j(a)+\Delta_{g_j}(a)\le0\ \text{for all }j\}.
\]
Then every retained candidate satisfies every stated constraint. If this set
is nonempty, its predicted minimizer $\hat a$ satisfies
\begin{equation}
 J(\hat a)-\min_{a\in\widehat{\mathcal A}_{\mathrm{safe}}}J(a)
 \le\Delta_J(\hat a)+
       \max_{a\in\widehat{\mathcal A}_{\mathrm{safe}}}\Delta_J(a).
 \label{eq:query-certificate-regret}
\end{equation}
Its ordering against a retained candidate $b$ is certified whenever
$\hat J(\hat a)+\Delta_J(\hat a)<\hat J(b)-\Delta_J(b)$.
Comparison with the full truly feasible optimum additionally requires the
optimum-retention condition of
Proposition~\ref{prop:robust-constrained-regret}.

These conclusions also hold on a common event of probability at least
$1-\alpha$ if the required envelopes hold on that event. In particular, if
candidate events $E_a$ have failure probabilities at most $\alpha_a$ and
$\sum_a\alpha_a\le\alpha$, all conclusions hold simultaneously with that
probability. Independence between candidates is unnecessary. A shared
initialization event that covers all assignments can instead be propagated
directly, without allocating the same event separately to every candidate.
\end{corollary}

\begin{proof}
On the stated event, Theorem~\ref{thm:transfer-bound} bounds each candidate
trajectory at every step. Proposition~\ref{prop:channel-reliability}, with the
two-endpoint extension in Corollary~\ref{cor:lipschitz-full-objective-margins}
for interval factors, bounds each consequence; the objective and constraint maps give their stated
envelopes. Thus $g_j(a)\le\hat g_j(a)+\Delta_{g_j}(a)\le0$ for every retained
candidate. If $a^\star$ minimizes the true score over the same retained set,
predicted optimality gives
\[
 J(\hat a)-J(a^\star)
 \le\hat J(\hat a)-\hat J(a^\star)
       +\Delta_J(\hat a)+\Delta_J(a^\star)
 \le\Delta_J(\hat a)+\Delta_J(a^\star).
\]
The interval-separation condition gives the ordering, and a union bound over
the events $E_a$ gives the simultaneous probabilistic claim. Because that
event covers all candidates, selecting $\hat a$ using the same predictions
does not require a new independence assumption. Any probabilistic bounds on
model or readout errors must also be included in the common event; observer
coverage alone does not certify those errors.
\end{proof}

An empty retained set gives no certified choice. Failure to certify a candidate
does not establish that it violates a constraint. A certificate for sampled
currents also does not exclude an intersample overload: that requires an
additional continuous-time enclosure. For measurement-refreshed prediction,
the simultaneous state envelope of Theorem~\ref{thm:prob-transfer} can replace
$\beta_k^a$; the subsequent readout and selection argument is unchanged.

\subsection{Worst-component rather than average error}
\label{app:blockwise-certificate}

An average error can conceal a poor prediction on the one line that
overloads. The RMS metric in
Lemma~\ref{lem:one-step-commutation-defect} controls average block error;
the following bound instead tracks each component's error separately.

\begin{proposition}[Blockwise comparison envelope]
\label{prop:blockwise-certificate}
For one fixed candidate, work in aligned coordinates and write the true and
predicted steps as $x^+=T_k(x)$ and $\hat x^+=\widehat T_k(\hat x)$.
For each block $i$, use a fixed norm $\|\cdot\|_i$. Suppose throughout the
common operating region that, for a nonnegative matrix $P_k$ and vector $d_k$,
\[
 \|T_{k,i}(x)-T_{k,i}(z)\|_i
       \le\sum_j(P_k)_{ij}\|x_j-z_j\|_j,
 \qquad
 \|T_{k,i}(z)-\widehat T_{k,i}(z)\|_i\le(d_k)_i.
\]
If $b_0$ bounds the post-assignment block errors, the recursion
\begin{equation}
 b_{k+1}=P_kb_k+d_k
 \label{eq:blockwise-envelope}
\end{equation}
bounds every block error simultaneously. If a local readout satisfies
$|o_m(x)-\hat o_m(z)|\le\sum_i(\ell_m)_i\|x_i-z_i\|_i+
\epsilon_m^{\mathrm{map}}$ for a nonnegative row $\ell_m$, its error is at
most $\ell_m b_k+\epsilon_m^{\mathrm{map}}$.
If uniformly over a deployment family
$\|P_k\|_\infty\le\gamma$, $\|d_k\|_\infty\le\bar d$, and
$\|b_0\|_\infty\le\bar b_0$, then
\begin{equation}
 \max_i\|x_{i,k}-\hat x_{i,k}\|_i
 \le\gamma^k\bar b_0+
       \bar d\sum_{r=0}^{k-1}\gamma^r.
 \label{eq:blockwise-size-uniform}
\end{equation}
This bound is independent of the number of blocks at fixed horizon. It is
uniform in horizon only if $\gamma<1$ (apart from special zero-defect cases).
\end{proposition}

\begin{proof}
Insert $T_k(\hat x_k)$ between $T_k(x_k)$ and
$\widehat T_k(\hat x_k)$ and apply the two block inequalities. Nonnegativity
of $P_k$ propagates the componentwise order by induction. Applying the readout
inequality gives its envelope. Finally,
$\|b_{k+1}\|_\infty\le\gamma\|b_k\|_\infty+\bar d$ and unrolling this scalar
recursion proves~\eqref{eq:blockwise-size-uniform}.
\end{proof}

For a one-step map with at most $d_{\max}$ nonzero off-diagonal sensitivities
per row, diagonal bound $a_0$, and off-diagonal bound $a_1$, one may take
$\gamma=a_0+d_{\max}a_1$. This condition concerns the \emph{step map}, not
merely the sparsity of the vector field: an exact flow or implicit solve may
have dense sensitivities. Uniform row sums, local readout sensitivities,
initialization bounds, and operating regions must be established rather than
inferred from pH structure.

\subsection{When the margins certify a decision}
\label{app:certificate-validation}

Can the bounds rule out an overload and identify a preferable input?
We examine a known-law electrical network with a supplied initial-state
uncertainty box. This example tests the decision bounds without fitting
dynamics or estimating the initial state from partial observations.

Three DGUs form a chain, with unit capacitances, inductances, and resistances
in their physical units. Initially, the bus voltages are $(22,24,26)$ V,
the DGU currents are $(2,2,2)$ A, and the two line currents are zero; each
node draws a known constant 2 A load. The nine candidates have source
voltages
\[
 u_{c,s}=26\mathbf 1+c\mathbf 1+s(-1,0,1)^\top\ \mathrm V,
 \qquad c\in\{-2,0,2\},\quad s\in\{-1.5,0,1.5\}.
\]
Each candidate keeps the graph fixed and rolls out 100 steps of 0.01 s.
C-PHAST uses four integration substeps per prediction step. DGU resistance in the
predictor is either the correct $1\,\Omega$ or a prescribed
$1.1\,\Omega$; no parameters are fitted. The coordinatewise initial radius
is $r\in\{0,0.001,0.01,0.05,0.2,1\}$ V for voltage coordinates and A for
current coordinates, shared by all candidates.

The score is the existing voltage-regulation/current-sharing objective,
averaged over samples $1{:}{N_{\mathrm{pred}}}$:
\[
 J(a)=\frac1{N_{\mathrm{pred}}}\sum_{k=1}^{{N_{\mathrm{pred}}}}\left[
 \left(\frac{\bar V_k-24\,\mathrm V}{1\,\mathrm V}\right)^2+
 \frac13\sum_{i=1}^3
 \left(\frac{I_{i,k}-\bar I_k}{1\,\mathrm A}\right)^2\right],
 \qquad \bar V_k=\frac13\sum_i V_{i,k},\quad
 \bar I_k=\frac13\sum_i I_{i,k}.
\]
The constraint limits the largest absolute sampled line current. We test
four synthetic limits, $0.25$, $0.5$, $1$, and $2$ A, rather than hardware
ratings.

\paragraph{Enclosure.}
The independent reference dynamics are linear, $\dot x=Ax+Gu$, with
$x=(V_1,I_1,V_2,I_2,V_3,I_3,I_{e,1},I_{e,2})^\top$ and
$u=(-I_{\mathrm{load},1},V_{\mathrm{src},1},\ldots,-I_{\mathrm{load},3},V_{\mathrm{src},3})^\top$.
Here each load is 2 A and the three source-voltage entries are $u_{c,s}$;
the six-input forcing includes both, with units carried by $G$.
We enclose the resulting $14\times14$ augmented exponential
$\exp(\Delta t[\begin{smallmatrix}A&G\\0&0\end{smallmatrix}])$
using 50-digit outward-rounded interval arithmetic, a 40-term Taylor
polynomial, and the remainder
$e^{\|Z\|_\infty}\|Z\|_\infty^{41}/41!$, where
$Z=\Delta t[\begin{smallmatrix}A&G\\0&0\end{smallmatrix}]$.
Interval powers retain the signed initial-state sensitivity over the horizon.
If $[E_k]$ encloses the state-transition block and $[c_k(a)]$ the reference
trajectory from the box center, then every allowed initial state satisfies
\[
 x_{i,k}(a)\in[c_{i,k}(a)]+[-r,r]\sum_j|[E_{k,ij}]|.
\]
Interval evaluation of the score and peak current gives uniform consequence
enclosures. Their maximum deviations from C-PHAST's predicted scores give
$\Delta_J$ and $\Delta_g$, including the prescribed model mismatch and
discretization error. This direct enclosure instantiates the decision-margin
argument without requiring a contraction estimate for this electrical
system.\footnote{\interlinepenalty=10000
An independent adaptive ODE integration agrees with the
nominal matrix flow within $1.6\times10^{-12}$ in the reported physical
coordinates. All 11,529 candidate--vertex diagnostic rollouts satisfy the
envelopes, orderings, feasibility implications and regret bounds within
$10^{-9}$ floating-point checking tolerance. These finite checks support
the implementation; the interval construction establishes the box-wide result.\par}

\begin{table}[t]
\centering
\small
\caption{Analytic certificate informativeness at the prescribed 1 A sampled
line-current limit. Feasible, infeasible, and unresolved counts sum to nine;
rankings count strictly separated score envelopes among 36 unordered pairs.
Color distinguishes resolved feasible cases (green) from unresolved cases
(orange), not a performance ranking.}
\label{tab:certificate-informativeness}
\begin{tabular}{ccrrrr}
\toprule
Predictor $R$ ($\Omega$) & Radius $r$ & Feasible & Infeasible & Unresolved & Rankings \\
\midrule
1.0 & 0     & \goodcell{6} & 3 & 0 & 33/36 \\
1.0 & 0.001 & \goodcell{6} & 3 & 0 & 33/36 \\
1.0 & 0.01  & \goodcell{6} & 3 & 0 & 33/36 \\
1.0 & 0.05  & \goodcell{6} & 0 & \warncell{3} & 29/36 \\
1.0 & 0.2   & 0 & 0 & \warncell{9} & 0/36 \\
1.0 & 1     & 0 & 0 & \warncell{9} & 0/36 \\
\midrule
1.1 & 0     & \goodcell{6} & 3 & 0 & 32/36 \\
1.1 & 0.001 & \goodcell{6} & 3 & 0 & 32/36 \\
1.1 & 0.01  & \goodcell{6} & 3 & 0 & 30/36 \\
1.1 & 0.05  & \goodcell{6} & 0 & \warncell{3} & 24/36 \\
1.1 & 0.2   & 0 & 0 & \warncell{9} & 0/36 \\
1.1 & 1     & 0 & 0 & \warncell{9} & 0/36 \\
\bottomrule
\end{tabular}
\end{table}

With 10\% resistance mismatch and $r=0.05$, six candidates satisfy the 1 A
limit for every state in the box, while three remain unresolved
(Table~\ref{tab:certificate-informativeness}). The selected retained candidate
has $c=s=0$; its peak-current envelope is $[0.8285,0.9667]$ A
(rounded outward). Its regret against the best candidate in the same
retained set is at most $0.417$ in the dimensionless score. The tighter
limits, 0.25 and 0.5 A, certify all nine candidates infeasible for
$r\le0.2$; the 2 A limit retains all nine for $r\le0.2$. At $r=1$, every
limit is unresolved. Thus validity alone does not imply an informative
decision, and lack of certification does not imply infeasibility.

The certificate covers the sampled horizon only, not intersample overloads
or repeated execution.
\FloatBarrier

\subsection{Comparing candidates under shared uncertainty}
\label{app:paired-candidate-bounds}

Two proposed connections start from the same uncertain system. Separate
cost intervals forget this shared starting point. For example, costs
$10+3\upsilon$ and $12+3\upsilon$, with
$\upsilon\in[-1,1]$, have overlapping intervals but differ by exactly $-2$.
This section applies dependence-preserving range analysis
\citep{stolfi2003affine} to the assignments and rewiring in a candidate query.
Absolute feasibility remains governed by Corollary~\ref{cor:query-certificate}.

\paragraph{Joint uncertainty after assignment.}
Fix the finite candidate family of Algorithm~\ref{alg:cphast_query} and a
joint physical uncertainty box, normalized as $\upsilon\in[-1,1]^m$.
Each coordinate represents one uncertain physical quantity, reused across
candidates only when it is the same quantity. Candidate-specific additions
receive distinct coordinates. The box is a joint set, not an assumption of
stochastic independence. For affine coordinate conversions and resets,
gathering retained states and inserting supplied new states gives
\[
 x_0^a(\upsilon)=d_a+D_a\upsilon,
 \qquad d_a\in\mathbb R^{n_a},\quad D_a\in\mathbb R^{n_a\times m}.
\]
The center and radii are included in $d_a,D_a$; $n_a$ may differ between
candidates. Assume exact known affine sampled dynamics
$x_{k+1}^a=F_{a,k}x_k^a+f_{a,k}$ over the fixed horizon, with prescribed inputs
included in $f_{a,k}$ and all trajectories in the region of validity.
Stacked affine readouts then have the form
$r_a(\upsilon)=\bar r_a+T_a\upsilon\in\mathbb R^{p_a}$.
For a fixed quadratic physical score, abbreviate
\begin{equation}
 J_a(\upsilon):=J_w(a;\upsilon)
 =r_a^\top W_a r_a+v_a^\top r_a+c_{0,a},
 \qquad W_a=W_a^\top\in\mathbb R^{p_a\times p_a},\quad
 v_a\in\mathbb R^{p_a}.
 \label{eq:paired-score-setup}
\end{equation}
All stage weights, normalizations, and terminal terms are fixed in this
score. Peak-current constraints are screened separately, not treated as
quadratic objectives.

\begin{proposition}[Assignment-aware candidate-difference enclosure]
\label{prop:paired-candidate-enclosure}
Under the preceding assumptions, each score is exactly
$J_a=c_a+\ell_a^\top\upsilon+\upsilon^\top Q_a\upsilon$, where
\begin{equation}
 \begin{aligned}
 Q_a&=T_a^\top W_a T_a,\qquad
 \ell_a=T_a^\top(2W_a\bar r_a+v_a),\\
 c_a&=\bar r_a^\top W_a\bar r_a+v_a^\top\bar r_a+c_{0,a}.
 \end{aligned}
 \label{eq:paired-score-coefficients}
\end{equation}
For a quadratic $p(\upsilon)=c+\ell^\top\upsilon+\upsilon^\top Q\upsilon$
with $Q=Q^\top$, define the monomial enclosure
\begin{equation}
 \begin{aligned}
 t(p)&=\sum_i|\ell_i|+2\sum_{i<j}|Q_{ij}|,\\
 \mathcal E(p)&=
 \left[c+\sum_i\min(0,Q_{ii})-t(p),\;
       c+\sum_i\max(0,Q_{ii})+t(p)\right].
 \end{aligned}
 \label{eq:paired-monomial-enclosure}
\end{equation}
Then the range of $J_a-J_b$ is contained in
$\mathcal E(J_a-J_b)$, computed by subtracting the coefficients in
Eq.~\eqref{eq:paired-score-coefficients}. With interval subtraction on the right,
\begin{equation}
 \mathcal E(J_a-J_b)\subseteq\mathcal E(J_a)-\mathcal E(J_b),
 \label{eq:paired-enclosure-inclusion}
\end{equation}
\end{proposition}

\begin{proof}
Affine propagation preserves the shared coordinates: if
$x_k^a=t_k+T_k\upsilon$, then
$t_{k+1}=F_{a,k}t_k+f_{a,k}$ and $T_{k+1}=F_{a,k}T_k$.
Stacking affine readouts and expanding Eq.~\eqref{eq:paired-score-setup}
gives Eq.~\eqref{eq:paired-score-coefficients}.
Each linear and off-diagonal monomial ranges in $[-1,1]$, whereas
$\upsilon_i^2\in[0,1]$; summing their signed ranges gives
Eq.~\eqref{eq:paired-monomial-enclosure}.
For any common monomial range $I$ and coefficients $\alpha,\beta$,
$(\alpha-\beta)I\subseteq\alpha I-\beta I$, since the right side permits
different values of that monomial. Summing these inclusions over the same
constant, linear, diagonal, and off-diagonal basis proves
Eq.~\eqref{eq:paired-enclosure-inclusion}.
\end{proof}

A strictly negative upper endpoint certifies $J_a<J_b$ throughout the joint
box; a strictly positive lower endpoint certifies the reverse.
The inclusion compares the \emph{same monomial representation}; a factored
expression or tighter marginal optimizer can do better. For any valid
individual score intervals $[L_a,U_a]$ and $[L_b,U_b]$, use
\begin{equation}
 \mathcal I_{ab}=
 \mathcal E(J_a-J_b)\cap[L_a-U_b,U_a-L_b].
 \label{eq:paired-hybrid}
\end{equation}
Both intervals contain the true difference, so their intersection is valid
and never wider than either. Containing zero leaves the ordering unresolved;
an empty intersection indicates inconsistent enclosures. For any retained
choice $a$, valid paired upper endpoints $U_{ab}^{\mathrm{pair}}$, with
$U_{aa}^{\mathrm{pair}}=0$, also give
\begin{equation}
 J_a(\upsilon)-\min_{b\in\widehat{\mathcal A}_{\mathrm{safe}}}J_b(\upsilon)
 \le\max_{b\in\widehat{\mathcal A}_{\mathrm{safe}}}U_{ab}^{\mathrm{pair}},
 \label{eq:paired-retained-regret}
\end{equation}
because the left side equals $\max_b(J_a-J_b)$ over that same set.

\paragraph{Rewiring and residual errors.}
The quadratic term cancels only when $Q_a=Q_b$. Even with shared initial
states and local laws, rewiring changes the response matrices $T_a,T_b$;
the term $\upsilon^\top(Q_a-Q_b)\upsilon$ must therefore be retained.
Shared fitted weights alone do not imply shared physical model error.
For surrogate quadratic scores with certified residuals
$|J_a-p_a|\le\rho_a$, a valid difference enclosure is
$\mathcal E(p_a-p_b)+[-\rho_a-\rho_b,\rho_a+\rho_b]$.
Nonlinear assignment, uncertain-parameter flow, and learned-law errors
require such validated remainders; they are absent from the exact known-law
case below. Numerical coefficients must also be outward enclosed through
flow construction, coefficient assembly, and interval evaluation.

\paragraph{Known-law rewiring check.}
We use the three-DGU physical laws, initial state, nine source-voltage choices,
quadratic regulation/current-sharing score, and 100-step horizon of
Appendix~\ref{app:certificate-validation}. All resistances are exactly
$1\,\Omega$. Two prospective graphs use incidence matrices
\[
 B_{\mathrm{inc}}^{(1)}=
 \begin{bmatrix}1&0\\-1&1\\0&-1\end{bmatrix},\qquad
 B_{\mathrm{inc}}^{(2)}=
 \begin{bmatrix}1&1\\-1&0\\0&-1\end{bmatrix}.
\]
The second graph moves one line's positive endpoint. Both graphs retain the
same components and eight uncertain initial voltage/current coordinates,
with identity assignment and reset. Each graph remains fixed during its
counterfactual rollout; no switching transient is modeled. The 18 candidates
yield 81 cross-graph comparisons before screening. We use 50-decimal
outward-rounded interval arithmetic and the degree-40 exponential enclosure
of Appendix~\ref{app:certificate-validation}, preserving the signed
initial-state dependence through the quadratic coefficient
construction.\footnote{\interlinepenalty=10000
Twelve exact-rational regression tests and 756 finite
reference paths check the implementation. The box-wide comparisons follow
from the interval construction, conditional on the known laws and correct
outward arithmetic, not from these finite tests.\par}

\begin{table}[H]
\centering
\small
\caption{\textbf{Shared uncertainty resolves additional rewiring comparisons.}
Number of strictly certified cross-graph orderings after the same synthetic
2 A sampled-current screen. Radius $r$ is in V for voltage coordinates and
A for current coordinates. Separate raw intervals evaluate the reference
score from state boxes; separate polynomial intervals subtract
$\mathcal E(J_a),\mathcal E(J_b)$; paired bounds use
Eq.~\eqref{eq:paired-hybrid}. Bold green marks the largest count among
nonempty comparisons, including ties. Zero eligible pairs means no admitted
comparison, not successful certification.}
\label{tab:paired-rewiring-bounds}
\setlength{\tabcolsep}{7pt}
\begin{tabular}{crrrrr}
\toprule
Radius $r$ & Retained & Eligible pairs & Separate raw & Separate polynomial & Paired \\
\midrule
0     & 18 & 81 & \goodcell{\textbf{81}} & \goodcell{\textbf{81}} & \goodcell{\textbf{81}} \\
0.001 & 18 & 81 & \goodcell{\textbf{81}} & \goodcell{\textbf{81}} & \goodcell{\textbf{81}} \\
0.01  & 18 & 81 & 72 & 75 & \goodcell{\textbf{79}} \\
0.05  & 18 & 81 & 56 & 62 & \goodcell{\textbf{74}} \\
0.2   & 18 & 81 & 6  & 32 & \goodcell{\textbf{60}} \\
1     & 0  & 0  & 0  & 0  & 0 \\
\bottomrule
\end{tabular}
\end{table}

At $r=0.05$, pairing resolves 12 more cross-graph comparisons than separate
polynomial bounds, beyond the improvement from changing the marginal
representation (Table~\ref{tab:paired-rewiring-bounds}). Direct and intersected
counts coincide in this example.

Absolute feasibility is unchanged: the
stricter 1 A screen retains only six chain candidates through $r=0.05$, so
admits no cross-graph comparison; at $r\ge0.2$ it retains none. The 0.25 and
0.5 A screens retain none at any tested radius. At $r=1$, none of the four
screens admits a candidate.

Shared uncertainty can therefore resolve which connection costs less
without making either connection more feasible. This improvement comes
from comparing the same uncertain quantities together, independently of the
model architecture; it establishes neither trained-model superiority nor
learned-observer coverage. Here the baseline encloses the reference score
directly, whereas Appendix~\ref{app:certificate-validation} uses an envelope
centered on the predictor's score.
\FloatBarrier

%==============================================================================
% APPENDIX: Planar Arm Benchmark and Diagnostics
%==============================================================================

\FloatBarrier
\Needspace{10\baselineskip}
\section{Shared Observation and Evaluation Conventions}
\label{app:experiment-details}

What the model knows at prediction time changes the task. A forecast started
once from a short history is different from tracking with fresh measurements.
Table~\ref{tab:benchmark-information-contracts} records the observations,
supplied physics and outputs for each study. The protocols that follow give
the settings needed to interpret its results, beginning with electrical
component learning in Appendix~\ref{app:dgu-learning}.
The comparisons evaluate complete procedures and do not isolate the effect
of architecture.

\subsection{Observation and Evaluation Protocols}
\label{sec:exp_setup}
Table~\ref{tab:benchmark-information-contracts} collects the observation,
supplied-input, and target-output definitions for the main studies.
For a trajectory of length $T$, let $\xi_t\in\mathbb{R}^{D_\xi}$ be the
evaluated coordinate vector. One-step MSE is
\[
\mathrm{MSE}
=
\frac{1}{(T-1)D_\xi}
\sum_t \|\hat \xi_{t+1}-\xi_{t+1}\|^2 .
\]
Mechanical tables evaluate joint positions; electrical tables report
voltage and current RMSE using the aggregation stated in their captions.
For mechanical count transfer, takeover uses five observed context frames
followed by ${N_{\mathrm{pred}}}$ open-loop predictions. Isaac's refreshed evaluation instead
uses ten-frame context and re-anchors every five steps.
The Isaac takeover exclusion rule is MSE $\ge 10^3$ per robot and seed;
refreshed means retain all five seeds. Other benchmark failure counts and
aggregation are specified with their tables.
The coupling-power diagnostic is
$\mathbb{E}[|(y^{\mathrm{port}})^\top\hat u|]$.
Robot-arm and canonical Isaac comparisons use 3 and 5 seeds, respectively,
unless a table states another count. The arm tables
report population standard deviations across their three completed runs.

\begin{table}[!htbp]
\centering
\scriptsize
\caption{\textbf{Benchmark models, supplied information, and evaluation protocols.}
The table separates component blocks, observations, supplied physics and targets.
Known laws are supplied; Partial laws are corrected from a supplied form;
law-unknown laws are learned. These labels do not say whether the layout is supplied.
Study-specific settings and ablations follow; Appendix~\ref{app:count-transfer-protocols} notes the remaining historical reproduction gaps.}
\label{tab:benchmark-information-contracts}
\label{tab:cphast-regimes-intro}
\setlength{\tabcolsep}{3pt}
\begin{tabularx}{\textwidth}{@{}>{\raggedright\arraybackslash}p{0.17\textwidth}>{\raggedright\arraybackslash}p{0.23\textwidth}>{\raggedright\arraybackslash}p{0.29\textwidth}>{\raggedright\arraybackslash}X@{}}
\toprule
\textbf{Benchmark and split} & \textbf{Observed input} & \textbf{Supplied contract and hidden quantities} & \textbf{Query and evidence} \\
\midrule
Isaac transfer: 350 train + 50 reserved validation ANYmal-D trajectories; 100 Go2 test trajectories. Final-epoch weights; no validation selection & Relative joint-position history and normalized policy action; 5 context frames for takeover, 10 for refreshed evaluation & Four shared 3-DOF leg blocks, excluding the floating base; layout and joint/command conventions supplied; the predictor receives neither target-specific physical parameters nor applied torques. Momentum, floating-base state and contact response are hidden & ${N_{\mathrm{pred}}}{=}50$ takeover and $K{=}5$ refreshed MSE; zero-shot fixed-layout embodiment transfer under a shared policy-command interface \\[2pt]

Go2 push decision: 8 development scenarios; 20 held-out scenarios & Current root/joint telemetry, contact/slip geometry, declared friction, and nine supplied commands & Separate root-aware body/four-leg model; push label, push magnitude, and future simulator state hidden & Forecast 8 steps, choose once, execute 24 steps; survival, recovery, longest-survival ranking, and shortfall \\[2pt]

Spot battery ranking: 82 overlapping 20-s windows from 5 recordings; leave-one-recording-out fits & Recorded states at 0.2-s or 1-s restarts, joint effort and arm motion; reconstructed ground inputs & Body/four shared-leg rollout; arm work recorded. Ground reconstruction uses motion within the forecast; coverage and clearance use recorded camera paths. Candidate menus pool held-out predictions from different fits & Retrospective minimum-battery-cost selection under coverage, deadline and clearance screens; 4,152 energy-discriminating menu comparisons, not independent trials \\[2pt]

Mechanical count transfer: arm trained at $N{=}4$ on 200 trajectories; 50 test trajectories generated per $N$, 20 evaluated for takeover per seed & $L_h{=}5$ position history and applied torque & Shared 1-DOF joint law; target count and chart supplied. Known/Partial supply local physics; law-unknown learns it. Coupling is fitted separately; momentum hidden in q-only rollout & ${N_{\mathrm{pred}}}{=}50$ takeover MSE under zero-shot count change \\[2pt]

Nonlinear DGU: five independent fits, each with 32 train, 8 validation, and 16 test trajectories & Calibrated charge, flux, three node voltages, source current, and fixed applied inputs & Circuit structure supplied; numerical constitutive laws withheld; full-state calibration and evaluation & Five-second voltage/current RMSE; local learning beyond a fitted-linear control, not network transfer \\[2pt]

Nonlinear electrical composition: five fits, 16 actual states and two candidate connections per fit & Full actual voltage/current state and supplied added-component state & Two four-to-five-node layouts, inputs, and line laws supplied; DGU laws learned. Component-only and source-network-calibrated fits reported separately & Two-second voltage/current RMSE, sampled peak-current error, and candidate ordering; fixed laws, no executed switch \\[2pt]

Electrical partial sensing: five fits; source 3-node chain and 4-node star; four episodes per 5-node target layout & 21 bus-voltage samples over 1 s, with 0 or 0.02 V measurement noise & Known source voltages, load currents, topology, and line coefficients; DGU and line currents, charge, and flux withheld at deployment; richer source calibration & 0.5/2 s open-loop voltage/current RMSE on chain, star, and heterogeneous cycle; numerical and learned initialization under fixed dynamics \\[2pt]

Attachment screening: 12 frozen scenarios, 5 fits, 2 attachments; 60 decisions per method & Supplied retained and added-unit states, source inputs and future demand & Fixed four-unit backbone; attach unit 5 at bus 1 or 3. Line laws and synthetic limits supplied; no retraining; prior calibration differs by method & 20-s forecasts; sampled voltage/current feasibility, then minimum peak utilization. Failures remain abstentions; no physical switching \\
\bottomrule
\end{tabularx}

\end{table}

\FloatBarrier
\Needspace{10\baselineskip}
\section{Electrical Component-Learning Protocols}
\label{app:dgu-learning}

Before connecting learned units, can we predict one unit well? We first
compare local nonlinear models, then reuse frozen laws in networks, and
finally separate state-entry failures from rollout error. These are distinct
tests: additional network calibration is identified where used. Prediction
from voltage histories is treated in Appendix~\ref{app:electrical-sensing}.

\subsection{Learning one nonlinear unit}

\paragraph{Data and information.}
The simulated reference has capacitor charge
$q_C/\mathrm{C}=2.2[(v_C/\mathrm{V})+(v_C/\mathrm{V})^3/3]$,
inductance $1.8$\,H, and resistance $1.2\,\Omega$.
Initial capacitor voltage is uniform on $[-1.5,1.5]$\,V and initial flux on $[-1,1]$\,Wb.
The applied current into the capacitor node is $0.1$\,A and source voltage is $1$\,V, both held constant.
Each fit has 32 training trajectories and eight validation trajectories of 200 transitions, plus 16 test trajectories of 500 transitions, with $\Delta t=0.01$\,s.
Calibration is noiseless and fully observed: charge, flux, three node voltages, voltage-source current, and applied inputs are available.
All learned models receive the same saved data, wiring, and component roles; the reference numerical laws are used only to generate and score trajectories.
The linear control and C-PHAST warm start are fitted from those calibration data.

\paragraph{Training and evaluation.}
The five repetitions use fresh data, model, and minibatch random streams.
Each trained arm receives 100,000 updates with batch size 128.
Combined-loss C-PHAST uses its combined objective throughout; constraint-first C-PHAST and N-PHDAE use 25,000 measured-constraint updates followed by 75,000 combined-loss updates, each with its own losses.
The C-PHAST arms start from identical installed weights and use the same minibatch sequence within each fit.
C-PHAST uses Adam at $10^{-4}$; N-PHDAE retains its Adam/cosine schedule starting at $10^{-4}$ and the pinned author networks and numerical implementation.
The linear control receives no neural updates.
We evaluate the fixed final checkpoints, without validation-based selection, on five-second open-loop test rollouts.
Capacitor-voltage ($e_3$) and inductor-current RMSE are computed separately over all test paths and steps, excluding time zero. The measured source-current channel has the opposite sign to inductor current; this sign convention does not change its RMSE.
If any path fails, the fit's all-path aggregate is unavailable rather than replaced by a successful-subset score.

\paragraph{Compositional pHNN component evaluation.}
\label{app:phnn-component-evaluation}
We add the local model from the authors' compositional pHNN implementation~\citep{neary2023compositional}.
Its Hamiltonian is a two-hidden-layer tanh network with 32 units per layer;
dissipation is a learned constant positive-semidefinite matrix. The canonical
skew matrix and input map are supplied. The model has 1,188 parameters, all
optimized. Five fresh fits use the same source trajectories and 100,000
updates, with batch size 128 and Adam at $10^{-3}$. The original loss predicts
the next charge and flux; no voltage/current or constitutive loss is added.
This differs from C-PHAST's data-fitted warm start and combined objectives.

The fixed final compositional pHNN checkpoints are also the component models used in
Table~\ref{tab:nonlinear-composition-comparison}. For
Table~\ref{tab:nonlinear-dgu-five-fit}, each rollout starts from the measured
test charge and flux, as do the C-PHAST rollouts. N-PHDAE retains those storage
coordinates while solving for consistent algebraic values. Compositional pHNN uses its
original RK4 transition at $\Delta t=0.01$\,s and the learned Hamiltonian
gradient to read out capacitor voltage and inductor current.
The physical-to-storage inversion used in the composition study is absent
from this component test. The same 16 held-out trajectories, 500 future
samples per trajectory, and all-path failure rule apply to every fit.

\paragraph{Results.}
% Existing cells retained from sealed full_v1 records; Compositional pHNN cells generated by docs/revisions/phnn_tables_20261010/build_component_table.py.
\begin{table}[!htbp]
\centering\small
\caption{\textbf{Learning unknown nonlinear DGU laws.}
C-PHAST is evaluated in its single-DGU configuration; all learners receive circuit structure and full-state calibration data, but not numerical constitutive laws.
Combined loss fits physical-consistency and prediction terms together;
constraint-first begins with physical-consistency pretraining.
Each cell is capacitor-voltage ($e_3$) RMSE (mV) / inductor-current RMSE (mA); lower is better.
Errors pool the 16 held-out, five-second rollouts within each fit and exclude time zero.
A fit is the repetition unit. The median and range include all five fits;
a failed path makes the entire N-PHDAE fit and its five-fit summary unavailable.
Compositional pHNN retains its original storage-transition loss; training procedures differ as detailed in Appendix~\ref{app:phnn-component-evaluation}. Best available errors are bold within each row and metric.}
\label{tab:nonlinear-dgu-five-fit}
\setlength{\tabcolsep}{3pt}
\renewcommand{\arraystretch}{1.12}
\begin{tabular}{lrrrrr}
\toprule
\rowcolor{cpblue!12}
\textbf{Fit} & \textbf{Fitted linear} & \shortstack{\textbf{Fresh}\\\textbf{N-PHDAE}} & \shortstack{\textbf{Compositional}\\\textbf{pHNN}} & \shortstack{\textbf{C-PHAST}\\\textbf{Combined loss}} & \shortstack{\textbf{C-PHAST}\\\textbf{Constraint-first}} \\
\midrule
1 & 100.6 / 54.38 & 1.353 / 2.327 & 58.83 / 44.27 & \goodcell{\textbf{0.1282} / \textbf{0.05257}} & 0.131 / 0.0581 \\
2 & 102.2 / 57.12 & 1.427 / 2.211 & 51.7 / 36.27 & 0.3435 / 0.2245 & \goodcell{\textbf{0.3428} / \textbf{0.1857}} \\
3 & 81.99 / 42.61 & \badcell{unavailable$^{\dagger}$} & 46.98 / 25.22 & 1.666 / 1.103 & \goodcell{\textbf{1.665} / \textbf{1.101}} \\
4 & 94.71 / 54.89 & 4.224 / 2.507 & 67.56 / 34.8 & \goodcell{\textbf{3.192} / \textbf{1.855}} & 3.197 / 1.905 \\
5 & 103.2 / 63.24 & 10.01 / 6.172 & 53.78 / 29.39 & \goodcell{1.225 / \textbf{0.7399}} & \goodcell{\textbf{1.216} / 0.746} \\
\midrule
Median & 100.6 / 54.89 & \badcell{unavailable$^{\dagger}$} & 53.78 / 34.8 & \goodcell{1.225 / \textbf{0.7399}} & \goodcell{\textbf{1.216} / 0.746} \\
Minimum & 81.99 / 42.61 & \badcell{unavailable$^{\dagger}$} & 46.98 / 25.22 & \goodcell{\textbf{0.1282} / \textbf{0.05257}} & 0.131 / 0.0581 \\
Maximum & 103.2 / 63.24 & \badcell{unavailable$^{\dagger}$} & 67.56 / 44.27 & \goodcell{\textbf{3.192} / \textbf{1.855}} & 3.197 / 1.905 \\
\bottomrule
\end{tabular}
\par\smallskip
\begin{minipage}{\linewidth}\footnotesize
$^{\dagger}$Fit 3: the initial algebraic consistency solve failed on one of 16 paths.
Across all fits, N-PHDAE completed 79/80 test paths; each C-PHAST arm and compositional pHNN completed 80/80.
Both C-PHAST schedules have \textbf{2,407 total parameters}, of which 2,404 are optimized;
N-PHDAE has \textbf{31,203 total parameters}, all optimized; compositional pHNN has \textbf{1,188}, all optimized.
\end{minipage}
\end{table}

Across the five local fits, compositional pHNN's voltage RMSE ranges from
46.98 to 67.56\,mV and its current RMSE from 25.22 to 44.27\,mA; both
improve on the fitted-linear control in every fit.
N-PHDAE also improves on the linear control in its four complete fits.
The local nonlinear models have 1,188 parameters for compositional pHNN,
2,407 for C-PHAST and 31,203 for N-PHDAE; the approximately thirteenfold
parameter reduction applies only to the last comparison.

Constraint-first training has no consistent effect on final accuracy.
Relative to combined-loss C-PHAST, constraint-first C-PHAST's voltage RMSE changes by $-0.77$\% to $+2.14$\% (median $-0.08$\%), and current RMSE by $-17.26$\% to $+10.52$\% (median $+0.82$\%).
No equivalence margin was specified, so these results do not establish equivalence.
Constraint-first training records 9.5--22.1\% less fitting time across the five runs, but other workloads were present and the timings exclude validation/checkpoint diagnostics; they do not establish a controlled speedup.

The gain is predictive improvement beyond a fitted linear approximation under
full-state calibration and fixed inputs. The methods differ in function family,
initialization, loss, optimizer and integrator, so equal data and update counts
do not isolate architecture or match compute. The following network tests are
needed to assess reuse; the local result alone does not identify unique laws
or establish prediction under new inputs, partial sensing or reconfiguration.

\subsection{Linear controls: initialization and network reuse}
\paragraph{Fitted initialization.}
A reconstructed linear-DGU benchmark tests component fitting on noiseless, fully observed data with fixed source inputs and one reference parameter set.
Each paired fit uses 30 training trajectories of 1,000 samples and ten evaluation trajectories of 10,000 samples at $\Delta t=0.01$\,s. Thus its approximately 100-second evaluation is separate from the five-second nonlinear study above.
Each learner completes 100,000 updates in each of five independent paired fits using matched data.
C-PHAST has lower voltage and current rollout root-mean-square error in all five fits than the authors' N-PHDAE implementation, both from measured starting states and after making the initial algebraic variables consistent with N-PHDAE's learned laws.
Trainable parameter counts are 2,404 and 31,203, respectively.
A data-fitted linear warm start already outperforms both N-PHDAE initialization modes; neural refinement further reduces its voltage and current errors by median paired values of 67\% and 14\%.
This compares complete fitting procedures with different function families, initializations, objectives, integrators, and compute, rather than isolating the effect of architecture or parameter count.
It is an isolated-component reconstruction, not a replay of published figures or evidence of composition, partial-sensing, or decision superiority.

\paragraph{Ten-DGU composition and numerical refinement.}
\phantomsection
\label{app:ten-dgu-composition}
\label{sec:results:ten-dgu-composition}

\begin{table}[!htbp]
\centering\small
\caption{\textbf{Ten-DGU composition without network retraining.}
Voltage RMSE pools ten capacitor-voltage channels and 499 future samples
from one five-second trajectory. Each learned method reuses one frozen
component checkpoint across all nodes. The known-law PHAST row is a numerical
control, not a learned comparator. Methods retain their own integrators and
different substep counts; this is not a matched-compute comparison.}
\label{tab:ten-dgu-composition}
\begin{tabular}{@{}lr@{}}
\toprule
\textbf{Model} & \textbf{Voltage RMSE (mV)} $\downarrow$ \\
\midrule
N-PHDAE & 14.26693 \\
Composed PHAST & \textbf{0.475286} \\
PHAST, known laws & 0.475253 \\
\bottomrule
\end{tabular}
\end{table}
The separate composition experiment uses a complete graph of ten identical
linear DGUs and 45 RL lines. Reference DGU parameters are $C=2.2$ F,
$L=1.8$ H, and $R=1.2\,\Omega$; these numerical laws are withheld from the
learned component fits. The line resistances and inductances are independently
sampled uniformly from $[0.1,2]$ in ohms and henries, respectively, and supplied
to both composed models. Source voltages are fixed at 1 V and load currents
are sampled uniformly from $[0.1,1]$ A and held constant.
Each method's single local checkpoint is fitted on the same 30 full-state
trajectories of 1,000 samples, with 100,000 updates and a 25,000/75,000
constraint-first schedule. This one-fit reconstruction is separate from the
five-fit linear control above and the nonlinear experiment in
Table~\ref{tab:nonlinear-dgu-five-fit}.

At deployment, each method copies its own frozen checkpoint to all ten nodes
and uses the supplied interconnection, without network fitting.
Initial DGU charges, DGU fluxes, and line fluxes are sampled uniformly from
$[-0.5,0.5]$ in their respective units. N-PHDAE solves compatible algebraic
initial values; PHAST uses the same initial storage values with its own
constitutive readouts. The reference uses the authors' adaptive network
integrator. Predictions are scored at 500 equally spaced times from zero to
five seconds, excluding time zero; voltage RMSE pools the remaining 499
samples and all ten capacitor-voltage channels. Only one network realization,
one initial condition, and one fitted checkpoint per method are evaluated.

The primary N-PHDAE prediction uses one RK4 step per output interval;
PHAST uses its native network transition with two effective substeps.
A fixed-checkpoint diagnostic doubles and quadruples those counts without
training or reference-state feedback. N-PHDAE's voltage RMSE is 14.26693,
14.28139, and 14.28441 mV at the three resolutions; PHAST's is 0.475286,
0.236616, and 0.118077 mV. The corresponding known-law PHAST errors are
0.475253, 0.236579, and 0.118035 mV.
The close agreement with the known-law control and decreasing PHAST error
indicate a numerical limitation in this instance, rather than an additional
nonlinear-learning gain. Different integrators and substep counts do not
establish compute parity. This reconstructs the released-code composition
of one reused checkpoint, not the paper's exact published trajectories or
a network of ten separately trained component models.

\subsection{Nonlinear composition and candidate comparison}
\label{app:nonlinear-composition}
Table~\ref{tab:nonlinear-composition-per-fit} gives the full per-fit breakdown
summarized in Table~\ref{tab:nonlinear-composition-comparison}, using the
candidate definition
$a=(\kappa,u_{0:{N_{\mathrm{pred}}}-1})$ from Section~\ref{sec:method:query}.

% Full per-fit component-only results moved to Appendix I.3 (exact numbers retained).
\begin{table}[!htbp]
\centering\small
\caption{\textbf{Per-fit unseen five-unit composition from component-only training.}
The first three error columns are voltage and current RMSE; peak error is the
absolute error in the largest sampled absolute line current. All exclude time
zero. Each row averages per-trajectory errors within one fit, with no network
calibration. C-PHAST uses explicit-midpoint coupling. Each fit has
16 starting states and two candidates (32 trajectories). Ordering counts
correct orderings among valid, reference-resolved pairs; reference gaps at most
0.002\,mA are unresolved. Bold marks lower errors only within complete
paired fits.}
\label{tab:nonlinear-composition-per-fit}
\setlength{\tabcolsep}{3.5pt}
\renewcommand{\arraystretch}{1.10}
\begin{tabular}{@{}lrrrrrr@{}}
\toprule
\textbf{Fit / method} & \shortstack{\textbf{Voltage}\\(mV)} & \shortstack{\textbf{DGU current}\\(mA)} & \shortstack{\textbf{Line current}\\(mA)} & \shortstack{\textbf{Peak error}\\(mA)} & \shortstack{\textbf{Qualified}\\\textbf{branches}} & \shortstack{\textbf{Correct}\\\textbf{orderings}} \\
\midrule
1 / Compositional pHNN & 13.02 & 21.13 & 15.15 & 8.929 & 32/32 & 16/16 \\
\rowcolor{cpgreen!20}
1 / C-PHAST & \textbf{0.1237} & \textbf{0.04041} & \textbf{0.1337} & \textbf{0.05838} & 32/32 & 16/16 \\
\addlinespace[2pt]
2 / Compositional pHNN & 12.48 & 20.50 & 15.13 & 8.036 & 32/32 & 16/16 \\
\rowcolor{cpgreen!20}
2 / C-PHAST & \textbf{0.2512} & \textbf{0.08510} & \textbf{0.2744} & \textbf{0.09036} & 32/32 & 16/16 \\
\addlinespace[2pt]
3 / Compositional pHNN$^{\dagger}$ & 8.033 & 11.57 & 8.544 & 5.109 & 22/32 & 11/11 \\
\rowcolor{cpgreen!20}
3 / C-PHAST & 0.3859 & 0.1393 & 0.3652 & 0.3918 & 32/32 & 16/16 \\
\addlinespace[2pt]
4 / Compositional pHNN & 10.43 & 16.01 & 14.48 & 6.920 & 32/32 & 16/16 \\
\rowcolor{cpgreen!20}
4 / C-PHAST & \textbf{0.1388} & \textbf{0.05030} & \textbf{0.1610} & \textbf{0.1068} & 32/32 & 16/16 \\
\addlinespace[2pt]
5 / Compositional pHNN & 11.19 & 17.68 & 14.65 & 7.842 & 32/32 & 15/16 \\
\rowcolor{cpgreen!20}
5 / C-PHAST & \textbf{0.2122} & \textbf{0.07449} & \textbf{0.1624} & \textbf{0.08842} & 32/32 & 16/16 \\
\bottomrule
\end{tabular}
\par\smallskip
\begin{minipage}{\linewidth}\footnotesize
$^{\dagger}$The compositional pHNN fit-3 errors use only 22 successful trajectories; ten
initialization failures exclude five of its 16 candidate pairs. This row is
conditional, not a paired comparison with the complete C-PHAST fit. No
five-fit aggregate is reported.
\end{minipage}
\end{table}

The actual four-DGU chain has edges $(0,1),(1,2),(2,3)$. Each candidate adds
the same DGU and line, connecting the new unit to bus 0 or bus 2. Existing
line resistances are $0.3,0.4,0.5\,\Omega$ and inductances are all $0.8$\,H;
the added line has resistance $0.4\,\Omega$ and inductance $0.8$\,H.
These line laws and both layouts are supplied. Numerical DGU laws remain
withheld from the learned predictors.

For each of five fits, 16 simulated actual-system episodes supply a complete
physical state after one second. Initial episode voltages are sampled from
$[0.5,1.3]$\,V, DGU currents from $[-0.25,0.35]$\,A, and line currents from
$[-0.1,0.1]$\,A. Loads in $[0.05,0.2]$\,A and source voltages in
$[0.9,1.2]$\,V remain fixed within a candidate rollout.
Each model maps the actual physical state to its own storage coordinates,
retains those coordinates for existing components, and assigns the supplied
state of the added DGU and line. No history estimator is used.
Both candidate futures run for 200 steps at $\Delta t=0.01$\,s with fixed laws.
The separately integrated physical reference is checked by comparing DOP853
and refined RK45 solutions; scores use the saved refined reference.

Table~\ref{tab:nonlinear-composition-comparison} uses only isolated-component fits.
C-PHAST uses the constraint-first
fits and explicit-midpoint coupling from Appendix~\ref{app:method:dgu-numerics}.
Compositional pHNN retains the authors' local Hamiltonian model, network assembly,
and RK4 transition.
An external quadratic-energy factory supplies the known RL-line laws;
the supplied incidence matrix defines their interconnection with the DGUs.
Every DGU copy shares the same fitted Hamiltonian and dissipation parameters.
For compositional pHNN, state entry solves the learned energy-gradient equations with a fixed
zero start, an analytic Hessian, and the function-evaluation limit set to 100;
the accepted physical residual is at most $10^{-7}$ in volts or amperes.
Ten branches in fit 3 fail this declared procedure: eight involve the added
DGU, and two an existing DGU. They remain failed outcomes; this does not show
that an inverse is mathematically absent. No solver settings were changed
after inspecting the outcomes. This comparison reuses the roots previously
examined in the source-network-calibrated study below and is descriptive.

\paragraph{Additional source-network calibration.}
\label{app:nonlinear-composition-calibrated}
Table~\ref{tab:nonlinear-composition-calibrated} instead uses checkpoints
with 10,000 additional calibration updates
on three- and four-node source networks. C-PHAST uses the Euler-coupling
transition in Appendix~\ref{app:electrical-sensing:numerics} for both calibration
and evaluation, including its first-order qualification; the local
implicit-midpoint core is unchanged. Its two N-PHDAE variants share
weights and retain the disclosed physical-state initialization and
composed-training extensions. The original-integrator variant uses the
authors' RK4 step. The corrected variant then solves the algebraic equations
while preserving charge and flux, and carries that correction into the next
step. The original-integrator trajectories are finite but all fail the
$10^{-6}$ algebraic-residual check; their errors remain diagnostic.
C-PHAST and corrected N-PHDAE pass the respective numerical checks on all
160 branches. Residuals of different model equations are not accuracy ratios.

\begin{table}[!htbp]
\centering\small
\caption{\textbf{Composition after additional source-network calibration.}
Means across five fits, each with 16 starting states and two candidates.
Voltage and current columns give RMSE; peak error is the absolute error in
the largest sampled absolute line current. All errors exclude time zero.
C-PHAST uses Euler coupling. Both N-PHDAE variants include the study's
initialization and source-network fitting extensions; the corrected variant
also changes the integration procedure. This is separate from the
component-only comparison in Table~\ref{tab:nonlinear-composition-comparison}.}
\label{tab:nonlinear-composition-calibrated}
\setlength{\tabcolsep}{3.5pt}
\begin{tabular}{@{}lrrrrrr@{}}
\toprule
Method & \shortstack{Voltage\\(mV)} & \shortstack{DGU current\\(mA)} & \shortstack{Line current\\(mA)} & \shortstack{Peak error\\(mA)} & \shortstack{Qualified\\branches} & \shortstack{Correct\\orderings} \\
\midrule
\textcolor{black!60}{N-PHDAE, uncorrected} & \textcolor{black!60}{0.4123} & \textcolor{black!60}{0.1665} & \textcolor{black!60}{0.3549} & \textcolor{black!60}{0.2763} & \textcolor{black!60}{0/160} & \textcolor{black!60}{--} \\
N-PHDAE, corrected & 0.4116 & 0.166 & 0.3549 & 0.2763 & 160/160 & 80/80 \\
C-PHAST & 0.1479 & 0.0494 & 0.2538 & 0.2663 & 160/160 & 80/80 \\
\bottomrule
\end{tabular}
\par\smallskip
\begin{minipage}{\linewidth}\footnotesize
The gray row contains finite but algebraically unqualified trajectories;
its 80/80 finite-path orderings are diagnostic, not qualified outcomes.
Reference peak gaps at most 0.002\,mA are unresolved. The prespecified
peak-current improvement criterion is not met; both qualified methods
correctly order 80/80 pairs.
\end{minipage}
\end{table}

C-PHAST reduces mean voltage, DGU-current and line-current RMSE by
64.06\%, 70.25\% and 28.50\%, respectively, relative to corrected N-PHDAE.
The different calibration and numerical protocols prevent a pooled ranking
with the component-only study.

Trajectory RMSE excludes time zero and is first computed within each branch,
then averaged over the 32 branches in a fit. Peak error is the absolute error
in the maximum absolute line current across all lines and future samples.
Candidate ordering compares these peaks; reference differences no larger
than $2\times10^{-6}$\,A are unresolved. The source-network-calibrated table
averages the five fit means; the component-only table retains all fit rows
and labels the incomplete fit's conditional mean. The calibrated study's
primary criterion requires positive peak-error improvement
in every fit, at least $0.01$\,mA mean improvement, and at least 10\% relative
improvement. It is not met: the corrected-baseline contrast improves in
three of five fits, by $0.009993$\,mA (3.62\%) on average.
The secondary trajectory errors and ordering scores do not replace this
primary result. Both studies evaluate full-state candidate prediction;
neither executes a topology switch or certifies overload avoidance.

\paragraph{Effect of the coupling integrator.}
To separate numerical error from the learned laws, we compare explicit midpoint
with Euler coupling on the same candidate bank, using the five constraint-first
component-only fits. Component parameters, initial storage states, inputs, local
DGU updates, step durations, scoring times, and physical references are identical;
only the coupling half-step changes. Both schemes qualify on all 160 trajectories.
Midpoint reduces each of the four fit-level errors in all five fits. Median
paired reductions are 11.0\% for voltage RMSE, 7.1\% for DGU-current RMSE,
32.5\% for line-current RMSE, and 69.6\% for sampled peak-current error.
The corresponding numbers of improved individual trajectories are 139, 126,
120, and 149 out of 160: improvement of every fit mean does not imply improvement
on every trajectory. Midpoint requires two coupling-field evaluations per
half-step instead of one, with the same number of local DGU and implicit-solver
calls. This comparison isolates the coupling discretization at fixed learned
laws; it does not establish a convergence rate, a gain on fresh candidate
networks, or improved decision performance.

\subsection{Supplied-state comparison with original baselines}
\label{app:supplied-state}
\label{sec:results:supplied-state}

Supplying the starting state removes history estimation, but not necessarily
conversion into a model's coordinates. We test both supplied charges/fluxes
and supplied voltages/currents to separate this entry problem from prediction.
Table~\ref{tab:supplied-state-original-baselines} reuses the fixed three-DGU
network, calibration banks and 40 evaluation episodes (five fits $\times$ eight)
of the CT-SUBNET comparison (Appendix~\ref{app:electrical-sensing}). Each
calibration bank has 16 training and 8 validation trajectories with 40 permitted
samples each, and provides physical and storage states and resistor drops; the
fitting objectives use these labels differently. Wiring, ports and line laws are
supplied, and the numerical DGU laws are withheld. Compositional pHNN and N-PHDAE
are trained for 10,000 updates with their authors' objectives at pinned author
commits; the C-PHAST fits are the 10,000-update fits of the CT-SUBNET comparison.
All weights are frozen before evaluation.

Each episode starts at physical time 1\,s and holds the recorded inputs for 200
steps of 0.01\,s. Errors are scored at 40 times from 1.05 to 3.00\,s, excluding the
supplied time. The charge/flux condition supplies the eight true storage
coordinates: three capacitor charges, three DGU fluxes and two line fluxes. The
voltage/current condition supplies the corresponding true physical values, which
each method converts through its learned laws. There is no observation history or
measurement noise. Every planned forecast stays in its denominator, and any failure
makes the five-fit mean unavailable.

% Values: experiment_sandboxes/supplied_state_originals_20261025/report/summary.json
% (compositional pHNN, C-PHAST) and supplied_state_consistency_20261025/report/summary.json
% (N-PHDAE, arm "consistent"); 2 s horizon, supplied charge/flux condition.
\begin{table}[!htbp]
\centering\small
\caption{\textbf{Supplied-state forecasts with the baselines' original objectives and solvers.}
Fixed three-DGU network, 2\,s forecasts from the true charges and fluxes under recorded
inputs. Each cell is the mean episode RMSE within a fit; voltage pools the three DGU
voltages and current pools three DGU and two line currents. N-PHDAE uses its authors'
repeated-consistency option. Each cell averages eight completed forecasts except the
daggered N-PHDAE fit-2 cells, which use one. Bold marks the lowest error in each fit
among methods that complete all eight forecasts; the five-fit mean is the mean
$\pm$ sample standard deviation of fit means. The lower block counts completed forecasts
out of 40 per method and supplied-state condition. The test bank was inspected before
this analysis, so the comparison is descriptive.}
\label{tab:supplied-state-original-baselines}
\setlength{\tabcolsep}{3.5pt}
\renewcommand{\arraystretch}{1.10}
\begin{tabular}{@{}lrrrrrr@{}}
\toprule
& \multicolumn{2}{c}{\textbf{Compositional pHNN}} & \multicolumn{2}{c}{\textbf{N-PHDAE}} & \multicolumn{2}{c}{\textbf{C-PHAST}} \\
\cmidrule(lr){2-3}\cmidrule(lr){4-5}\cmidrule(l){6-7}
\textbf{Fit} & V (mV) & I (mA) & V (mV) & I (mA) & V (mV) & I (mA) \\
\midrule
1 & 169.71 & 45.64 & 3.84 & 11.02 & \textbf{0.90} & \textbf{0.63} \\
2 & 144.92 & 48.31 & 1062.90$^{\dagger}$ & 289.75$^{\dagger}$ & \textbf{1.35} & \textbf{0.89} \\
3 & 183.61 & 91.85 & 3.67 & 3.35 & \textbf{0.81} & \textbf{0.35} \\
4 & 212.46 & 77.81 & 3.97 & 9.82 & \textbf{1.33} & \textbf{0.90} \\
5 & 254.14 & 142.45 & 6.83 & 16.14 & \textbf{1.06} & \textbf{0.63} \\
Five-fit mean & 192.97 $\pm$ 42.01 & 81.21 $\pm$ 39.44 & -- & -- & \textbf{1.09 $\pm$ 0.25} & \textbf{0.68 $\pm$ 0.23} \\
\midrule
\multicolumn{7}{@{}l}{\textbf{Completed forecasts}} \\
True charge/flux & \multicolumn{2}{c}{40/40} & \multicolumn{2}{c}{33/40} & \multicolumn{2}{c}{\textbf{40/40}} \\
True voltage/current & \multicolumn{2}{c}{19/40} & \multicolumn{2}{c}{26/40} & \multicolumn{2}{c}{\textbf{40/40}} \\
\bottomrule
\end{tabular}
\end{table}

From supplied charges and fluxes, the five-fit mean current RMSE is
0.68\,mA for C-PHAST and 81.21\,mA for compositional pHNN. N-PHDAE has
no complete five-fit mean because fit 2 completes only one of eight forecasts.
C-PHAST has lower voltage and current error in all five compositional pHNN
fits and all four complete N-PHDAE fits. Across both state-entry conditions,
C-PHAST completes 80/80 forecasts versus 59/80 for each baseline.
C-PHAST uses Euler coupling. This previously inspected test bank supports
a descriptive comparison, not matched compute, objectives or convergence.

\begin{table}[!htbp]
\centering\small
\caption{\textbf{N-PHDAE settings in the supplied-state comparison.} Completed /
constraint-qualified forecasts out of 40 per supplied-state condition. A forecast
is qualified when its maximum absolute algebraic residual is at most $10^{-6}$ over
every returned state, including entry.}
\label{tab:supplied-state-nphdae-arms}
\setlength{\tabcolsep}{4pt}
\begin{tabular}{@{}llcc@{}}
\toprule
\textbf{Arm} & \textbf{Setting} & \textbf{Charge/flux} & \textbf{Voltage/current} \\
\midrule
A & Saved setting: consistency solve at entry, then unprojected RK4 & 37 / 0 & 26 / 0 \\
B & A with a bounded state-entry adapter & 38 / 0 & 26 / 0 \\
C & B with the authors' repeated-consistency option & 33 / 33 & 26 / 26 \\
\bottomrule
\end{tabular}
\end{table}

N-PHDAE is evaluated in the three arms of Table~\ref{tab:supplied-state-nphdae-arms}.
Arm A, the authors' saved setting, solves the algebraic states once at entry and
then integrates with unprojected RK4. Arm B replaces the entry guess with a bounded
scalar adapter whose search domains come from training data. Arm C additionally
corrects the algebraic states after each step through the authors'
repeated-consistency option; only this arm produces qualified forecasts, and the
comparison table reports it. The residuals are in the model's mixed equation units, so
qualification is a numerical check. This option differs from the study-specific
per-step correction of Table~\ref{tab:nonlinear-composition-calibrated}.

All seven arm-C failures with supplied charges and fluxes occur in fit 2. Four
stop because the upstream solver reports insufficient progress although the
terminal residual is near $10^{-16}$, one stops with an unresolved residual of
about $3.7\times10^{-3}$, and two fail during state entry. With supplied voltages
and currents, all 21 compositional pHNN failures and all 14 N-PHDAE failures occur
during state entry. Accepting the four near-zero-residual states and continuing
their forecasts is untested. With supplied voltages and currents, C-PHAST's
five-fit mean current RMSE is 0.90\,mA, the supplied-state diagnostic of
Section~\ref{sec:results:sensing-qualification}.

\FloatBarrier
\Needspace{10\baselineskip}
\section{Supplied-State Attachment Screening}
\label{app:attachment-screen}

Where should a new unit connect when one line is already heavily loaded?
The backbone is $1$--$2$--$3$--$4$;
configuration A connects unit 5 to bus 1, and B connects it to bus 3.
The source inputs, future demand, retained states and added-unit state are
shared. Only the attachment changes within the candidate $a=(\kappa,u)$
of Section~\ref{sec:method:query}. The score is peak utilization, not the
time-integrated task cost:
\begin{equation}
 U(a)=\max_{e,\,t\in[0,T]}\frac{|i_e^a(t)|}{I_{e,\max}},\qquad
 a^\star\in\arg\min_{a\in\mathcal A_{\mathrm{pass}}} U(a).
 \label{eq:attachment-utilization}
\end{equation}
Here $e$ indexes lines, $i_e^a$ is their predicted current, $I_{e,\max}$ is
the corresponding current limit, and $\mathcal A_{\mathrm{pass}}$ contains
attachments passing every current and bus-voltage screen over the horizon.
Reported maxima and screens use the saved sampling grids, including time zero:
nominally 0.01 s for forecasts and 0.001 s for the reference. They do not
certify between-sample feasibility.
If neither passes, the decision is to reject both. If a required forecast is
unavailable or unresolved at a screening boundary, the paired comparison
abstains. Utilization differences no greater than $5\times10^{-5}$ are ties.
The independent reference uses
the same rule and inputs.

The horizon is 20 s. Line 2--3 has a 0.4 A limit, other lines have 0.8 A
limits, and all bus voltages must stay in $[0.5,1.3]$ V.
The frozen grid crosses initial corridor loadings $\{50,65,80\}\%$ and
future-demand multipliers $\{1,1.15,1.30,1.45\}$;
12 scenarios, five fits and two attachments give 120 forecasts and 60 paired
decisions per method. Table~\ref{tab:attachment-screen} retains every attempt.
Initial states are four-bus equilibria at the designated corridor loading;
at time zero the demand multiplier is applied to buses 3 and 4 and held fixed.
Forecast qualification requires successful state conversion and a complete,
finite trajectory satisfying the protocol's numerical/constraint checks;
it does not require passing the task's operating limits. An overload prediction
can therefore be a qualified, correct forecast.
The frozen tolerances are $10^{-7}$ for physical state roundtrip,
$10^{-8}$ for retained storage, $10^{-7}$ for entry constraints,
$10^{-6}$ for path constraints and $10^{-6}$ for native midpoint residuals.
Screens within $2\times10^{-5}$ A or $2\times10^{-6}$ V of a boundary
remain unresolved.

N-PHDAE's 82 unqualified attempts comprise 80 bounded current-to-flux
adapter-entry failures before candidate initialization and two strict
consistency-solver failures. The former are failures under the frozen
conversion policy, not evidence that no physical solution exists.
Among its 18 resolved pairs, the
selected action agrees with the reference in all 18, while the full feasible
set agrees in 16. Decision agreement and correct classification of every
attachment are therefore different metrics.
C-PHAST and compositional pHNN use their final 100,000-update
isolated-component fits; N-PHDAE uses its final 10,000-update fits from local
samples extracted from three-unit network trajectories. No target fitting or
checkpoint selection is performed. The supplied loads extend beyond the
earlier isolated-component sampling range. The original N-PHDAE consistency
solver is retained; no corrective projection or replacement solver is used.

Figure~\ref{fig:reconfiguration-question} uses the previously selected
illustration with 65\% initial corridor utilization and a 1.45 future-demand
multiplier. It was selected from reference outcomes because A and no-addition
fail while B passes, before comparing the model forecasts. Fit 1 is shown by
identifier, not by its error. The forecast/reference peaks on line 2--3 are
457.511/457.575 mA for A and 330.628/330.557 mA for B. All saved samples are
plotted on common axes without smoothing, at 0.01 s for the forecast and
0.001 s for the reference. This is an illustrative decision, not a
representative-case estimate. At the tighter 80\% corridor loading with the
1.45 future-demand multiplier (Fit~1), attachment~B crosses the 400~mA limit
in the reference (404.54~mA, rounded to 404.5~mA): C-PHAST catches the
overload (404.62~mA, fail) whereas compositional pHNN under-predicts it
below threshold (395.31~mA, pass). The complete campaign above supplies the
comparison; the figure's equipment rendering is conceptual.

\FloatBarrier
\Needspace{10\baselineskip}
\section{Electrical partial-sensing protocol and observer ablations}
\label{app:electrical-sensing}
Can voltage history reveal the currents needed to start a forecast? First we
check whether those currents are distinguishable at all. We then hold the
learned dynamics fixed and compare numerical history fitting with learned
initializers on larger networks. The final study compares C-PHAST with
CT-SUBNET on a fixed three-unit network, using fresh fits and a smaller
calibration set (Appendix~\ref{app:ct-subnet-sensing}).

\paragraph{Which hidden currents can voltage history reveal?}
\label{app:electrical-observability-control}
A separate known-law qualification tests whether voltage history can determine hidden currents.
It uses known linear DGU laws and observes all bus voltages on three-node networks; DGU and line currents are hidden.
The finite-horizon state-to-voltage sensitivity has rank 8/8 on the tested tree, but rank 8/9 on a symmetric cycle with equal line decay rates.
An explicit circulating-current perturbation leaves voltage trajectories equal to numerical precision: the maximum voltage difference is $4.44\times10^{-16}$\,V, despite initial branch-current differences of magnitude $0.577$\,A.
This is a property of the declared symmetric fixture, not a claim that every cycle is unobservable.
The learned-model evaluation in Section~\ref{sec:results:sensing-qualification} keeps this information limitation separate from prediction error.

\subsection{Measurements and evaluation}
For a network with $n$ DGUs and $m$ lines, only the bus-voltage history is observed:
\begin{equation}
 \tilde v_{i,k}=v_i(t_k)+\epsilon_{i,k},\qquad
 \epsilon_{i,k}\overset{\mathrm{iid}}{\sim}\mathcal N(0,\sigma_v^2).
 \label{eq:electrical-sensing-noise}
\end{equation}
Here $i=1,\ldots,n$, $k=0,\ldots,20$, and
$t_k=\tau_t-1+0.05k$ seconds, where $\tau_t$ is the physical query time.
We use $\sigma_v=0$ or $0.02$\,V, the latter 2\% of the 1\,V reference.
Noise affects the measurements only; the simulated dynamics and scoring targets are unchanged.
DGU inductor currents and line currents are withheld, as are charge and flux.
Source voltages, load currents, wiring, line resistance and inductance, and the assumed noise scale remain supplied.
In particular, known load current is an external input, distinct from the unmeasured DGU and line currents.

Each estimate initializes one open-loop prediction with $\Delta t=0.01$\,s, scored over 50 and 200 steps.
No future measurements enter the prediction; controls are constant within each episode.
The same trajectory and noise draws are used for all initialization variants.
Five independently fitted dynamics checkpoints, each calibrated on a three-node chain and four-node star, remain frozen at their final 10,000-update state (Appendix~\ref{app:method:source-calibration}). Each fit uses 16 training and eight validation trajectories per source graph, with 200 transitions per trajectory.
New observers use the training trajectories only, with windows ending at steps 100, 125, 150, and 175: 64 windows per graph from 16 independent trajectories, not 64 independent trajectories.
Source calibration includes phase, current, and voltage-rate labels.
All observer fitting finishes before generating the fresh evaluation episodes.
The target layouts are a five-node chain, star, and heterogeneous cycle, with four episodes per layout and fit.
They are held out from observer training, not graph families unseen in all prior project experiments.
Two fresh episodes per source layout and four per symmetric five-node cycle provide separate diagnostics.

Source and evaluation episodes sample initial bus voltages uniformly from
$[0.5,1.3]$ V, DGU currents from $[-0.25,0.35]$ A, and line currents from
$[-0.1,0.1]$ A. Constant load currents lie in $[0.05,0.2]$ A and source
voltages in $[0.9,1.2]$ V. Each line has inductance $0.8$ H; resistances are
equally spaced from $0.3$ to $0.5\,\Omega$ in the declared edge order.
The symmetric-cycle control instead uses $0.4\,\Omega$ on every line, so all
line decay rates coincide. DGU reference laws are those of
Appendix~\ref{app:dgu-learning}. Evaluation simulates three seconds per episode:
one second supplies the observation history and two seconds the forecast.

For each channel group, RMSE averages squared error over its coordinates and all future samples within an episode before taking the square root.
We average these episode RMSEs within each fit, then report the mean and sample standard deviation across the five fit-level means.
The primary average contains 12 target episodes per fit; neither source episodes nor the symmetric-cycle control is pooled into it.
The two horizons share a rollout and are not independent trials.
\subsection{Fixed dynamics and numerical initialization}
\label{app:electrical-sensing:numerics}
Let $x=(q,\phi,\phi_e)$ collect DGU charge, DGU flux, and line flux.
The DGU energy and readouts are those of Eq.~\eqref{eq:dgu-query-laws};
a line has $i_{e,k}=\phi_{e,k}/L_{e,k}$.
This sensing study uses Euler coupling.
For incidence matrix $A$ (negative at the sending bus, positive at the receiving bus),
its coupling increment over duration $\tau$ is
\begin{equation}
 \mathcal E_\tau(x)=
 (q+\tau A i_e,\ \phi,\ \phi_e-\tau A^\top v).
 \label{eq:electrical-evaluation-coupling}
\end{equation}
With $\delta=\Delta t/2$, let $\mathcal L_\delta$ apply
$\hyperref[alg:cphast_dgu_step]{\operatorname{LocalStep}_\theta}(x_i,u_i;\delta,1)$ to each DGU, using the
electrical maps specified with Algorithm~\ref{alg:cphast_dgu_step}.
It also multiplies each line flux by
$[(1-\delta R_{e,k}/(4L_{e,k}))/(1+\delta R_{e,k}/(4L_{e,k}))]^2$.
Two repetitions of
$\mathcal E_{\delta/2}\circ\mathcal L_\delta\circ\mathcal E_{\delta/2}$
define the network transition $F$ used by every initializer.
All initializer comparisons use this same transition: implicit midpoint
for the local conservative dynamics and explicit Euler for the connections.
This holds the dynamics and numerical scheme fixed while comparing state
initialization. The assembled transition is first order; the
\hyperref[par:first-order-consistency]{first-order consistency variant}
gives the corresponding $\BigO(\Delta t^2)$ local numerical-error term
in the transfer bound under its stated hypotheses.

Numerical history estimation adjusts a state at the beginning of the observed
interval to match recorded sensor readings, then propagates it to the query time.
Let $h_{\rm phys}(x)=(v_1,i_1,\ldots,v_n,i_n,i_{e,1},\ldots,i_{e,m})$
be the full physical readout, and write
$y^{\rm phys}(\xi)=\mu+S_{\rm prior}\xi$.
Here $\xi,\mu\in\mathbb R^{2n+m}$ and $S_{\rm prior}$ is the diagonal matrix of prior scales.
The prior means are 1\,V, 0.1\,A, and 0\,A for bus voltage, DGU current, and line current; their scales are 0.4\,V, 0.3\,A, and 0.2\,A.
The map $\operatorname{Storage}_\theta$ solves
$\partial_{q_i}H_i=v_i$, $\partial_{\phi_i}H_i=i_i$
and sets $\phi_{e,k}=L_{e,k}i_{e,k}$.
For history~\eqref{eq:query-history}, use simulation indices $j=0,\ldots,100$
from physical time $\tau_t-1$ to $\tau_t$. Define
\begin{equation}
\begin{aligned}
 x_0(\xi)&=\operatorname{Storage}_\theta(y^{\rm phys}(\xi)),\\
 x_{j+1}(\xi)&=F(x_j(\xi),u^{\mathrm{now}}_{t-100+j}),\quad j=0,\ldots,99,\\
 \hat\xi&\approx\arg\min_\xi
 \left\{\sum_{k=0}^{20}
 \frac{\|v_\theta(x_{5k}(\xi))-\tilde v_k\|_2^2}
      {\max(\sigma_v,0.002)^2}+\|\xi\|_2^2\right\},\\
 \hat x_t&=\operatorname{Storage}_\theta
              \bigl(h_{\rm phys}(x_{100}(\hat\xi))\bigr).
\end{aligned}
\label{eq:electrical-evaluation-initializer}
\end{equation}
The noise floor is an inference weight, not extra noise added to clean measurements.
The numerical fit returns $(\hat\xi,d_t)=\operatorname{HistoryFit}(h_t)$,
where $d_t=(s_t,g_t,r_t)$ records optimizer success, reported optimality,
and data-Jacobian rank. It uses \texttt{scipy.optimize.least\_squares}
with the trust-region reflective method, starts at $\xi=0$, and allows 20
function evaluations. Its supplied central-difference Jacobian uses
$\xi\pm10^{-4}e_j$; function, step, and gradient tolerances are $10^{-8}$.
$r_t$ counts singular values greater than $10^{-8}$ times the largest
singular value of the noise-scaled data Jacobian, excluding prior rows.
The state-only initializer uses this same fit's $\hat\xi$ in
Eq.~\eqref{eq:electrical-evaluation-initializer}.
Storage inversion starts at zero, caps each Newton update's infinity norm at 2, and allows 30 iterations with absolute residual tolerance $10^{-9}$.
A failed or singular conversion is recorded as a failure.
All component parameters stay fixed.
Finite forecasts retain $d_t$ even when the optimizer has not converged.
For a numerical-estimator decision query, the additional admission predicate is
$s_t\land(g_t\le10^{-4})\land(r_t=2n+m)$; the declared unobservable
negative control is excluded. Failure causes abstention before candidate
prediction, not removal of a finite forecast from this evaluation.
\subsection{Learned electrical observer and losses}
The alternative adapts PHAST's MAP-first temporal convolutional observer to voltage histories.
For each bus independently, let $z_{0:20}$ be the smoothed voltage sequence:
\begin{equation}
\begin{aligned}
 z&=\arg\min_z\left\{
 \sum_{k=0}^{20}\frac{(z_k-\tilde v_k)^2}{\bar\sigma_v^2}
 +\sum_{k=1}^{19}
 \frac{(z_{k+1}-2z_k+z_{k-1})^2}{\Delta_o^4\sigma_a^2}
 \right\},\\
 d_k&=(z_k-z_{k-1})/\Delta_o,\qquad k\ge1,\\
 \hat v&=z_{20},\qquad
 \widehat{\dot v}=d_{20}+r_\eta(\tilde v_{0:20},d_{0:20},\sigma_v).
\end{aligned}
\label{eq:electrical-sensing-learned-rate}
\end{equation}
Here $d_0=0$, $\Delta_o=0.05$\,s, $\bar\sigma_v=\max(\sigma_v,10^{-6})$\,V,
and $\sigma_a=1$\,V\,s$^{-2}$.
The residual $r_\eta$ is a shared causal TCN with two 32-channel layers, kernel size 3, and dilations 1 and 2.
The MAP-only ablation sets this residual to zero.

A shared linear estimator returns line current,
$\hat i_{e,k}=w^\top(f_k/s_f)$, with elementwise feature normalization.
The feature vector $f_k$ contains the 21-sample histories of signed endpoint voltage difference,
that difference times mean endpoint voltage, source-voltage difference, and external-current-injection difference.
It also contains these histories multiplied by the line's $R_{e,k}/L_{e,k}$, and the signed endpoint degree difference.
For any bus quantity $a$, the signed edge difference is $-A^\top a$.
The scale $s_f$ is each feature's source-training root-mean-square value, floored at $10^{-6}$.
Initial weights minimize source line-current MSE plus $0.01\|w\|_2^2$.

Voltage and its rate are then converted to each DGU's charge--flux state through the frozen energy law:
\begin{equation}
\begin{aligned}
 \partial_{q_i}H_i(q_i,\phi_i)&=\hat v_i,\\
 \nabla_{(q_i,\phi_i)}v_i^\top
 \begin{pmatrix}
 i_i+I_i^{\rm ext}+(A\hat i_e)_i\\
 V_i^{\rm src}-v_i-D_i(q_i)i_i
 \end{pmatrix}
 &=\widehat{\dot v}_i,\qquad
 \hat\phi_{e,k}=L_{e,k}\hat i_{e,k}.
\end{aligned}
\label{eq:electrical-sensing-learned-lift}
\end{equation}
Here $I_i^{\rm ext}=-I_i^{\rm load}$ and $i_i=\partial_{\phi_i}H_i$.
The inputs in this lift are the actual-system $u_t^{\mathrm{now}}$, not a
candidate action; its sampled input histories are rows $5k$, $k=0,\ldots,20$,
of $U_t^{\mathrm{now}}$ in Eq.~\eqref{eq:query-history}.
The local Newton solve uses at most 25 iterations, residual tolerance $10^{-8}$,
minimum Jacobian singular value $10^{-9}$, and update cap 2.
Initialization converts $(\hat v_i,0.1\,{\rm A},\hat i_e)$ through the storage map.
Training differentiates through the converged local root by the implicit-function rule.
No voltage-equals-charge or voltage-rate-equals-DGU-current approximation is used.

Rate-supervised training uses 600 Adam updates of
$\mathcal L_{\rm rate}=\operatorname{mean}[(\widehat{\dot v}-\dot v^\star)^2]$,
with batch size 64, learning rate $10^{-3}$, and gradient clipping at 10.
The star denotes source-training labels, not deployment measurements.
For a channel group $a$, write
$E_a=\operatorname{mean}[((\hat a-a^\star)/s_a)^2]$,
where the mean is over samples and coordinates and $s_a$ is its source endpoint population standard deviation, floored at $10^{-3}$ in the channel's units.
Two matched continuations minimize
\begin{equation}
\begin{aligned}
 \mathcal L_{\rm end}
 &=\tfrac12(E_{\phi}+E_{\phi_e})
   +\tfrac13(E_v+E_i+E_{i_e}),\\
 \mathcal L_{\rm pred}
 &=\mathcal L_{\rm end}
   +\tfrac13\sum_{a\in\{v,i,i_e\}}
       \operatorname{mean}_{b,\ell,c}
       \left(\frac{\hat a_{b,\ell,c}-a^\star_{b,\ell,c}}{s_a}\right)^2 .
\end{aligned}
\label{eq:electrical-sensing-observer-losses}
\end{equation}
In the second term, $b$ indexes batch samples, $\ell=1,\ldots,10$ future steps,
and $c$ the coordinates of that channel group; predictions use the native C-PHAST transition.
The endpoint quantities in $\mathcal L_{\rm end}$ are evaluated at the query time.
Both continuations use identical initial weights, batches, and noisy measurements for 300 updates.
Learning rates are $2\times10^{-4}$ for the TCN and $10^{-4}$ for line weights, with gradient clipping at 5.
Each update uses four source windows at each noise level, alternating source graphs.
The final checkpoint is used without target-based selection.
\subsection{What the initializer changes}

\begin{table*}[!htbp]
\centering\small
\setlength{\tabcolsep}{4pt}
\caption{\textbf{Voltage-only prediction on held-out electrical networks.}
Mean RMSE $\pm$ sample standard deviation across five fit-level means, each
averaging 12 episodes over the five-node chain, star, and heterogeneous cycle.
All 60 planned target cases per row are finite; both horizons use the same
rollouts. The supplied-state diagnostic bypasses noisy sensing and therefore
repeats across noise levels. Numerical history estimation has lower mean error
than the learned predictive observer in every displayed condition.
Best history-based RMSEs are bold per condition; gray rows are supplied-state diagnostics.}
\label{tab:electrical-partial-sensing}
% Derived from replication_v4/results/campaign_1791092660228406000/report.json.
% Primary targets only; five fit-level means, sample SD, values scaled by 1000.
\begin{tabular}{cclrrr}
\toprule
\rowcolor{cpblue!12}
$\sigma_v$ (V) & Horizon (s) & Initialization & Voltage (mV) $\downarrow$ & DGU current (mA) $\downarrow$ & Line current (mA) $\downarrow$ \\
\midrule
\rowcolor{cpgreen!20}
0 & 0.5 & Numerical history & $\mathbf{0.361 \pm 0.0400}$ & $\mathbf{26.1 \pm 1.76}$ & $\mathbf{25.4 \pm 2.33}$ \\
 &  & Learned + prediction & $9.89 \pm 2.69$ & $77.3 \pm 5.89$ & $57.6 \pm 19.3$ \\
\rowcolor{black!10}
 &  & Supplied state (diagnostic) & $0.0530 \pm 0.0235$ & $0.00628 \pm 0.00204$ & $0.0920 \pm 0.0246$ \\
\addlinespace
\rowcolor{cpgreen!20}
0 & 2 & Numerical history & $\mathbf{1.02 \pm 0.143}$ & $\mathbf{18.2 \pm 1.23}$ & $\mathbf{18.3 \pm 1.76}$ \\
 &  & Learned + prediction & $20.3 \pm 5.29$ & $50.9 \pm 3.78$ & $44.2 \pm 11.6$ \\
\rowcolor{black!10}
 &  & Supplied state (diagnostic) & $0.141 \pm 0.0261$ & $0.0443 \pm 0.0102$ & $0.219 \pm 0.0466$ \\
\addlinespace
\rowcolor{cpgreen!20}
0.02 & 0.5 & Numerical history & $\mathbf{8.42 \pm 0.787}$ & $\mathbf{42.9 \pm 3.38}$ & $\mathbf{36.6 \pm 2.65}$ \\
 &  & Learned + prediction & $17.8 \pm 2.87$ & $120 \pm 10.3$ & $57.0 \pm 17.7$ \\
\rowcolor{black!10}
 &  & Supplied state (diagnostic) & $0.0530 \pm 0.0235$ & $0.00628 \pm 0.00204$ & $0.0920 \pm 0.0246$ \\
\addlinespace
\rowcolor{cpgreen!20}
0.02 & 2 & Numerical history & $\mathbf{10.0 \pm 0.937}$ & $\mathbf{29.3 \pm 2.05}$ & $\mathbf{27.7 \pm 2.37}$ \\
 &  & Learned + prediction & $28.7 \pm 5.03$ & $78.6 \pm 6.97$ & $51.8 \pm 8.19$ \\
\rowcolor{black!10}
 &  & Supplied state (diagnostic) & $0.141 \pm 0.0261$ & $0.0443 \pm 0.0102$ & $0.219 \pm 0.0466$ \\
\bottomrule
\end{tabular}

\end{table*}
Table~\ref{tab:electrical-partial-sensing} reports the main initialization comparison;
Table~\ref{eq:electrical-sensing-ablations} supplies the additional variants.
Numerical history estimation has lower primary mean error than the learned predictive variant
for all three channels, both horizons, and both noise levels.
This is a comparison of the tested estimators, not a claim that learned observers cannot improve on numerical estimation.
Relative to rate-only supervision, endpoint-plus-prediction training reduces
noisy two-second DGU-current and line-current errors by 32.7\% and 12.8\%,
but increases voltage error by 27.3\%.
Matched endpoint-only and predictive training differ by at most 0.233\% in the primary means.
Adding the tested prediction loss does not resolve the voltage/current trade-off.

All 1,200 planned evaluations are finite.
The numerical history solver reports success in 200/200 calls, although one exceeds the reported stationarity threshold $10^{-4}$; its forecast is retained.
Finite output and a successful termination flag therefore do not imply that every state estimate is stationary or accurate.
A separate symmetric five-node cycle admits two different circulating-current states with identical voltage histories in the structural test, while their endpoint line currents differ by 0.0303\,A.
That control is excluded from the primary average and does not imply that every cycle has the same ambiguity.

These forecasts use known constant inputs and supplied topology. Measurement
noise is tested; process noise, actuator noise and topology switching are not.
The result concerns initialization accuracy, not electrical decision quality.

\begin{table*}[t]
\centering\small
\setlength{\tabcolsep}{4pt}
\caption{\textbf{Additional electrical observer variants.} Same primary targets, noise, horizons, aggregation, and units as Table~\ref{tab:electrical-partial-sensing}. Each row contains all 60 planned target cases. MAP only removes the temporal residual but retains the source-fitted line estimator. Endpoint training adds phase/port supervision without a prediction loss. No best-value highlighting is used.}
\label{eq:electrical-sensing-ablations}
% Derived from replication_v4/results/campaign_1791092660228406000/report.json.
% Primary targets only; five fit-level means, sample SD, values scaled by 1000.
\begin{tabular}{@{}cclrrr@{}}
\toprule
$\sigma_v$ (V) & Horizon (s) & Initialization & Voltage (mV) & DGU current (mA) & Line current (mA) \\
\midrule
0 & 0.5 & Rate-supervised & $3.76 \pm 0.431$ & $123 \pm 26.2$ & $53.2 \pm 10.1$ \\
 &  & MAP only + line fit & $0.353 \pm 0.0521$ & $81.8 \pm 17.6$ & $52.4 \pm 9.89$ \\
 &  & Endpoint-trained & $9.90 \pm 2.69$ & $77.2 \pm 5.88$ & $57.8 \pm 19.4$ \\
\addlinespace
0 & 2 & Rate-supervised & $7.43 \pm 1.09$ & $84.0 \pm 18.0$ & $45.2 \pm 8.98$ \\
 &  & MAP only + line fit & $1.66 \pm 0.435$ & $56.7 \pm 12.2$ & $38.6 \pm 7.30$ \\
 &  & Endpoint-trained & $20.3 \pm 5.30$ & $50.9 \pm 3.77$ & $44.3 \pm 11.6$ \\
\addlinespace
0.02 & 0.5 & Rate-supervised & $15.8 \pm 2.09$ & $174 \pm 25.5$ & $59.6 \pm 9.50$ \\
 &  & MAP only + line fit & $21.4 \pm 2.01$ & $221 \pm 31.5$ & $59.4 \pm 9.72$ \\
 &  & Endpoint-trained & $17.8 \pm 2.87$ & $120 \pm 10.3$ & $57.1 \pm 17.8$ \\
\addlinespace
0.02 & 2 & Rate-supervised & $22.5 \pm 3.58$ & $117 \pm 17.2$ & $59.4 \pm 9.30$ \\
 &  & MAP only + line fit & $36.7 \pm 5.54$ & $147 \pm 20.9$ & $64.8 \pm 12.3$ \\
 &  & Endpoint-trained & $28.7 \pm 5.04$ & $78.6 \pm 6.95$ & $51.8 \pm 8.22$ \\
\bottomrule
\end{tabular}

\end{table*}

\FloatBarrier
\subsection{Fixed-topology comparison with CT-SUBNET}
\label{app:ct-subnet-sensing}

\paragraph{Common data and deployment measurements.}
Table~\ref{tab:ct-subnet-sensing} uses five paired fits on the three-DGU chain
with edges $(0,1)$ and $(1,2)$. Both methods receive the same 16 source training
and eight validation trajectories per fit, sampled at 0.05\,s from 0 through
1.95\,s: 40 samples per trajectory. The 19 permitted labels comprise eight
physical channels $(v_0,i_0,v_1,i_1,v_2,i_2,i_{e,0},i_{e,1})$, eight measured
charge/flux coordinates, and three signed resistor voltage drops. Source/load
inputs are supplied and constant within an episode. Numerical DGU laws are
withheld. The line inductances are 0.8\,H and resistances are 0.3 and
0.5\,$\Omega$. C-PHAST uses these coefficients and the supplied incidence
matrix explicitly; CT-SUBNET learns from fixed-topology input/output sequences
without graph or coefficient conditioning.

These fits use no pretrained component checkpoints or four-node calibration
data. The voltage-only deployment history follows
Eq.~\eqref{eq:electrical-sensing-noise}, with 21 observations at 0, 0.05,
$\ldots$, 1\,s, plus the six known source/load inputs. Neither currents nor
storage measurements enter either history initializer. Predictions are scored
at 1.05, 1.10, $\ldots$, 3.00\,s under the supplied future inputs. Training
data are clean; noise standard deviations 0 and 0.02\,V test robustness to
measurement noise at deployment.

\paragraph{CT-SUBNET implementation.}
We use the author's \texttt{SUBNET\_CT} in
\href{https://github.com/MaartenSchoukens/deepSI/tree/3851ebda19144c658e0efc9beed25d3c916ed8d5}{deepSI (commit \texttt{3851ebda})}.
The model has eight latent coordinates and two-hidden-layer, width-64 residual
MLPs for its encoder, state derivative, and decoder. The encoder consumes
21 samples of three voltages and six inputs. The decoder predicts all 19
calibration channels, with no direct input feedthrough; only the eight physical
channels are scored. Selecting the voltage history before normalization prevents
the other labels from reaching the encoder during either training or deployment.
This voltage-only encoder and auxiliary-output supervision adapt the author
implementation to our information contract; they do not reproduce an original
CT-SUBNET benchmark. The latent coordinates are not identified physical states.

We retain the author's state-derivative normalization and one RK4 step per
0.05\,s sample, using float32 arithmetic. Training uses 10,000 Adam updates,
learning rate $10^{-3}$, batch size 16, and ten-sample prediction windows.
The loss is normalized output MSE across all 19 channels; normalization is
computed from training trajectories only. Source validation uses the 19 future
samples available after the history window. We retain the final model, not the
validation-best model. The encoder initializes the first predicted sample
according to the author's past/future window convention; no extra integration
step or future observation is added.

\paragraph{C-PHAST implementation.}
Each fresh fit uses the 2,407-parameter DGU family from
Appendix~\ref{app:dgu-learning}, shared over the three units. The linear
initialization is fitted only from the permitted source measurements.
Training uses 10,000 Adam updates, learning rate $10^{-4}$, and batch size 16.
The objective is next-physical-output MSE plus 0.01 times the current/voltage
and resistor-drop consistency loss, with parameter regularization weighted
by $10^{-8}$. Each observed 0.05\,s transition uses five 0.01\,s network
steps in float64 arithmetic. The final weights remain fixed during evaluation.
Numerical history initialization uses
Eq.~\eqref{eq:electrical-evaluation-initializer}, with the same priors, noise
floor, and solver settings given above. A supplied-physical-state diagnostic
bypasses history estimation. Thus the comparison matches available data and
observations, while comparing different physical priors, objectives, integrators,
and inference procedures; update counts do not imply equal computational cost
or convergence.

\paragraph{Evaluation and aggregation.}
After training, eight fresh episodes per fit use the initial-state and input
distributions specified above. All 40 reference episodes pass timestep
refinement with maximum physical-channel discrepancy below $10^{-6}$.
The same episode and voltage-noise draws are paired across methods. The primary
outcome is two-second RMSE pooled over the three DGU currents and two line
currents at 0.02\,V noise. We first compute each episode's RMSE, then average
eight episode errors within each fit, and report the mean and sample standard
deviation of the five fit means. The SD includes differences in source data,
fitted models, and test draws; it is not variation from initialization seeds alone.
Clean histories, individual channel groups, and the 0.5\,s horizon are secondary.

All ten training attempts complete their 10,000 updates. All 80 forecasts per
method and all 80 supplied-state diagnostic forecasts are finite. One of the
80 numerical history estimates exceeds the reported stationarity threshold
$10^{-4}$; its forecast remains included. With supplied states, the two-second
RMSEs are $1.19\pm0.41$\,mV for voltage, $0.44\pm0.06$\,mA for DGU current,
$1.28\pm0.48$\,mA for line current, and $0.90\pm0.27$\,mA for pooled hidden
current. These diagnostic values repeat across noise conditions because the
initializer bypasses the noisy history.

This study tests hidden-current prediction from voltage histories on a fixed
network, after calibration with richer measurements.

\FloatBarrier
\Needspace{10\baselineskip}
\section{Cross-Robot Evaluation Protocol and Rollout Diagnostics}
\label{app:accuracy_transfer}
Both robots have four legs, but the same command can produce different motion.
We fit on ANYmal-D and test on Go2 without target retraining. The protocol
below specifies the changed body and actuator response, then distinguishes
forecasting without new measurements from tracking as measurements arrive.

\subsection{Isaac Lab Benchmark Details}
\label{app:isaac-lab}

Both robots are observed through joint positions and receive commands of the
same dimension. Their bodies and controllers differ, so an identical command
need not produce the same motion.

\paragraph{Robots.}
We use ANYmal-D (ANYbotics) and Unitree Go2, which are commercially distinct quadrupeds with different mass distributions, link lengths, and actuator properties.
Both are simulated in NVIDIA Isaac Lab (IsaacSim 5.1) at 50\,Hz control frequency (decimation 4 from 200\,Hz physics).
Each robot has $N{=}12$ actuated joints organized as $s{=}4$ legs with $d{=}3$ joints per leg: hip abduction/adduction (HAA), hip flexion/extension (HFE), and knee flexion/extension (KFE).

\paragraph{Policy training.}
Locomotion policies are trained using RSL-RL on flat terrain with the default reward function (linear velocity tracking, angular velocity tracking, joint torque penalties).
We use 1,500 PPO iterations and 4,096 parallel environments per robot (policy seed 42).

\Needspace{12\baselineskip}
\paragraph{Commands and measurements.}
We record relative joint angles $q_t$ and normalized policy actions $a_t$ from the trained policies deployed in Isaac Lab.
The action is a desired joint-position offset, not measured applied torque.
At the nominal controller level,
\[
\tau_t^{\mathrm{nom}}
=K_p\bigl(s_a\,\operatorname{clip}(a_t,-1,1)-q_t\bigr)-K_d\dot q_t,
\]
where $s_a$, $K_p$, and $K_d$ differ between ANYmal-D and Go2.
The models receive $a_t$, not torque. Actual actuator torques were not
recorded, and $a_t^\top\dot q_t$ is not physical power. This study therefore
tests motion prediction across different robot controllers, not input-power
accuracy.

\paragraph{Data collection.}
We collect 500 trajectories per robot. For Table~\ref{tab:isaaclab-transfer},
350 ANYmal-D trajectories are used for training, 50 are reserved for
validation, and the remaining 100 measure source-robot error. Zero-shot
transfer is evaluated on 100 Go2 trajectories, each with $T{=}200$ steps.
The reserved validation data are not used for model selection.
Action noise is applied during data collection (Gaussian, $\sigma{=}0.05$ in normalized command coordinates) to diversify the training distribution.
Joint velocity is retained for diagnostics, but the matched transfer models receive only the position history and action sequence; contact state is not supplied.

The common twelve-joint layout allows fixed-dimension baselines to transfer
without changing their inputs or outputs. Appendix~\ref{app:count-transfer-protocols}
instead tests transfer to a different number of components.

\paragraph{Training recipe.}
All seven learned models use AdamW with initial learning rate $10^{-3}$,
weight decay $10^{-5}$, and cosine annealing over 50 epochs, stepped once
per epoch. Batches contain 64 trajectories, reshuffled each epoch; the final
partial batch is retained. Gradient norms are clipped at 1.0.
The loss is one-step position MSE, without energy or observer supervision.
Seeds are 42--46. Evaluation uses the final-epoch weights, not an
early-stopped or validation-selected checkpoint.

%==============================================================================
% APPENDIX: Cross-Robot Evaluation Protocol and Rollout Diagnostics
%==============================================================================
\subsection{Forecasting versus measurement-refreshed tracking}
\label{app:canonical-isaac}

\phantomsection
\label{app:cross-robot-tracking}
Table~\ref{tab:isaaclab-transfer} asks how well a model predicts the next
trajectory from five observed frames, without further measurements.
The second protocol asks how well it tracks motion when measurements return:
ten observed frames initialize the model, and new measurements reset it
every five prediction steps. Table~\ref{tab:isaaclab-full-protocols} retains
both evaluations. C-PHAST's Go2 tracking MSE is $0.015$, compared with
$0.047$ for Shared-GRU, $0.022$ for MPNN and monolithic PHAST, $0.021$ for
DeepSets, and $0.082$ for the fixed-dimension GRU. The matched
hold-last-position reference gives $0.025$.

\begin{table}[!htbp]
\centering
\caption{\textbf{Cross-robot prediction under two observation protocols.}
Joint-position MSE in $\mathrm{rad}^2$, mean $\pm$ population standard
deviation over five seeds before the stated exclusions. Takeover uses five
observed frames and no subsequent measurements; refreshed tracking uses ten
context frames and new measurements every five steps. Superscripts give
ANYmal-D/Go2 exclusion fractions for takeover errors at or above $10^3$;
tracking includes all five seeds. The gap is target/source error.
These are not a controlled comparison of refresh frequency alone.}
\label{tab:isaaclab-full-protocols}
\resizebox{\textwidth}{!}{% Cross-robot transfer on Isaac Lab (PhysX) quadrupeds -- canonical regeneration.
% Train on ANYmal-D (350 trajs, policy-driven, PPO 1500 iters), test on Unitree Go2 (100 trajs).
% All robots: 4 legs x 3 DOF/leg = 12 DOF, q-only. Matched protocol: 5 seeds (42-46),
% 50 epochs, one-step MSE only. Takeover: 5-step burn-in, then open loop for {N_{\mathrm{pred}}}=50.
% Refresh: 10-frame context, re-anchored in measurements every 5 steps.
% Takeover rule: exclude per-robot seed MSE >= 1e3.
% Superscript pairs report ANYmal-D/Go2 exclusions; refresh means include all seeds.
% Standard deviations are population standard deviations.
% Sources: results/isaac_canonical/manifest.json (one-step/refresh) and
% rollout_vs_horizon_canonical.json (five-frame takeover). Frozen reconstruction:
% rebuttal/evidence/cphast_canonical_isaac_20260728/analyze.py.
\begin{tabular}{lrcccccc}
  \toprule
  \textbf{Model} & \textbf{Params}
    & \multicolumn{3}{c}{\textbf{Takeover rollout (${N_{\mathrm{pred}}}{=}50$)}}
    & \multicolumn{3}{c}{\textbf{Refreshed rollout ($K{=}5$)}} \\
  \cmidrule(lr){3-5} \cmidrule(lr){6-8}
  & & ANYmal-D & Go2 & gap & ANYmal-D & Go2 & gap \\
  \midrule
  \multicolumn{8}{l}{\textit{Compositional (per-leg):}} \\
  \rowcolor{cpgreen!20}
  C-PHAST              & 40{,}034 & $0.045 \pm 0.000$ & $\mathbf{0.073 \pm 0.001}$ & $1.6{\times}$ & $0.0066 \pm 0.000$ & $\mathbf{0.015 \pm 0.000}$ & $2.3{\times}$ \\
  Shared-GRU$^{\,1/5,\,1/5}$ & 60{,}804 & $0.014 \pm 0.003$ & $0.178 \pm 0.025$ & $13{\times}$ & $0.048 \pm 0.087$ & $0.047 \pm 0.048$ & $1.0{\times}$ \\
  MPNN (per-leg)       & 42{,}692 & $0.638 \pm 0.686$ & \badcell{$263 \pm 361$} & --- & $0.0069 \pm 0.000$ & $0.022 \pm 0.001$ & $3.3{\times}$ \\
  DeepSets$^{\,0/5,\,1/5}$ & 26{,}116 & $0.071 \pm 0.050$ & \badcell{$28.1 \pm 45.7$} & --- & $0.0083 \pm 0.000$ & $0.021 \pm 0.001$ & $2.6{\times}$ \\
  \midrule
  \multicolumn{8}{l}{\textit{Non-compositional (fixed 12-DOF input):}} \\
  \rowcolor{cpblue!16}
  Monolithic PHAST     & 34{,}601 & $0.039 \pm 0.002$ & $0.145 \pm 0.016$ & $3.7{\times}$ & $\mathbf{0.0035 \pm 0.000}$ & $0.022 \pm 0.000$ & $6.4{\times}$ \\
  Fixed-dim GRU        & 43{,}020 & $\mathbf{0.005 \pm 0.000}$ & $0.112 \pm 0.005$ & $21{\times}$ & $\mathbf{0.0035 \pm 0.000}$ & $0.082 \pm 0.003$ & $23{\times}$ \\
  Neural ODE$^{\,1/5,\,3/5}$ & 14{,}860 & \badcell{$357 \pm 391$} & \badcell{$18.9 \pm 13.9$} & --- & $0.080 \pm 0.016$ & \badcell{$1.04 \pm 0.35$} & $13{\times}$ \\
  \midrule
  \multicolumn{8}{l}{\textit{Reference (no learned parameters):}} \\
  \rowcolor{black!10}
  Persist ($\hat q_{t+1}{=}q_t$) & 0 & $0.045$ & $0.152$ & $3.4{\times}$ & $0.012$ & $0.025$ & $2.0{\times}$ \\
  \bottomrule
\end{tabular}
}
\end{table}

Figure~\ref{fig:isaaclab-rollout-horizon} in Section~\ref{sec:results:isaaclab}
plots these cohorts across prediction horizons $1$--$50$, omitting a seed from
both robot panels if its fifty-step error reaches $10^3$ on either robot
(five seeds for C-PHAST, monolithic PHAST, fixed-dimension GRU, and MPNN; four
for Shared-GRU and DeepSets), whereas Table~\ref{tab:isaaclab-transfer} applies
exclusions per robot.

The C-PHAST predictor couples summed joint velocities in leg space and
distributes the resulting increments back to the joint momentum slots.
Its ordering of coupling and input updates differs from
Algorithm~\ref{alg:cphast_latent_step}. These comparisons measure motion
error; they do not test the finite-step scaling in
Theorem~\ref{thm:passivity-defect}.

Tables~\ref{tab:isaaclab-transfer} and~\ref{tab:isaaclab-full-protocols} use
regenerated data and checkpoints under the protocol above; the original caches
were not retained. Takeover excludes per-robot seed errors at or above $10^3$.
Excluded counts on ANYmal-D/Go2 are $1/1$ for Shared-GRU, $0/1$ for DeepSets,
and $1/3$ for Neural ODE, out of five seeds per robot; all other learned rows
retain five. These are rollout-threshold exclusions, not training-failure counts.
At the fifty-step takeover horizon, the target/source error ratio is
$1.6{\times}$ for C-PHAST, versus $21{\times}$ for the fixed-dimension GRU,
$3.7{\times}$ for monolithic PHAST and $13{\times}$ for Shared-GRU.

The observation history supplies information for inferring velocity. In a
separate ten-frame open-loop diagnostic, the predicted gait continued but its
amplitude decayed: lower coordinate MSE alone did not establish faithful gait
continuation. Prediction without future observations remains distinct from
tracking with new measurements.

\paragraph{Earlier diagnostics.}
\phantomsection\label{app:accuracy_transfer:jerk}
An earlier energy/observer-supervised recipe did not improve Go2 takeover
or refreshed prediction. A separate longer-context, longer-horizon diagnostic
produced over-smoothed continuations, more strongly for C-PHAST than
Shared-GRU. Neither diagnostic measures jerk for the models reported here.
The reported comparison uses matched position-loss training and persistence
baselines with the same observation schedule.

\FloatBarrier
\Needspace{10\baselineskip}
\section{Composition Across Subsystem Counts}
\label{app:count-transfer-protocols}

Can a model fitted on four joints predict eight? The test changes the number
of repeated components, unlike cross-robot transfer at a fixed four-leg layout.
We give the current rollout comparison first, then the simplified simulator
and historical ablations. The latter use different training and rollout
procedures and remain separate comparisons.

\subsection{Current Four-to-Eight-Joint Comparison}
\label{app:arm-current-comparison}
\phantomsection\label{sec:results:variable_n}\label{sec:results:ablation}

Table~\ref{tab:robot-arm-rollout} compares the retained C-PHAST fits with
Shared-GRU and MPNN attempts under the same input and target protocol.
C-PHAST achieves $3.97\times$ lower mean one-second MSE than Shared-GRU under
each predictor's own rollout and $1.29\times$ lower under a shared per-step
history estimator (where Shared-GRU is lower on two of three seeds). Additional
entries in C-PHAST's dense coupling receive no gradients during four-joint
training, and count normalization rescales retained entries; the test therefore
evaluates reuse of shared local joint laws rather than learning unseen
inter-joint interactions.

\begin{table}[!htbp]
\centering
\caption{\textbf{Train on four joints; predict eight without retraining.}
One-second joint-position MSE ($\mathrm{rad}^2$, lower is better), mean
$\pm$ population standard deviation across three seeds on the same 20 test
trajectories. All rows receive five observed frames and the same future
torques. \emph{Own rollout} uses each complete predictor; \emph{shared procedure}
reapplies the history estimator to predicted positions at each step.
Valid fits counts runs producing test forecasts, not individual trajectories.
MPNN produced none: two runs failed preflight and one failed during training.}
\label{tab:robot-arm-rollout}
\small
\begin{tabular}{lrccc}
\toprule
Model & Parameters & Valid fits & Own rollout & Shared procedure \\
\midrule
\rowcolor{cpgreen!20}
C-PHAST & 23{,}386 & $3/3$ & $\mathbf{0.00471\pm0.00044}$ & $\mathbf{0.01448\pm0.00079}$ \\
Shared-GRU & 59{,}602 & $3/3$ & $0.01868\pm0.01431$ & $0.01868\pm0.01431$ \\
MPNN & --- & $0/3$ & Unavailable & Unavailable \\
\bottomrule
\end{tabular}

\end{table}
All models train on four joints. Evaluation uses the same first 20
eight-joint test trajectories for each of three training seeds (0--2),
not 60 distinct test trajectories. Five observed positions precede 50
predictions at $\Delta t=0.02\,\mathrm{s}$ under supplied joint torques.
Neither future positions nor the simulator's coupling matrix are inputs.
The simulator and data split are specified below; data seed 123 is fixed.

\paragraph{Training and model differences.}
C-PHAST uses learned local potential, inertia and damping functions,
an identity coordinate chart, a finite-difference/TCN history estimator
clipped at velocity magnitude 6, and dense skew coupling normalized by
$1/\sqrt N$. Its mechanical update uses one symmetric local step and a
Cayley coupling update. AdamW uses learning rate $10^{-3}$, weight decay
$10^{-5}$, batch size 64 and cosine annealing over 50 epochs. The loss
weights for data, rollout, passivity, energy and observer supervision are
$(1,1,0.1,0.1,0.1)$; the rollout horizon is 50 steps from five observations.
Validation is checked at epochs 0, 10, 20, 30, 40 and 49; selected epochs
are 49, 40 and 49 for seeds 0, 1 and 2.
There are 23,386 trainable parameters (23,387 parameters including the
non-trainable entry).

The baseline recipe retains one-step position error, fixed-window and
growing-prefix rollout errors, and simulator-velocity supervision of the
history estimator. C-PHAST instead retains its rollout and physical penalties.
Thus the comparison holds deployment information and test trajectories
fixed, not the training objectives. Velocity labels are training supervision,
not extra deployment observations. Shared-GRU has 59,602 trainable parameters.
Both models retain dense couplings involving untrained new-joint entries;
there is no target fitting, chain prior or replacement seed.

\paragraph{Two rollout procedures.}
In its own rollout, C-PHAST initializes once and propagates the latent state;
Shared-GRU repeatedly estimates state from predicted positions. Under the
shared procedure, both repeatedly apply their own history estimator to the
growing predicted-position prefix. The Shared-GRU trajectories are therefore
the same in both columns. The per-seed values in
Table~\ref{tab:arm-current-seeds} explain the aggregate variation.

\begin{table}[!htbp]
\centering
\caption{\textbf{Per-seed eight-joint position MSE for the current comparison.}
All errors use the same 20 trajectories and one-second horizon.
No failed MPNN attempt is converted to a prediction score or removed.}
\label{tab:arm-current-seeds}
\begin{tabular}{lccc}
\toprule
Model / rollout & Seed 0 & Seed 1 & Seed 2 \\
\midrule
C-PHAST / own & $0.00409379$ & $0.00492375$ & $0.00510048$ \\
C-PHAST / shared & $0.01341720$ & $0.01531149$ & $0.01472063$ \\
Shared-GRU / either & $0.03875146$ & $0.00638334$ & $0.01090613$ \\
MPNN & Preflight failure & Preflight failure & Training failure \\
\bottomrule
\end{tabular}
\end{table}

Both MPNN preflight failures precede fitting; the third attempt fails after
one training update. None produces held-out forecasts. These failures do
not establish the MPNN architecture's attainable error. C-PHAST's lower
mean error under the shared procedure is driven by seed 0: Shared-GRU is
better on seeds 1 and 2. The saved-array audits reproduce the scores, but
this is not an isolated test of integrator choice: loss forwarding and the
rollout implementation also differ from the historical runs below.

\subsection{Simulator and Historical Diagnostics}
\label{app:robot-arm}
\label{app:additional-results}
\label{app:robot-arm-supp}
\label{app:robot-arm-companions}

The following simulator underlies the count-transfer tests. The older
one-step, supplied-physics and coupling ablations are retained separately
from the current comparison above; their numbers should not be mixed into
one baseline ranking.

\subsubsection{Protocol and Schematic}

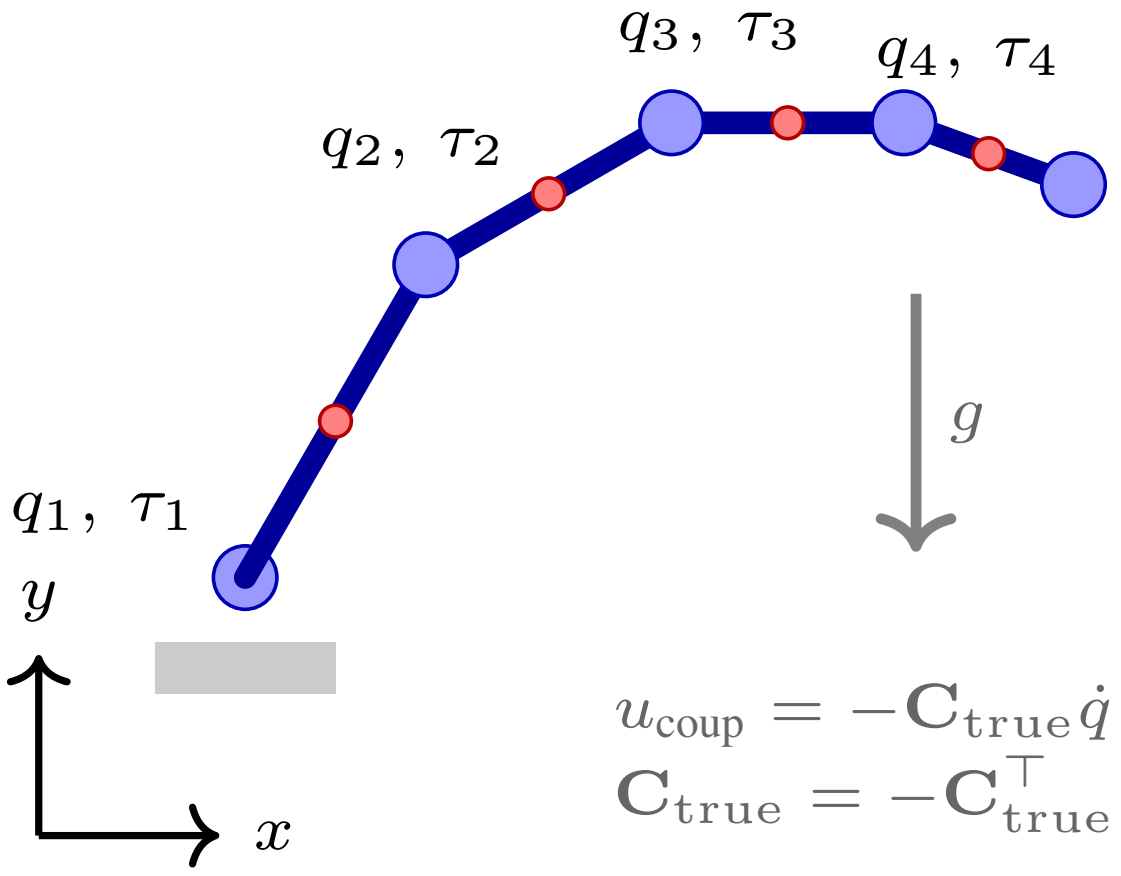
\begin{figure}[H]
  \centering
  \resizebox{0.45\textwidth}{!}{%
  \begin{tikzpicture}[
      joint/.style={circle, draw=blue!70!black, fill=blue!40, minimum size=7pt, inner sep=0pt},
      link/.style={line width=2.5pt, blue!60!black, line cap=round},
      com/.style={circle, draw=red!70!black, fill=red!50, minimum size=3.5pt, inner sep=0pt},
  ]
  \coordinate (J0) at (0,0);
  \fill[black!20] (-0.35,-0.25) rectangle (0.35,-0.45);
  \node[joint] at (J0) {};
  \draw[link] (J0) -- ++(60:1.4) coordinate (J1);
  \draw[link] (J1) -- ++(30:1.1) coordinate (J2);
  \draw[link] (J2) -- ++(0:0.9) coordinate (J3);
  \draw[link] (J3) -- ++(-20:0.7) coordinate (J4);
  \node[joint] at (J1) {};
  \node[joint] at (J2) {};
  \node[joint] at (J3) {};
  \node[joint] at (J4) {};
  \path (J0) -- (J1) coordinate[pos=0.5] (C1);
  \path (J1) -- (J2) coordinate[pos=0.5] (C2);
  \path (J2) -- (J3) coordinate[pos=0.5] (C3);
  \path (J3) -- (J4) coordinate[pos=0.5] (C4);
  \node[com] at (C1) {};
  \node[com] at (C2) {};
  \node[com] at (C3) {};
  \node[com] at (C4) {};
  \node[font=\scriptsize] at ($(J0)+(-0.55,0.25)$) {$q_1,\ \tau_1$};
  \node[font=\scriptsize] at ($(J1)+(-0.05,0.45)$) {$q_2,\ \tau_2$};
  \node[font=\scriptsize] at ($(J2)+(0.15,0.35)$) {$q_3,\ \tau_3$};
  \node[font=\scriptsize] at ($(J3)+(0.25,0.25)$) {$q_4,\ \tau_4$};
  \draw[->, very thick, black!50] (2.6,1.1) -- (2.6,0.1);
  \node[right, font=\scriptsize, black!60] at (2.6,0.6) {$g$};
  \draw[->, thick] (-0.8,-1.0) -- (-0.1,-1.0) node[right, font=\scriptsize] {$x$};
  \draw[->, thick] (-0.8,-1.0) -- (-0.8,-0.3) node[above, font=\scriptsize] {$y$};
  \node[font=\scriptsize, align=left, black!60] at (2.4,-0.7) {$u_{\text{coup}} = -\Ctrue\dot{q}$\\$\Ctrue = -\Ctrue^\top$};
  \end{tikzpicture}%
  }
\caption{\textbf{Robot arm benchmark schematic.} An $N$-joint planar arm with joint-limited revolute joints $q \in [-2.5,2.5]^N$, torques $u=\tau \in \R^N$, and q-only observations. Here $\Ctrue$ denotes the fixed simulator coupling used to generate data: $u_{\text{coup}}=-\Ctrue\dot q$ and $\Ctrue=-\Ctrue^\top$, so the coupling redistributes power across joints without injecting net energy.}
\label{fig:robot_arm_detail}
\end{figure}

This simplified benchmark isolates repeated-joint count scaling; it does
not model a full articulated arm's configuration-dependent mass matrix.
The robot arm is an $N$-joint planar manipulator with state $\vec{x} = (q, p) \in \R^{2N}$ where $q\in[-2.5,2.5]^N$ are joint angles (with joint limits) and $p\in\R^N$ are momenta.
Each joint has mass $m_i{=}1$, natural damping $d_{\mathrm{nat}}{=}0.1$, and sinusoidal potential $V_i(q) = -\cos(q_i)$ (gravity).
We simulate trajectories using semi-implicit Euler integration.
Control inputs are per-joint sinusoids with random phases and frequencies, timestep $\dt = 0.02$s, trajectory length $T=200$.
Train: 200 trajectories, validate: 50, test: 50 per morphology $N\in\{2,3,4,5,6,8\}$.
The simulator injects inter-joint coupling through a fixed ground-truth skew matrix
$\Ctrue\in\R^{N\times N}$:
$u_{\mathrm{coup}}=-\Ctrue\dot q$ with $\Ctrue=-\Ctrue^\top$.
This term is power-preserving because $\dot q^\top u_{\mathrm{coup}}=0$.
The learned model does not receive $\Ctrue$ in the \lawunk{} regime; it learns a deployed skew coupling $\hat{\Cmat}$ instead.
Figure~\ref{fig:robot_arm_detail} summarizes this repeated-joint simulator and the power-preserving coupling used to generate the data.

\FloatBarrier

\subsubsection{One-Step Accuracy and Example Rollouts}
\label{app:robot-arm-main-companions}

Table~\ref{tab:robot-arm-one-step-companion} retains the earlier one-step
comparison across all tested counts. Unlike a long rollout, a single-step
error does not measure accumulation of prediction error after composition.

\begin{table}[H]
\centering
\caption{Compositional generalization on robot-arm dynamics (q-only). Compositional models can be instantiated at unseen $N$, whereas fixed-dimension baselines cannot. One-step MSE. Train on $N{=}4$, test on all $N$. Mean $\pm$ std over seeds. Best per column in \textbf{bold}.}
\label{tab:robot-arm-one-step-companion}
\resizebox{\textwidth}{!}{% Auto-generated by experiments/scripts/summarize_control_paper_rerun.py
% Manually formatted for readability (values ×10⁻⁶)
\begin{tabular}{l|r|cccccc}
\toprule
\textbf{Model} & \textbf{Params} & \textbf{N=2} & \textbf{N=3} & \textbf{N=4} & \textbf{N=5} & \textbf{N=6} & \textbf{N=8} \\
\midrule
\multicolumn{8}{r}{\footnotesize MSE ($\times 10^{-6}$), mean $\pm$ std} \\
\midrule
C-PHAST (known local physics) & 13k & \textbf{3.17}{\scriptsize$\pm$0.05} & 2.00{\scriptsize$\pm$0.01} & 1.70{\scriptsize$\pm$0.00} & 2.49{\scriptsize$\pm$0.03} & 1.90{\scriptsize$\pm$0.01} & 1.95{\scriptsize$\pm$0.01} \\
C-PHAST (partial local physics) & 22k & 3.19{\scriptsize$\pm$0.07} & \textbf{1.96}{\scriptsize$\pm$0.02} & \textbf{1.66}{\scriptsize$\pm$0.04} & \textbf{2.47}{\scriptsize$\pm$0.02} & \textbf{1.86}{\scriptsize$\pm$0.02} & \textbf{1.92}{\scriptsize$\pm$0.02} \\
C-PHAST (unknown local physics, one-step) & 23k & 8.14{\scriptsize$\pm$0.11} & 6.27{\scriptsize$\pm$0.05} & 5.63{\scriptsize$\pm$0.04} & 6.95{\scriptsize$\pm$0.07} & 5.93{\scriptsize$\pm$0.05} & 6.18{\scriptsize$\pm$0.05} \\
C-PHAST (unknown local physics, rollout-aligned) & 23k & 14.4{\scriptsize$\pm$1.4} & 10.2{\scriptsize$\pm$1.4} & 9.30{\scriptsize$\pm$1.4} & 11.4{\scriptsize$\pm$1.4} & 9.50{\scriptsize$\pm$1.4} & 10.3{\scriptsize$\pm$1.3} \\
\bottomrule
\end{tabular}
}
\end{table}

\begin{figure}[!htbp]
\centering
\includegraphics[width=0.85\textwidth]{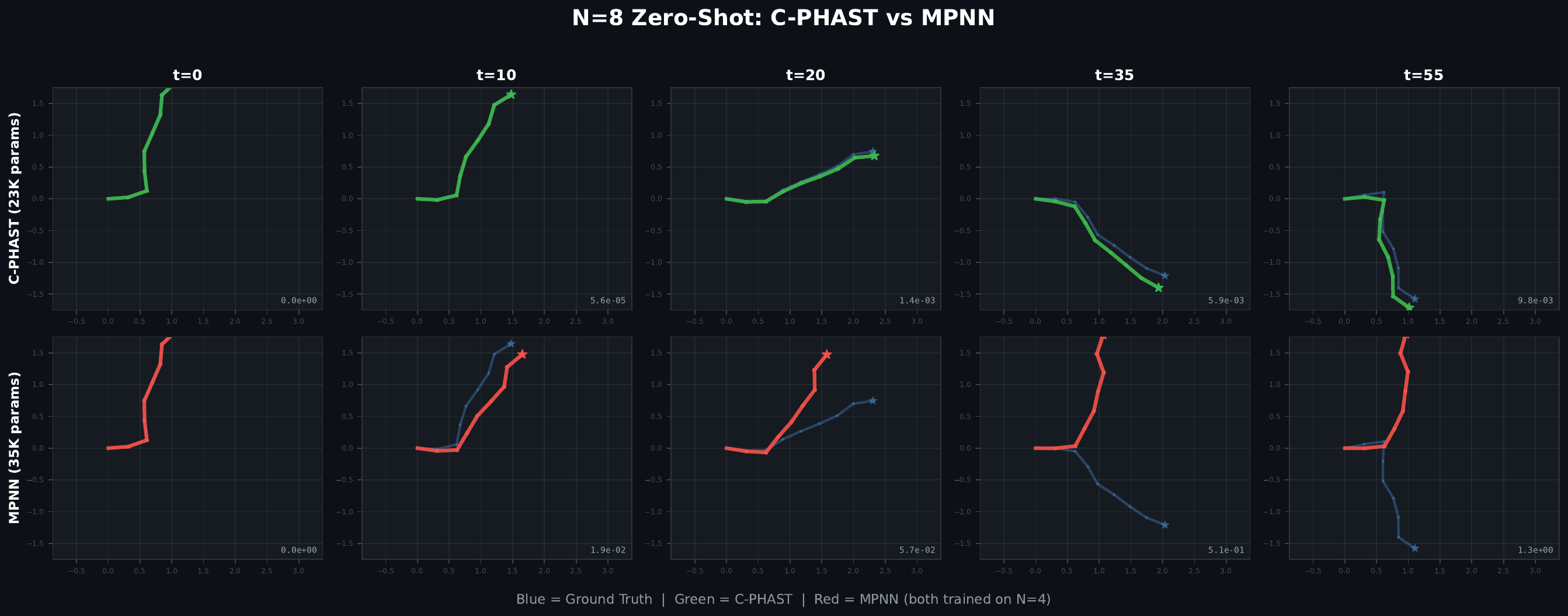}
\caption{\textbf{Zero-shot transfer at $N{=}8$: C-PHAST vs MPNN} (both trained on $N{=}4$).
This illustrative trajectory shows a hard extrapolation case: C-PHAST (green) stays close to ground truth with MSE $9.8{\times}10^{-3}$ at $t{=}55$, while the locally shared MPNN baseline (red) departs from the reference with MSE $1.3$ ($130{\times}$ gap).
This historical trajectory illustrates an error difference; it is not the
seed-level divergence criterion or the MPNN implementation evaluated in
Table~\ref{tab:robot-arm-rollout}.}
\label{fig:cphast-vs-mpnn}
\end{figure}
\FloatBarrier

\subsubsection{Historical Local-Physics and Training Ablations}
\label{app:arm-historical-physics}

For Table~\ref{tab:robot-arm-historical-physics}, five observations of joint position
initialize the latent state. The model then predicts 50 steps under the
supplied torque inputs without further position measurements or observer
calls. This infer-once evaluation, called takeover, uses 20 test trajectories
per count and seed, with three seeds. The \textsc{Known} and
\textsc{Partial} labels describe the local physics modules; they do not
designate a supplied interconnection. The two local-law-unknown columns
compare one-step and rollout-aligned training procedures, not a rollout-loss-only
ablation: their energy and passivity penalties also differ.
The dense coupling rule below explains what re-instantiating a learned model
at another count does; the subsequent autoregressive ablation is a separate
test with observer reuse.

The saved configurations assign weights to data, rollout, passivity, energy,
and observer losses, respectively, of $(1,1,0.1,0.1,0.1)$ for
\textsc{Known}, \textsc{Partial}, and rollout-aligned \lawunk{};
one-step \lawunk{} records $(1,0,0,0,0.1)$.
The rollout-aligned recipes use a 50-step training horizon initialized from
five observations and enable physics losses on that rollout. This context
applies to the rollout loss, not the one-step training sequence.
All four recipes record 50 epochs, batch size
64, learning rate $10^{-3}$, width 64, and data seed 123.
The reported aggregates use the retained runs with seeds 0--2.

Logs from this earlier planar-arm ablation do not record the optimizer
schedule or exact model-selection step; the reported aggregates evaluate the
archived models directly rather than re-running that historical training
campaign.

\begin{table}[!htbp]
\centering
\caption{\textbf{Historical ablation of supplied local physics and training.}
Train on four joints and predict 50 steps at each count from five observed
positions. Mean $\pm$ population standard deviation over seeds 0--2.
The first two columns use supplied local physical forms or their corrected
versions; the last two learn the local laws. These are local-law labels,
not declarations that the coupling is known. The two learned-law columns
also differ in physical penalties, not only rollout loss. This earlier
campaign is separate from Table~\ref{tab:robot-arm-rollout}.}
\label{tab:robot-arm-historical-physics}
\resizebox{\textwidth}{!}{% Transposed manuscript view of experiments/scripts/summarize_control_paper_rerun.py results.
\begin{tabular}{r>{\columncolor{cpgreen!20}}c>{\columncolor{cpgreen!16}}c>{\columncolor{cporange!20}}c>{\columncolor{cpblue!16}}c}
\toprule
& \shortstack{Known local\\physics} & \shortstack{Partial local\\physics} & \shortstack{Unknown local physics\\one-step} & \shortstack{Unknown local physics\\rollout-aligned} \\
Params & 13,015 & 21,977 & 23,386 & 23,386 \\
\midrule
$N{=}2$ & \textbf{0.0029 $\pm$ 0.0001} & 0.0031 $\pm$ 0.0001 & 0.3208 $\pm$ 0.0008 & 0.0684 $\pm$ 0.0038 \\
$N{=}3$ & \textbf{0.0021 $\pm$ 0.0000} & 0.0022 $\pm$ 0.0001 & 0.3191 $\pm$ 0.0012 & 0.0624 $\pm$ 0.0075 \\
$N{=}4$ & \textbf{0.0017 $\pm$ 0.0000} & 0.0018 $\pm$ 0.0001 & 0.2920 $\pm$ 0.0012 & 0.0645 $\pm$ 0.0053 \\
$N{=}5$ & \textbf{0.0016 $\pm$ 0.0000} & 0.0018 $\pm$ 0.0000 & 0.2474 $\pm$ 0.0015 & 0.0528 $\pm$ 0.0071 \\
$N{=}6$ & \textbf{0.0018 $\pm$ 0.0000} & 0.0019 $\pm$ 0.0000 & 0.2961 $\pm$ 0.0012 & 0.0663 $\pm$ 0.0046 \\
$N{=}8$ & \textbf{0.0014 $\pm$ 0.0000} & \textbf{0.0014 $\pm$ 0.0000} & 0.2943 $\pm$ 0.0003 & 0.0584 $\pm$ 0.0044 \\
\bottomrule
\end{tabular}
}
\end{table}

\subsubsection{Coupling Parameterization}
\label{app:ablations}
\label{app:coupling-ablation-detail}

\paragraph{Homogeneous count-transfer coupling parameterization}
The homogeneous count-transfer specialization indexes the deployed operator by the subsystem count $s$.
The coupling parameters $\theta_C$ are the entries of an unconstrained matrix
$\mat{U}_{\theta_C}\in\R^{s_{\max}\times s_{\max}}$. At count $s$, we use
\begin{equation}
  \hat{\Cmat}^{(s)}
  = \frac{1}{\sqrt{s}}\bigl((\mat{U}_{\theta_C})_{1:s,1:s} - (\mat{U}_{\theta_C})_{1:s,1:s}^\top\bigr),
  \label{eq:count-transfer-coupling}
\end{equation}
which guarantees $\hat{\Cmat}^{(s)}=-(\hat{\Cmat}^{(s)})^\top$ by construction and allows evaluation at any $s\le s_{\max}$ without changing parameters.
Training at $s_0$ updates only the top-left $s_0\times s_0$ block. A larger
slice therefore reuses learned local laws but includes coupling entries that
never received training gradients. It also depends on the ordering of otherwise
equivalent components. The strong supplied/corrected-physics rows support
reuse of local laws, not accurate inference of new connections. A shared edge
rule $C_{ij}=f_\theta(\mathrm{type}_i,\mathrm{type}_j,\mathrm{edge}_{ij})$
with $C_{ji}=-C_{ij}$ would address a different question: learning a coupling
rule that applies to new pairs. That is not the dense-slice test reported here.
In addition, the count normalization rescales the retained entries: $\hat{\Cmat}^{(s)}_{1:s_0,1:s_0}=\sqrt{s_0/s}\,\hat{\Cmat}^{(s_0)}$. For transfer from four to eight joints, the source-trained coupling strengths are multiplied by $1/\sqrt2$. This experiment therefore changes both the count and the normalized coupling operator, while retaining the local component parameters.
We use the $1/\sqrt{s}$ normalization. A separate archived sweep found little
accuracy difference between no normalization, $1/\sqrt{s}$, and $1/s$;
it did not establish size-uniform accuracy or uniquely favor this choice.

For chain-structured systems, a nearest-neighbor template with $O(1)$ parameters is also available.
Each subsystem exposes velocity port output $\hat y_i=\partial \Ham_i/\partial p_i$; for multi-DOF subsystems we use $\hat{\Cmat}^{(s)}\otimes I_d$ so the coupling remains defined at the subsystem level while the parameterization stays at $O(s^2)$ (dense) or $O(1)$ (chain).

\paragraph{Separate autoregressive coupling ablation.}
The coupling ablation asks which part of the compositional prior matters when the simulator contains the hidden skew inter-joint channel shown in Figure~\ref{fig:robot_arm_detail}.
All rows below are trained on the $N{=}4$ q-only arm and evaluated by instantiating the same learned template at each target joint count.
The ablation compares three ways of handling the unknown inter-joint channel:
no learned coupling, unconstrained neural coupling, and power-preserving skew coupling learned without access to $\Ctrue$.
One-step error mainly measures local fit; a 50-step autoregressive rollout tests error accumulation after recomposition. Here each prediction uses the evolving prefix of predicted positions, including observer reuse. Unlike the infer-once takeover in Table~\ref{tab:robot-arm-rollout}, this protocol does not propagate a single initialized latent state throughout; neither protocol uses future measurements.
In this historical ablation, Shared-GRU is best on one-step error, while
the learned-coupling C-PHAST variants are worse than the supplied/corrected
local-physics rows of Table~\ref{tab:robot-arm-historical-physics}.
We therefore tabulate the longer rollout stress below, where the limits of the unknown-coupling variants are most visible.

\begin{table}[ht]
\centering
\caption{\textbf{Robot-arm coupling ablation: 50-step autoregressive rollout MSE.}
All C-PHAST variants learn their local laws and differ in coupling parameterization; Shared-GRU and MPNN are learned baselines. Shared-GRU is strongest under this historical protocol. The supplied-physics results in Table~\ref{tab:robot-arm-historical-physics} and the current comparison in Table~\ref{tab:robot-arm-rollout} use different procedures and are not matched comparisons to these rows. Mean $\pm$ population standard deviation over three seeds.}
\resizebox{\textwidth}{!}{% Auto-generated by experiments/scripts/summarize_control_paper_rerun.py
\begin{tabular}{l|r|cccccc}
\toprule
\textbf{Model} & \textbf{Params} & \textbf{N=2} & \textbf{N=3} & \textbf{N=4} & \textbf{N=5} & \textbf{N=6} & \textbf{N=8} \\
\midrule
Shared-GRU & 59,602 & \textbf{0.0083 $\pm$ 0.0009} & \textbf{0.0050 $\pm$ 0.0007} & \textbf{0.0056 $\pm$ 0.0009} & \textbf{0.0057 $\pm$ 0.0005} & \textbf{0.0115 $\pm$ 0.0051} & \textbf{0.0079 $\pm$ 0.0015} \\
MPNN & 42,178 & 0.5069 $\pm$ 0.2053 & 60.3547 $\pm$ 65.9677 & 0.5207 $\pm$ 0.0500 & 15.6683 $\pm$ 19.5141 & 3.0587 $\pm$ 1.8844 & 1.1246 $\pm$ 0.3670 \\
C-PHAST (no coupling) & 23,243 & 0.0744 $\pm$ 0.0212 & 0.0526 $\pm$ 0.0109 & 0.0505 $\pm$ 0.0119 & 0.0477 $\pm$ 0.0139 & 0.0533 $\pm$ 0.0136 & 0.0464 $\pm$ 0.0101 \\
C-PHAST (neural coupling) & 23,391 & 0.0649 $\pm$ 0.0208 & 0.0528 $\pm$ 0.0190 & 0.0510 $\pm$ 0.0157 & 0.0458 $\pm$ 0.0186 & 0.0508 $\pm$ 0.0164 & 0.0476 $\pm$ 0.0153 \\
C-PHAST (skew coupling) & 23,387 & 0.0721 $\pm$ 0.0226 & 0.0516 $\pm$ 0.0114 & 0.0494 $\pm$ 0.0126 & 0.0464 $\pm$ 0.0144 & 0.0523 $\pm$ 0.0140 & 0.0458 $\pm$ 0.0104 \\
\bottomrule
\end{tabular}
}
\end{table}

\subsubsection{Energy Consistency}
\label{app:energy-analysis}

Rollout MSE alone can hide physically implausible trajectories when errors remain small in position space.
On these historical learned-coupling rollouts, the per-joint Hamiltonian diagnostic follows the same ordering as the rollout table: Shared-GRU has the smallest numerical error, MPNN is unstable, and the C-PHAST learned-coupling variants remain bounded but do not match the supplied/corrected local-physics rows in Table~\ref{tab:robot-arm-historical-physics}.
We use this as a boundary check rather than as a separate headline table.

\subsubsection{Robot Arm Hyperparameters}
\label{app:hyperparameters}

\begin{table}[H]
\centering
\caption{Hyperparameters for C-PHAST robot arm experiments.}
\label{tab:hyperparameters}
\begin{tabular}{ll}
\toprule
\textbf{Parameter} & \textbf{Value} \\
\midrule
Potential hidden dim & 64 \\
Number of PHAST substeps per step ($L$) & 1 \\
Coupling type & Skew-symmetric \\
Coupling structure & Dense (learn max-size skew matrix; slice to $N$) \\
Coupling normalization & $1/\sqrt{N}$ \\
Observer (q-only) & Finite-diff + TCN residual \\
Observer clamp & $\|\hat{\dot q}\|_\infty \le 6$ \\
Canonicalizer & Identity \\
Batch size & 64 \\
Learning rate & $10^{-3}$ \\
Weight decay & $10^{-5}$ \\
Epochs & 50 \\
Timestep $\Delta t$ & 0.02s \\
Trajectory length & 200 \\
History length $L_h$ & 5 \\
Rollout horizon ${N_{\mathrm{pred}}}$ & 50 \\
\bottomrule
\end{tabular}
\end{table}

\subsubsection{Fixed-Dimension Baselines}
\label{app:ssm_baselines}

Table~\ref{tab:ssm-baselines} contrasts fixed-dimension baselines, including non-compositional PHAST regimes, with C-PHAST at $N{=}4$.
``---'' indicates structural impossibility from shape mismatch, not poor performance.

\begin{table}[H]
\centering
\caption{Fixed-dimension baselines vs C-PHAST on robot-arm dynamics (q-only). One-step MSE at $N{=}4$. Fixed-dimension methods cannot be evaluated at $N\neq 4$ due to hard-coded input projections. Mean $\pm$ std over seeds. Best per column in \textbf{bold}.}
\label{tab:ssm-baselines}
\resizebox{\textwidth}{!}{% Auto-generated by experiments/scripts/summarize_control_paper_rerun.py
\begin{tabular}{l|r|ccc|c}
\toprule
\textbf{Model} & \textbf{Params} & \textbf{MSE (N=4)} & \textbf{MSE (N=6)} & \textbf{MSE (N=8)} & \textbf{Generalizes?} \\
\midrule
\multicolumn{6}{l}{\textit{Fixed-dimension baselines (trained at N=4; not compositional)}} \\
PHAST (known local physics) & 4,039 & $(1.660{\pm}0.007){\times}10^{-6}$ & --- & --- & \textcolor{red}{\ding{55}} \\
PHAST (partial local physics) & 14,547 & $(1.670{\pm}0.002){\times}10^{-6}$ & --- & --- & \textcolor{red}{\ding{55}} \\
PHAST (unknown local physics) & 19,433 & \textbf{$(1.58{\pm}0.02){\times}10^{-6}$} & --- & --- & \textcolor{red}{\ding{55}} \\
S5 & 17,732 & 0.0047 $\pm$ 0.0003 & --- & --- & \textcolor{red}{\ding{55}} \\
LRU & 34,372 & 0.0088 $\pm$ 0.0005 & --- & --- & \textcolor{red}{\ding{55}} \\
LinOSS & 17,732 & 0.0449 $\pm$ 0.0028 & --- & --- & \textcolor{red}{\ding{55}} \\
GRU & 39,428 & 0.0083 $\pm$ 0.0002 & --- & --- & \textcolor{red}{\ding{55}} \\
\midrule
\multicolumn{6}{l}{\textit{Compositional architecture (per-joint weight sharing)}} \\
C-PHAST (partial local physics) & 21,977 & $(1.66{\pm}0.04){\times}10^{-6}$ & \textbf{$(1.86{\pm}0.02){\times}10^{-6}$} & \textbf{$(1.92{\pm}0.02){\times}10^{-6}$} & \textcolor{green!60!black}{\ding{51}} \\
\bottomrule
\end{tabular}
}
\end{table}

\subsubsection{Coupling Diagnostics}
\label{app:coupling_diagnostics}

Beyond prediction error, we verify that the learned coupling behaves as a \emph{power-preserving} interconnection.
For skew-symmetric coupling, the coupling power residual $(y^{\mathrm{port}})^\top \hat u$ should be numerically zero (Theorem~\ref{thm:power_preserving}).

\begin{table}[H]
\centering
\caption{\textbf{Coupling diagnostics on robot-arm dynamics (q-only).}
The coupling power residual $(y^{\mathrm{port}})^\top \hat u$ should vanish for a skew interconnection (Theorem~\ref{thm:power_preserving}). The table reports mean and maximum absolute residuals over held-out trajectories and the relative skew-symmetry defect of $\hat{\Cmat}$; values near machine precision verify that the learned interconnection preserves power rather than injecting energy.}
\label{tab:coupling-diag}
\scriptsize
% Auto-generated by experiments/scripts/summarize_control_paper_rerun.py
\begin{tabular}{r|ccc}
\toprule
\textbf{N} & $\mathbb{E}[|(y^{\mathrm{port}})^\top \hat u|]$ & $\max |(y^{\mathrm{port}})^\top \hat u|$ & $\lVert \hat{\Cmat} + \hat{\Cmat}^\top \rVert_F / \lVert \hat{\Cmat} \rVert_F$ \\
\midrule
2 & $3.14{\times}10^{-9}$ & $5.96{\times}10^{-8}$ & $0$ \\
3 & $5.16{\times}10^{-9}$ & $1.24{\times}10^{-7}$ & $0$ \\
4 & $7.23{\times}10^{-9}$ & $1.19{\times}10^{-7}$ & $0$ \\
5 & $5.48{\times}10^{-9}$ & $9.00{\times}10^{-8}$ & $0$ \\
6 & $5.76{\times}10^{-9}$ & $1.02{\times}10^{-7}$ & $0$ \\
8 & $5.28{\times}10^{-9}$ & $9.00{\times}10^{-8}$ & $0$ \\
\bottomrule
\end{tabular}

\end{table}

\FloatBarrier

\FloatBarrier
\Needspace{10\baselineskip}
\section{Recovery Decision Protocols}
\label{app:robot-decision-interface}
\label{app:accuracy_transfer:safety_critic}

A warning is useful only if there is something better to do. The first study
asks whether a forecast warns before a fall; the second asks whether it helps
choose a recovery command. C-PHAST predicts supplied alternatives. An external
selector chooses the command, and a frozen locomotion policy executes it
(Figure~\ref{fig:decision-overview}).

\subsection{Directional Early Warning}

The directional sweep uses the frozen Go2 RSL-RL policy and lateral pushes
along $\pm x$ and $\pm y$ at five magnitudes per direction. Its failure predicate
is fall, support loss or slip, depending on the configured run. C-PHAST warns
when its predicted continuation leaves the calibrated physical envelope.
Table~\ref{tab:safety-critic-main} compares that warning with alarms based only
on measured body tilt or a learned linear function of measured state.

\begin{table}[!htbp]
\centering
\caption{\textbf{Early warning under Go2 lateral pushes.}
Four directions and five magnitudes, under a frozen locomotion policy.
Failure boundary is the smallest tested failing magnitude; lead is
minimum/mean/maximum control steps before failure.
Scalar and learned baseline thresholds use leave-one-direction-out calibration;
C-PHAST uses its existing typed-veto signal.
All 20 runs are retained. Best panel-B values are bold, including ties.}
\label{tab:safety-critic-main}
\small
% Directional safety-critic sweep generated from
% paper/figures/go2_directional_safety_critic_summary.csv.
\begin{tabular}{lcccc}
\toprule
\multicolumn{5}{l}{\textbf{A. C-PHAST directional warning sweep}} \\
\rowcolor{cpblue!12}
\textbf{Push dir.} & \textbf{Failure boundary} & \textbf{Detected} & \textbf{False warnings} & \textbf{Lead steps} \\
\midrule
$+x$ & $\geq 1.75$ m/s & $3/3$ & $1/2$ & $14/15.3/16$ \\
$-x$ & $\geq 1.50$ m/s & $4/4$ & $1/1$ & $7/12.8/22$ \\
$+y$ & $\geq 1.75$ m/s & $3/3$ & $0/2$ & $11/15.3/18$ \\
$-y$ & $\geq 1.50$ m/s & $4/4$ & $0/1$ & $13/19.0/29$ \\
\midrule
\rowcolor{cpgreen!20}
\textbf{All} & -- & $14/14$ & $2/6$ & $7/15.6/29$ \\
\midrule
\multicolumn{5}{l}{\textbf{B. Aggregate alarm comparison}} \\
\rowcolor{cpblue!12}
\textbf{Alarm} & \textbf{Calibration} & \textbf{Detected} $\uparrow$ & \textbf{False warnings} $\downarrow$ & \textbf{Mean lead} $\uparrow$ \\
\midrule
\rowcolor{cpgreen!20}
C-PHAST & existing typed veto & $\mathbf{14/14}$ & $2/6$ & $\mathbf{15.6}$ \\
IMU tilt & leave-one-direction-out & $\mathbf{14/14}$ & \goodcell{$\mathbf{1/6}$} & $7.4$ \\
Linear measured-state & leave-one-direction-out & $\mathbf{14/14}$ & \goodcell{$\mathbf{1/6}$} & $15.3$ \\
\bottomrule
\end{tabular}

\end{table}

Across 20 runs, C-PHAST warns before all 14 failures, with minimum/mean/maximum
lead times of $7/15.6/29$ control steps, and gives two false warnings among
six nonfailures. Both measured-state alarms also detect all 14 failures,
with only one false warning; their mean leads are 7.4 and 15.3 steps.

\begin{figure}[H]
\centering
\includegraphics[width=\textwidth]{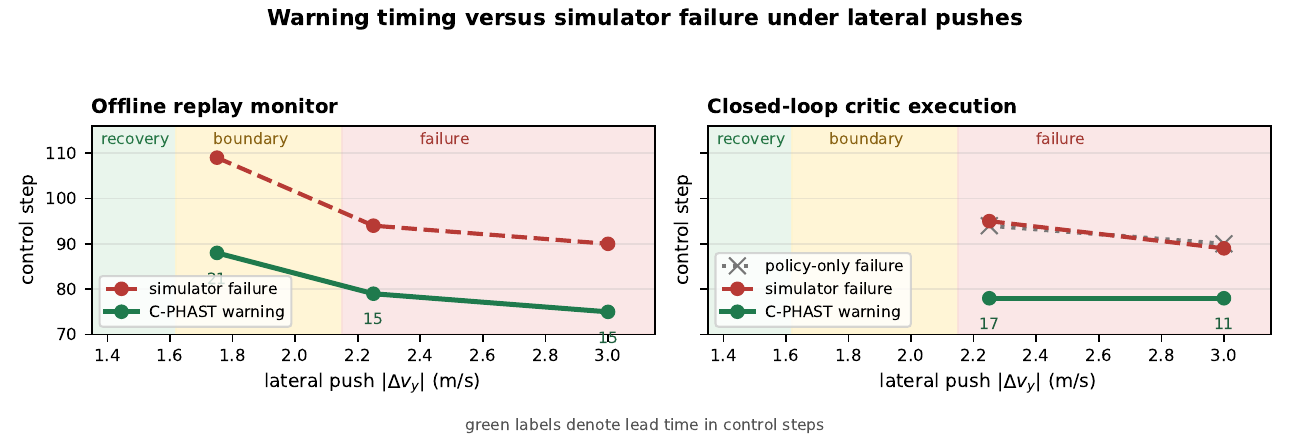}
\caption{\textbf{Warning timing versus simulator-level failure under lateral pushes.}
Left: offline replay asks whether C-PHAST consistency warnings appear before failure on logged policy rollouts.
Right: online critic execution asks whether the model-predictive critic emits an unsafe-future signal before simulator-level failure.
Green numbers denote lead time in control steps.
The intended readout is temporal: warnings appear before failure; executed command selection is evaluated separately in Table~\ref{tab:go2-single-decision}.}
\label{fig:go2-safety-signal-timing}
\end{figure}

The measured-state alarms are competitive at detecting failure. What they
do not provide is a predicted response to an alternative command.
Figure~\ref{fig:go2-safety-signal-timing} shows warning timing; the next study
tests whether action-conditioned forecasts improve the choice itself.

\subsection{Single-Decision Command Selection}
\label{app:single-decision-commands}

The next experiment asks a different question: after the push has occurred, can C-PHAST's predicted consequences improve one recovery-command choice supplied to the frozen locomotion policy?
The task is \texttt{Isaac-Velocity-Flat-Unitree-Go2-v0}.
A body-velocity change of $\Delta v_y=\pm2.75\,\mathrm{m/s}$ is applied at control step 75, and the command decision is made at step 76.
Normal terrain uses static/dynamic friction $(1.0,1.0)$; declared low-friction terrain uses $(0.25,0.15)$.

At decision time, C-PHAST receives current root pose and velocity, joint position and velocity, contact and slip geometry, the declared terrain material, and the supplied command candidates.
It does not receive the push label, push magnitude, or future simulator state.
The candidate library has nine labels: nominal, hold, forward, backward, left, right, turn-left, turn-right, and default stance.
Writing policy velocity commands as $(v_x,v_y,\omega_z)$, their values are nominal $(0.6,0,0)$, hold $(0,0,0)$, forward $(0.6,0,0)$, backward $(-0.6,0,0)$, left $(0,0.6,0)$, right $(0,-0.6,0)$, turn-left $(0,0,0.75)$, and turn-right $(0,0,-0.75)$.
Default stance is a raw zero low-level action rather than a zero velocity command passed through the policy.
Thus nominal and forward are distinct labels but share the same numerical velocity command in this experiment; hold and default stance are operationally different.

\paragraph{Single-decision predictor.}
\label{app:recovery-model}
The frozen runtime has one six-coordinate body block and four shared
three-coordinate leg blocks. Its 36-dimensional state contains relative body
translation, roll/pitch/yaw, joint positions, and their linear/angular or joint
velocities; the velocity entries occupy latent momentum slots, without an
independent physical-momentum calibration. Local potentials, mass and damping
operators, and masked skew coupling are learned. A rank-six positive-semidefinite
support correction conditions the response on 26 support/terrain features.
It is a learned damping correction, not a contact solver.
The runtime applies this support-conditioned momentum correction after its
base update. Its numerical ordering differs from
Algorithm~\ref{alg:cphast_latent_step}; the decision evaluations below assess
this complete predictor, without applying Theorem~\ref{thm:passivity-defect}
to the additional correction.

The candidate velocity command is held while the frozen locomotion policy
is reevaluated on predicted observations at each forecast step. The observation
reconstruction retains the initial reconstruction residual and updates the
previous-action channels. The resulting twelve policy actions enter the joint
input slots, with six zero body inputs; default stance substitutes zero actions.
Measured support and terrain context remain fixed. This command-conditioned
input is not converted to measured actuator torque: its port-work readout is
a model-coordinate feature, not calibrated work in joules.

The evaluated model was trained for 80 epochs on 474 eligible transitions
(403 training, 71 validation) collected from positive lateral pushes of
1.50, 2.25, and 3.00\,m/s across two friction settings, fitting standardized
state prediction with multistep and support-response penalties. Because the
archived training log does not record the exact penalty weights used during
that fit, the reported decision evaluation uses the fixed archived model
directly.

C-PHAST forecasts each candidate for eight model steps from the same measured state.
The selected command is held for 24 control steps at $0.02\,\mathrm{s}$ per step
($0.48\,\mathrm{s}$), after which the nominal command resumes.
During execution, the policy responds to live observations with fixed parameters;
default stance instead supplies raw zero actions during the 24-step interval.
The command is selected once, without further replanning.

The survival score counts control steps completed without triggering the
failure criterion, stopping at the first failure. A run with no failure
receives the maximum score of 140. The 140-step evaluation includes an initial
20-step settling period during which failure checks are inactive. After settling, failure is
checked after each control step: base height below $0.18\,\mathrm{m}$, absolute
roll or pitch above $0.85\,\mathrm{rad}$, or simulator termination or truncation.
Slip and support loss do not trigger failure in this experiment.
Recovery means completing all 140 steps without triggering this failure criterion.
Return to the nominal gait is not separately measured.

The development split contains seeds 58--59, both push signs, and both terrain settings: eight scenarios and $8\times9=72$ forced command branches.
The held-out split contains seeds 60--64 under the same sign/terrain crossing: 20 scenarios and $20\times9=180$ forced branches.
No held-out simulator outcome is used to fit the selector.
All three selectors use the same regularized pairwise head family, candidate
identity, current measured state, and candidate--state interaction features.
The state-only selector uses no forecast quantities. Its state features are
body-frame forward/lateral velocity, world-frame vertical velocity,
body-frame angular velocity, roll, and pitch; candidate identity is also
crossed with forward/lateral velocity and the first two angular-velocity components.
The reduced forecast variant adds predicted motion/action summaries and maximum
predicted energy growth; it is not strictly kinematics-only. The full variant
adds 17 readouts: mean/maximum absolute energy-ledger residual; signed/absolute
port-work and dissipation sums; total energy change; maximum support-response
norm; and nine modal summaries (absolute modal-power sum/maximum, modal-floor
sum, maximum damping coefficient and eigenvalue, minimum eigengap, inverse-gap
sum, near-tie count, and feature count). These are model readouts, not extra
future measurements. All three heads use pairwise logistic fitting with regularization
strength 1.0. This external learned selector differs from the fixed weighted
score in Eq.~\eqref{eq:decision-obj}.

Table~\ref{tab:go2-single-decision} independently executes the command selected
online by the frozen full head.
Its mean survival score is $121.80$ steps. Among fixed command choices for the
24-step interval, right has the highest mean score on the same 20 test
scenarios, $116.55$, giving a paired gain of $5.25$ steps.
To estimate uncertainty, we resample the five seeds with replacement, keeping
each seed's four paired sign/terrain scenarios together. The trained selector
and the right-command comparator remain unchanged across resamples.
Enumerating all $5^5$ resamples gives a $95\%$ percentile bootstrap interval
$[2.50,7.05]$ steps. This interval does not include uncertainty from fitting
the selector or choosing the comparator.
Every online selected outcome matches the corresponding independently forced branch outcome ($20/20$), which verifies the execution ledger.

\subsubsection{What does forecasting add to command selection?}
\label{app:recovery-ranking}
A separate ablation ranks the exhaustive held-out branches rather than
rerunning the online execution. The state-only selector can adapt its choice
to the robot's current motion, but cannot inspect a predicted response to
each command. It selects a longest-surviving branch in $11/20$ scenarios.
Adding predicted motion and energy growth raises this to $12/20$;
including the additional physical readouts raises it to $14/20$ and reduces
mean survival shortfall from the state-only selector's $12.0$ to $7.7$ steps
(Table~\ref{tab:go2-recovery-ranking}).
Choosing a longest-surviving branch does not mean recovering: all available
branches can fail in a scenario.

\begin{table}[!htbp]
\centering
\caption{\textbf{Command selection with and without forecasts.}
Twenty held-out scenarios, with nine command labels each.
All selectors share current-state and command-identity features and the
fitting procedure; rows differ in the forecast information they receive.
Longest-survival selection counts choices attaining the best survival score
available in that scenario, including ties. Shortfall is the difference
from that score, averaged over scenarios; lower is better.
This is distinct from the executed recovery counts in
Table~\ref{tab:go2-single-decision}.}
\label{tab:go2-recovery-ranking}
\begin{tabular}{lcc}
\toprule
Forecast information & Longest-survival choices & Mean shortfall (steps) \\
\midrule
None (state-only) & $11/20$ & $12.0$ \\
Motion summaries and energy growth & $12/20$ & $10.8$ \\
\rowcolor{cpgreen!20}
With additional physical readouts & $14/20$ & $7.7$ \\
\bottomrule
\end{tabular}
\end{table}

\paragraph{Candidate-library limitation.}
An earlier online library of policy continuation, held or scaled actions,
and simple posture sequences did not improve recovery despite warning of
impending failure; the supplied alternatives did not provide a recovery future.

\FloatBarrier
\Needspace{10\baselineskip}
\begingroup
\widowpenalty=10000
\clubpenalty=10000
\displaywidowpenalty=10000
\section{Recorded Spot Motion and Battery-Cost Comparison}
\label{app:spot-energy}

\subsection{Which inspection movement should we choose?}
\label{app:spot-command-plan}
Consider first a choice made \emph{before} the robot moves. Each candidate
plan $\pi=(c_{0:N_\pi-1},N_\pi)\in\Pi$ starts with the same observation
history, map $\mathcal M_0$ and set of already seen target cells. The body
and arm commands $c_k$ go to a controller, not directly to the joints:
$u_k=\mathcal U_\eta(X_k,c_k)$ is the resulting actuation. The state $X_k$
includes mechanical state, controller memory and any modeled drive state.
For a fixed robot $\mathcal S_0$, the complete-plan problem is
\begin{equation}
\begin{aligned}
 \min_{\pi\in\Pi}\quad &\int_0^{T_\pi}[P_{\rm bat}(t;\pi)]_+\,dt\\
 \text{subject to}\quad
 &X_{k+1}=\mathcal F_{\theta,\eta,\Delta t}^{(\mathcal S_0)}(X_k,c_k),
 \qquad T_\pi=N_\pi\Delta t\le T_{\max},\\
 &Q_{\rm map}(\pi)\ge Q_{\rm req},\qquad
 g_j(X(t),u(t);\mathcal M_0)\le0 \quad(0\le t\le T_\pi).
\end{aligned}
\label{eq:spot-complete-plan}
\end{equation}
Here $[z]_+=\max(z,0)$ counts discharge at the battery terminals.
$T_\pi$ includes any prescribed final hold. To compute coverage, we take the
union of the initial cells and the target cells seen in qualifying views;
$Q_{\rm map}$ is their fraction of total target weight. Revisiting a patch
adds no coverage. The $g_j$ specify clearance and any other declared
operating limits for the whole plan.

The recordings test the cost of a different choice: which \emph{executed}
movement to select. Each candidate is a 20 s stretch, sampled every 10 s from a
recording's longest standing span. Its recorded body and hand-camera paths
are replayed on the registered lab point cloud. This supplies the same
coverage and clearance tests to every energy estimator; no new route or
contact sequence is generated.

Let $c_a(t)$ be the fraction of target surfaces seen and $d_a(t)$ the
geometric clearance. The completion time is
$t_a=\inf\{t:c_a(t)\ge c_{\min}\}$.
For a four-candidate menu $\mathcal A$, Equation~\eqref{eq:spot-method-objective}
selects the lowest estimated battery cost among movements that finish by
$T$ and maintain $d_{\min}=0.1$ m clearance until completion.
We use coverage requirements $\{5,10,15,20\}\%$ and deadlines
$\{10,15,20\}$ s. Energy is charged over the entire declared deadline,
even if inspection finishes early, using signed terminal power $-VI$ rather
than gross discharge. A positive cost gap between two eligible movements
indicates a preference, not a guarantee: the predicted order is reliable
if the gap exceeds the sum of valid bounds on their cost errors. We do not
have such bounds for Spot. The virtual cameras are not calibrated
to the real optics: coverage is a geometric proxy, not measured
reconstruction quality, and clearance is a replay screen, not a safety guarantee.

\subsection{Predicting the leg motion}
The unified single-contract Spot benchmark reported in
Tables~\ref{tab:spot-cost-and-choice}--\ref{tab:spot-perturbation-audit} is
specified in Section~\ref{app:spot-matched-results}; the archival diagnostic
rows retained in Table~\ref{tab:spot-energy-detail} used the earlier
quasi-static contact-reconstruction fit described below.
C-PHAST learns effective laws for one body block and four shared
three-joint leg blocks, together with their coupling. The arm remains
attached, but its motion is recorded rather than predicted; neither arm
dynamics nor a foot-contact law is learned here. State conversion and the
coupling implementation are specified in Section~\ref{app:spot-state-coupling}.

The recordings supply leg torques, states at each restart and foot-contact
flags. Stance-leg torques and kinematics give the ground-input estimate
$f_i=-J_i^{-\top}\tau_i$, where $J_i$ is the $3\times3$ leg-joint block of
the foot Jacobian; these forces are mapped to the model's ports.
This quasi-static estimate is not a force measurement and uses recorded
future motion within each forecast block. Body velocities are differentiated
from pose; leg rates are reported joint velocities. Thus the test is an
input-conditioned replay, not a causal command-only forecast.

The time step is 0.02 s, with state resets every 0.2 s or 1 s.
For each held-out recording, training uses at most 120 s from each of the
other five recordings: 30 epochs, learning rate $10^{-3}$, eight-step
unrolls and positive-joint-work loss weight one. Only five of the six
recordings have registered lab paths and enter the inspection comparison.
Both dynamics training and the separate electrical calibration exclude
the target recording.

\subsection{From motion to battery cost}
\label{app:spot-electrical-readout}
For an ideal unit-ratio motor, a current $i$ produces torque $\tau=ki$ and
a shaft speed $\omega$ induces a back voltage $k\omega$. With winding
voltage $v_m$, resistance $r$ and inductance $L$, the voltage and power
balances are
\begin{equation}
 L\dot i=v_m-ri-k\omega,\qquad
 v_m i=\frac{d}{dt}\left(\tfrac12 Li^2\right)+\tau\omega+ri^2 .
 \label{eq:spot-drive-port}
\end{equation}
The shaft power leaving the drive is the same power entering the joint.
It cancels when the two balances are added; winding heat does not.
At a steady loaded hold, $\omega=\dot i=0$, so electrical input is
$r(\tau/k)^2$ despite zero shaft work. This distinction between mechanical
work and actuator heat matters in legged locomotion \citep{seok2015cheetah}.
The pack supplies auxiliary loads as well as the drives. Its terminal
energy is therefore not the sum of stored winding and mechanical energies.
Spot's meter measures the total, not the winding currents or individual
losses in this illustration.

For the recorded comparison, predicted leg displacements $\Delta\hat q_{j,k}$ and recorded torques
$\tau_{j,k}$ give positive work over $[0,T]$:
\begin{equation}
 \widehat W_{\mathrm{leg}}^+(a;T)
 =\sum_k\sum_{j\in\mathrm{legs}}
   [\tau_{j,k}\Delta\hat q_{j,k}]_+,
 \qquad [z]_+=\max(z,0).
 \label{eq:robotics-leg-work}
\end{equation}
The positive part counts work in the direction of applied torque,
without crediting negative work as recovered battery energy. It is a
readout feature, not a regenerative-braking model or an interconnection guarantee.

Measured battery power is $P_{\mathrm{bat}}=-VI$, using voltage and signed
discharge current. We estimate its energy increment from auxiliary draw,
squared effort and positive joint work:
\begin{equation}
 \widehat{\Delta E}_{\mathrm{bat},k}
 =P_0\Delta t+\alpha\|\tau_k\|^2\Delta t
  +\beta\left(
    \sum_{j\in\mathrm{legs}}[\tau_{j,k}\Delta\hat q_{j,k}]_+
    +\sum_{j\in\mathrm{arm}}[\tau_{j,k}\Delta q_{j,k}]_+
  \right).
 \label{eq:spot-electrical-readout}
\end{equation}
Here $P_0$ is auxiliary power, $\alpha$ weights effort and $\beta$ converts
positive work to an electrical-cost contribution. All 19 actuator channels,
including the gripper, enter the effort term. Only leg displacements are
forecast; arm/gripper displacements and all efforts remain recorded.
The measured-motion comparator replaces predicted leg displacements by
recorded ones; the no-leg-work comparator drops only the first sum.

Nonnegative least squares fits the three coefficients to one-second means
from the other four registered recordings, using measured motion.
The coefficients are then shared across motion-source comparisons for that
held-out recording. Although the implementation writes $\beta=1/\eta$,
only $\beta\ge0$ is constrained, not $0<\eta\le1$: this is an effective
regression coefficient, not an identified motor efficiency.
Battery samples are read 0.5 s later for the fixed measurement delay.
Path-and-arm-motion regression instead uses kinematic features to estimate
block energy; constant power uses the training recordings' mean power.
Neither receives effort measurements.

Figure~\ref{fig:spot-energy-evidence}(a) shows this readout on real recordings,
using measured joint motion: 468 s standing and 427 s walking, classified
by planar body speed above 0.1 m/s. Its held-out one-second means separate
auxiliary draw, squared effort, and positive leg and arm work weighted by
$\beta$. These fitted contributions do not independently identify physical
loss channels.

\subsection{Does the estimate choose well?}
We draw 2,000 menus of four distinct candidates (random seed zero) and reuse
them across the 12 coverage/deadline combinations. Of 24,000 comparisons,
10,834 have a feasible candidate. The primary evaluation retains the 4,152
with at least two feasible candidates and a measured cost spread above 1\%.
Each method's choice is scored by measured battery energy: excess cost is
$100(E_{\mathrm{selected}}/E_{\mathrm{best}}-1)$, and near-best means within
1\% of the best feasible cost.

The 82 candidates overlap in time and menus reuse them; these are comparisons,
not independent hardware trials. Candidates from different recordings use
different recording-held-out models, not one frozen planner acting from
a common initial state.

\begin{table}[H]
\centering\small
\caption{\textbf{Historical protocol: power accuracy and decision regret are different tests.}
Bias and RMSE use the 82 candidate mean powers, in watts. Near-best counts
use the 4,152 energy-discriminating full-slot comparisons. The last two rows
are fixed-coefficient diagnostics, not separately learned dynamics baselines.}
\label{tab:spot-energy-detail}
\label{tab:spot-energy-ranking}
\begin{tabular}{@{}lrrrr@{}}\toprule
Estimate & Bias (W) & RMSE (W) & Near-best & Excess (\%)\\\midrule
Measured leg motion & $+1.22$ & 9.65 & 3848/4152 & 0.187\\
C-PHAST, 0.2 s resets & $+7.11$ & 12.43 & 3866/4152 & 0.162\\
C-PHAST, 1 s resets & $-6.73$ & 17.09 & 3856/4152 & 0.202\\
Path/arm regression & $-3.05$ & 12.19 & 3650/4152 & 0.452\\
Without leg work & $-23.12$ & 34.55 & 3464/4152 & 0.715\\
Constant power & $+4.59$ & 41.50 & 1615/4152 & 9.227\\
Fixed assumed coefficients & $-188.95$ & 189.10 & 3901/4152 & 0.155\\
Fixed idle-adjusted coefficients & $-28.95$ & 29.88 & 3901/4152 & 0.155\\\bottomrule
\end{tabular}
\end{table}

C-PHAST selects near-best movements more often than path/arm regression,
despite its higher power RMSE (Table~\ref{tab:spot-energy-detail}).
Fixed-coefficient estimates also rank well despite large power bias:
ranking and absolute accuracy are different tests. The unequal inputs
prevent attributing the difference to composition alone.
Reported separately, completion-charged scoring gives 4,450
energy-discriminating comparisons; the earliest finisher is cheapest in 4,170.

\subsection{Matched real-recording battery comparison}
\label{app:spot-matched-results}
This comparison refits all five dynamics families under one unified 22-D
physical input contract rather than reusing earlier historical fits. The
movement bank, coverage requirements, deadlines, clearance threshold, menus,
and full-slot cost are unchanged: 82 candidates, 10,834 feasible comparisons,
and 4,152 discriminating comparisons. Recorded geometry fixes feasibility for
every model. The frozen clearance routine returns $+\infty$ outside the mapped
grid; such samples do not fail its clearance threshold. This is an outside-grid
convention, not evidence that unobserved space is safe. The 200-sample capture
grid ends at 19.9 s, so the 20 s deadline uses that endpoint; 10 s and 15 s
deadlines are sampled exactly.

Each of the five target recordings is excluded from a six-recording source
pool, whose additional recording is 17:30:56. From at most the first 120 s
of each source standing span, the first 70\% is used for fitting, followed
by a 2 s purge and a development segment. Windows are trimmed 0.2 s inside
each segment; neither history nor targets cross partitions. Normalization,
body-wrench reconstruction, and action scaling use fitting data only. Seeds
0 and 1 give 50 final fits (10 per dynamics family) and 820 candidate
predictions. These previously inspected recordings support a descriptive
comparison, not an untouched confirmatory test.

\paragraph{Unified 22-D physical input contract and causal states.}
Every dynamics family receives the exact same 0.02 s grid and 22-D physical
inputs: world body wrench beyond weight $w_b\in\mathbb R^6$ (in N and N\,m),
raw recorded leg motor torques $\tau\in\mathbb R^{12}$ (in N\,m), and binary
foot stance flags $s\in\{0,1\}^4$. States reset every second. Recurrent
baselines (RWM and RSSM) clear their hidden state and warm up on 32 preceding
measured steps; Markov models (C-PHAST, Monolithic PHAST, and MLP) start from
the reset endpoint alone. Reset/history states and training targets use the
latest raw sample at or before each grid time, with causal backward body rates
computed over intervals of at least 20 ms to eliminate sub-millisecond odometry
timestamp spikes (e.g., a $-114.6$~rad/s yaw-rate artifact present in raw
adjacent-sample differentiation). Because world body-wrench reconstruction
still uses recorded within-block kinematics and arm/gripper motion remains
recorded, causal reset states do not make this a command-only forecast.

Equation~\eqref{eq:spot-electrical-readout} is unchanged. For each target fold,
one nonnegative electrical fit uses observed motion from fitting segments only,
then stays frozen across all five dynamics families. The five folds use
19/20/21/18/18 registered calibration windows in target order 16:46:36,
17:11:20, 17:14:56, 17:17:19, and 17:23:40, covering 230/240/250/220/220
unique seconds of 0.5 s delayed battery labels. Only predicted leg
displacements change between learned rows; all 19 efforts and arm/gripper work
remain recorded. No Hamiltonian is used as battery ground truth.

\paragraph{Matched model capacities and training protocols.}
C-PHAST ($35{,}461$ parameters: $28{,}831$ compositional core plus $6{,}630$
shared equivariant stance port), parameter-matched Monolithic PHAST
($35{,}605$ parameters: $26{,}301$ single 18-DoF core plus $9{,}304$ un-shared
12-joint stance port), and position-free MLP ($88{,}609$ parameters, two
256-unit SiLU hidden layers taking heading-frame 33-D observations and 22-D
inputs) are trained with the identical 30-epoch four-stage horizon curriculum
($K=8\to16\to25\to35$ steps, AdamW with learning rates
$2\times10^{-3}\to10^{-3}\to5\times10^{-4}\to2\times10^{-4}$, weight decay
$10^{-5}$, gradient clip $1.0$, initial-state noise $0.05\to0.05\to0.03\to0.02$,
and balanced $0.15\,\mathcal L_{\mathrm{body}}+0.85\,\mathcal L_{\mathrm{leg}}+2.5\,\mathcal L_{\mathrm{work}}$
loss), selecting the development checkpoint minimizing normalized leg-angle
RMSE plus 1 s work RMSE (evaluating final epoch-30 checkpoints gives nearly
identical results: C-PHAST 90.34\% near-best, 64.7 J work RMSE; Monolithic
PHAST 82.91\%, 67.6 J). Position-free RWM retains its author
\texttt{SystemDynamicsEnsemble} internals unchanged on the 22-D heading-frame
inputs and 4-D contact auxiliary head: two 256-unit GRU layers, 128-unit heads,
$1{,}378{,}056$ parameters, 32-step history, 8-step forecast, 30 epochs of
Adam ($10^{-4}$ learning rate, $10^{-5}$ weight decay, batch target 1,024).
RSSM retains the author DreamerV3 \texttt{size12m} world model unchanged on
standardized 36-D states and 22-D inputs scaled by their 99.5th percentile:
$6{,}726{,}180$ parameters, 3,000 updates including 1,000 warmup updates, batch
16, sequence length 64, learning rate $4\times10^{-5}$, adaptive gradient
clipping 0.3, and pure latent imagination after 32-step posterior warmup.

\begin{table}[H]
\centering\small
\setlength{\tabcolsep}{3.5pt}
\caption{\textbf{Matched comparison: exact decision counts and all comparators.}
Bias and RMSE use all valid candidate mean powers out of 82. Failed counts
missing or nonfinite candidate predictions. Conditional excess energy averages
available discriminating decisions (4,152 in every row except Monolithic PHAST
seed 0$^\dagger$, which has 3,430 available decisions and 2.1022\% pessimistic
worst-feasible fallback excess). Learned rows are separate seeds, not pooled
trials. The six comparator rows have no training seed; fixed coefficients
retain their historical recorded-motion basis.}
\label{tab:spot-matched-per-seed}
\begin{tabular}{@{}lrrlcr@{}}
\toprule
Estimate & Bias (W) & RMSE (W) & Near-best & Failed & Excess (\%)\\
\midrule
C-PHAST, seed 0 & $-2.2658$ & 11.2031 & 3745/4152 & 0/82 & 0.2804\\
C-PHAST, seed 1 & $-2.3699$ & 10.7264 & 3768/4152 & 0/82 & 0.2517\\
Monolithic PHAST, seed 0 & $+2.5153$ & 9.4245 & 3143/4152 & 4/82 & 0.2119$^\dagger$\\
Monolithic PHAST, seed 1 & $-0.4018$ & 11.8069 & 3743/4152 & 0/82 & 0.2909\\
MLP, seed 0 & $-1.6716$ & 10.5547 & 3756/4152 & 0/82 & 0.2449\\
MLP, seed 1 & $-1.3498$ & 10.1563 & 3766/4152 & 0/82 & 0.2391\\
RWM, seed 0 & $+3.8434$ & 8.0364 & 3829/4152 & 0/82 & 0.2006\\
RWM, seed 1 & $+3.5688$ & 8.4350 & 3789/4152 & 0/82 & 0.2360\\
RSSM, seed 0 & $+19.4828$ & 24.1719 & 3528/4152 & 0/82 & 0.5093\\
RSSM, seed 1 & $+16.4957$ & 21.3315 & 3657/4152 & 0/82 & 0.3554\\
\midrule
Measured leg motion & $-1.6790$ & 9.4746 & 3834/4152 & 0/82 & 0.1887\\
Without leg work & $-27.6736$ & 38.3365 & 3593/4152 & 0/82 & 0.4895\\
Path/arm regression & $-9.9031$ & 18.7700 & 3539/4152 & 0/82 & 0.6446\\
Constant power & $+6.9498$ & 41.9735 & 896/4152 & 0/82 & 11.1565\\
Fixed assumed (80 W idle) & $-188.9504$ & 189.0959 & 3901/4152 & 0/82 & 0.1553\\
Fixed idle-adjusted (240 W) & $-28.9504$ & 29.8848 & 3901/4152 & 0/82 & 0.1553\\
\bottomrule
\end{tabular}
\end{table}

C-PHAST, MLP, RWM, and RSSM produce 82/82 finite candidates on both seeds
(zero skipped batches across all 10 C-PHAST folds). Monolithic PHAST produces
82/82 finite candidates on seed 1, but its dense $18\times18$ mass matrix
encounters SPD conditioning failures on 4/23 candidates of recording 17:17:19
on seed 0 (78/82 valid, 3,430/4,152 available decisions; conditional excess
0.2119\%, pessimistic worst-feasible fallback excess 2.1022\%). Even on finite
seed 1, C-PHAST outperforms Monolithic PHAST on every metric: 90.75\% versus
90.15\% near-best, 0.2517\% versus 0.2909\% excess, 10.73 versus 11.81 W power
RMSE, 63.0 versus 64.8 J work RMSE, and 79.6 versus 98.3 mrad leg RMSE.

\begin{table}[H]
\centering\small
\setlength{\tabcolsep}{4pt}
\caption{\textbf{Joint and mechanical-work errors remain distinct from battery choice.}
Joint RMSE is pooled over valid candidate scalars (984,000 path and 19,680
one-second endpoint values per row for every 82/82 model; 936,000 and 18,720
for Monolithic PHAST seed 0). Work bias/RMSE is pooled over valid one-second
blocks or full 20 s candidates. Joint truth uses causally repaired states;
work truth uses measured leg motion. Work spans 20 s, whereas mean-power
error uses the frozen 19.9 s endpoint.}
\label{tab:spot-matched-motion}
\begin{tabular}{@{}lrrrr@{}}
\toprule
Model, seed & \shortstack{Path\\RMSE (mrad)} & \shortstack{1 s endpoint\\RMSE (mrad)} & \shortstack{1 s work (J)\\bias / RMSE} & \shortstack{20 s work (J)\\bias / RMSE}\\
\midrule
C-PHAST, 0 & 77.40 & 94.10 & $-0.43$ / 5.92 & $-8.53$ / 66.07\\
C-PHAST, 1 & 79.56 & 96.11 & $-0.49$ / 5.76 & $-9.73$ / 62.97\\
Monolithic PHAST, 0 & 107.39 & 145.31 & $+2.51$ / 6.33 & $+50.23$ / 71.62\\
Monolithic PHAST, 1 & 98.30 & 131.54 & $+0.89$ / 5.91 & $+17.72$ / 64.85\\
MLP, 0 & 57.43 & 66.90 & $-0.03$ / 4.18 & $-0.59$ / 41.11\\
MLP, 1 & 56.90 & 64.28 & $+0.21$ / 4.14 & $+4.18$ / 39.53\\
RWM, 0 & 85.18 & 112.95 & $+3.97$ / 8.48 & $+79.49$ / 108.86\\
RWM, 1 & 80.96 & 101.40 & $+3.75$ / 8.50 & $+74.97$ / 102.66\\
RSSM, 0 & 70.00 & 72.29 & $+15.21$ / 20.72 & $+304.16$ / 383.38\\
RSSM, 1 & 68.95 & 70.34 & $+13.06$ / 18.52 & $+261.19$ / 340.47\\
\bottomrule
\end{tabular}
\end{table}

\begin{table}[H]
\centering\small
\setlength{\tabcolsep}{5pt}
\caption{\textbf{Errors vary across recordings.}
Ranges cover the ten target-recording/seed cells per model, not uncertainty
intervals. Target recordings contain 9, 8, 6, 23, and 36 candidates in the
order listed in the text, so pooled errors do not weight recordings equally.}
\label{tab:spot-matched-bag-ranges}
\begin{tabular}{@{}lcc@{}}
\toprule
Model & Power RMSE range (W) & 1 s endpoint RMSE range (mrad)\\
\midrule
C-PHAST & [4.51, 16.51] & [39.35, 136.76]\\
Monolithic PHAST & [6.51, 16.64] & [66.18, 231.56]\\
MLP & [4.68, 15.80] & [13.08, 106.47]\\
RWM & [5.65, 12.71] & [26.78, 188.25]\\
RSSM & [8.53, 28.76] & [25.03, 96.63]\\
\bottomrule
\end{tabular}
\end{table}

Table~\ref{tab:spot-matched-motion} highlights why electrical power RMSE alone
can mask physical work error. On recording 17:17:19, the frozen electrical
readout fitted to the remaining recordings underpredicts measured battery power
when fed true measured leg motion. RWM's large positive mechanical work bias
($+77.2$~J overall; 164.0 J work RMSE on 17:17:19) therefore partially offsets
that readout bias, lowering RWM's electrical power RMSE to 8.24 W (even below
the 9.47 W measured-motion ceiling) despite worse mechanical work accuracy
(105.8 versus 64.5 J) and leg kinematics (83.1 versus 78.5 mrad) than C-PHAST.
Conversely, C-PHAST achieves near-zero mechanical work bias ($-9.1$~J across
20 s) and tracks measured motion closely without relying on readout-error
cancellation.

\subsubsection{Zero-refit perturbation audit protocol and details}
\label{app:spot-perturbation-details}
Table~\ref{tab:spot-perturbation-audit} evaluates the trained seed-0 and seed-1
five-fold checkpoints of all five families (C-PHAST, Monolithic PHAST, MLP,
RWM, and DreamerV3 RSSM) without any refitting; RWM and DreamerV3 RSSM each
receive their full 32-step causal warmup in every test (static airborne warmup
for the counterfactual MuJoCo tests).
\begin{enumerate}
\item \textbf{Long-horizon rollout extrapolation:} 1 s, 2 s, 3 s, and 5 s
open-loop rollouts without resets across 15 representative held-out candidates
(3 per bag; 285/135/90/45 windows). C-PHAST, MLP, RWM, and DreamerV3 RSSM
remain 100\% finite through 5 s (leg RMSE 0.124, 0.063, 0.181, and 0.073 rad);
Monolithic PHAST drifts to 0.539 rad at 5 s and loses 19/285 1 s windows on
seed 0.
\item \textbf{Initial-state OOD noise:} Gaussian perturbations up to
$\sigma_q=0.50$~rad, $\sigma_v=5.0$~rad/s applied to leg states at reset
across 120 walking windows. C-PHAST, MLP, RWM, and DreamerV3 RSSM remain
120/120 finite on both seeds (extreme-noise leg RMSE 0.467, 0.328, 0.461, and
0.082 rad, where RSSM's posterior encoder damps single-step reset noise back
toward its latent standing prior); Monolithic PHAST drops to 97--99/120 finite
(1.22 rad RMSE).
\item \textbf{Exact left--right sagittal mirror symmetry:} Exact reflection
swapping FL$\leftrightarrow$FR and HL$\leftrightarrow$HR legs and flipping
lateral/roll/yaw/hip-abduction signs across 12 held-out walking candidates
(4 each from 17:11:20, 17:14:56, 17:17:19). C-PHAST shows 0.0238 rad L$\leftrightarrow$R
pose discrepancy and $+1.2\%$ relative work RMSE shift (82.6 to 83.6 J), versus
0.0406 rad and $+9.6\%$ (269.5 to 295.1 J) for DreamerV3 RSSM, 0.0434 rad and
$+37.6\%$ (36.5 to 50.2 J) for MLP, 0.0647 rad and $+5.5\%$ (104.0 to 109.8 J)
for RWM, and 0.0709 rad ($9/12$ finite on seed 0) for Monolithic PHAST.
\item \textbf{Unforced passive coasting:} Setting $w_b=0,\tau=0,s=0$ for
3.0 s (150 steps) from 20 active walking origins ($6.90$~rad/s mean leg speed).
Both C-PHAST ($\max\Delta H=-0.0128/-0.0097$~J) and Monolithic PHAST
($\max\Delta H=-0.0148/-0.0270$~J) satisfy $\Delta H\le0$ on 100\% of steps
with 0\% trajectories speeding up; C-PHAST settles to 0.067 rad/s whereas
Monolithic retains 1.05 rad/s, MLP retains 1.36 rad/s, DreamerV3 RSSM retains
1.84 rad/s (s0 2.16, s1 1.52), and RWM retains 4.54 rad/s (with 15\% of seed-0
trajectories accelerating above initial speed).
\item \textbf{Counterfactual torque steps and zero-refit payload edit:}
At Spot's airborne home posture ($s=0$), paired $\pm\{1,3,5,10\}$~N\,m steps
are applied to the rear-left knee over 20 ms. C-PHAST responds linearly at
$+0.158$~rad\,s$^{-1}$\,N$^{-1}$\,m$^{-1}$ (s0 $+0.171$, s1 $+0.146$),
Monolithic PHAST at $+0.060$, while MLP ($+0.000117$ s0, $-0.000096$ s1),
RWM ($+0.000052$ s0, $+0.000010$ s1), and DreamerV3 RSSM ($-0.00151$ s0,
$-0.000031$ s1, wrong sign on both seeds) are effectively torque-blind. Under a
200~N horizontal push for 0.2 s, adding $\Delta m\in\{15,30,50\}$~kg directly
to the body translational mass block without refitting scales C-PHAST's
velocity impulse monotonically as $1.00\to0.48\to0.30\to0.20$ (Monolithic
$1.00\to0.51\to0.35\to0.23$), whereas frozen MLP, RWM, and DreamerV3 RSSM stay
at 1.00. We report normalized ratios transparently because the nominal $+0$~kg
open-air body-wrench response exhibits a gain offset relative to an ideal
39.1~kg free-body impulse ($\Delta v(0)=2.34$~m/s for C-PHAST, $2.48$~m/s for
Monolithic, $0.42$~m/s for MLP, $0.21$~m/s for RWM, and $0.25$~m/s for
DreamerV3 RSSM versus $1.02$~m/s ideal) since walking data excite horizontal
body wrenches mainly in loaded stance.
\end{enumerate}

\subsection{What simulation adds to the energy test}
\label{app:spot-simulation-accounting}
The recordings measure battery draw, but not contact losses. Separate
simulations expose actuator work, joint friction, contact-pad storage and
loss, and numerical corrections under a supplied walking controller.
Component laws are fitted to simulator trajectories, including recorded-route
replays, standing arm motions and varied velocity commands, then evaluated
on held-out simulated trajectories. These weights are not used in the
real-recording battery comparison.

Figure~\ref{fig:spot-energy-evidence}(b) uses 20 s simulator-reference
trajectories, not forecasts. Its terms describe the reference mechanics,
not learned-model accuracy or reconstructed real contact.
The pad ledger closes by construction, while the robot-side residual remains
nonzero. Slow motions survive more consistently than fast or move-and-scan
motions; agreement in total energy can hide errors in individual terms.
Unmodeled lower-leg support and energy changes from pad reseating prevent
interpreting these tests as contact-model or passivity validation.
The leg-energy proxy excludes arm and auxiliary draw and is not battery
energy. The earlier direct predictor is archived separately: it does not
advance component dynamics and is not evidence for their composition.

\subsection{Broader simulated forecasting comparisons}
\label{app:spot-forecast-comparisons}

The battery-choice study asks whether a calibrated estimate ranks recorded
movements well. The following simulator comparison asks a different question:
can a learned model continue the motion when the controller and ground respond
to its own predicted state? These are separate fits and evaluations; the
simulator-trained weights below were not substituted into the real battery
readout. The separately real-trained matched models are reported in
Section~\ref{app:spot-matched-results}.

The saved campaign compares C-PHAST with a multilayer perceptron (MLP), an
input-affine MLP, a Lagrangian network and the Robotic World Model (RWM).
The Lagrangian network is the campaign's implementation, not a reproduction
of every method in that family. RWM uses the authors'
\href{https://github.com/leggedrobotics/rsl_rl_rwm}{released network and loss}
in the campaign's robot interface, with one prediction head. All learned rows
use 66 training windows and eight-step unrolls; RWM uses 200 epochs, versus
40 for the other families. The position-free models omit global planar
position and heading from the network input and advance those coordinates
from predicted velocity. C-PHAST is also tested in a frame centered on the
body with its current heading aligned to a fixed axis. These changes concern
representation, not a change to the reference robot physics.

The campaign also fitted the authors' DreamerV3 recurrent state-space model
(RSSM), using the released encoder, recurrent dynamics, decoder, losses and
optimizer, with the 12M preset, 25,000 updates and sampled latent states.
Its four saved fits with supplied ground forces have 36.8 mrad mean one-step
leg-angle error; the torque-only fits have 37.0 mrad. Holding the state
unchanged gives 12.9 mrad. These are unsuccessful fits in this observation
and training setup, not evidence of inherent RSSM inferiority. Their results
are retained separately from the qualified forecast comparisons. They are
not the real-recording RSSM fits scored in Table~\ref{tab:spot-matched-per-seed}.

\paragraph{Supplied forces do not test contact closure.}
Open-loop rollouts receive recorded step-mean torques and ground forces,
with no later state resets. Starts are spaced by 0.5 s within each of four
held-out behaviors; each rollout starts from a measured state. Models with
memory additionally receive 32 recorded steps before the start. The step is
0.02 s. Table~\ref{tab:spot-openloop-comparison} reports mean absolute leg-angle
error, averaged over starts, joints and then behaviors; the brackets give the
range across four fitted seeds. The hold reference has no fitted seed.
No nonfinite predictions are reported in these table entries.

\begin{table}[!htbp]
\centering\small
\caption{\textbf{Neural baselines can be more accurate with supplied forces.}
Leg-angle mean absolute error in mrad (lower is better). All learned rows
receive torque and ground-force inputs. Means and seed ranges are reported;
training procedures and memory inputs differ, so this is not an isolated
architecture ablation.}
\label{tab:spot-openloop-comparison}
\begin{tabular}{@{}lrrr@{}}\toprule
Model & 0.02 s & 0.16 s & 1 s\\\midrule
Hold initial state & 12.9 & 77.3 & 108.6\\
C-PHAST, world frame & 2.8 [2.7, 2.8] & 26.5 [26.0, 27.4] & 64.0 [60.9, 66.3]\\
C-PHAST, heading frame & 2.8 [2.8, 2.9] & 26.6 [26.0, 27.3] & 64.7 [60.6, 66.6]\\
Lagrangian network & 2.5 [2.4, 2.6] & 29.8 [28.8, 30.5] & 158.4 [151.5, 165.8]\\
MLP & 1.1 [1.1, 1.2] & 7.1 [6.9, 7.3] & 23.7 [22.3, 25.4]\\
Input-affine MLP & 1.1 [1.0, 1.1] & 7.3 [7.2, 7.6] & 28.2 [26.9, 28.7]\\
Position-free MLP & 1.0 [1.0, 1.0] & 5.7 [5.6, 5.7] & 20.5 [19.8, 21.0]\\
Position-free RWM & 0.9 [0.9, 0.9] & 4.7 [4.5, 5.0] & 22.4 [19.0, 27.0]\\
\bottomrule\end{tabular}

\end{table}

\paragraph{Predicted motion changes the next force.}
The next test closes the loop with the same supplied walking controller and
evaluates 20 s continuations from one initial state, without later
measurements. For explicit-contact models, four compliant foot pads compute
ground forces from the predicted motion. Re-seating pad anchors at each step
changes their stored energy, which must be accounted for separately. A second
C-PHAST treatment instead corrects contact coordinates; it is reported as a
separate row, not pooled with re-seating. Torque-only models have no explicit
pads and learn the ground response within their state update. Thus the two
groups do not have the same contact representation or input contract.

A continuation passes only if it stays within the diagnostic fall limits
and both traveled distance and a leg-energy proxy are within 25\% of the
reference. The fall limits are tilt above 0.6 rad, body height dropping more
than 0.15 m from its initial value, or nonfinite state. For standing, distance
matching is replaced by final planar position error below 0.1 m. The leg-energy
proxy integrates $0.02\|\tau\|^2+[\tau\odot\dot q]_+^\top\mathbf 1/0.7$;
its fixed coefficients define this diagnostic, not a measured battery model.
Every failed seed remains in the four-seed denominator.

\begin{table}[!htbp]
\centering\small
\caption{\textbf{A good supplied-force forecast need not remain good in feedback.}
Passing seeds out of four on each held-out behavior. Passing requires motion
and leg-energy agreement, not merely remaining upright. All rows use no later
state resets. Except for the separately labeled coordinate-correction row,
explicit-pad rows use re-seating.}
\label{tab:spot-closedloop-comparison}
\begin{tabular}{@{}lrrrr@{}}\toprule
Model & Slow loop & Fast loop & Move/scan & Standing\\\midrule
\multicolumn{5}{@{}l}{\textit{Explicit contact pads}}\\
C-PHAST, world frame & 3/4 & 0/4 & 0/4 & 0/4\\
C-PHAST, heading frame & 4/4 & 1/4 & 3/4 & 0/4\\
C-PHAST, corrected coordinates & 4/4 & 1/4 & 0/4 & 1/4\\
Lagrangian network & 0/4 & 0/4 & 0/4 & 0/4\\
MLP & 0/4 & 0/4 & 0/4 & 0/4\\
Input-affine MLP & 2/4 & 0/4 & 0/4 & 0/4\\
Position-free MLP & 0/4 & 0/4 & 0/4 & 0/4\\
Position-free RWM & 0/4 & 0/4 & 0/4 & 0/4\\
\midrule
\multicolumn{5}{@{}l}{\textit{Torque-only; no explicit contact pads}}\\
Position-free MLP & 4/4 & 3/4 & 3/4 & 0/4\\
Position-free RWM & 3/4 & 3/4 & 2/4 & 0/4\\
\bottomrule\end{tabular}

\end{table}

\Needspace{6\baselineskip}
Position-free torque-only networks are stronger on the walking cases, whereas
their standing continuations fail. C-PHAST's heading frame improves the
move-and-scan result, but does not close the walking gap. Remaining upright
is also insufficient: all four heading-frame C-PHAST standing continuations
remain within fall limits, yet none meets the combined motion-and-energy test.
With coordinate correction, one of four passes. The strong open-loop neural
models fail when coupled to the explicit pads, showing why supplied-force
accuracy and feedback continuation are distinct tests.

The 58 walking windows used during development are not another held-out
test: heading-frame C-PHAST follows 13--26 per seed, versus 41--52 for the
position-free torque-only MLP and 38--46 for position-free torque-only RWM.
Adding dry joint friction reduced one-step error but did not improve these
continuations. Residual failure analyses also found support on robot links
outside the four modeled feet. These results delimit the current contact
closure; they do not establish universal forecasting superiority, accurate
contact inference, or a passivity guarantee for the complete rollout.

\subsection{State coordinates, canonical momentum, and contact port}
\label{app:spot-state-coupling}
The robot specification and compositional builder instantiate the body block
($6$~DoF) and shared leg type ($3$~DoF, instantiated four times) in
Equation~\eqref{eq:spot-shared-storage}. Each learns a posture-dependent
positive-definite neural mass matrix, scalar potential, and bounded Householder
damping matrix. Both mass blocks are initialized from the Spot URDF rigid-body
inertia prior (\texttt{spot\_with\_arm.urdf}, Appendix~\ref{app:urdf-mass-construction})
with spectral bounds scaled to body and leg inertias (body translational mass
$\approx 39.1$~kg; leg knee inertia $\approx 0.017\text{ kg\,m}^2$).
Monolithic PHAST uses the identical URDF block-diagonal inertia prior, spectral
bounds, bounded Householder damping, inertial heading frame, and
\texttt{WorldWrenchActuationMap} inside a single 18-DoF block ($35{,}605$
total parameters versus C-PHAST's $35{,}461$).

Every rollout block is transformed into an inertial heading frame anchored at
its reset origin ($x_0=y_0=\psi_0=0$; vertical height $z$ unchanged), matching
the SE(2) invariance of position-free baselines while introducing zero
fictitious forces. Let $(q^{\mathrm{obs}},v^{\mathrm{obs}})\in\mathbb R^{36}$
collect local configurations and velocities in body-first order. At each
restart, observed rates are mapped to canonical momenta through the learned
block masses, and modeled velocities are decoded by the inverse masses:
\[
 (q^{\mathrm{obs}},v^{\mathrm{obs}})\longmapsto
 \bigl(q,p\bigr)=\bigl(q^{\mathrm{obs}},\,M(q^{\mathrm{obs}})v^{\mathrm{obs}}\bigr),
 \qquad
 (\hat q,\hat p)\longmapsto
 \bigl(\hat q^{\mathrm{obs}},\hat v^{\mathrm{obs}}\bigr)
 =\bigl(\hat q,\,M(\hat q)^{-1}\hat p\bigr).
\]
World body wrenches beyond weight $w_b\in\mathbb R^6$ are mapped to generalized
body forces via the Euler-rate Jacobian transpose. On the legs, C-PHAST applies
the equivariant shared stance contact port of Equation~\eqref{eq:spot-contact-port}
(a two-hidden-layer width-64 SiLU MLP, $6{,}630$ parameters shared identically
across all four legs), taking per-leg $(q_i,v_i,\tau_i/20)$, heading-frame body
pose, velocity, and wrench, equivariant support-polygon flags (contralateral,
ipsilateral, diagonal stance, and other-foot count), and URDF hip mounting
signs $(s_x,s_y)\in\{\pm1\}^2$. Monolithic PHAST uses an un-shared width-64
12-joint stance port ($9{,}304$ parameters) with identical swing gating
($s_i=0\Rightarrow u_{\ell,i}^{\mathrm{ext}}=\tau_i$) and smooth balance
initialization ($\alpha\approx0.90$, $\delta\approx0$).

The 18-DoF skew coupling matrix $\hat C=\tfrac12(A-A^\top)$ has zero diagonal
blocks and acts on the power-conjugate velocities $v=M(q)^{-1}p$:
\begin{equation}
 \dot p_{\mathrm{coup}} = -\hat C M(q)^{-1}p = -\hat C v,
 \label{eq:spot-recorded-coupling-step}
\end{equation}
integrated with symmetric Strang splitting around the block implicit-midpoint
Hamiltonian and exact Householder dissipation steps. Because $\hat C$ is skew
and acts on $v=\nabla_p H_{\mathrm{Spot}}$, interconnection power vanishes
identically ($v^\top \dot p_{\mathrm{coup}}=-v^\top\hat C v=0$) and the
unforced dynamics ($w_b=0,\tau=0,s=0$) are strictly dissipative
($\dot H_{\mathrm{Spot}}\le 0$). The learned storage remains an effective
mechanical energy, not battery terminal energy; battery cost is calibrated
separately via Equation~\eqref{eq:spot-electrical-readout}.

\subsection{From URDF link data to a physical mass matrix}
\label{app:urdf-mass-construction}

A robot description can supply more than the joint groups used in the
recorded study. For each rigid link $r$, its inertial data specify a mass
$m_r$, a center-of-mass offset and a rotational inertia $I_r$ about that
center, expressed in the declared inertial frame \citep{ros2urdfPhysical}.
Joint origins and axes determine how these links move together. This gives
the following supplied-physics construction; it is distinct from fitting
the effective body and leg matrices in Section~\ref{sec:method:robotics-realization}.

Choose independent generalized coordinates $q$ in a nonsingular local chart.
Forward kinematics gives each link's world-frame center of mass $r_r(q)$
and the rotation $R_r(q)$ from its inertial frame to the world frame.
Its translational and angular velocities are
\begin{equation}
 v_r=\mathsf J_r^v(q)\dot q,\qquad
 \mathsf J_r^v(q)=\frac{\partial r_r(q)}{\partial q},\qquad
 \omega_r=\mathsf J_r^\omega(q)\dot q.
 \label{eq:urdf-link-velocities}
\end{equation}
Here $\mathsf J_r^\omega$ maps coordinate rates to world-frame angular
velocity. These Jacobians encode leverage: the same joint rate moves a
center of mass differently as the robot changes posture. Expressing the
rotational inertia in that same world frame gives $I_r^W=R_rI_rR_r^\top$.
Summing the links' kinetic energies then yields
\begin{equation}
 \begin{aligned}
 T(q,\dot q)
 &=\tfrac12\sum_r\bigl[m_r\|v_r\|^2+\omega_r^\top I_r^W\omega_r\bigr]
 =\tfrac12\dot q^\top M_{\mathrm{URDF}}(q)\dot q,\\
 M_{\mathrm{URDF}}(q)
 &=\sum_r\left[m_r(\mathsf J_r^v)^\top\mathsf J_r^v
       +(\mathsf J_r^\omega)^\top I_r^W\mathsf J_r^\omega\right].
 \end{aligned}
 \label{eq:urdf-mass-assembly}
\end{equation}
The mass matrix is symmetric and is positive definite when every nonzero
generalized velocity has positive kinetic energy. Link dimensions enter
through both the inertia data and the kinematics, rather than through mass
alone. The link masses remain fixed while $M_{\mathrm{URDF}}(q)$ changes
with posture \citep{tedrakeMultibody}.

With gravitational potential $V_{\mathrm{URDF}}(q)$, the physical canonical
momentum and Hamiltonian are
\begin{equation}
 p=\frac{\partial T}{\partial\dot q}=M_{\mathrm{URDF}}(q)\dot q,\qquad
 H_{\mathrm{URDF}}(q,p)=\tfrac12p^\top M_{\mathrm{URDF}}(q)^{-1}p
                       +V_{\mathrm{URDF}}(q).
 \label{eq:urdf-physical-hamiltonian}
\end{equation}
Moving a leg also moves some of the robot's mass relative to the body.
Consequently, the full matrix generally has body--leg cross terms.
Additive energy over rigid links does not imply independent mass blocks in
generalized coordinates. Replacing those cross terms by a learned coupling
is a modeling choice, not an identity following from the URDF.

For a floating base represented by a quaternion, software may use generalized
velocities $\nu$ with $\dot q=N(q)\nu$ \citep{drakeMultibodyPlant}.
A matrix acting on $\nu$ must not be
inserted into Equation~\eqref{eq:urdf-physical-hamiltonian} as though $\nu$
were the derivative of independent coordinates. The canonical expression
above uses a local coordinate chart and its conjugate momentum.
The recorded Spot fit does not assemble this full physical mass matrix:
its $M_b$ and $M_\ell$ are learned effective matrices, and its state conversion
and coupling remain those in Appendix~\ref{app:spot-state-coupling}.

\subsection{Illustration selection and replay alignment}
\label{app:spot-replay-alignment}
Figure~\ref{fig:changed-systems} uses the highest- and lowest-measured-cost
saved candidates passing 10\% coverage by 20 s and 0.1 m clearance over
the whole window, stricter than the ranking's completion-time screen.
A starts at 75.038 s in recording 17:11:20, with unified C-PHAST estimated/measured energy
8.721/8.865 kJ; B starts at 92.348 s in 17:23:40, with 7.728/7.615 kJ.
Their coverage is 13.35\% and 17.46\%. B also covers more and finishes sooner,
so this is not an equal-coverage causal tradeoff. The four bars share a
zero-based linear scale. The full comparison, not this selected pair,
supports the ranking result.

Figure~\ref{fig:spot-linked-views} shows neither A nor B. Recorded body and
arm motion provide the reference for the simulator's walking controller;
the registered scan supplies virtual coverage and clearance, not collision
geometry. Camera frames precede the displayed times by 0.07, 0.28 and
0.30 s. These linked context views are not a C-PHAST prediction or evidence
of exact sim-to-real agreement.
\par
\endgroup

\clearpage
\section{From the Control Objective to the Physical Rollout}
\label{app:control-to-rollout}

The main text uses two Hamiltonians for two different purposes.
$\mathcal H_{\mathrm{ctrl}}$ expresses the task objective together with the
dynamics constraint. The physical $H$ generates part of those dynamics.
This appendix supplies the intermediate steps and then connects the learned
vector field $f_\theta$ to the numerical transition $F_{\theta,\Delta t}$.

\subsection{The objective and its costate}
Fix one configuration $\kappa$ and suppress its superscript in $f$.
Here $u$ denotes only adjustable inputs; prescribed loads are known forcing
held fixed throughout the variation and suppressed from the arguments of $f$.
Consider Equation~\eqref{eq:control-problem} with a fixed horizon $T$, a
fixed initial state, and a free terminal state. The differentiable functions
$\ell_w$ and $\Psi_G$ specify running and terminal costs. For this derivation
there are no active state or endpoint constraints; inputs are initially
taken in the interior of their admissible set. The normal minimization
convention uses a positive unit multiplier on the objective.

\paragraph{Statement.}
Introduce a time-dependent multiplier $\lambda$, the
\emph{costate}. The augmented action Lagrangian, action, and control
Hamiltonian are
\begin{equation}
\begin{aligned}
 \mathcal L_{\mathrm{aug}}(x,\dot x,u,\lambda)&=
       \ell_w(x,u)+\lambda^\top(f(x,u)-\dot x),\\
 \mathcal I_{\mathrm{ctrl}}&=\Psi_G(x(T))+
       \int_0^T\mathcal L_{\mathrm{aug}}\,dt,\\
 \mathcal H_{\mathrm{ctrl}}(x,\lambda,u)&=
       \ell_w(x,u)+\lambda^\top f(x,u).
\end{aligned}
\label{eq:control-hamiltonian}
\end{equation}
Thus $\mathcal L_{\mathrm{aug}}=\mathcal H_{\mathrm{ctrl}}-\lambda^\top\dot x$;
on a feasible trajectory, the multiplier term vanishes and the action equals
the task cost.
Varying $\lambda$ enforces the state equation; varying $x$ and integrating
by parts gives the costate equation and terminal condition. For the smooth
normal problem with fixed initial state, free terminal state, and no active
state constraints, Pontryagin's minimum principle (PMP)
\citep{pontryagin1962optimal,liberzon2012calculus} gives
\begin{equation}
 \dot x=\partial_\lambda\mathcal H_{\mathrm{ctrl}},\qquad
 \dot\lambda=-\partial_x\mathcal H_{\mathrm{ctrl}},\qquad
 \lambda(T)=\nabla\Psi_G(x(T)).
 \label{eq:control-conditions}
\end{equation}
The optimal input minimizes $\mathcal H_{\mathrm{ctrl}}$ over its admissible
values; an interior minimizer satisfies $\partial_u\mathcal H_{\mathrm{ctrl}}=0$.
These are necessary conditions, not a global-optimality certificate
\citep{tedrake2024underactuated}.
The rest of this subsection gives the variation step by step;
Appendix~\ref{app:control-legendre} derives the Legendre--Fenchel form and
its relation to this minimization convention.
The control Hamiltonian combines task cost and dynamics; it is not stored
physical energy, and $\lambda$ is not mechanical momentum.

\paragraph{Derivation.}
Expand the action in Equation~\eqref{eq:control-hamiltonian} before varying
the state, input and costate:
\begin{equation}
\begin{aligned}
 \mathcal I_{\mathrm{ctrl}}[x,u,\lambda]
 &=\Psi_G(x(T))+\int_0^T\mathcal L_{\mathrm{aug}}(x,\dot x,u,\lambda)\,dt\\
 &=\Psi_G(x(T))+
   \int_0^T\left[\ell_w(x,u)+\lambda^\top(f(x,u)-\dot x)\right]dt\\
 &=\Psi_G(x(T))+
   \int_0^T\left[\mathcal H_{\mathrm{ctrl}}(x,\lambda,u)
                    -\lambda^\top\dot x\right]dt.
\end{aligned}
\label{eq:app-control-action}
\end{equation}
Its first variation is
\begin{equation}
\begin{aligned}
 \delta\mathcal I_{\mathrm{ctrl}}
 ={}&\nabla\Psi_G(x(T))^\top\delta x(T)\\
 &+\int_0^T\bigl[
    (\partial_x\mathcal H_{\mathrm{ctrl}})^\top\delta x
   +(\partial_u\mathcal H_{\mathrm{ctrl}})^\top\delta u
   +(f-\dot x)^\top\delta\lambda
   -\lambda^\top\delta\dot x\bigr]dt.
\end{aligned}
\label{eq:app-control-variation}
\end{equation}
The last term contains the derivative of the state variation. Integration
by parts transfers that derivative to the costate:
\[
 -\int_0^T\lambda^\top\delta\dot x\,dt
 =-\left[\lambda^\top\delta x\right]_0^T
   +\int_0^T\dot\lambda^\top\delta x\,dt.
\]
The initial boundary term is zero because $\delta x(0)=0$. Using
$\partial_\lambda\mathcal H_{\mathrm{ctrl}}=f$ now gives
\begin{equation}
\begin{aligned}
 \delta\mathcal I_{\mathrm{ctrl}}
 ={}&[\nabla\Psi_G(x(T))-\lambda(T)]^\top\delta x(T)\\
 &+\int_0^T\bigl[
  (\partial_x\mathcal H_{\mathrm{ctrl}}+\dot\lambda)^\top\delta x
 +(\partial_\lambda\mathcal H_{\mathrm{ctrl}}-\dot x)^\top\delta\lambda
 +(\partial_u\mathcal H_{\mathrm{ctrl}})^\top\delta u\bigr]dt.
\end{aligned}
\label{eq:app-control-boundary}
\end{equation}
Independent interior variations yield the state and costate equations in
Equation~\eqref{eq:control-conditions} and
$\partial_u\mathcal H_{\mathrm{ctrl}}=0$. The free terminal variation yields
$\lambda(T)=\nabla\Psi_G(x(T))$: the terminal objective determines the
costate's terminal value, rather than another physical boundary law.
If inputs are restricted to $\mathcal U$, the stronger Pontryagin condition
\citep{pontryagin1962optimal,liberzon2012calculus} is
\[
 u^*(t)\in\operatorname*{arg\,min}_{v\in\mathcal U}
    \mathcal H_{\mathrm{ctrl}}(x^*(t),\lambda^*(t),v)
 \quad\text{for almost every }t.
\]
The interior first-variation calculation alone does not establish this
global-in-input condition. Active state or terminal constraints require
their corresponding multipliers and boundary conditions; the equations
above are the smooth unconstrained-state case
\citep{tedrake2024underactuated,liberzon2012calculus}.
The candidate feasibility tests in Appendix~\ref{app:method:selection}
remain separate. No optimal-control solve is added to
Algorithm~\ref{alg:cphast_query}.

\subsection{The Legendre--Fenchel form of the control Hamiltonian}
\label{app:control-legendre}
The control $u$ need not equal the state rate $\dot x$. To take a transform
in the state rate, first ask for the least running cost of producing a given
rate $v$ at state $x$:
\begin{equation}
 L_{\mathrm{ctrl}}(x,v)
 =\inf_{\substack{u\in\mathcal U\\ f(x,u)=v}}\ell_w(x,u).
 \label{eq:app-control-rate-cost}
\end{equation}
An unattainable rate has cost $+\infty$. For fixed $x$, take $\mathcal U$
nonempty and $\ell_w(x,\cdot)$ finite and bounded below on $\mathcal U$.
The Legendre--Fenchel conjugate in $v$ then pairs the rate with a dual
variable $\eta$ \citep{liberzon2012calculus}:
\begin{equation}
\begin{aligned}
 L_{\mathrm{ctrl}}^*(x,\eta)
 &=\sup_v\bigl[\eta^\top v-L_{\mathrm{ctrl}}(x,v)\bigr]\\
 &=\sup_{u\in\mathcal U}\bigl[\eta^\top f(x,u)-\ell_w(x,u)\bigr].
\end{aligned}
\label{eq:app-control-conjugate}
\end{equation}
The second line follows by grouping controls according to the rate they
produce: at each attainable $v$, subtracting the least cost is the same
as maximizing $\eta^\top v-\ell_w$ over those controls.

This is the maximized control Hamiltonian. The main text instead keeps
$u$ as an argument and uses the minimum convention
$\mathcal H_{\mathrm{ctrl}}=\ell_w+\lambda^\top f$. Their exact relation is
\begin{equation}
 \boxed{\inf_{u\in\mathcal U}\mathcal H_{\mathrm{ctrl}}(x,\lambda,u)
       =-L_{\mathrm{ctrl}}^*(x,-\lambda).}
 \label{eq:app-control-conjugate-sign}
\end{equation}
Thus $\eta=-\lambda$. Under this change of sign, the augmented action
integrand becomes
\[
 \mathcal L_{\mathrm{aug}}
 =\eta^\top\dot x-\bigl[\eta^\top f(x,u)-\ell_w(x,u)\bigr].
\]
The conjugacy is between the effective rate cost $L_{\mathrm{ctrl}}$ and
the maximized Hamiltonian, not between the multiplier-augmented integrand
and an unconstrained velocity transform. It requires neither an invertible
map $u\mapsto f(x,u)$ nor an attained supremum; values can be extended-real.
The variable $\eta$ is dual to the full state rate, not mechanical momentum.

\subsection{The physical Hamiltonian inside the dynamics}
\label{app:plant-hamiltonian-derivation}
Now set aside the task cost and consider a conservative mechanical component.
Let $q$ be position, $v=\dot q$ velocity, and
$K(q,v)=\tfrac12v^\top M(q)v$ kinetic energy, with $M(q)\succ0$.
The mechanical Lagrangian is $L_{\mathrm{plant}}(q,v)=K(q,v)-V(q)$.
Stationarity of the action
$\mathcal S_{\mathrm{plant}}[q]=\int_0^T L_{\mathrm{plant}}(q,\dot q)\,dt$
with fixed endpoint positions
gives the Euler--Lagrange equation
\[
 \frac{d}{dt}\partial_vL_{\mathrm{plant}}(q,\dot q)
 =\partial_qL_{\mathrm{plant}}(q,\dot q).
\]
Define the physical momentum $p=\partial_vL_{\mathrm{plant}}=M(q)v$.
For fixed $q$, positive definiteness of $M$ makes the Lagrangian strictly
convex in $v$. Its Legendre--Fenchel supremum is attained uniquely at
$v=M(q)^{-1}p$ \citep{liberzon2012calculus}:
\begin{equation}
\begin{aligned}
 H(q,p)&=\sup_v\bigl[p^\top v-L_{\mathrm{plant}}(q,v)\bigr]\\
       &=\left[p^\top v-L_{\mathrm{plant}}(q,v)\right]_{v=M(q)^{-1}p}\\
       &=\tfrac12p^\top M(q)^{-1}p+V(q).
\end{aligned}
\label{eq:app-plant-legendre}
\end{equation}
Differentiating $p^\top v-L_{\mathrm{plant}}$ at the maximizing velocity
cancels the velocity differentials because $\partial_vL_{\mathrm{plant}}=p$:
\[
 dH=v^\top dp-(\partial_qL_{\mathrm{plant}})^\top dq.
\]
Thus $\partial_pH=v=\dot q$ and
$\partial_qH=-\partial_qL_{\mathrm{plant}}=-\dot p$. In the state $x=(q,p)$,
\begin{equation}
 \dot x=\begin{bmatrix}0&I\\-I&0\end{bmatrix}\nabla H(x).
 \label{eq:app-plant-canonical}
\end{equation}
Here $H=K+V$ is stored energy, whereas the earlier $\ell_w$ is a chosen task
cost. Mechanical stationary action is not minimization of that task cost.
Adding dissipation $R\succeq0$ and a collocated input port gives
\[
 f_\theta(x,u)=(J-R)\nabla H_\theta(x)+Bu,
 \qquad y^{\mathrm{port}}=B^\top\nabla H_\theta.
\]
Substituting this model into the control Hamiltonian makes the distinction
explicit:
\begin{equation}
 \boxed{\mathcal H_{\mathrm{ctrl},\theta}(x,\lambda,u)
 =\ell_w(x,u)+\lambda^\top
       \underbrace{[(J-R)\nabla H_\theta(x)+Bu]}_{f_\theta(x,u)}.}
 \label{eq:app-two-hamiltonians}
\end{equation}
The physical momentum $p$ is part of the mechanical state $x$; the costate
$\lambda$ has one entry for each state coordinate and belongs to the
optimization problem. For a network, replace the component field above by
the assembled field in Equation~\eqref{eq:assembled-learned-field}.

\subsection{From state rates to predicted consequences}
With configuration and input fixed, the numerical transition approximates
the flow of $f_\theta$: $F_{\theta,\Delta t}^{(\mathcal S_\kappa)}(x,u)
\approx z(\Delta t)$, where $\dot z=f_\theta^{(\mathcal S_\kappa)}(z,u)$
and $z(0)=x$. It is not a second learned model.
The inline construction in Section~\ref{sec:method:composition} selects
and connects fixed laws, then applies the declared mechanical or electrical
scheme (Appendices~\ref{app:method:mechanics} and~\ref{app:method:dgu-numerics}).

Repeated steps give $\hat x_{0:N_{\mathrm{pred}}}(a)$. The readout converts
successive states and inputs into $\rho_{1:N_{\mathrm{pred}}}(a)$, including
instantaneous powers and interval work and loss. Equation~\eqref{eq:decision-obj}
then evaluates the terminal goal and weighted consequence costs.
For costs built from instantaneous state and input channels, the running
sum is a quadrature approximation to the integral in
Equation~\eqref{eq:control-problem}. Interval work or loss is already an
integrated quantity; when used as a cost its normalization must account for
the outer $\Delta t$ in the score (for example, using interval loss divided
by $\Delta t$ as an average loss power). The declared consequence factors,
rather than an assumed identification of energy with cost, specify the task.

Changing the weights $w$ can rescore the same predicted futures. Changing
the configuration $\kappa$ assembles a different field and transition from
the same component laws. Changing the numerical step size changes the
approximation of those laws, not the laws themselves.

\end{document}